\providecommand{\main}{.} 
\documentclass{article}

\usepackage[preprint]{tmlr}
\usepackage{eqnarray}
\usepackage{mathtools}

\usepackage[utf8]{inputenc} %
\usepackage[T1]{fontenc}    %
\usepackage{hyperref}       %
\usepackage{url}            %
\usepackage{booktabs}       %

\usepackage{nicefrac}       %
\usepackage{microtype}      %
\usepackage{xcolor}         %
\usepackage{amsmath,amsfonts,bm}
\usepackage[singlelinecheck=false,justification=justified]{caption}
\usepackage{longtable}
\usepackage{xcolor}
\usepackage{placeins}
\usepackage{float}
\usepackage{subcaption}
\usepackage{wrapfig}
\usepackage{graphicx}
\usepackage{pgffor}
\usepackage{multirow}
\usepackage{pict2e}
\usepackage{array}
\usepackage{enumitem}

\numberwithin{equation}{section}

\usepackage{todonotes}
\usepackage{tcolorbox}
\usepackage[acronym]{glossaries}

\newcommand{\Exp}[1]{\mathbb{E}[#1]}
\newcommand{\sg}[1]{[#1]_{sg}}
\newcommand{\bbE}{\mathbb{E}}

\newcommand{\cH}{\mathcal{H}}

\providecommand{\Var}{\mathrm{Var}}
\providecommand{\Cov}{\mathrm{Cov}}
\providecommand{\diag}{\mathrm{diag}}

\newcommand{\rvx}{{\mathbf{x}}}
\newcommand{\rvy}{{\mathbf{y}}}
\newcommand{\rvz}{{\mathbf{z}}}
\newcommand{\rvxr}{\tilde{\mathbf{x}}}

\newcommand{\rmW}{{\mathbf{W}}}

\newcommand{\ve}{{\bm{e}}}

\newcommand{\vm}{{\bm{m}}}

\newcommand{\vx}{{\bm{x}}}
\newcommand{\vy}{{\bm{y}}}
\newcommand{\vz}{{\bm{z}}}
\newcommand{\vsigma}{\bm{\sigma}}
\newcommand{\vlambda}{\bm{\lambda}}
\newcommand{\vtheta}{\bm{\theta}}
\newcommand{\vbeta}{\bm{\beta}}

\newcommand{\veps}{\bm{\varepsilon}}
\newcommand{\vzero}{{\bm{0}}}
\newcommand{\vone}{{\bm{1}}}
\newcommand{\vmu}{{\bm{\mu}}}

\newcommand{\mA}{{\bm{A}}}
\newcommand{\mB}{{\bm{B}}}
\newcommand{\mC}{{\bm{C}}}
\newcommand{\mD}{{\bm{D}}}
\newcommand{\mE}{{\bm{E}}}

\newcommand{\mI}{{\bm{I}}}
\newcommand{\mJ}{{\bm{J}}}

\newcommand{\mL}{{\bm{L}}}
\newcommand{\mM}{{\bm{M}}}

\newcommand{\mP}{{\bm{P}}}
\newcommand{\mQ}{{\bm{Q}}}
\newcommand{\mR}{{\bm{R}}}
\newcommand{\mS}{{\bm{S}}}
\newcommand{\mT}{{\bm{T}}}
\newcommand{\mU}{{\bm{U}}}
\newcommand{\mV}{{\bm{V}}}
\newcommand{\mW}{{\bm{W}}}
\newcommand{\mX}{{\bm{X}}}
\newcommand{\mY}{{\bm{Y}}}

\newcommand{\mLambda}{\bm{\Lambda}}
\newcommand{\mSigma}{{\bm{\Sigma}}}

\newcommand{\mIpm}{{\mI_{\pm}}}

\newcommand{\cJ}{\mathcal{J}}
\newcommand{\cL}{\mathcal{L}}

\newcommand{\mSigmay}{\bm{\Sigma}_y}
\newcommand{\mSigmays}{\bm{\Sigma}_{y_*}}

\newcommand{\vxr}{\tilde{\vx}}

\DeclareMathOperator*{\argmin}{argmin}

\DeclareFontFamily{U}{BOONDOX-calo}{\skewchar\font=45 }
\DeclareFontShape{U}{BOONDOX-calo}{m}{n}{
  <-> s*[1.05] BOONDOX-r-calo}{}
\DeclareFontShape{U}{BOONDOX-calo}{b}{n}{
  <-> s*[1.05] BOONDOX-b-calo}{}
\DeclareMathAlphabet{\mathcalboondox}{U}{BOONDOX-calo}{m}{n}
\SetMathAlphabet{\mathcalboondox}{bold}{U}{BOONDOX-calo}{b}{n}
\DeclareMathAlphabet{\mathbcalboondox}{U}{BOONDOX-calo}{b}{n}

\newcommand{\jay}{\mathcalboondox{ j}}
\newcommand{\jayb}{\mathcalboondox{ j}_\text{B}}
\newcommand{\cJb}{\mathcal{ J}_\text{B}}

\newcommand{\sign}{\text{sign}}

\providecommand{\colnorm}[1]{||#1||_{2,\text{col}}}

\newcommand{\pdrv}[2]{\frac{\partial #1}{\partial #2}}

\newcommand{\opt}{^{(*)}}

\newcommand{\true}{_{\scriptscriptstyle\mathcal{T}}}

\newcommand{\rank}{\text{rank}}
\newcommand{\R}{\mathbb{R}}
\usepackage{xr}
\usepackage{subfiles} %

\usepackage{ifthen}
\newboolean{printBibInSubfiles}
\setboolean{printBibInSubfiles}{true}
\def\bib{\ifthenelse{\boolean{printBibInSubfiles}}
    {\bibliographystyle{tmlr}\bibliography{references}}
    {}
}

\usepackage{amsthm}
\theoremstyle{definition}

\newtheorem{proposition}{Proposition}
\newtheorem{lemma}{Lemma}
\newcolumntype{C}[1]{>{\centering\arraybackslash} m{#1}}

\usepackage{xcolor}

\usepackage{nomencl}
\makenomenclature

\graphicspath{{tikz/out/}{code/notebooks/}}

\usepackage{fancyhdr}
\title{Recovering identifiable principal eigenvectors: sparsity, regularized autoencoders, and independent principal component analysis (part I: linear perspective)}

\author{Fahdi Kanavati  \& Lucy Katsnith\\
Invertible AI\\
London, U.K. \\
\texttt{\{fkanavati, lkatsnith\}@invertibleai.com}
}
 
\begin{document}
\setboolean{printBibInSubfiles}{false}
\maketitle
\documentclass[../../main.tex]{subfiles}
\ifSubfilesClassLoaded{%
\externaldocument{../../out/main}%
}{}
\begin{document}

\begin{abstract}
Principal component analysis (PCA) is intrinsically connected to linear autoencoders. This connection does not disappear when autoencoders are regularized. In this manuscript, we present a view for understanding regularized autoencoders, including sparse autoencoders, through PCA. This begins with understanding when linear PCA fails to be identifiable. Linear PCA recovers orthonormal principal eigenvectors of the covariance matrix by successively maximizing projected variance, resulting in uncorrelated components. However, when two or more components have equal (or nearly equal) variances, their corresponding eigenvectors are theoretically (and practically) unidentifiable. This identifiability failure stems from linear PCA maximizing statistical independence only up to second order. Dropping this second-order restriction, to seek orthonormal principal eigenvectors that maximize statistical independence, improves identifiability and yields a hybrid of linear PCA and independent component analysis (ICA), which we call independent PCA. Independent PCA explains the underlying mechanism of a class of regularized autoencoders, including sparse autoencoders.  Following detailed, illustrated preliminaries on identifiability, PCA, ICA, and autoencoders, we show how and when tied and untied regularized autoencoders perform independent PCA: characterizing their solutions under Gaussian, sub-Gaussian, and super-Gaussian (sparse) source priors, determining identifiability conditions, showing what occurs with misspecified priors, and, from stationary-point analyses, deriving analytical upper bounds on regularization strength, which help determine suitable values to avoid dead features. Experiments confirm the proposed view. Independent PCA reframes regularized autoencoders, including sparse autoencoders, around a fundamental, structure-revealing concept: eigenvectors.
\end{abstract}

\end{document}

\providecommand{\main}{../..} 
\documentclass[\main/main.tex]{subfiles}
\ifSubfilesClassLoaded{%
\externaldocument{\main/out/main}%
}{}

\begin{document}

\section{Introduction}

\subsection{Problem formulation}

\begin{figure}[!h]
    \centering
    \begin{subfigure}[b]{0.64\textwidth}
        \vspace{0pt}
        \includegraphics[width=1\textwidth]{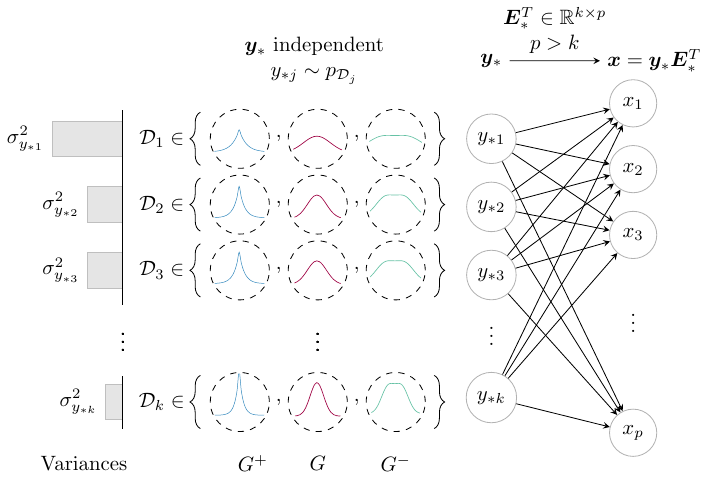}
        \caption{The components of $\vy_*$ are statistically independent and have Gaussian ($G$), sub-Gaussian ($G^-$), or super-Gaussian ($G^+$) distributions. The matrix $\mE_* \in \mathbb{R}^{p\times k}$ is semi-orthogonal, i.e. $\mE_*^T\mE_* = \mI$.}
    \end{subfigure}\hfill
    \hfill
    \begin{subfigure}[b]{0.34\textwidth}
        \vspace{0pt}
        \includegraphics[width=1\textwidth,page=3]{latent-representation.pdf}
        \caption{The low-dimensional latent space $\mathcal{Y}$ is embedded in the high-dimensional input space $\mathcal{X}$. The columns of $\mE_*$ define the generative axes.}
    \end{subfigure}\hfill

    \caption{Illustration of the generative process with low-dimensional sources embedded in a high-dimensional space.} \label{fig:problem-statement}

\end{figure}

Consider the following assumed linear generative process (Fig. \ref{fig:problem-statement}): a high-dimensional observable random vector $\rvx \in \mathcal{X} \subseteq  \mathbb{R}^{1 \times p}$ is generated from a low-dimensional latent random vector $\rvy_* \in \mathcal{Y} \subseteq \mathbb{R}^{1\times k}$ via a \emph{semi-orthogonal} transformation $\mE_*^T \in \mathbb{R}^{k \times p}$, where $\mE_*^T\mE_*=\mI$, such that
\begin{equation*}
    \rvx = \rvy_*\mE_*^T.
\end{equation*}
The columns of $\mE_*$ form an orthonormal basis -- the generative basis -- whose axes are the generative axes.
In this basis, the components of $\rvy_*$ constitute the sources, the generative factors. The sources are assumed to be statistically independent, each being either Gaussian or non-Gaussian, with zero mean ($\Exp{\rvy_*} = \vzero$), and are ordered by their variances $\vsigma_{y_*}^2$. The variances are not necessarily unitary, and subsets of them may be equal or nearly equal.

Now, suppose that we observe $n \gg p$ data points $\{\vx_i\}_{i=1}^n$ of $\rvx$.
From these observations alone, we want to recover their corresponding source values $\{\vy_{*i}\}_{i=1}^n$, which is the same as wanting to recover the transformation $\mE_*$, because, once $\mE_*$ is known, we can compute $\vy_* = \vx\mE_*$.

To perform the recovery, we introduce a linear model with the above assumptions, taking the form
\begin{equation*}
    \rvy = \rvx\mW,
\end{equation*}
where $\mW \in \mathbb{R}^{p\times k}$ is a semi-orthogonal transformation. And we want an estimator  $\hat{\mW}_n$ of $\mW$ to converge to $\mE_*$ at the limit of infinite data.

\begin{figure}
    \center
    \includegraphics[page=2]{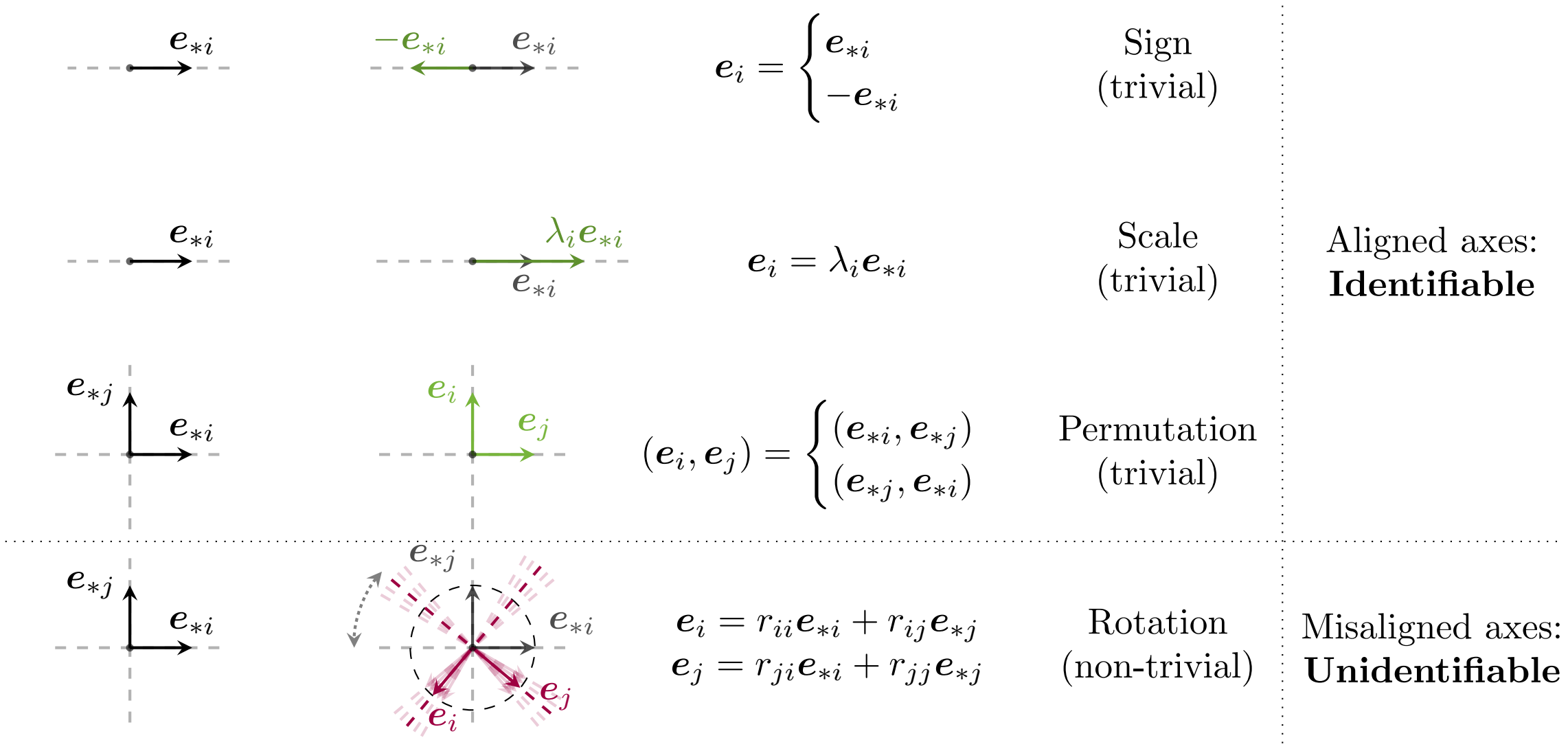}
    \caption{With arbitrary trivial transformations -- sign, scale, permutation -- the eigenvectors remain aligned with the same fixed axes, making them identifiable. With an arbitrary non-trivial transformation -- rotation -- there are infinitely many eigenvectors that do not align with the original axes, making the eigenvectors unidentifiable.}
    \label{fig:trivial-nontrivial-indeterminacies}
\end{figure}

Without further assumptions, recovering $\mE_*$ without some indeterminacies is impossible.  Nonetheless, we would be satisfied if these indeterminacies are trivial. Specifically, if at the limit of infinite data, we have 
\begin{equation}
    \hat{\mW}_n \underset{n \to \infty}{\longrightarrow}  \mE = \mE_*\mIpm\mP_s, \label{eq:identifiable-target}%
\end{equation}
where $\mIpm$ is an arbitrary sign matrix, and $\mP_s$ is an arbitrary diagonal block permutation matrix. Both are trivial indeterminacies\footnote{Scaling is also a trivial indeterminacy, but it is absent here because the basis vectors are constrained to be orthonormal.},  because arbitrary reversals or permutations of the basis vectors leave the vectors aligned with the original generative axes. Even though the recovered basis, in the presence of such trivial indeterminacies, is not exactly unique, the generative axes and the target of the estimator remain trivially unique -- in other words, identifiable.
By contrast, if the target contains non-trivial indeterminacies, such as rotations, the basis vectors would be arbitrarily mixed; there would be infinitely many axes that do not align with the original generative axes. In the presence of non-trivial indeterminacies, it would be impossible to identify which axes correspond to the original generative axes (see Fig. \ref{fig:trivial-nontrivial-indeterminacies}), so the axes would be unidentifiable. 

Identifiability under the assumed model, in this sense, is a prerequisite for consistent recovery. If the target of an estimator is unidentifiable, consistent recovery of the sources is impossible \citep[p.~62]{van2000asymptotic}.
When identifiability holds, however, the estimated sources acquire a definite meaning: if the model is well-specified, they converge to the \emph{true} statistically independent sources up to trivial indeterminacies; and if 
it is misspecified, they converge to \emph{pseudo‑true} \citep{white1982maximum} sources up to trivial indeterminacies -- the best possible approximation given the model's constraints, and so they may not be truly statistically independent, but still are as maximally statistically independent as possible.

In this manuscript, we are interested in how such an estimator can be implemented with a particular model architecture: an autoencoder. Specifically,  how can an autoencoder be made to recover the semi-orthogonal transformation corresponding to the identifiable target in Eq.~\ref{eq:identifiable-target}?

To answer this, we first need to understand the nature of this semi-orthogonal transformation and the conditions of its identifiability.
For that, we need only start by looking at what transformations do \emph{not} change -- eigenvectors.

\subsection{Orthonormal principal eigenvectors that maximize statistical independence}

Consider the population covariance matrix $\Cov(\rvx,\rvx) = \Exp{\vx^T\vx}$. It can be easily verified that the orthonormal columns of $\mE_*$ are, in fact, its principal eigenvectors, and the variances of the sources are its principal eigenvalues. 

Indeed, given that the components are assumed statistically independent, and therefore uncorrelated\footnote{Although statistical independence implies uncorrelatedness, uncorrelatedness does not always imply statistical  independence \citep[p.~140]{casella2024statistical}.}, we have $\Exp{\vy_*^T\vy_*}= \diag(\vsigma_{y_*}^2)$.  Expanding the covariance gives 
\begin{align*}
    \Cov(\rvx,\rvx) = \Exp{\vx^T\vx}= \mE_*\Exp{\vy_*^T\vy_*}\mE_*^T= \mE_*\diag(\vsigma_{y_*}^2)\mE_*^T,
\end{align*}
which is precisely the form of an eigendecomposition.

\begin{figure}[!h]
    \centering
    \includegraphics[]{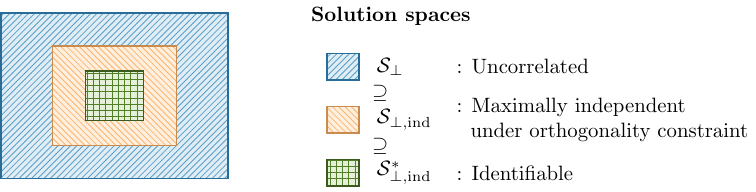}
    \caption{Linear PCA recovers solutions
in $\mathcal{S}_{\perp}$, which includes the maximally independent
solutions $\mathcal{S}_{\perp,\text{ind}}$, which in turn includes the
identifiable solutions $\mathcal{S}^*_{\perp,\text{ind}}$,
with $\mE_* \in \mathcal{S}^*_{\perp,\text{ind}}$. For linear
PCA these sets only coincide when eigenvalues are distinct.
}
\label{fig:pca-solution-space}
\end{figure}

We might therefore expect that we can recover $\mE_*$ by performing the reduced eigendecomposition of the covariance matrix -- the algebraic method underlying linear principal component analysis (PCA)  \citep{pearson1901liii,hotelling1933analysis}. 
But linear PCA seeks only components that are uncorrelated, 
which are not necessarily independent nor identifiable.
The identifiable eigenvectors, $\mE_*$, exist in the solution space of linear PCA, but its solution space does not always consist only of identifiable solutions (see Fig.~\ref{fig:pca-solution-space}). In order to recover $\mE_*$, the reduced eigendecomposition needs to result in components that are maximally independent, and also in eigenvectors that are identifiable. With linear PCA, these only hold under a certain condition: when eigenvalues are distinct.

\subsection{The identifiability problem of linear PCA}

The identifiability problem of linear PCA can be split into two aspects: theoretical and practical.

\subsubsection{Repeated eigenvalues induce a subspace rotation indeterminacy}

\begin{figure}[!h]

    \centering
    \begin{subfigure}[t]{0.52\textwidth}
        \centering
        \includegraphics[page=1,width=\textwidth]{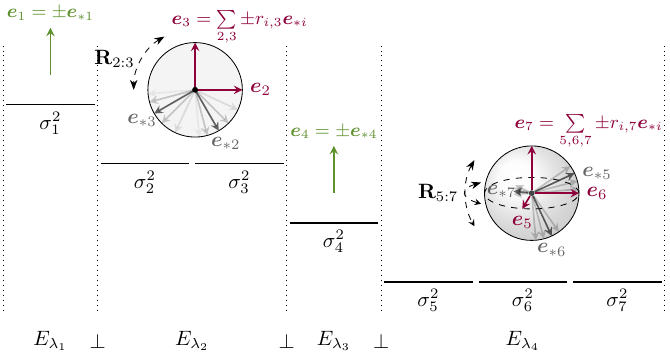}
        \caption{\centering
        }
        \label{fig:pca-entangled-eigenspaces}
    \end{subfigure}
    \hfill
    \begin{subfigure}[t]{0.44\textwidth}
        \centering
        \includegraphics[width=1\textwidth,page=2]{block-matrix.pdf}
        \caption{\centering}
        \label{fig:block-matrix}
    \end{subfigure}

    \caption{The identifiability problem of linear PCA, illustrated in $\mathbb{R}^7$. (a) In eigenspaces that have more than one eigenvector, the eigenvectors are unidentifiable. 
    In theory, when the eigenvalues $\lambda_i$ are  repeated, that is, the variances $\sigma_j^2$ are equal, the corresponding eigenspace is multidimensional, and any arbitrary rotation of eigenvectors in multidimensional eigenspaces are also eigenvectors. In one-dimensional eigenspaces, rotations are impossible. Thus, the eigenvectors in one-dimensional eigenspaces ($E_{\lambda_1}$ and $E_{\lambda_3}$) are identifiable, whereas the eigenvectors in multidimensional eigenspaces ($E_{\lambda_2}$ and $E_{\lambda_4}$) are not. (b) In matrix form, the eigenvectors can be expressed as $\mE = \mE_*\mIpm\mR_s$, where $\mIpm$ is an arbitrary sign matrix and $\mR_s$ is a block rotation matrix. }
\end{figure}

The theoretical identifiability problem arises when eigenvalues of the population covariance matrix are repeated, i.e. degenerate, not distinct. 
A repeated eigenvalue has more than one eigenvector, and the eigenvectors within the corresponding multidimensional eigenspace are not trivially unique: arbitrary rotations of those eigenvectors are also eigenvectors\footnote{Within an eigenspace, any nonzero linear combination of eigenvectors is also an eigenvector. Linear combinations of eigenvectors from different eigenspaces are not necessarily eigenvectors.} (\citealp[p.~27]{jolliffe2002principal}; \citealp[p.~103]{hyvarinen2009natural}).
A multidimensional eigenspace thus contains infinitely many valid eigenbases; without further assumptions, its eigenvectors are unidentifiable.
This is illustrated in  Fig. \ref{fig:pca-entangled-eigenspaces}.

In general, an eigendecomposition of $\Cov(\rvx,\rvx)$ in the form $\mE\diag(\vsigma_{y_*}^2)\mE^T$ yields
\begin{align*}
    \mE = \begin{cases}
              \mE_*\mIpm, \quad       & \text{if all eigenvalues are distinct,}  \\
              \mE_*\mIpm\mR_s,  \quad & \text{if some eigenvalues are repeated,}
          \end{cases}
\end{align*}
where $\mR_s$ is an \emph{arbitrary} block diagonal matrix, such that each block is a rotation confined to a multidimensional eigenspace, reducing to identity if all the eigenvalues are distinct, or to a rotation of the entire space if all are equal.
The matrix $\mR_s$ represents a "factor rotation indeterminacy" \citep[p.~23]{harman1976modern} affecting subspaces, or, more precisely, a subspace rotational indeterminacy (SRI) \citep{kanavati2023sigma}.

\subsubsection{Spurious rotations in the sample covariance matrix}
\begin{figure}[!h]
    \begin{subfigure}[t]{0.35\textwidth}
        \centering
        \includegraphics[width=1\textwidth]{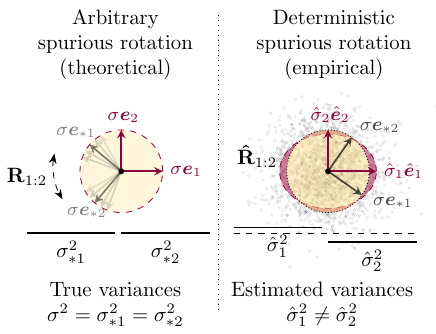}
        \caption{
            Example of a spurious rotation in a 2D eigenspace of linear PCA. In practice, small numerical differences in the estimated variances result in a deterministic spurious rotation, but the eigenvectors are theoretically unidentifiable.
        }
    \end{subfigure}
    \hfill
    \begin{subfigure}[t]{0.63\textwidth}
        \centering
        \includegraphics[page=1,width=\textwidth]{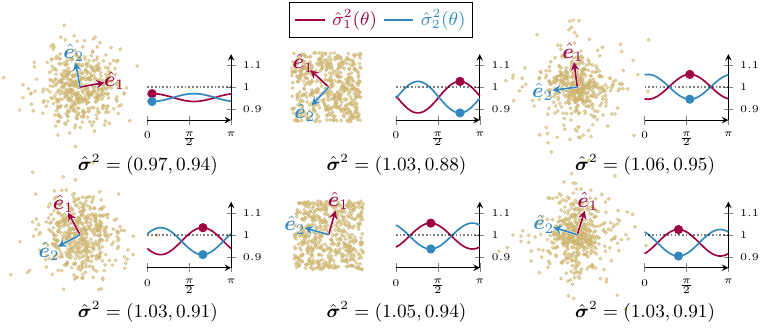}
        \caption{Numerical simulation ($n=500$) with two random seeds of three 2D unit-variance distributions: Gaussian, sub‑Gaussian, and super‑Gaussian. For each, we plot the estimated variances $\hat{\sigma}_1(\theta)$ and $\hat{\sigma}_2(\theta)$ of two orthogonal directions as a function of the rotation angle  $\theta$, and we indicate the maxima that correspond to the two estimated eigenvectors $\hat{\ve}_1$ and $\hat{\ve}_2$.
            Even though, in theory, the distributions are independent and have unit-variances, any finite samples will almost always show slightly unequal sample variances, resulting in spurious deterministic rotations, as seen when comparing different samplings from the same distribution (first vs second row).
        }
        \label{fig:spurious-rotation-b}
    \end{subfigure}
    \caption{In practice, with finite data, linear PCA results in a spurious rotation for components with equal or nearly equal variances. }
    \label{fig:spurious-rotation}
\end{figure}

The \emph{practical} identifiability\footnote{Unlike theoretical identifiability, which does not depend on data,
practical identifiability takes into account the amount and quality of the data \citep{raue2009structural}.} problem arises when working with finite data. 
This is because in theory we work with the population covariance matrix, whereas in practice we work with the \emph{sample} covariance matrix.
The estimated eigenvalues of the latter are almost never exactly equal, simply because sampling noise introduces small numerical differences (see Fig. \ref{fig:spurious-rotation}). This breaks the degeneracy and mixes estimated eigenvectors associated with equal or nearly equal population eigenvalues, producing estimated eigenvectors that are apparently unique.
But these estimated eigenvectors contain a spurious rotation, highly sensitive to tiny fluctuations (\citealp[p.~43]{jolliffe2002principal}; \citealp[p.~103]{hyvarinen2009natural}), making the affected eigenvectors practically unidentifiable. Different samples from the same distribution produce different spurious rotations (see Fig.~\ref{fig:spurious-rotation-b}). Thus, to avoid this problem in practice with linear PCA, the population eigenvalues need to be clearly distinct.

Many real-world data contain sources with equal or nearly equal variances (\citealp[p.~104]{hyvarinen2009natural}; \citealp{meilua2024manifold}), and so linear PCA will fail in practice to recover the sources, despite appearing to return a unique and reproducible solution for any given sample.

\subsubsection{The identifiability problem is due to the Gaussian assumption}

The underlying assumption of linear PCA is that the components are uncorrelated, which is the same as assuming that the components are statistically independent up to second order \citep{comon1994independent}. For a jointly Gaussian distribution, uncorrelatedness is equivalent to statistical independence.
Thus, probabilistically, linear PCA assumes that the sources are statistically independent Gaussians.

A zero-mean Gaussian is fully characterized by its covariance matrix.
From the perspective of a Gaussian, finding orthogonal directions that maximize statistical independence is the same as finding orthogonal directions that successively maximize variance, which can be done by diagonalizing the covariance matrix. Identifiability of the principal axes depends on the variances.
When variances are distinct, the principal axes are identifiable. However, when variances are equal, as in an isotropic Gaussian, all orthogonal directions are statistically independent, and so, due to rotational symmetry, the axes become unidentifiable \citep[p. 161]{hyvarinen2000independent}.

\begin{figure}[!h]
    \centering
    \includegraphics[page=2,width=\textwidth]{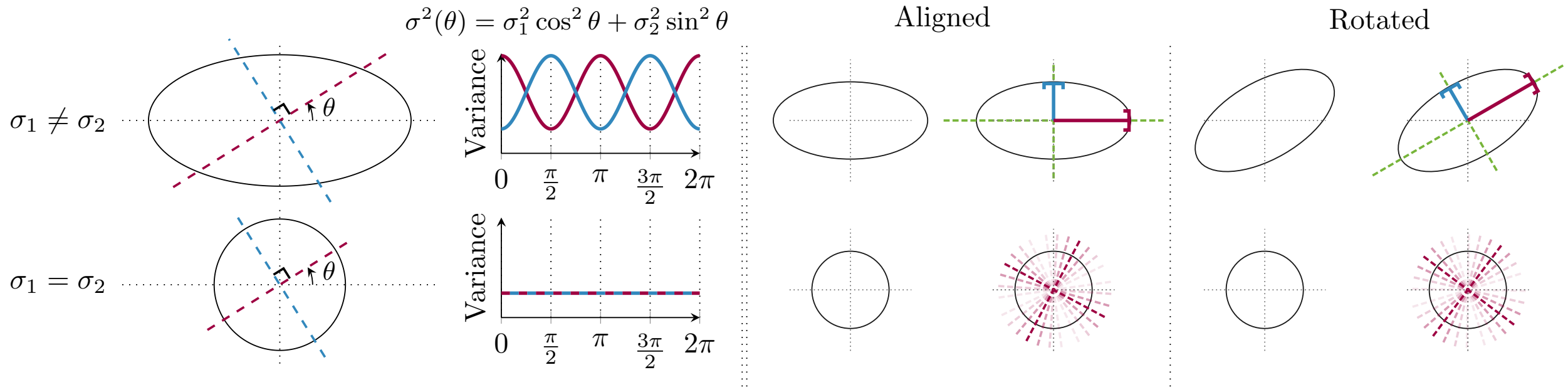}
    \caption{Identifiability of a Gaussian model. Under the assumption that the Gaussian has undergone a rotation, a Gaussian with distinct variances is identifiable. This is because the distinct variances introduce an asymmetry, which allows us to identify unique axes. 
    The variance function of the Gaussian model, $\sigma^2(\theta)$, has extrema at the principal axes, corresponding to orthogonal directions that successively maximize projected variance.
        On the other hand, an isotropic Gaussian is unidentifiable, because variance is the same in all directions: it is rotationally symmetric and has no privileged orthogonal axes.}
    \label{fig:gaussian-rotation}
\end{figure}

The identifiability problem of the Gaussian can be illustrated geometrically (Fig. \ref{fig:gaussian-rotation}).
Consider an ellipse, representing an uncorrelated Gaussian with distinct variances: no matter how it is rotated, we can easily identify that it has been rotated and measurably determine its axes, simply because the distinct lengths of the semi-axes make the orientation identifiable. 
Contrast that with a circle, representing an isotropic Gaussian: after a rotation, it looks the same. Due to its rotational symmetry, we cannot tell that it has been rotated nor can we identify unique axes.

\subsubsection{What happens when linear PCA is applied to non-Gaussian sources?}

\begin{figure}[!h]
    \centering
    \includegraphics[width=\textwidth,page=1,trim=0 20pt 0 0,clip]{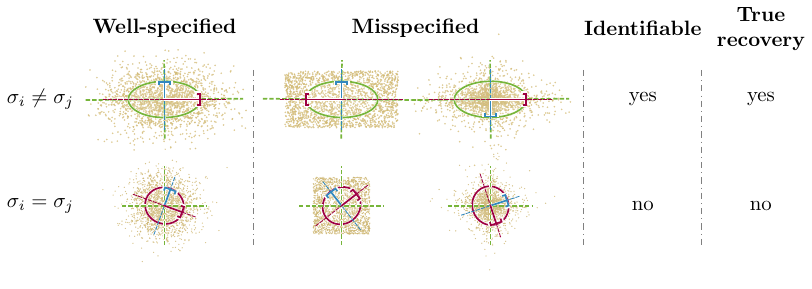}
    \caption{Linear PCA assumes that the data has an uncorrelated Gaussian, which geometrically is akin to fitting ellipses in $\mathbb{R}^2$. From an optimization perspective, this is done by iteratively looking for orthogonal axes that maximize projected variance.
        Except in the case of the isotropic Gaussian, the true generative axes correspond to axes that maximize statistical independence.
        As long as the sources variances are clearly distinct, the axes that maximize variance align with the axes that maximize statistical independence for both Gaussian and non-Gaussian sources, even when the linear PCA model is misspecified.
        But when the source variances are equal (or nearly equal), linear PCA fails when misspecified, because the orthogonal axes that maximize projected variance no longer align with the orthogonal axes that maximize statistical independence for non-Gaussian sources.
    }
    \label{fig:gaussian-fitting-var}
\end{figure}

\begin{figure}[!h]
    \centering
    \includegraphics[page=2]{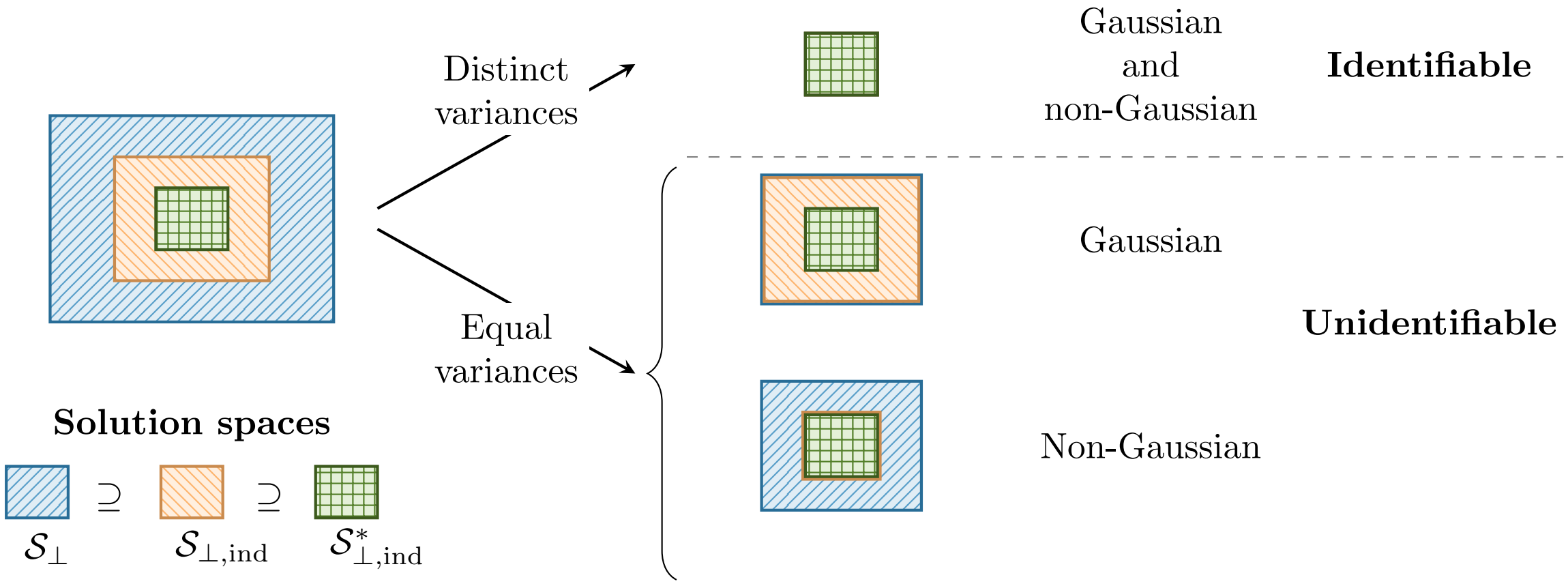}
    \caption{Solution space of linear PCA, when applied to Gaussian or non-Gaussian sources with distinct or equal variances.}
\label{fig:pca-solution-space-2}
\end{figure}

As long as the sources have distinct variances, linear PCA results in identifiable \emph{orthonormal} principal eigenvectors that maximize statistical independence, even under the misspecified case where the sources are non-Gaussian  (see Fig. \ref{fig:gaussian-fitting-var} and \ref{fig:pca-solution-space-2}).  
In other words, when variances are distinct, the orthogonal axes that successively maximize variance align with the orthogonal axes that maximize statistical independence, for both Gaussian and non-Gaussian sources.

In degenerate eigenspaces, where variances are equal, linear PCA remains unidentifiable. However, there is one main distinction: for true Gaussian sources, all orthonormal directions are statistically independent, whereas this is \emph{not} the case for non-Gaussian sources (see Tab.~\ref{tab:variance-independence}).

\begin{table}[h]
\centering
\renewcommand{\arraystretch}{1.8}
\begin{tabular}{l | >{\large}c | >{\large}c}
 & \textbf{Gaussian} & \textbf{Non-Gaussian} \\

$\sigma_i \neq \sigma_j$ & variance $\implies$ independence & variance $\implies$ independence \\
$\sigma_i = \sigma_j$ & variance $\implies$ independence & variance $\;\not\!\!\!\implies$ independence \\

\end{tabular}
\caption{Variance-independence implications under different distribution assumptions when successively maximizing variance subject to an orthogonality constraint. For a Gaussian distribution, successively maximizing variance is equivalent to maximizing statistical independence regardless of variance. However, for non-Gaussian sources, maximizing variance fails to maximize statistical independence when variances are equal.}
\label{tab:variance-independence}
\end{table}

\begin{figure}[h!]
    \includegraphics[width=\textwidth, page=1]{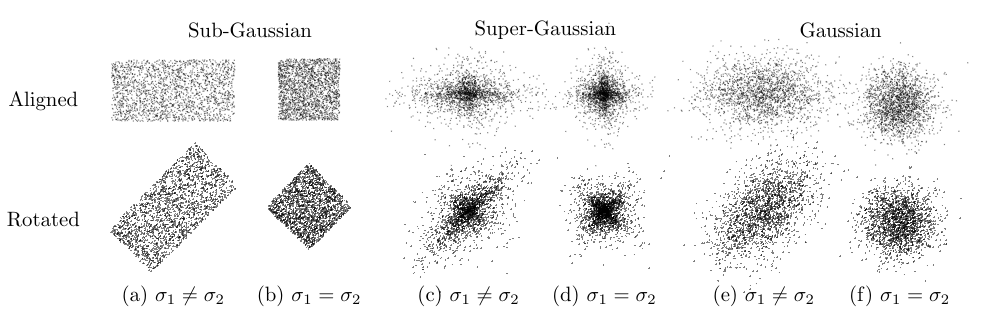}
    \caption{Identifiability of a rotation based on characteristics of different distributions.
        We can see that we can visually identify the rotation for all (a-e), except the isotropic Gaussian (f).
        When the source variances are clearly distinct (a, c, e),  the asymmetric axes create easily identifiable landmarks regardless of the distribution.
        When the source variances are equal (b, d, f),
        the distinctive shapes of the unit-variance sub- and super-Gaussian distributions (b, d) create identifiable landmarks -- they are identifiable by their non-Gaussianity.
        The isotropic Gaussian (f) has no distinctive landmarks, for the distribution looks exactly the same after a rotation -- it is unidentifiable.
    }
    \label{fig:distribution-identifiability}
\end{figure}

For non-Gaussian sources that have equal variances, there are still identifiable orthogonal directions that maximize statistical independence; linear PCA simply cannot identify them because of the Gaussian assumption. 
Non-Gaussian distributions have distinctive shapes, such as thin or heavy tails, sparse or dense structure, that break the rotational symmetry and create identifiable landmarks corresponding to axes that maximize independence (Fig. \ref{fig:distribution-identifiability}).
A model that exploits the non-Gaussianity of the sources can therefore use these landmarks to make such sources identifiable. 
  
Such aspects of non-Gaussianity can be quantified using criteria based on sparsity or higher order moments. Optimizing such a criterion, by maximizing or minimizing it depending on whether a source is sub- or super-Gaussian, maximizes the statistical independence of non-Gaussian components.
Maximizing statistical independence by maximizing non-Gaussianity is one leading estimation principle of linear independent component analysis (ICA)  (\citealp{comon1994independent}; \citealp[p.~165]{hyvarinen2000independent}).

\subsection{Independent PCA: principal eigenvectors that maximize statistical independence}
\label{sec:independent-pca-intro}

To make the identifiability of PCA not depend on sources variances, we simply need to drop the restriction of maximizing statistical independence only up to second order, which is equivalent to removing the assumption that the independent sources are only Gaussian.
This leads to a combination of linear PCA and ICA, a method that recovers independent principal components, which we call \textbf{independent PCA}.

Independent PCA recovers \emph{orthonormal} principal eigenvectors that maximize statistical independence. It is a special case of linear ICA  in which the recovered unmixing matrix is constrained so that its columns are orthonormal eigenvectors of the input covariance matrix\footnote{In linear ICA, the full recovered transformation matrix is not necessarily semi-orthogonal, and its columns do not necessarily correspond to principal eigenvectors of the input covariance matrix. A discussion on the distinction between independent PCA (in the form of nonlinear $\sigma$-PCA) and linear ICA can be found in \citet{kanavati2023sigma} and Section~\ref{sec:linear-ica}.}.
Linear PCA, in turn, is a special case of independent PCA that maximizes statistical independence only up to second order, or, equivalently, assumes Gaussian sources. 
One way to interpret independent PCA is that it maximizes projected variance to recover eigenspaces, and it maximizes non-Gaussianity, within each multidimensional eigenspace, to make the eigenvectors identifiable.

The identifiability of  independent PCA no longer depends on source variances, and the usual ICA identifiability result applies within \emph{each} eigenspace: the eigenvectors are identifiable as long as at most one of the sources -- within each eigenspace -- is Gaussian.
When this holds, the theoretical solutions of linear PCA and independent PCA, when some variances are equal, differ as follows:
\begin{equation}
    \mE = \begin{cases}
        \mE_*\mIpm\mR_s               \qquad\qquad(\text{Linear PCA})                   \\
        \mE_*\mIpm\mP_s\qquad\qquad(\text{Independent PCA})\label{eq:identifiable-form}
    \end{cases}
\end{equation}
Thus, as long as its assumptions are met, independent PCA eliminates the SRI from the linear PCA solution, recovering the identifiable PCA solution.

\subsubsection{Identifiability when sources are isotropic Gaussian}

When the sources are isotropic Gaussian, a model that assumes statistical independence of the sources is unidentifiable. However, there is still a possibility of recovering identifiable orthonormal eigenvectors if the \emph{eigenvectors themselves} are non-Gaussian. A typical case would be if the eigenvectors are sparse. Existing methods that do this are generally known as sparse PCA  \citep{zou2006sparse, shen2008sparse}, which are related to lasso \citep{tibshirani1996regression}.

\subsection{Connection to autoencoders}

\begin{figure}[!h]
    \centering
    \includegraphics[page=1]{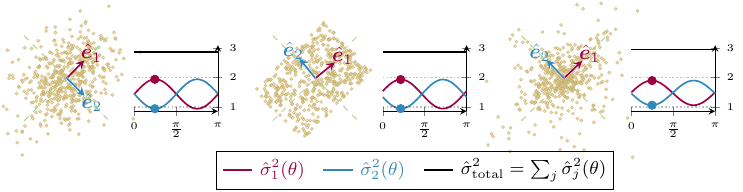}
    \caption{Total variance is rotationally invariant. When sources have distinct variance, the projected variance (blue and red) varies based on the direction, but the total sum (black) remains constant, providing no information about the direction of the eigenvectors. The plotted estimated eigenvectors, marked with dots on the variance curves, correspond to those obtained via eigendecomposition.}
    \label{fig:total-variance-invariance}
\end{figure}

We can now address the connection between PCA and autoencoders. All forms of the PCA solution reside in the subspace spanned by the principal eigenvectors, denoted by $\mathcal{V}_{\text{PCA}}$. Within $\mathcal{V}_{\text{PCA}}$, there exists an infinite number of (orthogonal and non-orthogonal) bases. In all orthonormal bases of  $\mathcal{V}_{\text{PCA}}$, the \emph{total} projected variance is constant and maximal, equal to the sum of the eigenvalues. (See Fig. \ref{fig:total-variance-invariance}.)

From an optimization perspective, maximizing \emph{total} variance is equivalent to minimizing the squared error reconstruction loss of a linear autoencoder  \citep{baldi1989neural}, resulting in a global optimum that lies in $\mathcal{V}_{\text{PCA}}$.
That is, given two matrices $\mW_e \in \mathbb{R}^{p \times k}$ and $\mW_d \in \mathbb{R}^{p \times k}$, representing the encoder and the decoder, respectively, and denoting the latents as  $\vy = \vx\mW_e$ and the reconstructed inputs as $\vxr = \vx\mW_e\mW_d^T$, then it can be easily verified that
\begin{equation}
   \mathcal{L}_{\text{rec}}(\mW) =  \Exp{|| \vx-\vx\mW_e\mW_d^T||^2}
\end{equation}
achieves its global minimum with
\begin{equation}
    \mW_e{\opt} =  \mE\mT \qquad\text{and}\qquad  \mW_d{\opt} =  \mE\mT^{-T},
\end{equation}
where $\mT \in \text{GL}_k(\mathbb{R})$ is an arbitrary invertible matrix. In other words, the columns of $\mW_e{\opt}$ are arbitrary linear combinations of all the eigenvectors, but they are not necessarily eigenvectors themselves\footnote{A nonzero linear combination of eigenvectors is an eigenvector only if the eigenvectors belong to the \emph{same} eigenspace.}.

The origin of the indeterminacy $\mT$ is easily justified: in a product of any two matrices, it always holds that $\mW_e\mW_d^T = \mW_e\mT\mT^{-1}\mW_d^T = \mW_e'\mW_d^{'T}$.
If the autoencoder is tied, i.e. $\mW_e = \mW_d = \mW$, the indeterminacy $\mT$ reduces to an orthogonal matrix $\mQ$.
This indeterminacy, whether $\mT$ or $\mQ$, represents an arbitrary change of basis, and the loss is invariant under it.
This invariance induces a symmetry, and no particular basis is favoured over the other, so every basis of $\mathcal{V}_{\text{PCA}}$ is equally a valid solution.
An optimum obtained from a reconstruction loss alone is therefore unidentifiable.

From a probabilistic perspective, the squared error reconstruction loss is derived by assuming that
\begin{equation*}
    \tilde{\rvx} = \underbrace{\rvx\mW_e}_{=\rvy}\mW_d^T + \veps,
\end{equation*}
where $\veps \sim \mathcal{N}(\vzero,\mI)$. That is, the output random variable consists of a linear reconstruction of the input random variable corrupted by additive isotropic Gaussian noise. This is equivalent to
\begin{equation*}
    p(\tilde{\vx}|\mW_e,\mW_d) \sim \mathcal{N}(\rvx\mW_e\mW_d^T,\mI).
\end{equation*}
Note that this model makes only one distributional assumption: the reconstruction has some Gaussian noise. It does not make any assumptions about the transformations or the sources. 

\subsubsection{Priors as regularizers}
For an autoencoder to recover the identifiable PCA solution, what is lacking, then, are further assumptions about the eigenvectors or the sources, or both, that would break the symmetry of the unregularized autoencoder, and select a particular basis. 

Consider, for example, the tied autoencoder. Such further assumptions are represented in the model by including priors, placed on the latents $\vy$, on the weights $\mW$, or on both:
\begin{center}
    \includegraphics{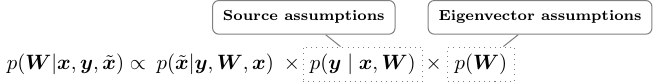}
\end{center}

From an optimization perspective, such priors take the form of regularizers, where the objective becomes
\begin{equation*}
    \mathcal{L}(\mW) =  \mathcal{L}_\text{rec}(\mW) + \mathcal{L}_\text{reg}(\mW).
\end{equation*}
Intuitively, we can understand the actions of the two loss terms as follows: the reconstruction loss confines the solution to $\mathcal{V}_{\text{PCA}}$, while the regularizer favours a solution, within that space, corresponding to a particular basis.
A suitable regularizer, derived from an appropriate choice of prior, introduces an asymmetry that breaks the symmetry of the unregularized autoencoder, allowing the recovery of  PCA solutions with different degrees of identifiability (see Tab.~\ref{tab:source-assumptions-identifiability}). 

\begin{figure}[!h]
    \centering
    \includegraphics[]{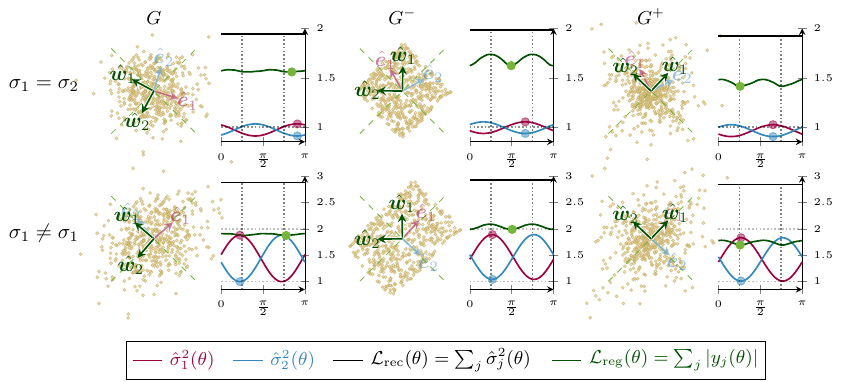}
    \caption{Illustrative example  in 2D showing how a prior favours a particular solution. Here we use a tied sparse autoencoder. 
    Data ($n=500$) were generated from three distributions (Gaussian, sub-Gaussian, and super-Gaussian) with equal (top row) or distinct variances (bottom row), and were rotated by $\pi/4$.
    Vertical dotted lines correspond to the true generative angle.  The faded red and blue vectors correspond to eigenvectors estimated via eigendecomposition.
    The reconstruction loss $\mathcal{L}_\text{rec}(\mW)   = ||\vx-\vx\mW\mW^T||_2^2= \mathcal{L}_{\text{rec}}(\theta)$, reparametrized by $\theta$ is constant for all angles, so it cannot identify a particular solution. On the other hand, the loss of the sparsity regularizer (super-Gaussian Laplace prior)  $\sum|(\vx\mW)_j|$ has maxima for all except the isotropic Gaussian (at the limit of infinite data). The sparsity regularizer recovers the principal eigenvectors for the super-Gaussian distributions (regardless of variance) and for the anisotropic Gaussian. For the sub-Gaussian, it recovers a solution that is biased. For the isotropic Gaussian, the recovered eigenvectors have a spurious rotation.}
    \label{fig:rec-sparse-reg-2d-example}
\end{figure}

\begin{table}[!h]
    \centering
    \begin{tabular}{l|l|p{4.5cm}|p{6cm}}
         \toprule
        \textbf{Model} &\textbf{Prior on} & \textbf{Assumption} & \textbf{Identifiability condition}   \\
        \midrule
        PCA subspace & Sources & None (improper uniform prior, i.e.\ an isotropic Gaussian in the limit of infinite variance) & Unidentifiable   \\
        Linear PCA & Sources & Independent Gaussian & Distinct source variances \\
        Sparse autoencoder & Sources & Independent super-Gaussian & At most one Gaussian source in each eigenspace; otherwise, super-Gaussian Sources \\
                Independent PCA &Sources & Independent  & At most one Gaussian source in each eigenspace \\
                \midrule
            Sparse PCA & Weights & Independent super-Gaussian  & Sparse eigenvectors, even if sources are isotropic Gaussian \\
    \end{tabular}
    \caption{Assumptions and identifiability conditions for the recovery of identifiable principal eigenvectors, by the target of the prior.}
    \label{tab:source-assumptions-identifiability}
\end{table}

\begin{figure}[!h]
    \centering
    \includegraphics[page=2]{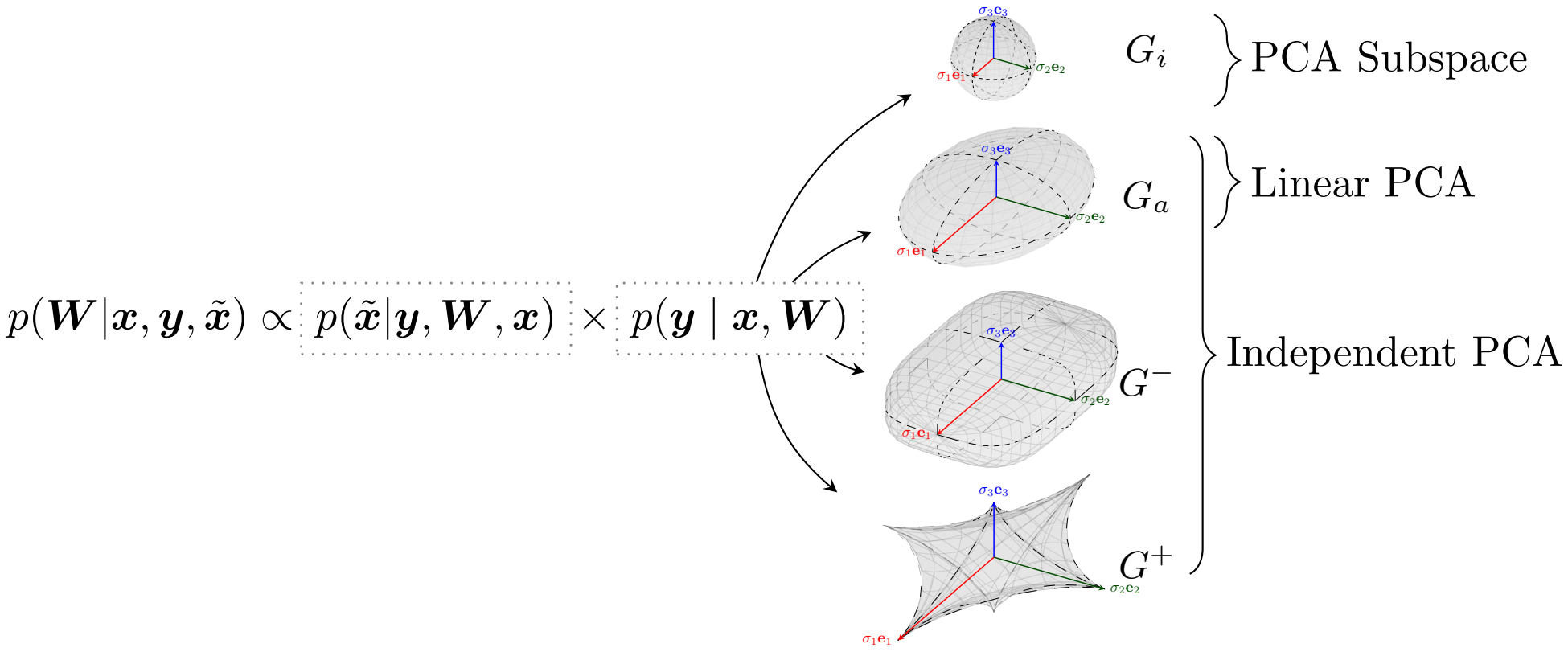}
\caption{Probabilistic view of a tied autoencoder under different priors on the sources. Subspace PCA corresponds to an isotropic Gaussian prior ($G_i$), which, at the limit of infinite variance, becomes an uninformative prior and reduces to minimizing the reconstruction loss without regularization; at finite variance, the prior yields a truncated subspace solution whose degree of truncation depends on the variance value. Linear PCA corresponds to an anisotropic Gaussian prior ($G_a$), whose components have distinct variances. Independent PCA corresponds to priors that may be anisotropic Gaussian ($G_a$), super-Gaussian ($G^+$), or sub-Gaussian ($G^-$).}
    \label{fig:method-summary}
\end{figure}

\paragraph{Source assumptions.} Consider the case of various source assumptions for a tied autoencoder, illustrated in Fig. \ref{fig:method-summary}. When the prior on the latents is uninformative, such as an isotropic Gaussian (geometrically, a hypersphere) at the limit of infinite data, the resulting solution lies in the PCA subspace.
When the prior on the latents is a diagonal Gaussian distribution with distinct variances (geometrically, a hyperellipsoid), the resulting solution corresponds to the canonical linear PCA solution. An autoencoder with such a prior is equivalent to the weighted subspace learning algorithm  \citep{oja1992principal}.
In contrast, if the prior is a diagonal non‑Gaussian (sub‑ or super‑Gaussian) distribution (geometrically, rectangular hyperellipsoid or astroidal hyperellipsoid), the solution corresponds to independent PCA.

Understanding regularized autoencoders from this point of view allows us to better understand how they work, when they fail, and what happens when they are misspecified. In particular, it provides a better understanding of sparse autoencoders, which assume a super-Gaussian prior in the form of a Laplace distribution: under a super-Gaussian source model, they implement independent PCA. Figure~\ref{fig:rec-sparse-reg-2d-example} illustrates this in 2D for a sparse autoencoder.

\subsection{Aims and overview}

This manuscript presents a unified probabilistic view of the recovery of identifiable eigenvectors of the covariance matrix. This problem sits at the intersection of PCA, ICA, and their neural implementation in the form of regularized autoencoders, of which a special case is the sparse autoencoder. Although each of these methods has been studied in isolation, the direct relationship between principal eigenvectors and the learned autoencoder weights is rarely made explicit in the case of regularized autoencoders, especially sparse autoencoders; our goal is to illuminate this relationship, providing a framework for understanding the solution of a certain class of regularized autoencoders in terms of eigenvectors and eigenvalues, fundamental objects in linear algebra for revealing intrinsic structures. We primarily focus on the statistical independence of the sources as a means to identifiability, and propose the generalization of PCA as the unifying concept: independent PCA.

We begin with preliminaries on PCA, ICA, identifiability, and the intrinsic relationship between PCA and autoencoders. We show how the identifiable, or partially identifiable, PCA solutions can be recovered from both linear PCA and independent PCA, and how each can be implemented as regularized autoencoders. We then characterize which solution is recovered depending on whether the autoencoder is tied or untied, and on whether the priors on the components are Gaussian, sub-Gaussian, or super-Gaussian.
In particular, under such priors, we provide a theoretical explanation for the behaviour of regularized autoencoders, including sparse autoencoders, highlighting under what conditions they fail, and what happens when they are misspecified. Specifically, from an analysis of the stationary point, we derive upper bounds for the regularization strength that allow for the recovery of all the principal eigenvectors, providing an understanding how that strength is related to the minimum eigenvalue and the distribution of the data. We also show how to handle mixtures of source distributions, which stem directly from existing ICA literature.
Finally, we report empirical results that confirm the theory.

\end{document}

\documentclass[../../main.tex]{subfiles}
\ifSubfilesClassLoaded{%
\externaldocument{../../out/main}%
}{}

\begin{document}

\section{Preliminaries I: indeterminacies, estimation, and identifiability}

In this section we start with indeterminacies, ambiguities that arise in matrix decompositions, which may be trivial or non-trivial; the data-generating process and the notion of disentangled factors; and  model specification and estimation, which addresses recovery of optimal parameters from finite data. We then discuss how these depend on a fundamental property: identifiability, which determines when a parameter or latent variable is uniquely determined up to trivial indeterminacies. We end on how parameters or latent variables can be made identifiable via informative assumptions.

In this manuscript, vectors are represented as row vectors, and matrices act on them from the right, e.g. a matrix $\mA$ maps a vector $\vx$ to $\vx\mA$.

\subsection{Indeterminacies in matrix decompositions}
\label{sec:indeterminacies}
Whenever we have a product of two matrices  $\mA \in \mathbb{R}^{p\times k}$ and $\mB \in \mathbb{R}^{k\times q}$, we can always inject between them the product $\mT^{-1}\mT = \mI$, where $\mT \in \operatorname{GL}(k,\mathbb{R})$\footnote{The general linear group $\operatorname{GL}(k,\mathbb{R})$ is the subset of invertible matrices in $\R^{k\times k}$ with non-zero determinant.} is an arbitrary invertible matrix -- an \textbf{indeterminacy}.

This means that if we decompose a matrix $\mW  \in \mathbb{R}^{p\times q}$ into a product of two matrices, then, without other assumptions, this decomposition will \emph{not} be unique, simply because we can always write
\begin{align}
    \mW = \mA\mB =  \mA\underbrace{\mT^{-1}\mT}_{\mI}\mB =   (\mA\mT^{-1})(\mT\mB) = \mA'\mB', \label{eq:prod-indeterminacy}
\end{align}
with $\mT$ being an indeterminacy. 

One way to interpret such an indeterminacy is as a change of basis.
The decomposition of a transformation into $\mA\mB$ introduces an intermediate \emph{latent space} between the input and output spaces. The matrix $\mA$ maps the data from the input space to the latent space, while $\mB$ maps it from the latent space to the output space.  
But, within the latent space, there exists infinitely many possible bases. Changing from one basis to another is an invertible transformation, so unless we specify based on additional assumptions a preferred basis, all bases are equally valid.

\begin{figure}[!h]
    \centering
    \includegraphics[width=1\textwidth]{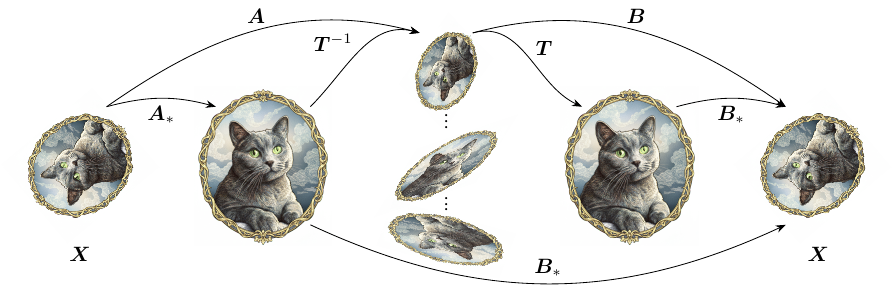}
    \caption{Suppose we want to figure out the most meaningful reversible transformation of an image. Letting $\mX$ denote the matrix of pixel coordinates, we want to transform it with $\mA$ into $\mX\mA$, while being able to invert it with $\mB$ such that $\mA\mB = \mI$. Although there exists many intermediate transformations such that $\mX=\mX\mA\mB$, there exists a preferred transformation $\mA_*$ using a preferred basis where $\mX\mA_*$ results in a cat that is upright. An "upright cat" is meaningful.  }
    \label{fig:indeterminacy-image-rotate}
\end{figure}

What we typically want is to pick a preferred basis in which the decomposition satisfies certain meaningful properties, or corresponds in some sense to the "true" basis.
Let  $\mA_*$ and $\mB_*$ denote the matrices expressed with respect to this preferred basis. Then the set of all decompositions representing the same overall transformation is
$$\mathcal{S} = \big\{ (\mA_*\mT^{-1}, \mT\mB_*)\ : \mT \in \operatorname{GL}(k,\mathbb{R}) \big\}.$$
Figure  \ref{fig:indeterminacy-image-rotate} illustrates an example where a transformation is expressed in a preferred basis.

\subsubsection{Semi-orthogonal and diagonal matrices as building blocks}
\label{sec:building-block-matrices}
It is convenient to think of any linear transformation as a composition of simpler transformations, each represented by a matrix with special structure: diagonal, orthogonal, and semi-orthogonal.
A diagonal matrix is a square matrix that performs coordinate-wise scaling.
An orthogonal matrix is a square matrix that performs a rotation or a reflection.
A semi-orthogonal matrix is a rectangular matrix whose rows or columns are orthonormal, generalizing orthogonal transformations to mappings between spaces of different dimensions. 

More precisely, a semi-orthogonal matrix $\mU \in \mathbb{R}^{p \times q}$ satisfies
\begin{align*}
\mU^{T}\mU &= \mI, \quad \text{if } p \geq q \quad \text{(orthonormal columns)},\\
\mU\mU^{T} &= \mI, \quad \text{if } p \leq q \quad \text{(orthonormal rows)}.
\end{align*}
When $p=q$, these two conditions coincide, reducing to the definition of an orthogonal matrix. Thus, orthogonal matrices are a special case of semi-orthogonal matrices.
Geometrically, if $p \geq q$, a semi-orthogonal matrix corresponds to a rotation or reflection followed by a projection onto a lower-dimensional subspace, or, if $p \leq q$, to an embedding into a higher-dimensional space followed by a rotation or reflection.

 Schematically, the three matrices look as follows:
\begin{center}
    \includegraphics[]{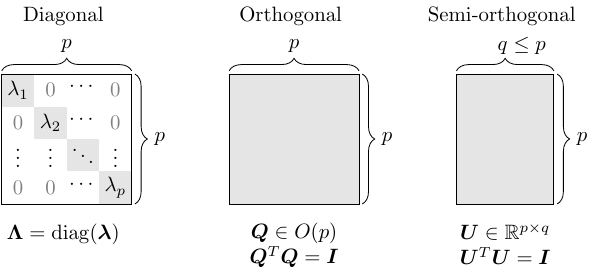}
\end{center}

\subsubsection{Singular Value Decomposition (SVD)}

There is one particular matrix decomposition that expresses any matrix, square or rectangular, as the product of three matrices with the above special structures: the singular value decomposition (SVD).

We can decompose a full-rank matrix $\mX \in \R^{p \times k}$ into its reduced SVD form,
\begin{equation}
    \mX = \mU\mSigma\mV^T,
\end{equation}
where $\mSigma \in \mathbb{R}^{k\times k}$ is a diagonal matrix representing the ordered singular values,  $\mU \in \mathbb{R}^{p\times k}$ is semi-orthogonal and $\mV \in  O(k)$ is orthogonal.  The column vectors of $\mU$ and $\mV$ are, respectively, the left and right singular vectors of $\mX$, and also the eigenvectors of $\mX\mX^T$ and $\mX^T\mX$. The reduced SVD is illustrated as follows:
\begin{center}
    \includegraphics[]{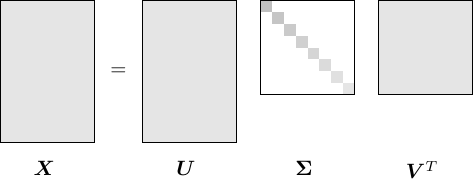}
\end{center}

Although the SVD has a specific form, it is not strictly unique; it contains an indeterminacy whose form depends on the multiplicity of the singular values. To characterize this indeterminacy precisely, we first need to introduce the notions of trivial and non-trivial indeterminacies, as well as subspace indeterminacies.

\subsubsection{Trivial and non-trivial indeterminacies}
\FloatBarrier

\begin{figure}[!h]
    \begin{subfigure}[T]{0.45\textwidth}
        \centering
        \includegraphics[width=1\textwidth, page=3]{axes-indeterminacy.pdf}
        \caption{
            Matrix forms of trivial and non-trivial indeterminacies in $\mathbb{R}^2$.
        }
    \end{subfigure}\hfill
    \begin{subfigure}[T]{0.55\textwidth}
        \centering
        \includegraphics[width=1\textwidth, page=1]{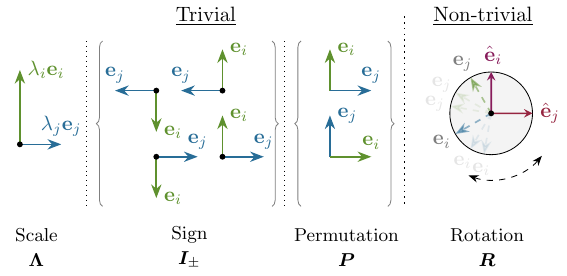}
        \caption{
            Trivial and non-trivial indeterminacies applied on axes in $\mathbb{R}^2$. It is only the rotational indeterminacy that mixes.
        }
    \end{subfigure}
\caption{Example of trivial and non-trivial indeterminacies in $\R^2$.}
\label{fig:indeterminacies-2d}
\end{figure}

Since any indeterminacy $\mT$ also has an SVD, it can be decomposed into orthogonal and diagonal matrices. This motivates expressing every indeterminacy in terms of four elementary orthogonal and diagonal indeterminacies, categorized as either trivial or non-trivial:
\begin{center}
    \renewcommand{\arraystretch}{1.5} %
    \begin{tabular}{r|rl@{\hspace{1cm}}r}
        \multirow{ 3}{*}{Trivial
        }
                    & Scale\quad       & \refstepcounter{equation} $\mLambda  \in \mathcal{D}_k,\ \text{where}\  \mathcal{D}_k = \{\diag(\lambda_1,...,\lambda_k)  \ |\ \lambda_j > 0 \} $                                                                   & (\theequation) \\
                    & Sign\quad        & \refstepcounter{equation} $\mIpm  \in \mathcal{D}^{\pm1}_k \subset  O(k),\ \text{where}\ \mathcal{D}^{\pm1}_k=\big\{\diag(d_1,...,d_k)\ |\ d_i \in \{-1,+1\}\big\} $                                                & (\theequation) \\
                    & Permutation\quad & \refstepcounter{equation}$\mP   \in \mathcal{P}_k \subset O(k), $ where $\mathcal{P}_k = \left\{ \mP \in \{0,1\}^{k \times k} \;\middle|\; \mP \mathbf{1}^T = \mathbf{1}^T,\;  \mathbf{1}\mP = \mathbf{1} \right\}$ & (\theequation) \\
        \cline{1-3}
        Non-trivial & Rotation\quad    & \refstepcounter{equation}$\mR \in  \mathrm{SO}(k), \text{ an orthogonal matrix with} \det(\mR) = 1. $                                                                                                               & (\theequation)
    \end{tabular}
\end{center}
The sign, scale, and permutation indeterminacies are trivial -- the rotation is not.
Unlike the other three, an arbitrary rotation mixes, entangles, superposes, the components, such that the column vectors do not remain aligned with the original axes, making an arbitrary rotation a non-trivial indeterminacy. Figures \ref{fig:trivial-nontrivial-indeterminacies} and \ref{fig:indeterminacies-2d} illustrate trivial and non-trivial indeterminacies.

An orthogonal matrix $\mQ$ is either a rotation ($\det(\mQ)=+1$) or a reflection ($\det(\mQ)=-1$). Any reflection can, in turn, be expressed as the product of a rotation and a trivial reflection, where a trivial reflection is a sign flip or a permutation with determinant $-1$. This fact makes it possible to explicitly highlight the presence of a rotation in an orthogonal matrix by writing $\mQ = \mIpm\mR$.

\subsubsection{Subspace indeterminacies}
\label{sec:subspace-indeterminacy}
An indeterminacy can be restricted to subspaces. Under the assumption that the subspaces are ordered, a subspace indeterminacy takes the form of a block diagonal matrix.
To denote a subspace indeterminacy, we will use the subscript $s$.
For example, $\mR_{s}$ denotes a block rotation matrix in block diagonal form, where each block $\mR_j \in \mathrm{SO}(k_j)$ for $  j \in \{1,\dots,m\}$ applies a rotation to its corresponding subspace:
\begin{center}
    \includegraphics[]{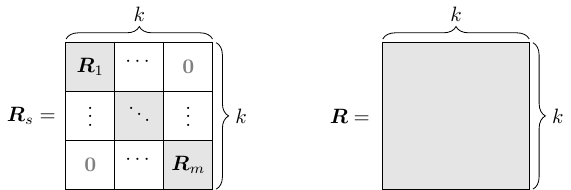}
\end{center}

\subsubsection{The form of indeterminacies in singular value and spectral decompositions}

In both the SVD of a rectangular matrix and the eigendecomposition of a symmetric matrix (spectral decomposition), subspace indeterminacies appear in the form of block orthogonal matrices.

\paragraph{SVD indeterminacy} The SVD indeterminacy takes the form of a block orthogonal matrix $\mQ_s$ that can commute with the diagonal matrix of singular values:
\begin{align}
    \mU\mSigma\mV^T= \mU\underbrace{\mQ_s\mQ_s^T}_{=\mI}\mSigma\mV^T =  (\mU\mQ_s)\mSigma(\mV\mQ_s)^T =   \mU'\mSigma\mV^{'T}.
\end{align}

\begin{center}
    \includegraphics[page=2]{svd.pdf}
\end{center}

\paragraph{Spectral decomposition} Similarly, the eigendecomposition of a symmetric matrix admits an indeterminacy of the same form:
\begin{align}
    \mE\mSigma\mE^T= \mE\underbrace{\mQ_s\mQ_s^T}_{=\mI}\mSigma\mE^T =  (\mE\mQ_s)\mSigma(\mE\mQ_s)^T =   \mE'\mSigma\mE^{'T}.
\end{align}
\begin{center}
    \includegraphics[page=2]{eigendecomposition.pdf}
\end{center}

The multiplicity of the singular values (for SVD) or eigenvalues (for eigendecomposition) determines the form of the blocks $\mQ_s$:
If all the values have a multiplicity of one, that is, all the eigenspaces are one-dimensional, then each block aligning with such an eigenspace reduces to a sign indeterminacy, i.e. $\pm1$ -- a trivial indeterminacy.
But if some values are repeated, that is, some eigenspaces are multidimensional, then each block aligning with such an eigenspace is an arbitrary orthogonal matrix -- a non-trivial indeterminacy. In short:
\begin{align}
    \mQ_s = \begin{cases}
                \mIpm,      & \text{if all  values are distinct} \\
                \mIpm\mR_s, & \text{if some are equal }                  \\
                \mIpm\mR,   & \text{if all are equal}.
            \end{cases}
\end{align}

\subsection{Data-generating process and disentanglement}

Observed data are assumed to be generated from a set of latent variables, commonly called sources \citep[p.~3]{hyvarinen2000independent} or generative factors \citep{bengio2013representation}. These variables have a joint distribution and are transformed into observations by a generative function. Together, these define the data-generating process (DGP).

Let $\rvx \in \mathcal{X} \subseteq \mathbb{R}^{1 \times p}$ denote the observed data random variable and let $\rvy\true \in \mathcal{Y} \subseteq \mathbb{R}^{1 \times k}$ denote the true generative factors. We assume that the observed data are generated from these factors through the true generative function $g\true : \mathcal{Y} \rightarrow \mathcal{X}$, such that
\begin{equation*}
  \rvx = g\true(\rvy\true).
\end{equation*}

\subsubsection{Disentangled factors}

\begin{figure}

  \includegraphics[width=1\textwidth]{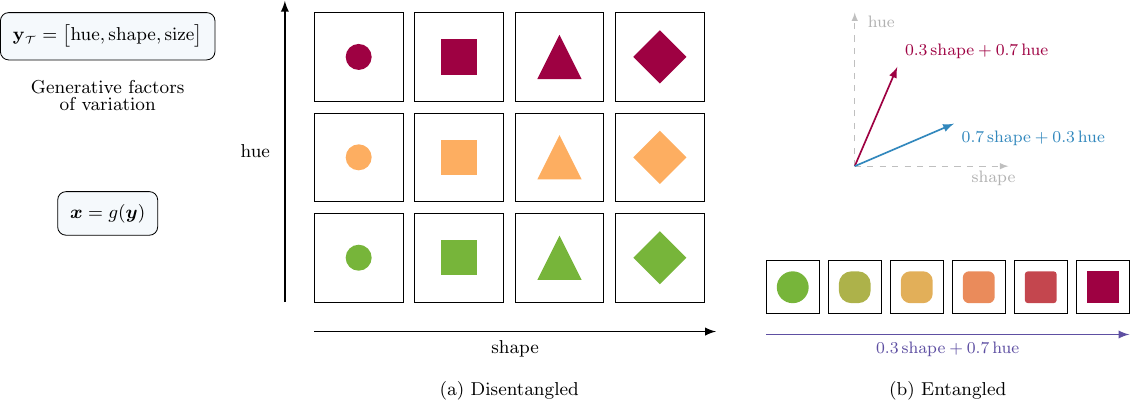}
\caption{Shapes generated using a nonlinear generative function from three factors of variation: hue, shape, and size. Panel (a) illustrates disentangled factors: while keeping size fixed, moving along the hue axis changes only hue, and moving along the shape axis changes only shape. Panel (b) shows entangled factors: moving along an entangled axis changes both shape and hue.}
\label{fig:disentangled-shapes}
\end{figure}

A key property assumed of the true generative factors is that they are disentangled. That is, they correspond to distinct explanatory factors of variation in the data \citep{bengio2013representation}, each factor having a clear meaning, explaining a single aspect of the observations.
Changing one factor affects only the aspect of the observations associated with that factor. For example, consider images of objects that vary in hue, shape, and size.  Changing the factor associated with hue would change only the object's hue, without affecting its shape or size, and similarly for the other factors.  On the other hand, when factors are said to be entangled, then a change along the entangled factors would change more than one aspect of the data. This is illustrated in Fig.~\ref{fig:disentangled-shapes}.

\begin{figure}
    \centering
  \includegraphics[width=0.5\textwidth]{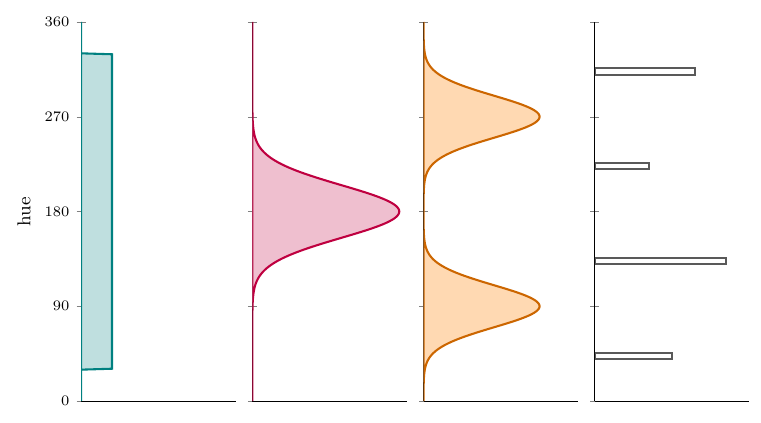}
\caption{Examples of different distributions of the same disentangled factor.}
\label{fig:disentangled-factor-dists}
\end{figure}

Disentanglement is simply concerned with \emph{what} a generative factor represents, not its distribution. Multiple generative factors can share the same axis of variation as a true generative factor yet have different marginal distributions (see Fig. \ref{fig:disentangled-factor-dists}).

Formally, let $\mathrm{y}{\true}_{,i}$ denote the i-th true generative factor having the marginal distribution $ p\true(y{\true}_{,i})$.  A latent variable $\mathrm{y}_i$ is disentangled if there exists a function $f_i: \mathbb{R} \to \mathbb{R}$ such that
\begin{equation*}
  \mathrm{y}_i=f_i(\mathrm{y}{\true}_{,i}).
\end{equation*}
Thus, a single disentangled latent variable corresponds to a single true generative factor up to a (linear or nonlinear) transformation.  

\subsubsection{Disentanglement versus statistical independence}

\begin{figure}
    \centering
\begin{subfigure}[t]{0.3\textwidth}
  \includegraphics[page=1,width=\textwidth]{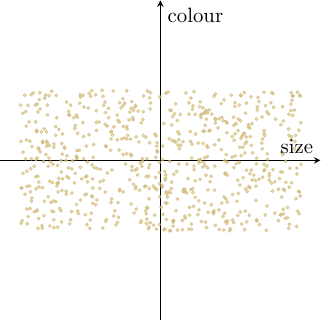}
\caption{Disentangled and statistically independent}
\end{subfigure}
\hfill
\begin{subfigure}[t]{0.3\textwidth}
  \includegraphics[page=2,width=\textwidth]{disentangled-2d.pdf}
\caption{Disentangled and statistically independent}
\end{subfigure}
\hfill
\begin{subfigure}[t]{0.3\textwidth}
  \includegraphics[page=3,width=\textwidth]{disentangled-2d.pdf}
\caption{Disentangled but not statistically independent}
\end{subfigure}
\caption{Example of disentanglement not always implying statistical independence. Three disentangled representations sharing the same axes of variations (size and colour) but with different distributions. In the first two panels (a and b) the factors are statistically independent, while in the third panel (c) they are statistically dependent, despite being disentangled. }
\label{fig:disentangled-representation-cases}
\end{figure}

Disentanglement should not be confused with statistical independence. Disentanglement concerns whether distinct factors control distinct aspects of the data, whereas statistical independence concerns whether the joint distribution of those factors factorizes into the product of their marginal distributions. 
For example, two factors $y_1$ and $y_2$ are statistically independent if
$$p(y_1,y_2)=p(y_1)p(y_2).
$$
But this says nothing about whether they are disentangled. Figure~\ref{fig:disentangled-representation-cases} illustrates how disentangled factors may still be statistically dependent. 
Nonetheless, statistical independence, under certain conditions, can imply disentanglement. We shall come back to this in Section \ref{sec:statistical-independence-informative}.

\subsection{Model specification and estimation}

\begin{figure}[!h]
    \centering
        \includegraphics[width=0.5\textwidth]{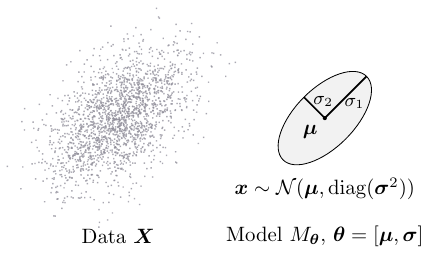}
    \caption{Data vs model.}
\end{figure}

In practice, the true DGP is rarely fully known, so it needs to be learnt from the observed data. Any sort of mathematical description of the DGP involves formulating a parametrized model based on a set of hypotheses $\cH$ and a space of parameters $\Theta$.
A hypothesis, for instance, could be that the DGP is linear, or that the distribution of the latent variables is Gaussian or non-Gaussian.
A specific parameter $\vtheta \in \Theta$ might then be a matrix representing a linear transformation, or a vector representing the mean of the distribution.

Such a model typically belongs to a parametric family of functions $\{M_{\vtheta}(\vx)\}_{\vtheta \in \Theta}$.
The model function $M_{\vtheta}$ may take various forms, allowing it to represent a wide range of mathematical structures \citep[p.~35]{cole2020parameter}. A particularly common form, and the one considered here, is that of probabilistic models, which are specified through probability densities such as $p(\vx|\vtheta, \cH)$ or $p(\vtheta|\vx, \cH)$, which respectively give rise to the likelihood or the posterior.

In the notation of probabilistic models, the hypotheses or assumptions are often implicit, so the conditioning on $\cH$ is usually omitted to reduce clutter \citep[p.~5]{sivia2006data}; for example, $p(\vx|\vtheta, \cH)$ is simply denoted as $p(\vx|\vtheta)$. But it is important to remember that $\cH$ is always there. 
True densities are denoted with the subscript $\mathcal{T}$, e.g. $p\true(\vx)$.

\subsubsection{Disentangling factors of variation}

When the true DGP is unknown and the objective of modelling is to recover the factors of variation, a natural compromise is to aim for a disentangled representation \citep{bengio2013representation}. This is a weaker objective than recovering the true DGP, since the distribution of the probabilistic model does not necessarily need to match exactly the true distribution. 

\subsubsection{Model specification}

A model can be either well-specified (its assumptions are correct) or misspecified (one or more of its assumptions are incorrect). In practice, however, since we rarely possess perfect knowledge, all models are likely to be misspecified to some degree.
Misspecification can be partial, where some assumptions are incorrect, and can occur in various forms, degrees, and combinations. It may be functional (e.g. the true relationship is nonlinear but assumed linear -- Fig.~\ref{fig:model-misspecification-a}), or distributional (e.g. the true distribution is super-Gaussian but assumed Gaussian -- Fig.~\ref{fig:model-misspecification-b}), or structural (e.g. wrong number of variables).
\begin{figure}[!h]
    \begin{subfigure}[t]{0.4\textwidth}
        \centering
        \includegraphics[page=2,width=\textwidth]{model-misspecification.pdf}
        \caption{ Functional misspecification. The true data-generating process is non-linear, but the assumed model is linear.}
        \label{fig:model-misspecification-a}
    \end{subfigure}
    \hfill
    \begin{subfigure}[t]{0.4\textwidth}
        \centering
        \includegraphics[page=3,width=\textwidth]{model-misspecification.pdf}
        \caption{ Distributional misspecification. Data from a Laplace distribution (super-Gaussian) is fitted with an isotropic Gaussian model.
        }
        \label{fig:model-misspecification-b}
    \end{subfigure}
    \caption{Examples of model misspecification.}

\end{figure}

Nonetheless, a partially misspecified model can still represent an approximation of the "truth", producing useful predictions\footnote{"All models are wrong, but some are useful." \citep[p.~424]{box1987empirical}}. In general, the closer the approximation is to the truth, the better its predictions\footnote{A familiar example from physics is classical mechanics, which is often regarded as an approximation to more fundamental theories such as quantum mechanics and relativity, yet remains highly useful for describing many macroscopic phenomena.}.

Having specified a model, we then suppose that, within the parameter space, some parameter values are \emph{optimal}, that is, they fit the data better than others, bringing the model's distribution closest to the true distribution. One useful measure of "distance" between distributions is the Kullback-Leibler (KL) divergence \citep[p.~62]{van2000asymptotic}.

Formally, an optimal parameter $\vtheta\opt$ is any parameter that minimizes the KL divergence between the true distribution $p\true$ and the model family $\{p(\vx|\vtheta)\}_{\vtheta \in \Theta}$:
\begin{equation}\vtheta\opt \in \Theta\opt =  \arg \min_{\vtheta \in \Theta} D_{KL}(p\true(\vx) \parallel p(\vx|\vtheta)).\label{eq:kl-fitting}\end{equation}This $\vtheta\opt$ represents the best-case parameter in the limit of infinite data. Whether this optimum corresponds to the true distribution or merely a best-fit approximation within the model family depends on the model specification. The number of minimizers may be one, finite, or infinite -- this is determined by the \emph{identifiability} of the parameter, which we shall come to later (Section~\ref{sec:identifiability}).

\paragraph{Well-specified models and true parameters}
A model is well-specified if the true data distribution $p\true$ is a member of the model family $\{p(\vx|\vtheta)\}_{\vtheta \in \Theta}$. That is, there exists a true parameter $\vtheta{\true} \in \Theta$ such that
$$p(\vx|\vtheta\true) = p\true (\vx).$$
When a model is well-specified, both the optimal parameter, $\vtheta\opt$, and the true parameter, $\vtheta\true$, result in the KL divergence attaining its global minimum of zero:
$$D_{KL}(p\true (\vx) || p(\vx|\vtheta{\opt}))=D_{KL}(p\true (\vx) || p(\vx|\vtheta{\true})) = 0.$$
If there exists a unique global minimum, then $\vtheta\opt = \vtheta\true$; otherwise, $\vtheta\true \in \Theta\opt$.

\paragraph{Misspecified models and pseudo-true parameters}

A model is misspecified if $p\true$ is not a member of the model family. Even if no parameter can perfectly replicate the true distribution, the optimization problem remains well-defined. Unlike the well-specified case, however, the minimum KL divergence is strictly greater than zero:
$$D_{KL}(p\true(\vx) \parallel p(\vx|\vtheta\opt)) > 0.$$
This makes $\vtheta\opt$ the best possible approximation -- the \textbf{pseudo-true} parameter \citep{white1982maximum,muller2013risk}: the parameter that makes the misspecified model as close as possible to the true distribution within the model family's constraints.

\paragraph{The relativity of parameter truth}

A parameter that is pseudo-true under one misspecified model may, in some instances, be the true parameter under another, assuming they share the same parameter space. Consider two models, $p_\text{m}(\vx|\vtheta)$ and $p_\text{w}(\vx|\vtheta)$, defined over the same $\Theta$. It is possible that
\begin{equation*}
    \Theta\opt = \arg \min_{\vtheta \in \Theta} D_{KL}(p\true(\vx) \parallel p_\text{m}(\vx|\vtheta)) = \arg \min_{\vtheta \in \Theta} D_{KL}(p\true(\vx) \parallel p_\text{w}(\vx|\vtheta)),
\end{equation*}
yet have
$$D_{KL}(p\true(\vx) \parallel p_\text{m}(\vx|\vtheta\opt)) > 0 \quad \text{and} \quad D_{KL}(p\true(\vx) \parallel p_\text{w}(\vx|\vtheta\opt)) = 0.$$
In this scenario, $\vtheta\opt \in \Theta\opt$ is a pseudo-true parameter for the misspecified model $p_\text{m}$, but the true parameter for the well-specified model $p_\text{w}$. And so some degree of misspecification may still result in the recovery of the true parameter. 
For parameters representing linear transformations, we will encounter such cases with PCA and ICA in Section~\ref{sec:pca-ica-misspecification}.

\subsubsection{Estimation}

Once the model is specified, the goal is to estimate the optimal parameters from the observations $\{\vx_i\}_{i=1}^n$.
One way to do so is via M-estimators \citep[p.~41]{van2000asymptotic}: estimators defined by optimizing an objective function based on a sample average,
\begin{equation}
  L_n(\vtheta) = \frac1n\sum_{i=1}^n\ell(\vtheta,\vx_i),
\end{equation}
where $\ell$ is a known function. 

\paragraph{Maximum likelihood estimator}
One common instance of an M-estimator is the maximum likelihood (ML) estimator, obtained by taking $\ell$ to be the log-density, resulting in
\begin{equation}
    \hat{\vtheta}_{n} \in \arg \max_{\vtheta \in \Theta} \frac{1}{n} \sum_{i=1}^n \log p(\vx_i | \vtheta).
\end{equation}

The ML estimator is a natural choice of M-estimator because maximizing the likelihood is, in population, equivalent to minimizing the KL divergence between the model density and the true data density \citep[p.~62]{van2000asymptotic}.
To see this, we need to expand the KL divergence to obtain a sum of the negative entropy of the true density and the expected log-likelihood:
\begin{align}
    D_{KL}(p\true (\vx) \| p(\vx|\vtheta)) & = \int p\true (\vx) \ln \frac{p\true (\vx)}{p(\vx|\vtheta)} d\vx                                                                                                                       \nonumber \\
                                           & = \underbrace{\int p\true (\vx) \ln p\true (\vx) d\vx}_{-H(p\true (\vx))} - \underbrace{\int p\true (\vx) \ln p(\vx|\vtheta) d\vx}_{\mathbb{E}_{p{\true}(\vx) }[\ln p(\vx|\vtheta)]}.
\end{align}
Rearranging, we can express the expected log-likelihood as
\begin{equation}
    \mathbb{E}_{p\true(\vx) }[\ln p(\vx|\vtheta)] = -H(p\true (\vx)) - D_{KL}(p\true (\vx) \| p(\vx|\vtheta)).
\end{equation}
Since the term $-H(p\true (\vx))$ is constant with respect to  $\vtheta$, maximizing the expected log-likelihood over $\vtheta$ is equivalent to minimizing the KL divergence:
\begin{equation}
    \arg \max_{\vtheta} \mathbb{E}_{p\true(\vx) }[\ln p(\vx|\vtheta)] = \arg \min_{\vtheta} D_{KL}(p\true (\vx) \| p(\vx|\vtheta)).\label{eq:kl-ml-equivalence}
\end{equation}
The sample-based $L_n(\vtheta)$ above is just the empirical estimate, with the expectation under $p\true$ replaced by an average over the observed data.

\paragraph{Consistency of the maximum likelihood estimator}

If the KL divergence has a \emph{unique} minimum, $\vtheta\opt$, the ML estimator, under simple conditions \citep{white1982maximum}, is consistent for that minimum. That is, with infinite data, the estimator will converge to the optimal value: 
\begin{equation*}
\hat{\vtheta}_{n} \underset{n \to \infty}{\longrightarrow} \vtheta\opt.
\end{equation*}
If the model is well-specified, the estimator will converge to the true parameter, since $\vtheta\opt=\vtheta\true$; otherwise, it converges to the pseudo-true parameter. 

However, if the KL divergence does \emph{not} have a unique minimum, the estimator will be inconsistent for any single value from the minimizing set $\Theta\opt$; instead of converging deterministically to a single value, it may converge to different, equally optimal elements of $\Theta\opt$. Whether this is a problem depends on the structure of $\Theta\opt$. 
If $\Theta\opt$ is finite and its elements are related by trivial indeterminacies, then the minimum is still trivially unique, so it is not a problem. However, if the relationships between the elements are non-trivial, or if the minimizing set is infinite, then the non-uniqueness becomes a problem. 
In such instances, statistical inference may become unreliable.
The reliability of the estimator therefore depends on the structure of the minimizing set $\Theta\opt$, which is fundamentally a question of identifiability.

\paragraph{Maximum a posteriori or regularized likelihood estimator}

A general M-estimator can be derived from the Bayesian perspective through the posterior.
Consider first the simple posterior
\begin{equation*}
p(\vtheta| \vx) \propto p(\vx | \vtheta)p(\vtheta).
\end{equation*}
From the average log-posterior, we obtain the estimator
\begin{equation}
\hat{\vtheta}_n
\in
\arg\max_{\vtheta\in\Theta}
\frac1n\sum_{i=1}^n
\log p(\vtheta|\vx_i)
=
\arg\max_{\vtheta\in\Theta}
\underbrace{\frac1n\sum_{i=1}^n\log p(\vx_i|\vtheta)}_{\text{likelihood}}
+
\underbrace{\log p(\vtheta)}_{\text{regularizer}}.
\end{equation}

Here we see the familiar data log-likelihood term and another term that can be interpreted as a regularizer, resulting in a maximum regularized likelihood (MRL) estimator. 
This estimator is also, in this case, a maximum a posteriori (MAP) estimator.\footnote{In the standard derivation of the MAP estimator, when averaged, we typically have the term $\frac{1}{n} \log p(\vtheta)$ instead of $\log p(\vtheta)$. But by choosing a prior that depends on the sample size ($\log p(\vtheta) \propto n g(\vtheta)$), we can derive the equivalent of the average log-posterior, which prevents the prior from vanishing.}

If the prior is chosen to be uninformative, i.e. $p(\vtheta)\propto1$, then the regularizer becomes constant, and we recover the ML estimator. In this sense, the ML estimator is simply a special case of the MAP (or MRL) estimator.

More generally, regularization can also arise from additional probabilistic decompositions. Consider the posterior
$$
p(\vtheta|\vx,\vy)
\propto
p(\vx|\vtheta,\vy)\,
p(\vy|\vtheta)\,
p(\vtheta).
$$
This leads to the objective
$$
\underbrace{\frac1n\sum_{i=1}^n\log p(\vx_i|\vtheta,\vy_i)}_{\text{conditional likelihood}}
+
\underbrace{\frac1n\sum_{i=1}^n\log p(\vy_i|\vtheta)}_{\text{regularizer}}
+
\underbrace{\log p(\vtheta)}_{\text{regularizer}},
$$
where we obtain additional regularization terms.

Thus, different decompositions of the posterior naturally give rise to different regularized likelihood objectives. By choosing different factorizations of the posterior, and by setting each component to be informative or uninformative, we obtain regularizers that encode additional assumptions. In this way, the Bayesian formulation provides a convenient recipe for constructing regularized likelihood estimators.

One advantage of introducing informative priors\footnote{For convenience, the term \emph{prior} is used in a broad sense to refer to any distribution that encodes prior assumptions about parameters or latent variables, including data-dependent distributions.} is that it can help resolve the non-uniqueness problem in the ML estimator. When the likelihood has multiple equivalent optima, an informative prior can help reduce the size of the set of optimal solutions. In other words, an appropriate choice of priors would result in
$$\Theta\opt_{\text{MRL}}\subseteq\Theta\opt_{\text{ML}},$$
with equality only when the priors are uninformative. For example, suppose $\Theta\opt_{\text{ML}}$ is the set of orthogonal matrices. A prior favouring sparse matrices reduces the set of optimal solutions to that of sparse orthogonal matrices, which are still contained within the original set. 
We shall come back to this in Section~\ref{sec:identifiability-via-informative-assumptions} after discussing identifiability.

\subsection{Identifiability}
\label{sec:identifiability}

Estimating a target quantity  -- whether a parameter, a function of parameters, or a latent variable -- naturally raises the question of its identifiability: does the model allow the target quantity to be uniquely determined? 
This question concerns a \emph{structural} property of the model, irrespective of data \citep[p.~423]{casella2024statistical}, and it is important because an unidentifiable target quantity has no consistent estimator  (\citealp{white1982maximum};\citealp[p.~62]{van2000asymptotic}).

What identifiability refers to above is \emph{theoretical} (or structural) identifiability. There is also a notion of \emph{practical} identifiability \citep{raue2009structural}, which concerns whether a target quantity can be identified with finite, potentially noisy data. Theoretical identifiability implies practical identifiability only at the population level, in the idealized limit of infinite, noise-free data \citep{wieland2021structural}; outside that limit, theoretical identifiability does not always guarantee practical identifiability.  In what follows, we use \emph{identifiability} to mean theoretical identifiability.

\subsubsection{Identifiability of parameters}

We say that a function of parameters $f(\vtheta)$ -- itself a parameter under a reparameterization -- is identifiable if the mapping $f(\vtheta) \mapsto M_{\vtheta}$ is injective \citep[p.~125]{freedman2009statistical}:
\begin{equation}
    f(\vtheta_1) \neq f(\vtheta_2) \;\implies\; M_{\vtheta_1} \neq M_{\vtheta_2}.\label{eq:identifiability-injective}
\end{equation}
That is, if $f(\vtheta_1)$ and $f(\vtheta_2)$ have different values, then $M_{\vtheta_1}$ and $M_{\vtheta_2}$ are not the same model, not the same function of the inputs $\vx \in \mathcal{X}$. In a probabilistic formulation, this means that changing $f(\vtheta)$ changes the underlying probability density.

Depending on the parametrization we are interested in, the function of parameters, $f(\vtheta)$, can be the identity ($f(\vtheta) = \vtheta$) or any reparameterization of the parameters (e.g. $f(\vtheta) = \prod\theta_i$).
It may happen that individual parameters are not identifiable, yet certain reparameterizations of them are.
For instance, consider an over-parametrized model $\vtheta = [\theta_1,...,\theta_k]$ representing a rotation through a sequence of intermediate rotations. While identifying any individual rotation $\theta_i$ may be impossible, identifying the overall rotation $f(\vtheta) = \sum_1^k \theta_i$ may be possible.

\begin{figure}
    \centering
    \includegraphics[width=0.6\textwidth]{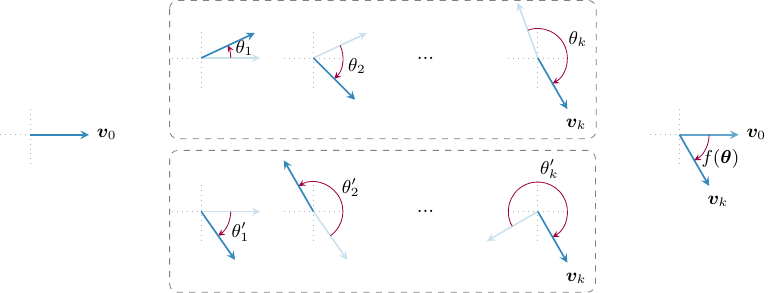}
    \caption{Without any prior knowledge about the intermediate rotations $\theta_i$, they are unidentifiable. Only the final rotation, $f(\vtheta)=\sum_1^k\theta_i$, is identifiable.}
\end{figure}

\subsubsection{Identifiability of latent variables}

While latent variable identifiability is distinct from parameter identifiability, the two are linked.
Consider again the previous rotation example, but this time using a matrix parametrization in the form $f(\vtheta) = \prod_1^k\mR_i$.
The overparameterized linear model is $\rvx = \rvy f(\vtheta)$.
If the overall rotation $f(\vtheta)$ is identifiable, then by inverting $f(\vtheta)$, the latent variable $\rvy$ is also identifiable, even if the individual rotations that produced it are not.
Thus, in the overparameterized model, identifiability of the latents does not require parameters to be identifiable individually: it only requires that the reparameterization representing the mapping from latents to observations be identifiable.
In the case where there is only one parameter ($\mB$) representing the linear transformation ($\rvx=\rvy\mB$), identifiability of the latent variables is directly linked to the identifiability of the parameter.

Formally, a latent variable $\rvy$ is identifiable if for every $\vy_1,\vy_2 \in \mathcal{Y}$, we have
\begin{equation}
    \vy_1 \neq \vy_2 \implies  p(\vx|\vy_1,\vtheta{\opt}) \neq p(\vx|\vy_2,\vtheta{\opt}),\ \forall \vtheta{\opt} \in \arg \max_{\vtheta} \mathbb{E}_{\vx\sim p\true }[\ln p(\vx|\vtheta)].
\end{equation}

If the model is well-specified and the latents are identifiable, then the latents correspond to the true ones.  On the other hand, if the model is misspecified, identifiability of the latents only ensures we find unique pseudo-true latents.

\subsubsection{Identifiability and disentanglement}

Identifiability of the factors is a necessary condition for disentanglement \citep{hyvarinen2023nonlinear}, but it is not sufficient on its own.
Without identifiability, it is impossible to talk about disentanglement of the factors, because, if the factors are unidentifiable, it can always be shown that there exists a non-trivial indeterminacy that entangles the factors without changing the model distribution.

Identifiability only determines whether a unique solution exists, but it says nothing about whether the solution is correct.
In the ideal case, an identifiable model that is well-specified recovers a disentangled representation corresponding to the true DGP. Nonetheless, an identifiable model with some misspecification can, in some instances, still recover a disentangled representation (see Fig.~\ref{fig:disentangled-representation-cases-2}).

\subsubsection{Degrees of identifiability}

A parameter can be globally identifiable, locally identifiable, or unidentifiable \citep[p.~8]{cole2020parameter}; the same applies to latent variables.

A parameter is \textbf{globally identifiable} if the injectivity condition holds for the entire parameter space $\Theta$.

A parameter is \textbf{locally identifiable} if the injectivity condition holds only locally, i.e. there exists a finite number of open neighbourhoods $\mathcal{V}_1,\ldots,\mathcal{V}_K \subset \Theta$  such that on each the mapping is injective.

Otherwise, a parameter is \textbf{unidentifiable} if it is neither locally nor globally identifiable. In this case there are infinitely many parameters that result in the same model, making it impossible to identify unique values.

Global identifiability is generally difficult to achieve as it is too strict a requirement \citep{hyvarinenIdentif2023}, 
but what is typically achievable is local identifiability. When a parameter, without explicit qualification, is said to be identifiable, it is typically understood to be globally or locally identifiable.

Another way to refer to identifiability of a parameter is to say that a parameter is identifiable \emph{up to a specific class of transformations}. For example, to say that it is identifiable \emph{up to trivial indeterminacies}, means that the injectivity condition is 
\begin{equation*}
    M_{\vtheta_1} = M_{\vtheta_2} \implies \vtheta_1 = f_{\text{trivial}}(\vtheta_2).
\end{equation*}
In such a case, the parameter is locally identifiable, and the relationships between the parameter values that result in the same model are mathematically trivial (sign flips, scalings, or permutations).\footnote{Care needs to be taken to ensure that the class of transformations still results in local identifiability; otherwise, it can become misleading. For example, saying that a parameter is "identifiable up to a rotation" is an implicit way of saying it is unidentifiable.} 

Parameters are generally multidimensional, and such parameters can be partially identifiable. This occurs when only a subset of the parameter components are identifiable, e.g. certain rows or columns of a matrix. 

Table~\ref{tab:identifiability} provides a summary of terminology.

\begin{table}[h]
    \centering
    \begin{tabular}{lp{9cm}}
        \toprule
        \textbf{Term}          & \textbf{Meaning}                                                                                                 \\ \midrule
        Globally identifiable  & $\vtheta \to M_{\vtheta}$ is injective over the entire space $\Theta$.                                             \\
        Locally identifiable   & $\vtheta \to M_{\vtheta}$ is injective only within a finite number of neighbourhoods $\mathcal{V} \subset \Theta$. \\
        Identifiable           & Locally or globally identifiable                              \\
     Identifiable up to trivial indeterminacies & Locally identifiable, and the relationships between the optimal values are trivial (e.g., permutations, sign flips, scalings).  \\
                Partially identifiable & Only certain components of $\vtheta$ are identifiable.                                                             \\
            Unidentifiable         & Not locally or globally identifiable                                                                               \\
        \bottomrule
    \end{tabular}
    \caption{Summary of identifiability terminology.}
    \label{tab:identifiability}
\end{table}

\paragraph{Identifiable linear transformation}

A linear transformation parameterized by a given matrix $\mB$ is identifiable if the indeterminacies are trivial -- specifically, there are \emph{no} rotational indeterminacies.  
This means that if two learnt linear transformations $\mB_1$ and $\mB_2$ result in the same distribution, then $\mB_1 = f_\text{trivial}(\mB_2) = \mB_2\mIpm\mLambda\mP$. It is partially identifiable if it contains subspace rotational indeterminacies. In other words, we have
\begin{align*}
    \mB_1 & = \mB_2\mIpm\mLambda\mP,   &  & \text{identifiable -- no  rotational indeterminacy;}                         \\
    \mB_1 & = \mB_2\mIpm\mLambda\mR_s, &  & \text{partially identifiable -- contains subspace rotational indeterminacy;} \\
    \mB_1 & = \mB_2\mIpm\mLambda\mR,   &  & \text{unidentifiable -- contains rotational indeterminacy.}
\end{align*}
When $\mB_1 = f_\text{trivial}(\mB_2)$, the basis vectors represented by the columns of $\mB$ are locally identifiable, but their corresponding axes (the infinite lines they span) are globally identifiable.

\subsubsection{Identifiability and optimization landscape}
\label{sec:identifiability-and-optimization-landscape}
\begin{figure}
    \centering
    \includegraphics[width=0.7\textwidth]{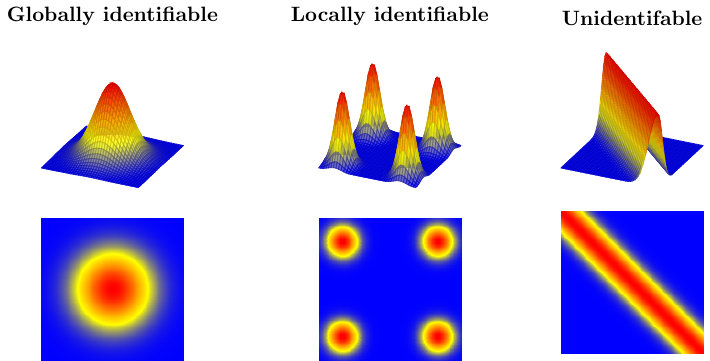}
    \caption{In the likelihood (or posterior) the number of maxima is influenced by the parameter's identifiability. Globally identifiable parameters will have a single peak; locally identifiable parameters will have multiple equivalent peaks; unidentifiable parameters will have flat regions or ridges.}
    \label{fig:likelihood-identifiability}
\end{figure}

Parameter identifiability shapes the topology of the optimization landscape of the likelihood or posterior objective function \citep[p.~62]{van2000asymptotic}. For globally identifiable parameters, the maximum likelihood (or maximum a posteriori) estimate corresponds to a unique global maximum \citep{white1982maximum}, producing a single peak. For locally identifiable parameters, the maximum is unique only within specific neighbourhoods of the parameter space, producing multiple peaks with equal height. For unidentifiable parameters, the likelihood (or posterior) surface will exhibit "flat" regions or ridges.
This is summarized in Figure~\ref{fig:likelihood-identifiability}.
Because the identifiability of parameters is intrinsically tied to the structure of the objective function, it is common to speak of the identifiability of the likelihood or posterior \citep[p.~127]{cole2020parameter} as a shorthand for these topological properties.

\subsection{Identifiability via informative assumptions}
\label{sec:identifiability-via-informative-assumptions}
An important idea relating to identifiability:  a parameter or latent variable can be made identifiable by the inclusion of informative assumptions into the model  (\citealp[p.~42]{lindley1972bayesian};\citealp[p.~127]{cole2020parameter}). Informative assumptions serve to further restrict the solution space, narrowing it down to an identifiable set. These take the form of structural constraints (e.g. orthogonality), informative priors, auxiliary distributions, or auxiliary variables (e.g. time index or class labels) \citep{hyvarinen2019nonlinear,locatello2019challenging}.
From an optimization perspective, these take the form of constraints and regularizers.

\begin{figure}[!h]
    \centering
    \includegraphics[width=0.5\textwidth]{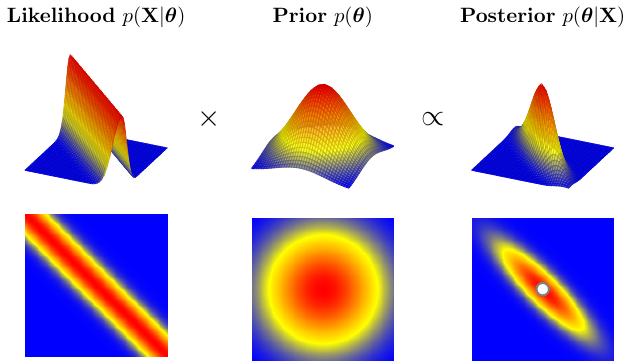}
    \caption{Although the likelihood is unidentifiable, the addition of an informative prior makes the posterior identifiable.}
    \label{fig:posterior-identifiable}
\end{figure}

At its simplest, informative priors can be illustrated in the Bayesian view, where the model is defined via the posterior distribution:
\begin{equation*}
    p(\vtheta| \mX) \propto p(\mX|\vtheta) p(\vtheta).
\end{equation*}
Even if the likelihood, $p(\mX|\vtheta)$, is unidentifiable, the posterior can be made identifiable through the use of an informative prior \citep[p.~42]{lindley1972bayesian}. While the likelihood may be flat over a region of parameter space, an informative prior will "sculpt" the posterior, creating a unique peak (Fig.~\ref{fig:posterior-identifiable}). Conversely, if an uninformative prior is used ($p(\vtheta)\propto 1$), the posterior effectively becomes proportional to the likelihood, inheriting its unidentifiability \citep[p.~127]{cole2020parameter}.

More generally, identifiability can be induced by incorporating multiple informative auxiliary distributions into the joint model, not just a single prior.
For instance, consider a generative process, where the posterior is
\begin{equation*}
    p(\vtheta| \vx,\vy) \propto p(\vx|\vtheta, \vy)p(\vy|\vtheta) p(\vtheta).
\end{equation*}
The conditional likelihood $p(\vx|\vtheta, \vy)$ on its own may be unidentifiable, yet adding an informative $p(\vy|\vtheta)$, $p(\vtheta)$, or both can make the model identifiable. And these show up as regularizers.
In the linear case, then, identifiability can be induced by including informative assumptions about the parameters, the sources, or both.
Methods imposing assumptions on the parameters include Lasso and Ridge regression \citep[p.~61]{hastie2009elements}, among others. Methods imposing assumptions on the sources include PCA and ICA.

As we shall see later, the inclusion of informative priors is central to understanding what makes regularized autoencoders identifiable.

\subsubsection{Statistical independence as an informative assumption}
\label{sec:statistical-independence-informative}
One particularly useful informative assumption is that of statistical independence \citep{comon1994independent}. For example, when applied to the sources, it simplifies their joint distribution by factorizing it into a product:
\begin{equation*}
  p(\vy|\vtheta) = \prod_{j=1}^k p(y_j|\vtheta).
\end{equation*}
Although it is a powerful informative assumption, statistical independence alone does not guarantee identifiability. Counterexamples, where the model assumes statistical independence of the sources yet is unidentifiable, can be given in both the linear and nonlinear settings:  for the former, the isotropic Gaussian, \citep[p.~161]{hyvarinen1998independent}, and for the latter, nonlinear transformations absent other structural assumptions \citep{hyvarinen1999nonlinear}.  

Nonetheless, when combined with additional structural assumptions such as linearity or a semi-orthogonal Jacobian \citep{hyvarinenIdentif2023}, statistical independence can lead to identifiability, and potentially disentanglement, even if the model contains some misspecification. In the linear setting, this is exemplified with PCA and ICA.  Figure~\ref{fig:disentangled-representation-cases-2} illustrates cases where linear PCA (an identifiable model when variances are distinct) recovers a disentangled representation, despite being distributionally misspecified, provided that the independence assumption holds. The model assumes a semi-orthogonal transformation (consequently, semi-orthogonal Jacobian) and independent Gaussian components; even if the true sources are non-Gaussian or multi-modal, the combination of semi-orthogonality and statistical independence ensures the recovered axes align with the true generative factors. We shall go into more detail in the next section.

\begin{figure}
\begin{subfigure}[t]{0.3\textwidth}
  \includegraphics[page=4,width=\textwidth]{disentangled-2d.pdf}
\caption{\textbf{Model:} misspecified but identifiable.  \\
\textbf{Generative factors:} statistically independent.\\
\textbf{Recovered factors:} disentangled and statistically independent. }
\end{subfigure}\hfill
\begin{subfigure}[t]{0.3\textwidth}
  \includegraphics[page=5,width=\textwidth]{disentangled-2d.pdf}
\caption{\textbf{Model:} misspecified but identifiable. \\
\textbf{Generative factors:} statistically independent.\\
\textbf{Recovered factors:} disentangled and statistically independent. }
\end{subfigure}\hfill
\begin{subfigure}[t]{0.3\textwidth}
  \includegraphics[page=6,width=\textwidth]{disentangled-2d.pdf}
\caption{\textbf{Model:} misspecified but identifiable.\\
\textbf{Generative factors:} statistically dependent.\\
\textbf{Recovered factors:} entangled and statistically independent. }
\end{subfigure}
\caption{The three from above are fitted with a linear PCA model, which is identifiable when the pseudo-true variances are distinct. The linear PCA models recovers a disentangled representation provided that the statistical independence assumption of the true generative factors holds (a and b).}
\label{fig:disentangled-representation-cases-2}
\end{figure}

\section{Preliminaries II: linear PCA, independent PCA, and linear ICA}

In this section we discuss three models that rely on the assumption that sources are statistically independent with some constraints: linear PCA, which assumes orthogonal Gaussian sources; independent PCA, which assumes orthogonal Gaussian or non-Gaussian sources; and linear ICA, which assumes non-orthogonal non-Gaussian sources.  
Each model demonstrates how different combinations of assumptions affect identifiability.
Maximizing statistical independence under an orthonormality constraint takes different forms, depending on whether the sources are assumed Gaussian or non-Gaussian. When assumed Gaussian, it takes the form of maximizing variance; when assumed non-Gaussian, it takes the form of maximizing objectives based on higher-order moments or sparsity, in the case of equal variances.
We motivate the case for independent PCA, which seeks to recover orthonormal principal eigenvectors that maximize statistical independence under an orthonormality constraint, as a fundamental method underpinning both PCA and ICA.

\subsection{Recovering a rotation via statistical independence of the sources}

Consider statistically independent sources that have been mixed by a rotation. 
We want to recover the original sources. To do so, we must recover and then invert this rotation.
There are two ways that could allow us to identify the rotation: (1) use prior knowledge about the rotation, or (2) exploit distinguishable characteristics of the source distributions. Here, we focus on the latter.

The source distributions can be broadly categorized into two types: Gaussian and non-Gaussian. 
These two types constitute the theoretical basis for linear PCA (orthogonal Gaussian sources), independent PCA (orthogonal Gaussian or non-Gaussian sources) and linear ICA (non-orthogonal non‑Gaussian sources).

\begin{figure}
    \centering
    \includegraphics[width=0.9\textwidth]{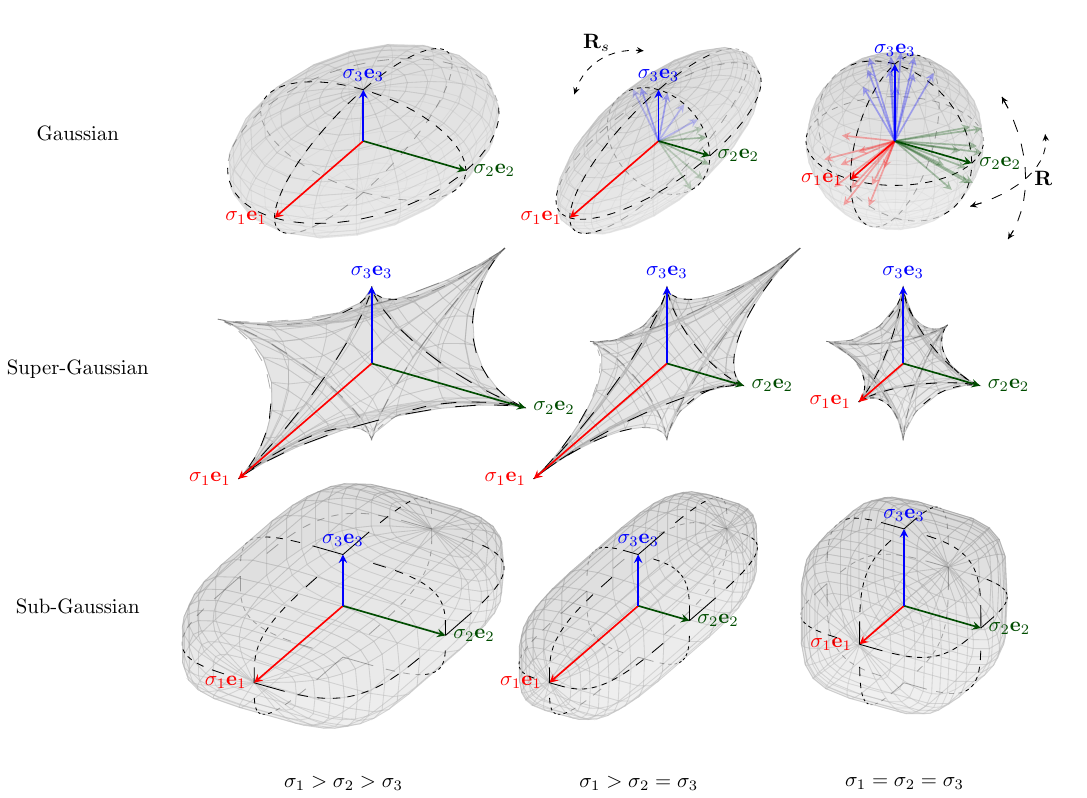}
    \caption{
 Identifiability of axes based on the distribution shape. For non-Gaussian distributions, it is possible to always identify unique orthogonal axes. For Gaussian distributions, it is only possible for directions with distinct variances. If a distribution with identifiable axes undergoes a rotation, then it is still possible to identify the rotation and realign the axes.
    }\label{fig:3d-dist-rotation-indeterminacy}
\end{figure}

Geometrically, the core idea for identifiability from the sources is the following: as long as their distribution has identifiable axes (landmarks), it is possible to identify the rotation. Figure \ref{fig:3d-dist-rotation-indeterminacy} illustrates this idea. 

Recovering a rotation involves finding orthogonal axes that align with the generative axes. Since the assumption is that the generative axes correspond to statistically independent sources, the recovery can be formulated as an optimization problem: find the orthogonal axes that maximize statistical independence. 
The form that maximizing statistical independence takes differs depending on whether the distribution of a source is Gaussian or non-Gaussian.

\subsubsection*{Gaussian case: variance}

Let each source be a zero-mean independent Gaussian. Their joint distribution is characterized fully by their variances, which form a diagonal covariance matrix (second-order statistics).
Because they are jointly Gaussian, uncorrelated components are also statistically independent\footnote{In general, uncorrelated does not imply statistically independent.}. 
This means that finding orthogonal axes that diagonalize the covariance (uncorrelated components) directly recovers independent components. Therefore, from an optimization perspective of a Gaussian, maximizing statistical independence takes the form of finding orthogonal axes that sequentially maximize projected variance.

\paragraph*{Distinct variances} If each Gaussian source has a distinct variance, the anisotropy creates unique directional landmarks along the axes. The unique orthogonal axes that sequentially maximize projected variance coincide with the generative axes. Thus, the rotation is identifiable.

\begin{figure}[!h]
    \centering
    \includegraphics[width=0.6\textwidth]{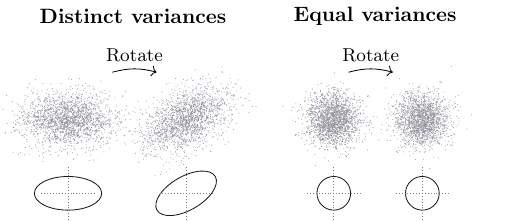}
      \caption{When the variances are distinct it is possible to identify the rotation, unlike the case when the variances are equal.}
    \label{fig:isotropic-gaussian-rotation}
\end{figure}

\paragraph*{Equal variances} If all Gaussian components share the same variance, the distribution becomes isotropic: variance is identical in every direction and the unique directional landmarks disappear  (see Fig. \ref{fig:isotropic-gaussian-rotation}). Infinitely many orthogonal axes equally maximize variance and statistical independence, making it impossible to know which ones correspond to the generative axes. Thus, from objectives based on distributional characteristics of the sources, a rotation of an isotropic Gaussian is unidentifiable.

\FloatBarrier
\subsubsection*{Non-Gaussian case: higher-order statistics/sparsity}

Let the sources each be a zero-mean independent non-Gaussian. Their distribution is characterized not just by variances but also by higher-order statistics.

\paragraph*{Distinct variances} If the non‑Gaussian sources have \emph{clearly} distinct variances, anisotropy again produces directional landmarks, so looking for orthogonal axes that sequentially maximize projected variance can still act as a proxy for maximizing statistical independence.

\paragraph*{Equal variances} When the variances are equal, the distribution is again isotropic with respect to second‑order statistics, so variance fails to be a proxy for statistical independence. Nonetheless, the non‑Gaussian shapes retain directional structure: super‑Gaussian sources exhibit sharp spikes (high sparsity); sub‑Gaussian sources display flattened profiles (low sparsity). These features vary with orientation, and they can be described by properties based on higher-order statistics (such as skewness and kurtosis) or sparsity. Therefore, maximizing objectives based on these properties, under an orthonormality constraint, maximizes statistical independence.

\begin{figure}[!h]
    \centering
    \includegraphics[width=0.6\textwidth,page=2]{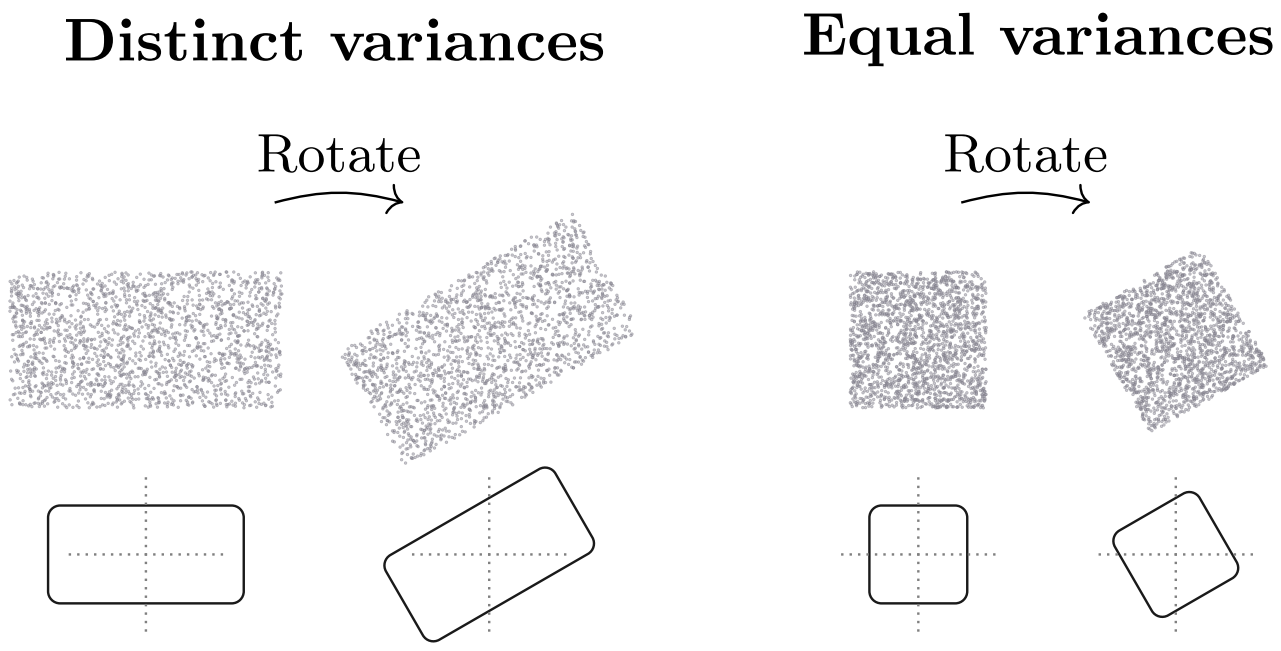}
      \caption{Example of rotation identifiability in a sub-Gaussian distribution. It is possible to identify a rotation regardless of the variances.}
    \label{fig:subgaussian-rotation}
\end{figure}
\FloatBarrier

\subsection{Semi-orthogonal transformation}

Suppose that the sources $\rvy$ are linearly mixed using a full rank transformation $\mW^T\in \mathbb{R}^{k\times p}$, $k \leq p$, with the constraint that $\mW$ is semi-orthogonal. The observed data is modelled as 
\begin{equation}
  \rvx = \rvy\mW^T.
\end{equation}
 If $k=p$, $\mW^T$ represents a rotation; if $k<p$, the transformation embeds the sources into a higher-dimensional space followed by a rotation. Since $\mW^T\mW = \mI$, we can recover the sources by applying the inverse transformation, $\mW$:
$$ \rvx\mW = \rvy\mW^T\mW= \rvy.$$
\paragraph{Eigenvectors and eigenvalues of the covariance matrix}

Now suppose that the sources are uncorrelated, that is,  $\Exp{\rvy^T\rvy} = \diag(\vsigma^2)$.
The model-implied data covariance matrix is
\begin{align*}
   \mathbb{E}_{p(\vx|\vtheta)}[{\rvx^T\rvx}]&=\Exp{\mW\rvy^T\rvy\mW^T} = \mW\Exp{\rvy^T\rvy}\mW^T =  \mW\diag(\vsigma^2)\mW^T.
\end{align*}
We can immediately recognize that the resulting expression is the spectral decomposition of the covariance matrix. Because $\mW$ is semi-orthogonal and $\Exp{\rvy^T\rvy}$ is diagonal, the columns of $\mW$ are necessarily the principal eigenvectors of the covariance matrix, and the variances $\vsigma$ are the corresponding eigenvalues.

Since statistical independence implies uncorrelatedness\footnote{Statistical independence implies uncorrelatedness, but uncorrelatedness does not imply statistical independence.}, then if we were to make the stronger assumption that the sources are statistically independent, it still holds that the semi-orthogonal $\mW$ consists of principal eigenvectors.

\subsubsection{Gaussian assumption: Linear PCA}
\label{sec:gaussian-assumption-linear-pca}
Linear PCA assumes that the sources -- the principal components -- are uncorrelated. Probabilistically, this is equivalent to assuming that the sources are independent Gaussian variables, 
\begin{equation*}
  p(\vy) = \prod_{j=1}^k\mathcal{N}(y_j|0,\sigma_j^2).
\end{equation*}

By the affine property of the Gaussian, we can directly obtain
\begin{equation*}
   p(\vx|\vtheta) =  \mathcal{N}(\vx|\mathbf{0}, \mW\diag(\vsigma^2)\mW^T).
\end{equation*}

Under the Gaussian assumption, the covariance matrix fully characterizes the distribution. 
Consequently, learning amounts to matching the model-implied covariance to the population covariance of the data:
\begin{align*}
   \mathbb{E}_{p(\vx|\vtheta)}[{\rvx^T\rvx}]& =  \mW\diag(\vsigma^2)\mW^T\\ 
\mathbb{E}_{p\true(\vx)}[{\rvx^T\rvx}]&= \mE\diag(\vsigma_*^2)\mE^T.
\end{align*}
Fitting the model by minimizing the KL divergence, $D_{KL}(p\true (\vx) \| p(\vx|\vtheta))$, or equivalently by maximizing the likelihood (Eq. \ref{eq:kl-ml-equivalence}), therefore matches these two quantities.

Algebraically, linear PCA can be straightforwardly performed by diagonalizing the data covariance matrix via the reduced eigendecomposition, or, equivalently, by performing the reduced singular value decomposition (SVD) of the centred data matrix.
Geometrically, this is equivalent to fitting to the data a hyperellipsoid, characterized by its centre (the mean) and its principal semi-axes (orthogonal eigenvectors scaled by the square roots of the variances).
From an optimization viewpoint, linear PCA looks for successive orthogonal axes that maximize the data's projected variance within a lower-dimensional subspace, effectively performing a rotation followed by a projection, reducing dimensionality with minimal loss of information.

In all three views the problem of equal variances becomes apparent: linear PCA cannot separate components that share the same variance. Mathematically, this can be seen from the non-uniqueness of the eigendecomposition for equal eigenvalues (Section \ref{sec:subspace-indeterminacy}).

Denoting $\mE_{*} \in \mathbb{R}^{p\times k}$ as the matrix of orthonormal eigenvectors that maximize the statistical independence of the principal component,  we can express the canonical linear PCA solution explicitly as
\begin{align}
    \mW\opt = \mE=
    \begin{cases}\begin{aligned}
             & \mE_*\mI_{\pm},       &  & \quad\text{if all the variances are  distinct;} & \quad (\text{fully identifiable})      \\
             & \mE_*\mI_{\pm}\mR_s , &  & \quad\text{if the variances are partially distinct;}  & \quad  (\text{partially identifiable}) \\
             & \mE_*\mI_{\pm}\mR ,   &  & \quad\text{if all the variances are equal}.             & \quad     (\text{unidentifiable})      \\
        \end{aligned}
    \end{cases}\label{eq:linear-pca-solution}
\end{align}

Thus, the identifiability of eigenvectors using linear PCA is dependent on the source variances, which can result in eigenvectors that are either identifiable, partially identifiable, or unidentifiable, depending, respectively, on whether the source variances are distinct, partially distinct, or equal.

\paragraph{Sample covariance}

\begin{figure}[!h]
    \includegraphics[width=\textwidth]{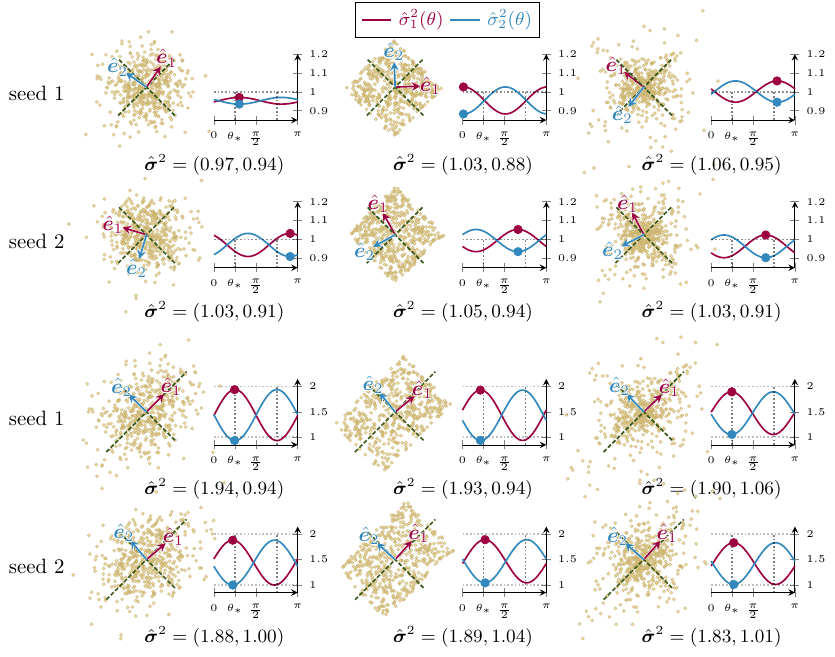}
\caption{Principal eigenvectors computed from the sample covariance ($n=500$) of Gaussian, sub-Gaussian, and super-Gaussian distributions, each with equal or distinct variances. When variances are equal (first two rows), the recovered rotation is spurious yet deterministic, determined by the given sample. Different random seeds produce different spurious rotation.}
\label{fig:sample-covariance-mixed-seeds}
\end{figure}

In practice, estimation relies on the sample covariance matrix
\begin{equation*}
  \hat{\mC}_{\vx}=\frac1{n-1}\sum_{i=1}^n (\vx_i-\vmu_x)^T(\vx_i-\vmu_x).
\end{equation*}
Unlike the population covariance matrix (the limit as $n \to \infty$), the sample covariance matrix almost never has exactly equal eigenvalues.
This is because sampling noise introduces small numerical differences (see Fig. \ref{fig:sample-covariance-mixed-seeds}) in the estimated eigenvalues (\citealp[p.~43]{jolliffe2002principal}; \citealp[p.~103]{hyvarinen2009natural}), breaking the degeneracy.   Although this results in a numerically deterministic output,  the eigenvectors remain theoretically unidentifiable in the multidimensional eigenspace. 

\begin{figure}[!h]
    \includegraphics[width=\textwidth]{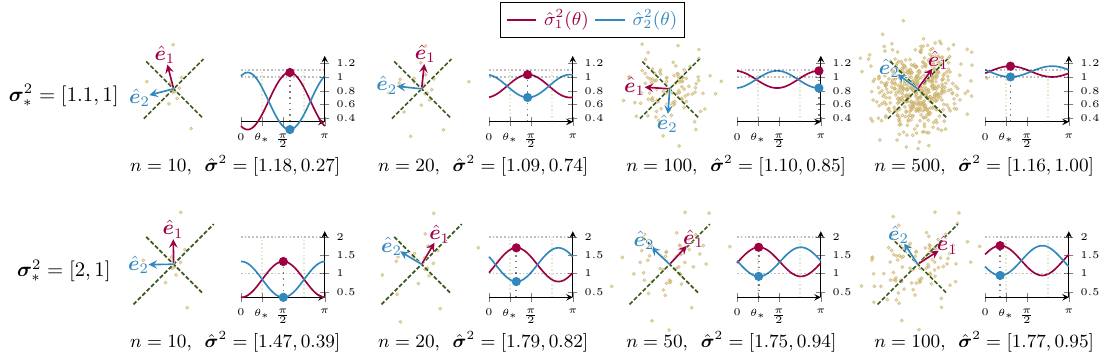}
\caption{Principal eigenvectors computed with increasing sample size for Gaussian sources with distinct variances. The top row has a small eigengap  ($\vsigma_*^2=[1.1,1]$) and the bottom row a large eigengap ($\vsigma_*^2=[2,1]$). When an eigengap is small, a  much larger sample size is required to reduce the effect of sampling error on eigenvector estimation.}
\label{fig:pca-sample-size-spurious}
\end{figure}

Eigenvectors are extremely sensitive to tiny perturbations when they are nearly equal \citep[p.~241]{wainwright2019high}.
While rigorous perturbation bounds exist to quantify this sensitivity (e.g., \citet{DavisKahan1970}; \citet{yu2015useful}; \citet[p.~243]{wainwright2019high}), we defer their detailed derivation here. In essence, these bounds show that the estimation error scales inversely with the eigengap (the minimum difference between a given eigenvalue and its nearest neighbour). So, small eigengaps amplify spurious rotations, causing estimated eigenvectors to mix between the corresponding eigenspaces. Figure \ref{fig:pca-sample-size-spurious} illustrates how sampling error can have a pronounced effect when an eigengap is small.

Assuming $n \gg k$, $\rank(\mX) = k$, and no additive noise, the estimated eigenvectors take the form
\begin{equation*}
   \hat{\mE}_n = \mE\hat{\mR}_n,
\end{equation*}
where $\hat{\mathbf{R}}_n$ denotes the unique spurious rotation induced by a given sample $\{\mathbf{x}_i\}_{1}^n$. This rotation satisfies  $\hat{\mR}_n\to \mI$ when $n \to \infty$, and it can be viewed as a product of multiple block rotation matrices, where each block converges to identity at a rate determined by the local eigengap and sampling noise. Different samples drawn from the same distribution produce different spurious rotations.

When additive Gaussian noise is present in addition to sampling noise, dimensionality reduction results in an additional error in the recovery of the PCA subspace.

\subsubsection{Gaussian and non-Gaussian assumption: independent PCA}
\label{sec:prelim-ipca}
Independent PCA assumes that the principal components are statistically independent. This extends linear PCA, which assumes only that components are statistically independent \emph{Gaussian} sources (i.e. uncorrelated), by also allowing for independent non-Gaussian sources. 

Like linear PCA, independent PCA aims to recover the eigenspaces by maximizing projected variance. However, it goes a step further: within multidimensional eigenspaces, it aims to resolve the unidentifiability of eigenvectors by also maximizing statistical independence via objectives based on non-Gaussianity, similar to linear ICA. Ultimately, independent PCA aims to recover orthogonal principal eigenvectors of the covariance matrix that maximize the statistical independence of the components.

Under the assumption that at most one component in each eigenspace is Gaussian, the independent PCA solution takes the following form:
\begin{align}
    \mE=
    \begin{cases}\begin{aligned}
             & \mE_*\mI_{\pm},       &  & \quad \text{if all variances are distinct;} & \text{(identifiable)} \\
             & \mE_*\mI_{\pm}\mP_s , &  & \quad \text{if some  variances are equal;}  & \text{(identifiable)} \\
             & \mE_*\mI_{\pm}\mP ,   &  & \quad\text{if all variances are equal}.              & \text{(identifiable)}
        \end{aligned}
    \end{cases}\label{eq:ipca-identifiable-solution}
\end{align}

Probabilistically, independent PCA assumes that the sources have this general exponential family form:
\begin{equation*}
  p(\vy) = \prod_{j=1}^k\alpha_je^{-\beta_j g_j(\frac{y_j}{\sigma_j}) },
\end{equation*}
where $g_j$ is a component-wise function, $\beta_j > 0$ is a scale parameter, $\alpha_j$ is a normalization constant ensuring each marginal integrates to one, and $\sigma_j$ is the standard deviation of the $j$th component. The main difference from linear ICA methods that assume whitened input is the presence of $\sigma_j$.

\begin{figure}
\begin{subfigure}[t]{0.55\textwidth}
  \includegraphics[width=1\textwidth]{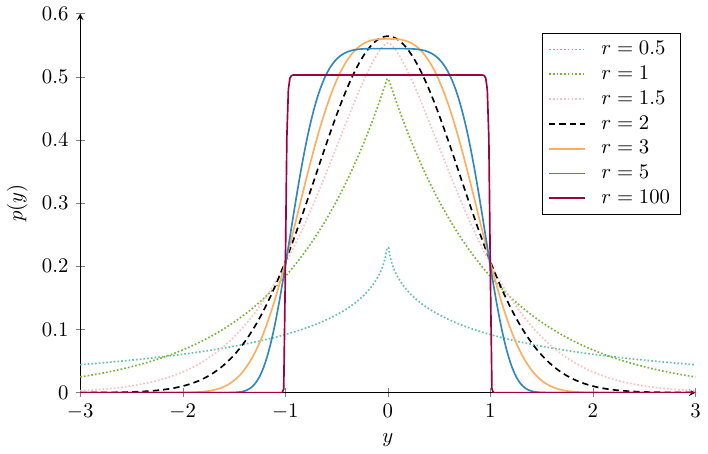}
\caption{ The probability density function is given by $p(y) = \frac{r}{2 \, \Gamma(1/r)} \exp\!\left(-|y|^r\right)$ (assuming unit scale for visualization). As $r$ varies, the distribution transitions from super-Gaussian ($r < 2$, e.g., Laplace at $r=1$) to Gaussian ($r=2$) to sub-Gaussian ($r > 2$, approaching uniform as $r \to \infty$).}

\end{subfigure}
\hfill
\begin{subfigure}[t]{0.35\textwidth}
  \includegraphics[width=1\textwidth]{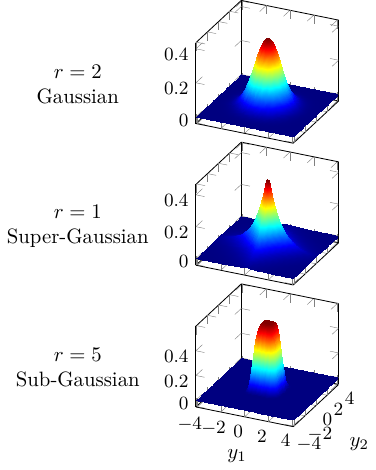}
\caption{The probability density function in 2D.}
\end{subfigure}
  \caption{Generalized Gaussian distribution for different values of the shape parameter $r$.}
  \label{fig:generalized-gaussian}
\end{figure}

This general formulation allows us to model sub-Gaussian, Gaussian, and super-Gaussian distributions by an appropriate choice for $g_j$. While other choices exist (as we will see later), one straightforward choice, adapted from linear ICA \citep[p.~279]{hyvarinen2000independent}, is $g_j(y) = |y|^{r_j}$ with shape parameter $r_j > 0$, which, if we write out the full normalized density, yields the generalized Gaussian distribution \citep{subbotin1923law, nadarajah2005generalized}: 
\begin{equation*}
  p(\vy)
=
\prod_{j=1}^{k}
\frac{r_j}{2 s_j \, \Gamma(1/r_j)}
\exp\!\left(
-\left(\frac{|y_j|}{s_j}\right)^{r_j}
\right),
\end{equation*}
where the scale parameter $s_j$ is defined as
\begin{equation*}
  s_j=\sigma_j\sqrt{\frac{\Gamma(1/r_j)}{\Gamma(3/r_j)}}.
\end{equation*}
Here, $\Gamma$ denotes the gamma function.
The value of $r_j$ determines the distribution class (Fig. \ref{fig:generalized-gaussian}):
\begin{itemize}
    \item For $r_j = 2$, the distribution is Gaussian.
    \item For $r_j < 2$, it is super-Gaussian (e.g., the Laplace distribution with $r_j = 1$).
    \item For $r_j > 2$, it is sub-Gaussian (e.g., the uniform distribution as $r_j \to \infty$).
\end{itemize}

Thus, independent PCA can be viewed as using a generalized form of the Gaussian that extends beyond the standard independent Gaussian assumption to also explicitly model both independent sub- and super-Gaussian sources. 

As we will see in Section \ref{sec:autoencoder-independent-pca}, one method implementing independent PCA is nonlinear $\sigma$-PCA \citep{kanavati2023sigma}, an autoencoder with a symmetric nonlinear activation function, and is a generalization of an earlier method known as nonlinear PCA \citep{karhunen1994representation, oja1997nonlinear}, which assumed whitened inputs and unit-variance components.  We will also see that another formulation of independent PCA is the regularized autoencoder, of which a special case is the sparse autoencoder.

\begin{figure}[!h]
    \centering
    \includegraphics[width=1\textwidth]{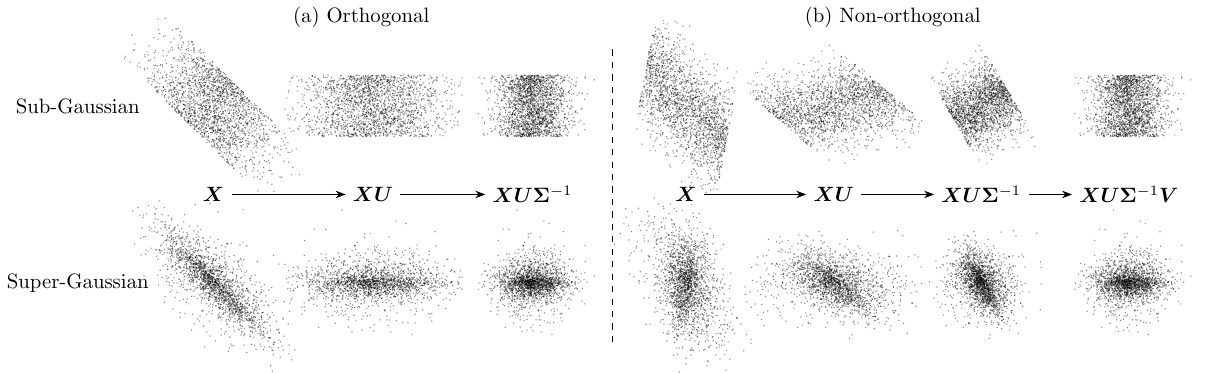}
    \caption{Mixed distributions where one source is Gaussian. Despite one source having a Gaussian distribution, it is still possible to identify the transformation (both visually and numerically), regardless of whether it is orthogonal (a) or non-orthogonal (b).}
    \label{fig:dist-mixed}
\end{figure}

\subsection{Non-orthogonal transformation}

Consider independent sources $\rvy$ linearly mixed using a full rank, linear transformation $\mA = \mW^{-1}_{\text{(L)}}\in \mathbb{R}^{k\times p}$, $k \leq p$, the left inverse of $\mW$. Unlike the previous section, $\mW$ is no longer constrained to be semi-orthogonal. The observed data is modelled as 
\begin{equation}
  \rvx = \rvy\mA.
\end{equation}
\paragraph*{Eigenvectors and eigenvalues of the covariance matrix}

As in the semi-orthogonal case, we look into how the eigenvectors of the covariance matrix  $\mC_{\vx} = \Exp{\rvx^T \rvx}$ relate to the model.
Assuming the sources have zero mean and diagonal covariance $\Exp{\rvy^T\rvy} = \mSigmay^2 = \diag(\vsigma_{\vy}^2)$, we have:
\begin{equation}
  \mC_{\vx} = \mA^T \mSigmay^2 \mA.
\end{equation}
Since $\mC_{\vx}$ is symmetric and positive semi-definite, we can perform its spectral decomposition:
\begin{equation}
  \mC_{\vx} = \mE \mSigma^2 \mE^T,
\end{equation}
where $\mE \in \mathbb{R}^{p \times k}$ is the orthonormal matrix of principal eigenvectors and $\mSigma^2 = \diag(\vsigma^2)$ contains the eigenvalues.

By equating the two expressions for $\mC_{\vx}$, we obtain
\begin{equation}
  \mA^T \mSigmay^2 \mA = \mE \mSigma^2 \mE^T.
\end{equation}
It can be verified that any matrix $\mA$ satisfying this equation can be written in the following general form:
\begin{equation}
  \mA = \mSigmay^{-1} \mV^T \mSigma \mE^T,
\end{equation}
where $\mV \in O(k)$ is an orthogonal matrix, with the right inverse of $\mA$ being
\begin{equation}
  \mW = \mE \mSigma^{-1} \mV \mSigmay.
\end{equation}
The non-orthogonal transformation $\mW$ thus decomposes into a whitening transformation, $\mE\mSigma^{-1}$, that decorrelates and unit-normalizes the inputs, followed by an additional rotation, $\mV$, that maximizes statistical independence, and a scale, $\mSigmay$, that sets the variances. We already know how to obtain $\mE$ and $\mSigma$, so what remains to be determined are $\mV$ and $\mSigmay$.

Unfortunately, neither the Gaussian nor the non-Gaussian assumption will allow us to recover $\mSigmay$.
This is because the absence of the orthonormality constraint introduces a scale indeterminacy, $\mLambda = \diag(\vlambda)$, with $\lambda_j\neq 0$: 
\begin{equation*}
  \rvx = \rvy\mLambda\mLambda^{-1}\mA = (\rvy\mLambda)(\mLambda^{-1}\mA)  = \rvy'\mA'.
\end{equation*}
The new sources $\rvy'$ remain statistically independent, but their variances are arbitrarily scaled ($\Var(\rvy')=\Var(\rvy\mLambda) = \mLambda^2\Var(\rvy)$). Without additional assumptions, it is impossible to distinguish between $\rvy$ and $\rvy'$. Nonetheless, the scale indeterminacy is trivial, because the generative axes remain identifiable.

\subsubsection{Gaussian assumption: an unidentifiable model}

Let $p(\vy) = \mathcal{N}(\mathbf{0}, \mSigmay^2)$. From the affine property of the multivariate Gaussian, we have
\begin{equation}
    p(\vx|\mA,\mSigmay) = \mathcal{N}(\mathbf{0}, \mA^T\mSigmay^2\mA).
\end{equation}
The model is again fully determined by the covariance matrix $\mC_{\vx} = \mA^T\mSigmay^2\mA$.

\begin{figure}[!h]
  \includegraphics[width=1\textwidth]{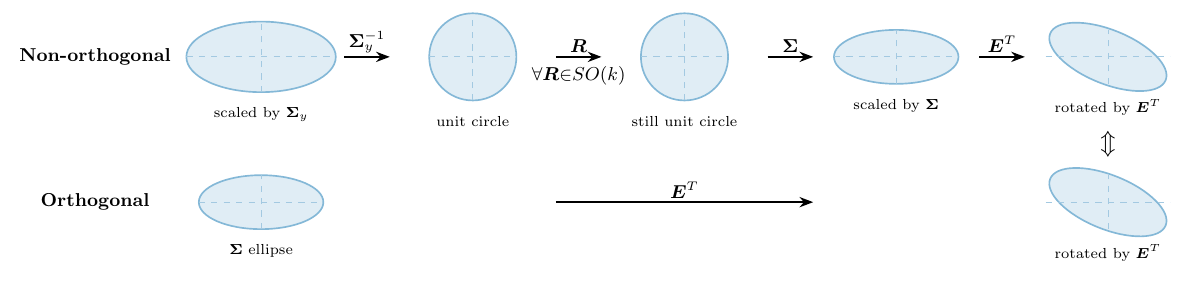}
\caption{A non-orthogonal transformation with a Gaussian assumption is unidentifiable. We can note that it cannot be distinguished from an equivalent semi-orthogonal transformation.}
\label{fig:gaussian-non-orthogonal-unidentifiable}
\end{figure}

The Gaussian assumption thus offers no further information beyond that obtained by the spectral decomposition of the covariance matrix. The solution, as illustrated in Fig.~\ref{fig:gaussian-non-orthogonal-unidentifiable}, takes the form of $$\mA\opt = \mW^{-1}_{\text{(L)}}{\opt} = \mSigmay^{-1}\mR^T\mSigma\mE^T \quad\text{and}\quad \mW\opt=\mE\mSigma^{-1}\mR\mSigmay,$$ where $\mR \in SO(k)$ is a rotational indeterminacy. Therefore, the model is unidentifiable.  Another way to see this is that, after whitening the inputs, the problem reduces to fitting an isotropic Gaussian model with an orthonormality constraint (Section~\ref{sec:gaussian-assumption-linear-pca}), which is unidentifiable.

\subsubsection{Non-Gaussian assumption: linear ICA}
\label{sec:linear-ica}

\begin{figure}[!h]
  \includegraphics[width=1\textwidth]{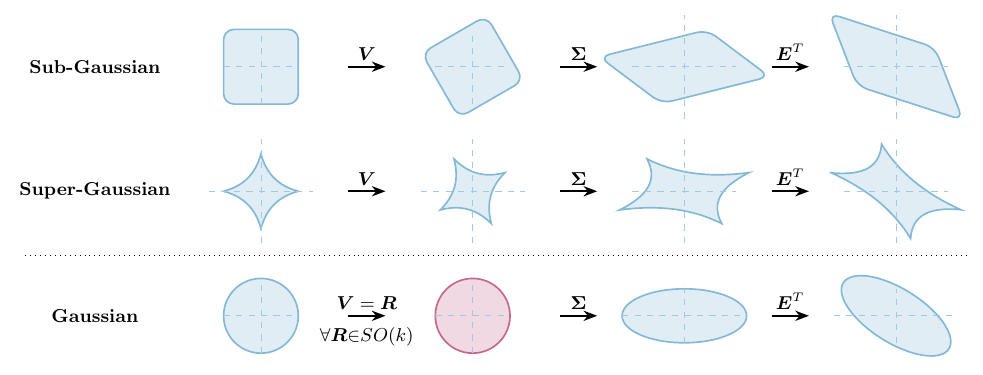}
\caption{With sub- and super-Gaussian models it is possible to identify the rotation $\mV$, unlike in the Gaussian case.}
\label{fig:non-gaussian-non-orthogonal}
\end{figure}

Linear ICA \citep{jutten1991blind,comon1994independent} resolves the non-trivial rotational indeterminacy of the Gaussian model by assuming that the sources are non-Gaussian (Fig. \ref{fig:non-gaussian-non-orthogonal}).  It also resolves the trivial scale indeterminacy by assuming the sources are unit variance \citep[p.~154]{hyvarinen2000independent}.
The model thus reduces to 
$$\mW=\mE\mSigma^{-1}\mV.$$

\begin{figure}[!h]
    \begin{minipage}[c]{0.67\textwidth}
        \vspace{0pt}
        \includegraphics[width=1\textwidth]{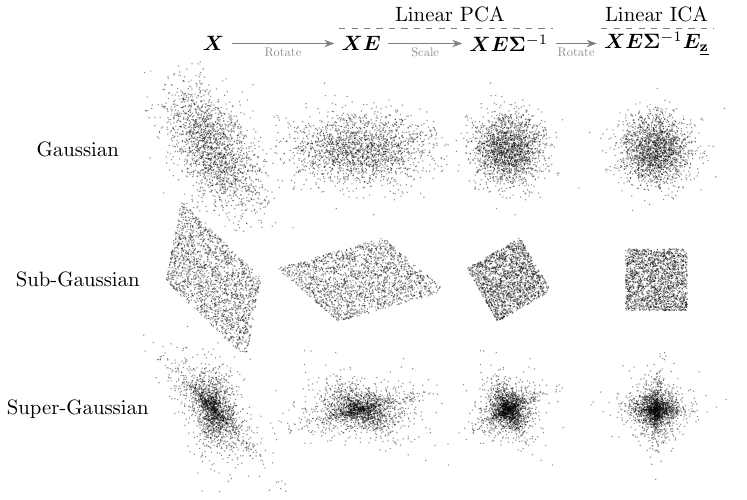}
    \end{minipage}\hfill
    \begin{minipage}[c]{0.3\textwidth}
        \vspace{0pt}
        \caption{
            Linear ICA applied to recover sources entangled with a non-orthogonal transformation.
            The most common approach for performing linear ICA is in two stage: first to apply linear PCA to rotate and scale the inputs into unit variance components, then to find a rotation that maximizes statistical independence based on measures of non-Gaussianity.
        } \label{fig:linear-ica-dist-types}
    \end{minipage}
\end{figure}

Using this decomposition of the non-orthogonal transformation is the basis of many linear ICA methods.
One of the most common methods, such as FastICA, ({\citealp[p.~147]{hyvarinen1998independent}; \citealp{hyvarinen1999fast}})  first applies linear PCA to both whiten the inputs and reduce their dimensionality, then  searches for an additional rotation that maximizes statistical independence via measures of non-Gaussianity (see Fig.~\ref{fig:linear-ica-dist-types}).

Linear ICA can also be reframed from the point of view of independent PCA.
Indeed, the recovering of $\mV$ can just as well be seen as performing independent PCA on unit-variance components without dimensionality reduction.
Consequently, there are two ways that linear ICA can be expressed in terms of PCA: (1) linear PCA followed by independent PCA, and (2) two successive applications of independent PCA. Both result in the same learnt transformation:

\begin{equation}
    \mW\opt = \mE\mSigma^{-1}\mV\opt = \left\{\begin{aligned}
         & \smash{\overbrace{(\mE_*\mIpm^{(1)}\mR_s)}^{\mathclap{\text{Linear PCA}}}}\mSigma^{-1}\overbrace{\big((\mR_s^T\mIpm^{(1)}\mE_{\underline{\rvz}_*})\mIpm^{(2)}\mP\big) }^{\mathclap{\text{ Independent PCA}}}         \\
         & \smash{\underbrace{(\mE_*\mIpm^{(1)}\mP_s)}_{\mathclap{\text{ \ Independent PCA}}}}\mSigma^{-1}\underbrace{\big((\mP_s^T\mIpm^{(1)}\mE_{\underline{\rvz}_*})\mIpm^{(2)}\mP\big)}_{\mathclap{\text{Independent PCA}}}
    \end{aligned}\right\} =\mE_*\mSigma^{-1}\mE_{\underline{\rvz}_*}\mIpm\mP,
\end{equation}
where $ \mE_{\underline{\rvz}_*} \in O(k)$ is the orthonormal matrix of the (pseudo-)true orthonormal principal eigenvectors that maximize the statistical independence of $\underline{\rvy}_* = \underline{\rvz}_*\mE_{\underline{\rvz}_*}$, where  $\underline{\rvz}_* = \rvx\mE_*\mSigma^{-1}$. 

When framed from the point of view of independent PCA, linear ICA can be seen as performing two successive spectral decompositions of covariance matrices, first of  $\Exp{\rvx^T\rvx}$,  and second of $\Exp{\underline{\rvz}^T\underline{\rvz}} = \mI$\footnote{Given that $\Exp{\underline{\rvz}^T\underline{\rvz}} = \mI$, we are effectively performing an eigendecomposition of the identity matrix. Every nonzero vector is an eigenvector of the identity matrix, so independent PCA looks for the particular set of identifiable orthonormal eigenvectors that maximize statistical independence.}, where $\underline{\rvz} = \underline{\rvz}_*\mIpm\mP_s$,
recovering each time orthonormal eigenvectors that maximize statistical independence.
Independent PCA thus serves as a building block for identifiable linear representations \citep{kanavati2023sigma}.

One way to look at the distinction between independent PCA and linear ICA is that independent PCA maximizes statistical independence within each orthogonal eigenspace, whereas linear ICA maximizes statistical independence across all eigenspaces, by placing the eigenvectors of $\Exp{\rvx^T\rvx}$ in the same subspace and then maximizing statistical independence.

\subsection{Model misspecification}
\label{sec:pca-ica-misspecification}

Let us consider what occurs when the linear or independent PCA model is misspecified, either functionally or distributionally.

\begin{figure}[!h]
    \centering
    \begin{subfigure}[t]{0.46\textwidth}
  \includegraphics[page=5,width=\textwidth]{model-misspecification.pdf}
    \caption{Independent PCA model (Gaussian) applied to data mixed with nonlinear transformation.}
\end{subfigure}
\hfill
  \begin{subfigure}[t]{0.3\textwidth}
  \includegraphics[page=6,width=\textwidth]{model-misspecification.pdf}
    \caption{Independent PCA model (sub-Gaussian) applied to sub-Gaussian data mixed with non-orthogonal linear transformation.}
\end{subfigure}
\caption{Functional misspecification of independent PCA.}
\label{fig:ind-pca-func-misspecification}
\end{figure}

\paragraph{Functional misspecification}

In functional misspecification (Fig.~\ref{fig:ind-pca-func-misspecification}), the true transformation is not semi-orthogonal, ranging from linear non-orthogonal mixtures to fully nonlinear relationships. In this case, the model will recover pseudo-true sources that serve as the best linear approximation of the original sources using a semi-orthogonal transformation. 
Since independent PCA maximizes statistical independence under an orthonormality constraint, the recovered pseudo-true sources, when the true transformation is not semi-orthogonal, cannot achieve perfect statistical independence; rather, they are as maximally independent as possible under the imposed orthogonality constraint.

\paragraph{Distributional misspecification}

Suppose that the true transformation is semi-orthogonal. When the PCA model is distributionally misspecified but still identifiable, the recovered pseudo-true sources will generally be biased; nonetheless, they can, in some instances, still coincide with the true sources.

Bias arises when the true distribution is super-Gaussian but is assumed sub-Gaussian, or vice versa. Here the semi-orthogonal mixing transformation will be recovered with a biased rotation.

\begin{figure}[!h]
        \centering
        \includegraphics[page=4,width=\textwidth]{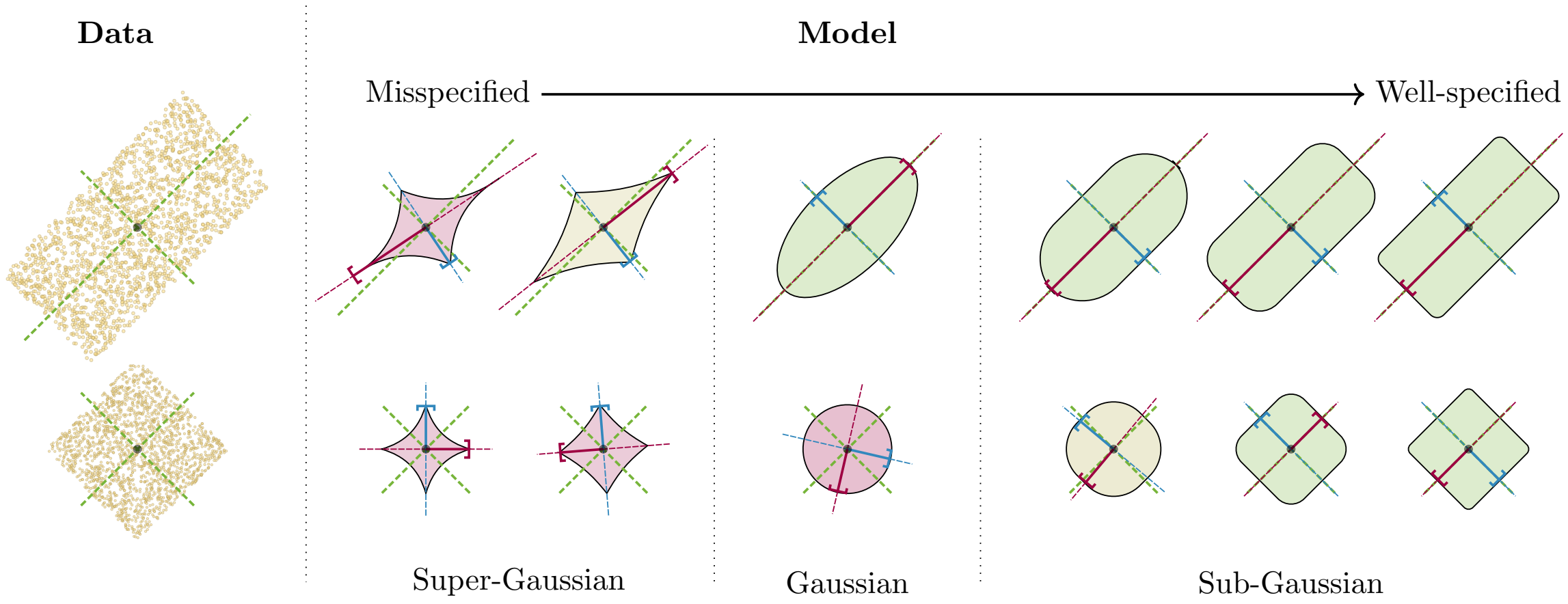}
        \caption{Distributional misspecification. A misspecified model can, in some instances, recover the true parameters. This example shows data generated by sampling from two independent uniform distributions (with either distinct or equal variances) followed by a rotation. We then look into the recovery using three models with different distributional assumptions.  (1) Super-Gaussian models: misspecified yet identifiable, they recover biased pseudo-true axes regardless of variance. (2) Gaussian model: misspecified, it still recovers the true axes when variances are distinct; it fails when they are equal, due to unidentifiability.  (3) Sub-Gaussian models: ranging from slightly misspecified to well-specified,  they recover the true axes, with recovery being more robust when variances are distinct or when the distributional shape is less similar to an isotropic Gaussian.
        }
        \label{fig:pca-model-misspecification}
   
\end{figure}

Recovery is possible in two scenarios. First, when the sources are non-Gaussian but assumed Gaussian, provided the source variances are clearly distinct (Fig.~\ref{fig:pca-model-misspecification}).
Second, when the distribution class (e.g. sub-Gaussian) is known but not the specific instance (e.g. uniform), then, as illustrated in Fig.~\ref{fig:pca-model-misspecification}, a slightly misspecified model can still recover the true sources \citep[Theorem 9.1, p.~206]{hyvarinen2000independent}.

\begin{figure}[!h]
    \begin{subfigure}[t]{0.46\textwidth}
        \centering
        \includegraphics[page=1,height=6.5cm]{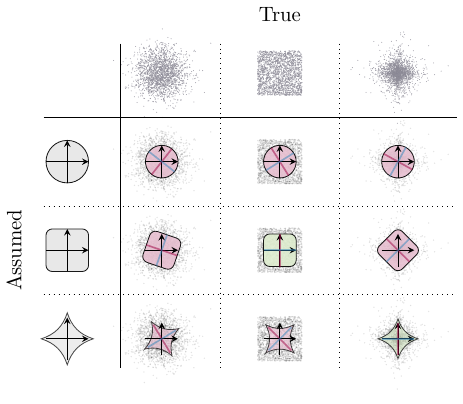}
        \caption{Equal variances. The model needs to be well-specified in order to recover the true axes with non-Gaussian sources. Otherwise, if the sources are sub-Gaussian but assumed super-Gaussian, or vice versa, then there is a systemic bias.}
    \end{subfigure}\hfill
    \begin{subfigure}[t]{0.50\textwidth}
        \centering
        \includegraphics[page=2,height=6.5cm]{dist-assumed-vs-true.pdf}
        \caption{Clearly distinct variances. Even if the model is misspecified, it will still recover the true axes, except in the case of sub-Gaussian assumed super-Gaussian, and vice versa.}
    \end{subfigure}
    \caption{Distributional misspecification based on variances. When the variances are equal or nearly equal (a), misspecification has a greater impact on recovery, compared to when variances are clearly distinct (b).}
\end{figure}

\begin{figure}[!h]
        \includegraphics[width=1\textwidth]{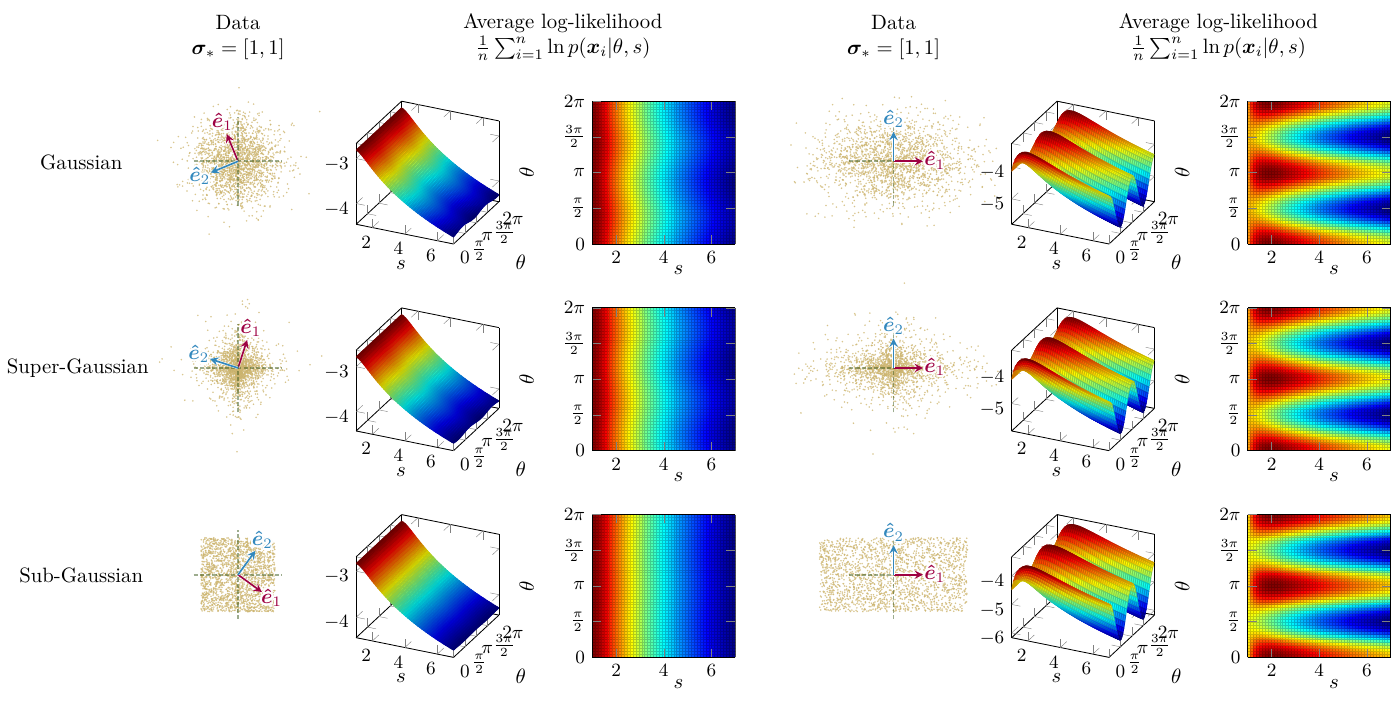}
  \caption{Linear PCA as viewed via maximum likelihood. The left panel shows the case of fitting the linear PCA model to data ($n=500$) generated from an isotropic Gaussian, super-Gaussian, and sub-Gaussian, where we see that the likelihood surface is flat, indicating unidentifiability. The right panel shows fitting to data with distinct variances, where we the surface contains trivially unique peaks, indicating local identifiability. Even if the linear PCA is misspecified in the case of sub- and super-Gaussian it still also recovers the true axes.}
    \label{fig:gaussian-maximum-likelihood}
\end{figure}

Figure \ref{fig:gaussian-maximum-likelihood} illustrates the likelihood surface for equal versus distinct variances, when fitting the Gaussian model to data from three different distributions (see Section \ref{sec:identifiability-and-optimization-landscape}).

\begin{figure}[!h]
        \includegraphics[width=1\textwidth]{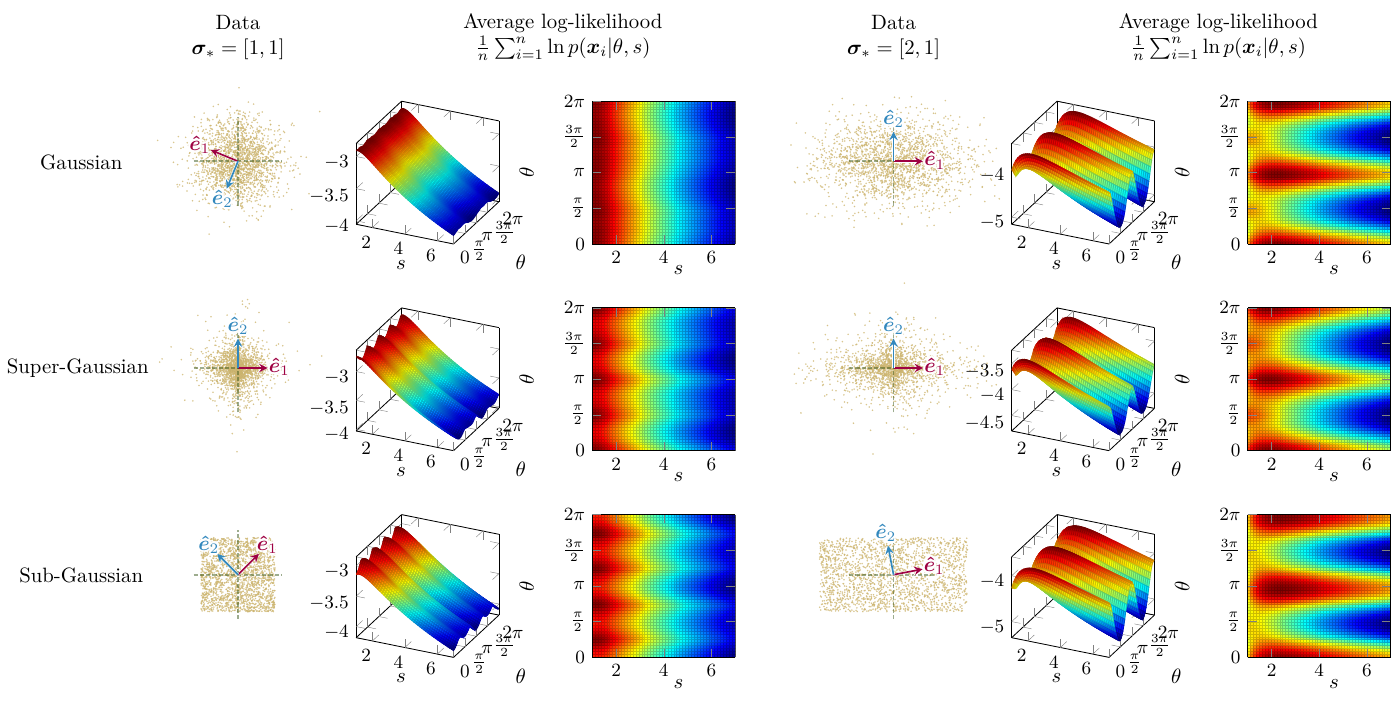}

  \caption{ML estimation using 2D super-Gaussian model. The model is unidentifiable when applied to isotropic Gaussian source. It is identifiable when applied to sub-Gaussian sources but results in biased eigenvectors.}
    \label{fig:supergaussian-maximum-likelihood}
\end{figure}

\section{Preliminaries III: learning linear transformations with an autoencoder}
\label{sec:learning-linear-transformations}

In this section we highlight how an autoencoder formulation naturally arises from the assumption that observations are generated from latent variables (sources).
Both PCA and linear ICA solutions are global minimizers of an autoencoder's reconstruction loss, but, due to the symmetry present in the loss, arising from the product of two matrices (see Eq.~\ref{eq:prod-indeterminacy}), those solutions are unidentifiable.
The symmetry can be broken by introducing an asymmetry, in the form of an asymmetric regularizer or a nonlinear function.
Early neural implementations of linear PCA \citep{diamantaras1996principal} introduced asymmetries to recover the canonical linear PCA solution, of which the most relevant here is the weighted subspace learning algorithm \citep{oja1992principal,oja1992principal3,xu1993least}. This algorithm is equivalent to an autoencoder with an asymmetric regularizer in the form of an anisotropic diagonal Gaussian prior, indicating that the components have distinct variances.
Two neural implementations of independent PCA are nonlinear $\sigma$-PCA \citep{kanavati2023sigma} and sparse autoencoders \citep{le2011ica}, with the latter exclusively focusing on the assumption that the components have super-Gaussian distributions.

\subsection{Motivation for an autoencoder formulation}

Consider again sources $\rvy$ linearly mixed using a full-rank, linear transformation $ \mW^{-1}_{\text{(L)}}\in \mathbb{R}^{k\times p}$, $k \leq p$, the left inverse of $\mW$. Under this model, the data take the form
\begin{equation*}
  \rvx = \rvy\mW^{-1}_{\text{(L)}}.
\end{equation*}
We want to recover $\rvy$ solely from the observations, that is, we want to apply $\mW$ such that
\begin{equation}
    \rvx\mW = \rvy\mW_{(\text{L})}^{-1}\mW = \rvy.
\end{equation}
The problem is that since we do not observe $\rvy$, we cannot use it directly to estimate $\mW$.
Nonetheless, we can note that an autoencoding relationship on the input holds:
\begin{equation}
    \rvx\mW\mW_{(\text{L})}^{-1} = \rvy(\mW_{(\text{L})}^{-1}\mW)\mW_{(\text{L})}^{-1} = \rvy\mW_{(\text{L})}^{-1} = \rvx.\label{eq:autoencoding-relationship}
\end{equation}
The transformation $\mW$ is the encoder, and it is the right inverse of $\mW_{(\text{L})}^{-1}$, the decoder.
It is through this autoencoding relationship that we have a gateway to recovering the sources using a neural network implementation.

\subsubsection{Reconstruction loss}
The autoencoding relationship naturally suggests a reconstruction loss that we can minimize. By introducing two trainable matrices, $\mW_e$ and $\mW_d$, and letting $\vxr  = \vx\mW_e\mW_d^T$ be the reconstruction, we can write the loss as
\begin{equation}
    \mathcal{L}(\mW_e, \mW_d) = \Exp{\ell(\mW_e, \mW_d)} =  \frac{1}{2}\Exp{||\vx\mW_e\mW_d^T - \vx||^2_2}.\label{eq:basic-reconstruction}
\end{equation}

The reconstruction loss has a global optimum that can be found by looking at the stationary points \citep{baldi1989neural}. That is, given the stochastic gradient
\begin{align}
    \frac{\partial \ell}{\partial  \mW_e} & = \vx^T(\vx\mW_e\mW_d^T-\vx)\mW_d    \\
    \frac{\partial \ell}{\partial  \mW_d} & =  (\vx\mW_e\mW_d^T-\vx)^T \vx\mW_e,
\end{align}
then $\mW_e{\opt}$ and $\mW_d{\opt}$ satisfy
\begin{equation}
    \Exp{\frac{\partial \ell}{\partial  \mW_e}} = \vzero\qquad\text{and}\qquad\Exp{\frac{\partial \ell}{\partial  \mW_d}} = \vzero.
\end{equation}

From this an important fact can be derived: any global minimum of the reconstruction loss lies in the \textbf{PCA subspace} \citep{baldi1989neural}, the space spanned by the principal eigenvectors. Specifically, the optimal solutions for both the encoder and decoder can be expressed as
\begin{equation}
    \mW_e{\opt}= \mE\mT  \qquad\text{and}\qquad \mW_d^{T}{\opt} = \mT^{-1}\mE^T,
\end{equation}
where $\mT \in \text{GL}(k,\mathbb{R})$ is an arbitrary invertible matrix, an indeterminacy. In the tied autoencoder, where  $\mW_e = \mW_d = \mW$, the optimal solution reduces to
\begin{equation}
    \mW{\opt} = \mE\mQ,\label{eq:tied-ae-solution}
\end{equation}
where $\mQ$ is an orthogonal indeterminacy. In set notation, we have

\begin{alignat*}{2}
\mathcal{S}_{\text{untied}} &=\argmin_{(\mW_e,\mW_d)}\Exp{|| \vx\mW_e\mW_d^T-\vx||_2^2} &&= \{ (\mE_*\mT, \mE_*\mT^{-T}) : \mT \in  \text{GL}(k,\mathbb{R}) \},\\  
\mathcal{S}_{\text{tied}}  &                                                           = \argmin_{\mW}\Exp{|| \vx\mW\mW^T-\vx||_2^2} &&= \big\{ \mE_*\mQ :  \mQ \in O(k)\big\}.
\end{alignat*}

Due to the non-trivial indeterminacy, this model is unidentifiable. The unidentifiability can also be directly seen as stemming from the product of two matrices, as per  Eq. \ref{eq:prod-indeterminacy}.

\subsubsection{Probabilistic formulation}
What is the probabilistic model underpinning the reconstruction loss (Eq. \ref{eq:basic-reconstruction})?
Consider $\rvx$ and  $\rvxr$ as the input and output random variables, respectively. 
With an autoencoder, although both the input and output are distinct random variables, both take the same value $\vx$.  In addition, we assume that $\rvxr$ is a noisy transformation of $\rvx$, passing via a latent random variable $\rvy$.  We thus have
\begin{align}
\rvy &= \rvx\mW_e \\
    \rvxr &= \rvy\mW_d^T + \veps =  \rvx\rmW_e\rmW_d^T + \veps,
\end{align}
where $\veps \sim \mathcal{N}(\vzero, \mI)$ and  $\rmW_e$ and $\rmW_d$ are random variables representing the encoder and decoder, respectively.
We want to estimate the optimal values of $\rmW_e$ and $\rmW_d$. To do so, we can write out their posterior density
\begin{equation}
    p(\mW_e,\mW_d|\vx,\vy,\vxr ) \propto p(\vxr |\vx,\vy,\mW_e,\mW_d)p(\vy| \mW_e,\vx)p(\mW_e)p(\mW_d) \label{eq:prob-model-untied}
\end{equation}
and then seek to maximize it by minimizing the negative average log posterior:
\begin{equation}
    \mathcal{J}(\mW_e,\mW_d) =  -\Exp{\ln p(\mW_e,\mW_d|\vx,\vy,\vxr )\big}.
\end{equation}
In the case of the basic reconstruction loss (Eq. \ref{eq:basic-reconstruction}), the main assumptions simply are that
\begin{center}
    \includegraphics[page=2]{autoencoder-summary.pdf}
\end{center}
\begin{align*}
    p(\vxr |\vx,\vy,\mW_e,\mW_d) & = \mathcal{N}( \vxr|\vx\mW_e\mW_d^T,\mI) = \mathcal{N}(\vx| \vx\mW_e\mW_d^T,\mI) \\
    p(\vy| \mW_e,\vx)            & \propto \text{constant}                                                          \\
    p(\mW_e)                     & \propto \text{constant}                                                          \\
    p(\mW_d)                     & \propto \text{constant}.
\end{align*}
That is, $p(\vy| \mW_e,\vx)$, $p(\mW_e)$, and $p(\mW_d)$ are all implicitly assumed to be improper uniform distributions, corresponding to a uniform distribution $\mathcal{U}(a,b)$ with $a \to -\infty$ and $b \to \infty$, effectively meaning that all values are equally likely, or it could equally be an isotropic Gaussian with infinite variance -- in other words, they are uninformative priors.
As a result, their log densities are constants, so they have no effect on the loss, allowing them to be omitted, simplifying the model into
\begin{equation}
    p(\mW_e,\mW_d|\vx,\vy,\vxr ) \propto p(\vxr |\vx,\vy,\mW_e,\mW_d).
\end{equation}
Thus, the objective function $\mathcal{J}$ reduces to maximizing the average log likelihood, $\Exp{\ln p(\vxr |\vx,\vy,\mW_e,\mW_d)\big}$, which is the reconstruction loss in Eq. \ref{eq:basic-reconstruction} up to constants.

\subsubsection{The PCA and ICA solutions are global minima of the reconstruction loss}

If an autoencoder is untied, both the PCA and ICA solutions satisfy the global minima of the reconstruction loss.
This can be easily seen by noting that given the minimum is of the form $\mW_e\opt = \mE\mT$, where $\mT$ is an arbitrary invertible matrix, then $\mT = \mSigma^{-1}\mE_{\underline{\rvz}}\mT'$  is also a solution:
$$\mW_e\opt = \mE\mT = \underbrace{\mE\mSigma^{-1}\mE_{\underline{\rvz}}}_{\text{Linear ICA}}\mT'.$$
On the other hand, if the autoencoder is tied, it imposes an orthogonality constraint, so only $\mathcal{S}_{\text{PCA}} \subset \mathcal{S}_{\text{tied}}$. 

In the linear setting, the utility of an untied autoencoder is thus mainly for the recovery of non-orthogonal transformations like those of the ICA solution. In an autoencoder where the decoder is the left inverse of the encoder, and by writing the encoder weight in an SVD form as $\mW = \mU\mSigma^{-1}\mV$, we have
$$\mW\mW_{\text{(L)}}^{-1} =\mU\mSigma^{-1}\mV\mV^T\mSigma\mU^T = \mU\mU^T.$$
That is, the problem reduces to finding semi-orthogonal transformations. In the presence of indeterminacies, we have
\begin{equation*}
\mU\mT\mT^{-1}\mU^T = \mU(\mSigma^{-1}\mV\mT')(\mSigma^{-1}\mV\mT')^{-1}\mU^T.
\end{equation*}
Both $\mSigma^{-1}$ and $\mV$ are absorbed by the indeterminacy. Thus, in the presence of a non-trivial indeterminacy, it is impossible to distinguish a non-orthogonal transformation from a semi-orthogonal transformation.

Given the potential source of ambiguity, and since both $\mU$ and $\mV$ are (semi-)orthogonal, it may be easier to recover  a (semi-)orthogonal matrix at a time via an identifiable autoencoder.
In fact, linear ICA can be formulated as two successive tied autoencoders that perform independent PCA \citep{kanavati2023sigma}.

\subsection{Tied autoencoder -- linear PCA}
\label{sec:linear-pca-subspace}

At this point, it is worth making the connection between the tied autoencoder and some of the earliest implementations of neural PCA: the subspace learning algorithm \citep{oja1982simplified,oja1989neural} and the weighted subspace learning algorithm \citep{oja1992principal}. The first reveals the fact that, when reformulated as a reconstruction loss, it is the decoder's gradient contribution to the weight update that is the main driver; the second, the fact that the identifiable PCA solution for distinct variances can be recovered by placing a prior that the components have distinct variances.

In the tied case, the full probabilistic model reduces from Eq. \ref{eq:prob-model-untied} to
\begin{equation}
    p(\mW|\vx,\vy,\vxr ) \propto p(\vxr |\vx,\vy,\mW)p(\vy| \mW,\vx)p(\mW).
\end{equation}

\subsubsection{Subspace solution}

Consider now the simplest model for a tied autoencoder where we only have the likelihood:
\begin{align}
    p(\mW|\vx,\vy,\vxr )                & \propto p(\vxr |\vx,\vy,\mW)    = \mathcal{N}(\vx|\vx\mW\mW^T,\mI)         \\
    \Rightarrow  \quad \mathcal{L}(\mW) & = \frac{1}{2}\Exp{||\vx - \vx\mW\mW^T||^2_2} \label{eq:ae-symmetric-loss}.
\end{align}

There is a particularly interesting observation about the optimization of this reconstruction loss via gradient descent: the main driver is the decoder's gradient contribution \citep{kanavati2023sigma}.
What this means is that, given the additive nature of the gradient computation, it can be easily verified that we have
\begin{align}
    \frac{\partial( ||\vx - \vx\mW\mW^T||^2_2)}{\partial \mW} & =\overbrace{\frac{\partial( ||\vx - \vx\mW[\mW]_{sg}^T||^2_2)}{\partial \mW}}^{\text{encoder contribution}} +\overbrace{\frac{\partial( ||\vx - \vx[\mW]_{sg}\mW^T||^2_2)}{\partial \mW}}^{\text{decoder contribution}}
\end{align}
where $[\quad]_{sg}$ is the stop gradient operator, which treats the value of the variable as a constant during differentiation.\footnote{The stop gradient operator is a convenient way to express omitting the contribution to the gradient of a particular occurrence of a variable. It has a direct implementation in TensorFlow \url{https://www.tensorflow.org/api_docs/python/tf/stop_gradient}.}
By writing the gradient contributions of both, we obtain
\begin{alignat}{3}
    \text{(Encoder contribution)}\qquad & \frac{1}{2} \frac{\partial( ||\vx - \vx\mW[\mW]_{sg}^T||^2_2)}{\partial \mW} &  & = \vx^T\vy(\mW^T\mW-\mI)                                    \\
    \text{(Decoder contribution)}\qquad & \frac{1}{2} \frac{\partial( ||\vx - \vx[\mW]_{sg}\mW^T||^2_2)}{\partial \mW} &  & = -\vx^T\vy   +\mW\vy^T\vy. \label{eq:lpca-decoder-contrib}
\end{alignat}
The stationary point for the encoder contribution is achieved by any (semi-)orthogonal matrix, whereas that of the decoder contribution is achieved by Eq.~\ref{eq:tied-ae-solution}. 

The decoder contribution is the subspace learning algorithm \citep{oja1982simplified,oja1989neural}, one of the earliest instances of neural PCA. It is aptly named because its global minimum lies in the PCA subspace as per Eq.~\ref{eq:tied-ae-solution}.
The subspace learning algorithm was originally derived from formulating PCA as maximizing variance under an orthonormality constraint:
\begin{align}
    \text{minimize}\quad \mathcal{L}(\mW) & =  \Exp{\ell(\mW)} = -\frac{1}{2}\Exp{||\vx\mW||^2_2} \\
                                          & \text{subject to } \mW^T\mW = \mI \nonumber
\end{align}
It can be shown (see \cite{oja1992principal} and also Appendix \ref{ap:pca-ae-subspace}) that expanding the projective constraint up to first order of the learning rate $\eta$ in the stochastic weight update $\mW \leftarrow \mW + \eta\vx^T\vy$ results in
\begin{align}
    \Delta \mW \propto    \overbrace{\vx^T\vy}^{\text{variance}}   -\underbrace{\mW\vy^T\vy}_{\text{orthonormality}}, \label{eq:lpca-weight-update-subspace}
\end{align}
a weight update that combines both a variance maximization term and an orthonormality enforcing term.
Thus, the decoder contribution already having the latter, the encoder contribution is merely a redundant orthonormality term.
Both models, the full tied loss (Eq.~\ref{eq:ae-symmetric-loss}) and the decoder-only loss, have a global optimum of the form 
\begin{equation*}
    \mW\opt = \mE_*\mQ,
\end{equation*}
so omitting the encoder contribution leaves the optimum unchanged.
This implies that, from an optimization perspective, the most basic form of the tied linear autoencoder model is
\begin{align}
    p(\vxr |\vy,\vx,\mW) = \mathcal{N}(\vx|\vx[\mW]_{sg}\mW^T,\mI)\qquad \Rightarrow  \quad \mathcal{L}(\mW) = \frac{1}{2}\Exp{||\vx - \vx[\mW]_{sg}\mW^T||^2_2}\label{eq:pca-subspace}.
\end{align}
In the linear case, omitting the encoder's redundant orthonormality term allows us to focus, without loss of generality, on the main drivers that determine the optimum.

\subsubsection{Identifiable solution for distinct variances}
\label{sec:weighted-subspace-ae-formulation}

The previous formulation did not take into account that we expect the variances to be distinct. Indeed, the implicit assumption in PCA is that we expect to order the components by their variances.
Let us now include this assumption by adding to the previous model an asymmetric prior on $\vy$ in the form of a Gaussian with distinct variances:
\begin{center}
    \includegraphics[page=3,width=0.5\textwidth]{autoencoder-summary.pdf}
\end{center}
\begin{align}
    p(\vy|\mW,\vx) & =  \mathcal{N}(\vy|\vzero,\mLambda^{-1}),
\end{align}
where $\mLambda = \diag(\lambda_1, ..., \lambda_k)$ is a non-trainable diagonal matrix such that $1 \geq \lambda_1 > ... > \lambda_k > 0$.
The resulting loss is
\begin{align}
    \mathcal{L}(\mW) = \frac{1}{2}\Exp{||\vx[\mW]_{sg}\mW^T-\vx||^2_2} +  \frac{1}{2}\Exp{||\vx\mW\mLambda^{1/2}||^2_2}.\label{eq:weighted-subspace-algorithm-loss}
\end{align}
This model is fully identifiable if the source variances are clearly distinct. In other words, it recovers the canonical linear PCA solution, albeit scaled.
It can be shown (see Appendix \ref{ap:weighted-subspace-learning-algorithm}) that this loss achieves its minimum with
\begin{equation}
    \boxed{\mW{\opt} = \mE_*\mI_{\pm}\mR_s(\mI-\mLambda)^{1/2}.}
\end{equation}
The weight update derived from the loss is equivalent to the weighted subspace learning algorithm \citep{oja1992principal} (see Appendix \ref{ap:weighted-subspace-learning-algorithm}), where it can be shown that principal eigenvectors are the only asymptotically stable limits \citep{oja1992principal,oja1992principal3,xu1993least}.

In the case of the symmetric  loss (Eq. \ref{eq:ae-symmetric-loss}), we have a symmetric prior in the form of a uniform distribution ($ p(\vy|\mW,\vx) = \mathcal{U}(\cdot,\cdot)$), indicating that all components have the same variances.
In the case of the asymmetric loss, we have an asymmetric prior in the form of a Gaussian with distinct variances ($ p(\vy|\mW,\vx)  =  \mathcal{N}(\vy|\vzero,\mLambda^{-1})$), indicating that all the components have distinct variances.
In the former we recover an unidentifiable solution that lies in the PCA subspace, whereas in the latter, we recover the canonical linear PCA solution, identifiable for clearly distinct variances.

\subsubsection{An isotropic Gaussian prior on the weights}
Suppose now we consider the following model
\begin{center}
    \includegraphics[page=4,width=0.5\textwidth]{autoencoder-summary.pdf}
\end{center}
where
\begin{equation}
    p(\mW) = \prod_{i,j} \mathcal{N}(\mW[i,j]|0,\alpha^{-2}).
\end{equation}
Then, this results in an $\ell_2$ regularization on the weights:
\begin{align}
    \mathcal{L}(\mW) = \frac{1}{2}\Exp{||\vx[\mW]_{sg}\mW^T-\vx||^2_2} +  \frac{\alpha^2}{2}||\mW||^2_F. \label{eq:pca-loss-w-prior}
\end{align}
It can be shown that the global minimum is achieved when
\begin{equation}
   \mW\opt  = \mE_*\mL\mQ,
\end{equation}
where $\mL = \max(\vzero,\mI - \alpha^2\mSigma_*^{-2})^{1/2}$. Thus, this model is unidentifiable.

We can note here that if $\alpha^2 \to 0$, the prior becomes an isotropic Gaussian with infinite variance -- an uninformative prior -- and we obtain the standard tied autoencoder. The precision $\alpha^2$ acts as a minimum tolerance level such that the model recovers components with variances greater than $\alpha^2$. 

\subsection{Tied autoencoder -- independent PCA}
\label{sec:autoencoder-independent-pca}
In this section, we give a brief overview of two tied autoencoder formulations that implement independent PCA: nonlinear $\sigma$-PCA and the sparse autoencoder. Whereas the former can account for factors being either sub- or super-Gaussian, the latter only assumes super-Gaussian.

\subsubsection{Nonlinear $\sigma$-PCA}
\label{sec:nonlinear-pca}

Nonlinear  $\sigma$-PCA \citep{kanavati2023sigma} is a tied autoencoder with a nonlinear activation function, having the following reconstruction loss:
\begin{align}
    \mathcal{L}_{\text{NLPCA}}(\mW) & = \frac{1}{2}\mathbb{E}(|| \vx -  h(\vx\mW\mSigmay^{-1}) \mSigmay \sg{\mW^T} ||^2_2),\label{eq:npca-loss-main} \\
                                    & \text{subject to } \colnorm{\mW} = \mathbf{1},     \nonumber
\end{align}
where $ \colnorm{\mW}$ is a vector of the $\ell_2$-norm of the columns of $\mW$, $\mSigmay = \diag(\vsigma^2)$  is a diagonal matrix\footnote{If $\mSigmay$ is set to $\mI$ and $\mW$ is orthogonal, rather than semi-orthogonal, then nonlinear $\sigma$-PCA reduces to conventional nonlinear PCA \citep{karhunen1994representation}, a method that would only work if the sources have unit variance or the inputs are pre-whitened (if the inputs are pre-whitened, this is akin to performing the second stage of linear ICA).} such that ${\vsigma^2 = \sg{\text{var}(\vx\mW)}}$, and  $h$ is a nonlinear function, typically
\begin{equation}
    h(z) = a\tanh(z/a).
\end{equation}
The scalar $a$  depends on the distribution of the sources:
\begin{align*}
    0<a\leq 1,\quad & \text{if sub-Gaussian;}   \\
    a > 1,\quad     & \text{if super-Gaussian.}
\end{align*}
It can be shown that orthogonal principal eigenvectors that maximize statistical independence are stable stationary points \citep{hyvarinen1998independent,kanavati2023sigma}.

\subsubsection{Sparse autoencoder}
\label{sec:sparse-ae}
A sparse autoencoder, by definition, assumes that the distributions of the latents are super-Gaussian.
A tied autoencoder with a sparsity constraint on the latents \citep{le2011ica} translates into the following reconstruction loss with a sparsity regularization term:
\begin{align}
    \cL_{\text{SAE}}(\mW) = \Exp{\ell(\mW)} = \frac{1}{2}\Exp{||\vx - \vx\mW\mW^T||^2_2} +\beta\Exp{ g(\vx\mW)}\vone^T, \label{eq:sae-with-encoder-contrib}
\end{align}
where $\beta $  is a scalar, and the function $g$ is an $\ell_1$ penalty such as $g(y) = |y|$, or its smooth counterpart $g(y)  = \ln\cosh(ay)/a$, whose limit when $a \to \infty$ is $|y|$.
The regularizer is derived from maximizing the log probability of a super-Gaussian prior, such as a Laplacian distribution or its smooth counterpart:
\begin{equation}
    \ln p(\vy|\mW,\vx) \propto   -\beta|\vy|\quad\text{or} \quad {-\frac{\beta}{a}\ln\cosh(a\vy)}.
\end{equation}
Under suitable conditions and an appropriate choice of $\beta$, this model recovers the identifiable PCA solution Eq.~\ref{eq:ipca-identifiable-solution}.
The value of $\beta$ has generally been set empirically \citep{le2011ica}, by training models with different values and evaluating how they perform on certain criteria \citep{sharkey2023technical, cunningham2023sparse}.
\citet{olshausen1996emergence} set $\beta$ to be proportional to the standard deviation of the input.
We shall see (Section  \ref{sec:value-of-beta})  that we can derive an appropriate value of $\beta$ from an analysis of the stationary point. In the section that follows, we shall see that the sparse autoencoder is a special case of the regularized autoencoder.

\begin{figure}
    \begin{minipage}[c]{0.67\textwidth}
        \begin{center}
            \includegraphics[width=0.45\textwidth]{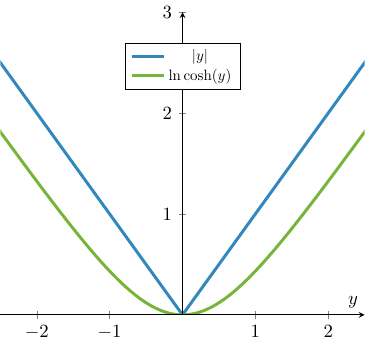}
            \hfill
            \includegraphics[width=0.45\textwidth]{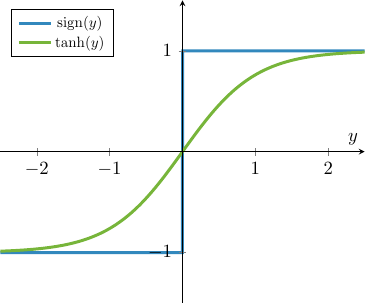}
        \end{center}
    \end{minipage}\hfill
    \begin{minipage}[c]{0.3\textwidth}
        \caption{
            The functions $|y|$ and $\ln\cosh(y)$ and their respective derivatives $\operatorname{sign}(y)$ and $\tanh(y)$.
        }     \label{fig:sign-tanh}
    \end{minipage}
\end{figure}

\bib
\end{document}

\documentclass[../../main.tex]{subfiles}
\ifSubfilesClassLoaded{%
\externaldocument{../../out/main}%
}{}
\begin{document}

\section{Regularized autoencoder}
\label{sec:regularized-ae}

We now present a general framework that takes the form of a regularized autoencoder.
We will look into how and under what conditions, the identifiable PCA solution can be recovered using a regularized autoencoder that is either tied or untied. Their corresponding full probabilistic models take the following forms:
\begin{align}
    \text{(Tied)}   & \quad & p(\mW|\vx,\vy,\vxr )         & \propto p(\vxr |\vy,\vx,\mW)p(\vy|\vx,\mW)p(\mW)                      \\
    \text{(Untied)} & \quad & p(\mW_e,\mW_d|\vx,\vy,\vxr ) & \propto p(\vxr |\vy,\vx,\mW_e,\mW_d)p(\vy|\vx,\mW_e)p(\mW_e)p(\mW_d).
\end{align}

Throughout, the data is assumed centred, that is, $\Exp{\rvx} = \vzero$, which implies  $\Exp{\rvy} = \vzero$.

In what follows, we predominantly address the cases that use source assumptions, that is, cases where the prior  $p(\vy|\cdot)$ is suitably informative about the sources. In such cases, identifiability is guaranteed provided that at most one source in each eigenspace is Gaussian. When the distribution of the sources is an isotropic Gaussian, no prior on the sources can identify them; nonetheless, identifiability can still be possible through a suitably informative prior on the weights, $p(\mW)$. For example, if the transformation is sparse, then a super-Gaussian prior on the weights can identify it (see Appendix~\ref{ap:sparse-weights}).

\subsection{Tied autoencoder -- using source assumptions}

In a tied autoencoder, the decoder weight matrix is the transpose of the encoder weight matrix.
By tying the weights, we are implicitly restricting the solution space to transformations that have orthogonal columns -- which is exactly the form of the solution we seek.

\subsubsection{Probabilistic formulation and loss function}
A general probabilistic model satisfying the above assumptions takes the following form:
\begin{center}
    \includegraphics[width=0.6\textwidth]{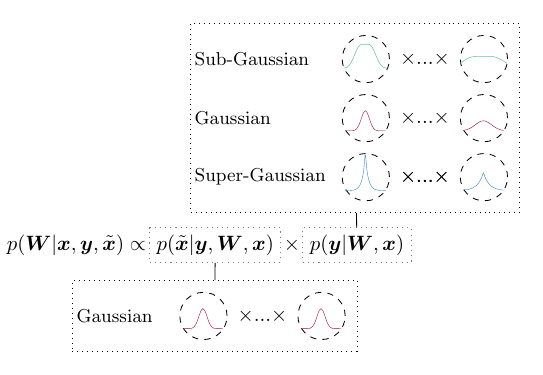}
\end{center}
where
\begin{align}
    p(\vxr |\vy,\mW,\vx) & =\mathcal{N}( \vx\sg{\mW}\mW^T|\vx,\mI)                                                \nonumber\\ 
    p(\vy|\mW,\vx)           & \propto \prod_je^{-\beta_j g(\frac{y_j}{\sigma_{y_j}}) }.
     \label{eq:reg-tied-ae-prob} 
\end{align}
The corresponding loss function\footnote{As in the case of linear PCA (Sec. \ref{sec:linear-pca-subspace}), the presence or absence of the encoder contribution obtained from the linear reconstruction loss in Eq.~\ref{eq:sae-with-encoder-contrib} does not fundamentally change the solution, because the main driver is the decoder contribution. Therefore, without loss of generality, to avoid cluttering the gradient with non-essential terms, we treat here the variant without the encoder contribution (the variant with the encoder contribution is treated in Appendix \ref{ap:rae-encoder-contrib}).} is
\begin{align}
    \cL_{\text{RAE}}(\mW) = \Exp{\ell(\mW)} = \frac{1}{2}\Exp{||\vx - \vx\sg{\mW}\mW^T||^2_2} +  \Exp{  g(\vx\mW\mSigmay^{-1})}\vbeta^T\label{eq:rec-loss-with-prior},
\end{align}
where  $\mSigmay=\diag(\vsigma_y)=\diag(\sqrt{\Var(\sg{\vx\mW})})$ is the diagonal matrix of standard deviations and $\vbeta$ is a vector of component-wise scaling coefficients.

Note that the loss is similar to Eq.~\ref{eq:sae-with-encoder-contrib}, but with two important differences: 
\begin{enumerate}
\item We introduce component-wise normalization through $\mSigmay$.
This normalization is essential, because it takes into account that the sources do not necessarily have the same variances. It ensures that the function $g$ is applied to components normalized to unit-variance, similar to $\sigma$-PCA (Sec.~\ref{sec:nonlinear-pca}).
\item We introduce component-wise scaling through $\vbeta$, defined as
$$\beta_j=\beta\sigma_{y_j}\lambda_{w,j},$$
where $\beta>0$ is a scalar global scale, $\sigma_{y_j}$ is the standard deviation of the $j$-th component, and $\lambda_{w,j}$  is a component-dependent weighting factor. In matrix notation, $\mLambda_w=\diag(\vlambda_w)$.
The weighting factor $\vlambda_w$ is optional, and the default choice is $\vlambda_w=\mathbf{1}$. However, we shall see that choosing
$\vlambda_w$ to be a function of $\mW$, for example
$$
\vlambda_w=\colnorm{\sg{\mW}}
    \quad\text{or}\quad
    \vlambda_w=\colnorm{\sg{\mW}}^{-1},
$$
leads to a simpler expression for the stationary point.
\end{enumerate}

Intuitively, we can understand what this loss is doing as follows: within the PCA subspace, enforced by the linear reconstruction loss, the regularizer looks for the subset of solutions that fit the prior on the latents, narrowing down the solution space to that of identifiable PCA.
The choice of the prior, parameterized by the function $g$, will depend on our assumption about the distribution of the components, which can be one of three:  sub-Gaussian, Gaussian, or super-Gaussian.

\subsubsection{Choice of functions}
\label{sec:choice-of-functions}

Ultimately what matters is a function that falls within one of the three distributional classes: sub-Gaussian, Gaussian, and super-Gaussian. This is because some mild misspecification does not affect the consistency of the estimator \citep[Theorem 9.1, p.~206]{hyvarinen2000independent}.
Several functions satisfy this requirement.

\paragraph{Generalized Gaussian}

A straightforward choice, previously discussed  in Section~\ref{sec:prelim-ipca}, is the Generalized Gaussian:
\begin{equation}
  g(y) = |y|^r,
\end{equation}
which takes on different distribution classes based on the parameter $r$:
\begin{itemize}[noitemsep,nolistsep]
      
    \item For $r = 2$, the distribution is Gaussian.
    \item For $r < 2$, it is super-Gaussian (e.g., the Laplace distribution with $r = 1$).
    \item For $r > 2$, it is sub-Gaussian (e.g., the uniform distribution as $r \to \infty$).
\end{itemize}

\paragraph{Classical super-Gaussian}

For the super-Gaussian, another option is to use the functions based on the log-cosh function, typically employed by the sparse autoencoder (Section~\ref{sec:sparse-ae}):

\begin{figure}[H]
\begin{subfigure}[c]{0.6\textwidth}
\centering
\begin{equation}
g(y)=
\begin{cases}
\dfrac{1}{a}\ln\cosh(ay) & (\text{smooth})\\
|y| & (\text{non-smooth})
\end{cases}
\end{equation}
\end{subfigure}
\hfill
\begin{subfigure}[c]{0.35\textwidth}
\centering
\includegraphics[width=\linewidth,page=3]{functions.pdf}
\end{subfigure}
\end{figure}

where $a > 0$. Here,  $|y|$ is simply the limit of $\frac{1}{a}\ln\cosh(ay)$ when $a \to +\infty$, which ends up being the same as the one derived from the Laplace distribution.

\paragraph{Symmetrical around Gaussian}

The same log-cosh function can be used to construct functions arranged symmetrically around the Gaussian.
By adding or subtracting the log-cosh function from the Gaussian function, we obtain sub- and super-Gaussian counterparts:

\begin{minipage}[t]{0.55\textwidth}
    \vspace{0pt}
    \centering
    \renewcommand{\arraystretch}{1.5}
    \everymath{\displaystyle}
    \begin{tabular}{m{2.4cm}|m{2.8cm}|m{2.1cm}|m{1cm}}
        Type                                     & $g(y)$          & $ g'(y)  =h(y)$                                              & \\[2mm]
        \midrule
        Sub-Gaussian                             & $
            \frac{y^2}{2} - \frac{1}{a}\ln\cosh(ay)$
                                                 & $  y-\tanh(ay)$ & \refstepcounter{equation}(\theequation)                        \\[2mm]

        Gaussian                                 & $
        \frac{y^2}{2}$                           & $y$             & \refstepcounter{equation}(\theequation)\label{eq:gaussian-g}   \\[2mm]

        Super-Gaussian                           & $
        \frac{y^2}{2} + \frac{1}{a}\ln\cosh(ay)$ & $y+\tanh(ay)$   & \refstepcounter{equation}(\theequation)                        \\[2mm]
    \end{tabular}
\end{minipage}
\hfill
\begin{minipage}[t]{0.40\textwidth}
    \vspace{0pt}
    \includegraphics[width=1\textwidth,page=1]{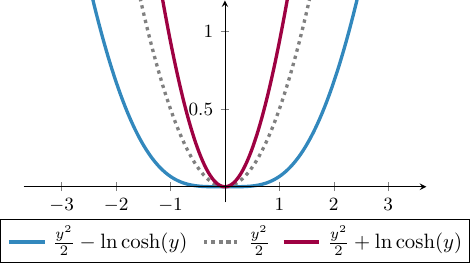}
\end{minipage}%

where $a$ is a scalar, typically $\geq 1$; taking $a \to +\infty$, results in non-smooth functions:

\begin{minipage}[t]{0.55\textwidth}
    \vspace{0pt}
    \centering
    \renewcommand{\arraystretch}{1.5}
    \everymath{\displaystyle}
    \begin{tabular}{m{2.4cm}|m{2.8cm}|m{2.1cm}|m{1cm}}
        Type                 & $g(y)$         & $ g'(y)  =h(y)$                                                      \\[2mm]
        \midrule
        Sub-Gaussian         & $
            \frac{y^2}{2} - |y|$
                             & $  y-\sign(y)$ & \refstepcounter{equation}(\theequation)     \label{eq:hard-func-sub} \\[2mm]

        Super-Gaussian       & $
        \frac{y^2}{2} + |y|$ & $y+\sign(y) $  & \refstepcounter{equation}(\theequation)\label{eq:hard-func-super}    \\[2mm]
    \end{tabular}
\end{minipage}
\hfill
\begin{minipage}[t]{0.35\textwidth}
    \vspace{0pt}
    \includegraphics[width=1\textwidth,page=2]{functions.pdf}
\end{minipage}%

\subsubsection{Gradient and the role of \texorpdfstring{$\beta$}{beta}}
We can gain some insight into the role of $\beta$ by re-expressing the loss in a general form that allows us to relate it to other methods, such as nonlinear $\sigma$-PCA, which does not have such a parameter.
This general form is
\begin{equation*}
   \cL_{\text{RAE}}(\mW) =\cJb(\mW)+\mathcal{J}_\text{orth}(\mW),
\end{equation*}
where the first is a nonlinear criterion, used to link various linear ICA methods \citep[p.~252]{hyvarinen2000independent}, and the second is an orthogonalization term.

The stochastic gradient of Eq.~\ref{eq:rec-loss-with-prior} is
\begin{align}
    \frac{\partial\ell}{\partial  \mW} & =  (\vx\mW\mW^T-\vx)^T \vy +  \beta\vx^Th(\vy\mSigmay^{-1})\mLambda_w \\ \nonumber
                                       & =-\vx^T\vy + \mW\vy^T\vy +  \beta\vx^Th(\vy\mSigmay^{-1})\mLambda_w.
\end{align}
By regrouping the terms into
\begin{equation}
    \vx^T( \beta h(\vy\mSigmay^{-1})\mLambda_w - \vy) + \mW\vy^T\vy,
\end{equation}
we can note two things: the first term can be obtained as the stochastic gradient of
\begin{equation}
    \cJb(\mW) =  -\frac{1}{2}\Exp{ ||\beta\sg{h(\vy\mSigmay^{-1})\mLambda_w}- \vy||_2^2 },
\end{equation}
a term related to the Bussgang criterion from blind deconvolution \citep[p.~252, p.~357]{hyvarinen2000independent}, and the second term, $\mW\vy^T\vy$, is an orthogonalization term --  the same as in  Eq. \ref{eq:lpca-weight-update-subspace}, which, on its own, can be obtained in the form of a loss as the stochastic gradient of
\begin{equation}
    \cJ_\text{orth}(\mW) =
    \frac{1}{2}\Exp{||\sg{\vy}\mW^T||_2^2}.
\end{equation}

By comparing the stochastic gradient to that of a nonlinear PCA variant (see Appendix \ref{ap:nonlinear-sigma-pca}), we can clearly see how both methods are similar and where they differ:
\begin{alignat*}{3}
    \text{(Regularized AE)}         & \qquad \vx^T(  \beta h_1(\vy\mSigmay^{-1})\mLambda_{w} - \vy) & + & \mW\vy^T\vy                \\
    \text{(Nonlinear $\sigma$-PCA)} & \qquad \vx^T(h_2(\vy\mSigmay^{-1})\mSigmay -  \vy)         & + & \mW\vy^T\vy(\mW^T\mW-\mI).
\end{alignat*}

\subsubsection{Stationary point }

The existence of the stationary point depends on $\beta$.
In contrast to nonlinear $\sigma$-PCA, in the regularized autoencoder neither $\cJb$ nor $\cJ_\text{orth}$ can separately have a stationary point -- only their sum can:

\begin{align}
    \frac{\partial  \cL_{\text{RAE}}}{\partial \mW}   & =  \underbrace{\frac{\partial \cJb}{\partial \mW}}_{\neq \vzero} +  \underbrace{\frac{\partial \cJ_\text{orth}}{\partial \mW}}_{\neq \vzero} = \underbrace{\Exp{\vx^T(  \beta h(\vy\mSigmay^{-1})\mLambda_w - \vy)}}_{\neq \vzero} + \underbrace{\Exp{\mW\vy^T\vy}}_{\neq \vzero} = \vzero    \label{eq:stationary-point-rae} \\
    \frac{\partial  \cL_{\text{NLPCA}}}{\partial \mW} & =  \underbrace{\frac{\partial \cJb}{\partial \mW}}_{=\vzero} +  \underbrace{\frac{\partial \cJ_\text{orth}}{\partial \mW}}_{=\vzero} =  \underbrace{\Exp{\vx^T(h_2(\vy\mSigmay^{-1})\mSigmay -  \vy)}}_{=\vzero}  +\underbrace{\Exp{ \mW\vy^T\vy(\mW^T\mW-\mI)\big}}_{=\vzero} = \vzero.
\end{align}
This is because in Eq. \ref{eq:stationary-point-rae} the loss $\cJ_\text{orth}$, on its own, does not have a stationary point (excluding the trivial solution $\mW = \vzero$).
Consequently, for the total loss to have a stationary point, the loss $\cJb$ has, in a way, to compensate.
The scalar $\beta$ allows it to do so by introducing an offset that can cancel, at the stationary point, the orthogonalization term.

Thus, we see why the regularized autoencoder is dependent on the choice of $\beta$ -- it affects whether the loss ends up having a stationary point.
In fact, we shall see shortly that its existence depends on the relative value of $\beta$ in relation to the variances of the principal eigenvectors.

For a stable stationary point to exist, the columns of $\mW$ cannot have unit norm. Suppose that \emph{at most} one of the components in each eigenspace is Gaussian.
The solution (see Appendix \ref{ap:stationary-point}) takes the form
\begin{equation}\mW{\opt} = \mE_*\mIpm\mP_s\mL,\end{equation}
where $\mL =  \diag(\colnorm{\mW\opt})$ is a positive diagonal matrix, satisfying the following stationary point equation:
\begin{equation}
   \vzero  = \mL^3 -\mL  + \beta\mLambda_w\mSigmays^{-2}\mLambda_h,\label{eq:stationary-point-equation}
\end{equation}
where 
\begin{equation}
\mLambda_h = \diag\big(\Exp{\vy_*\odot h(\vy_*\mSigmays^{-1})\big}.
\end{equation}
A valid stationary point exists only if this equation admits a positive solution for $\mL$.

\subsubsection{Determining the value of \texorpdfstring{$\beta$}{beta}}
\label{sec:value-of-beta}
To find how to optimally set the value of $\beta$, we simply need to determine the values that allow for the existence of valid solutions -- that is, allow for a positive discriminant and a positive $\mL$. We consider two cases: $\vlambda_w = \vone$ and $\vlambda_w = \colnorm{\mW}$. The derivations are given in more detail in Appendix~\ref{ap:reg-stationary-point-nonlinear}, along with the additional case $\vlambda_w = \colnorm{\mW}^{-1}$. In each case, we obtain an upper bound for $\beta$, and so any positive value below it allows for a valid solution. 

\subsubsection*{Based on  $\vlambda_w$ }
\paragraph{Case $\vlambda_w =  \vone$.} Solving for a positive discriminant for the cubic equation (Eq.~\ref{eq:stationary-point-equation}), we obtain the following
\begin{equation}
    \boxed{\vzero < \beta\mI  <  \frac{2}{3\sqrt{3}}\mSigmays^2\mLambda_h^{-1}.}
\end{equation}

This means that $\beta$ is upper-bounded by the smallest non-zero component:
\begin{equation}
    0 <   \beta <  \underbrace{\frac{2}{3\sqrt{3}}}_{\approx0.38}\min_j\frac{\Exp{y_{*j}^2}}{\Exp{y_{*j}h(y_{*j}/\sigma_{*j})\big}}.\label{eq:beta-upperbound-tied}
\end{equation}

\paragraph{Case $\vlambda_w = \colnorm{\mW}$. } Assuming $\vlambda_w$ strictly positive, the stationary point equation (Eq.~\ref{eq:stationary-point-equation}) becomes a quadratic equation:

\begin{equation}
    \vzero  = \mL^2 -\mI  + \beta\mSigmays^{-2}\mLambda_h.
\end{equation}
The constant $\beta$ then satisfies the following
\begin{equation}
  \boxed{ \vzero <\beta\mI < \mSigmays^{2}\mLambda_h^{-1}.}
\end{equation}

\subsubsection*{Bounds for different distribution functions}
Let us now consider a few common choices of functions, summarized in Tab.~\ref{tab:tied-valid-beta}.

\paragraph{Super-Gaussian.} Let $g(y) = |y|$ with $\vbeta = \beta\vsigma_y$. This is the sparse autoencoder. For $\beta$, we obtain
\begin{align}
   0<\beta & < \frac{2}{3\sqrt{3}}\min_j\frac{\Exp{y_{*,j}^2}}{\Exp{|y_{*,j}|}}.
\label{eq:super-beta-bound}
\end{align}
\paragraph{Gaussian.} Let $g(y) = \frac12y^2$ with $\vbeta = \beta\vsigma_y\odot\colnorm{\sg{\mW}}$. For $\beta$, we obtain 
\begin{equation}
   0<\beta  < \min_j(\sqrt{\Exp{y_{*,j}^2}}).
\end{equation}
This is equivalent to the weighted subspace learning algorithm (Sec. \ref{sec:weighted-subspace-ae-formulation}).

\paragraph{Sub-Gaussian.} Let $g(y) = \frac13|y|^3$ with $\vbeta = \beta\vsigma_y$. For $\beta$, we obtain
\begin{equation}
   0<\beta  < \frac{2}{3\sqrt{3}}\min_j\frac{\Exp{y_{*,j}^2}^2}{\Exp{|y_{*,j}^3|}}.                      
\end{equation}

\begin{table}[H]
\centering
  \begin{tabular}{c|c|c|c}
  Distribution & $g(y)$ & $m(\vy_*)$ & upper bound on $\beta$ \\
  \hline
Super-Gaussian & $|y|$ & $\min_j\frac{\Exp{y_{*,j}^2}}{\Exp{|y_{*,j}|}}$ & $ c(\vlambda_w)\cdot m(\vy_*)$\\
Gaussian & $\frac12y^2$ &  $  \min_j(\sqrt{\Exp{y_{*,j}^2}})$&  $ c(\vlambda_w)\cdot m(\vy_*)$\\
Sub-Gaussian & $\frac13|y|^3$ &   $\min_j\frac{\Exp{y_{*,j}^2}^2}{\Exp{|y_{*,j}^3|}}$  &  $ c(\vlambda_w)\cdot m(\vy_*)$\\
\end{tabular}
\caption{Valid choices for $\beta$, where $ c(\vlambda_w)  =  \begin{cases}
        2/(3\sqrt{3}) & \text{if }    \vlambda_w=\mI       \\
        1                     & \text{if }  \vlambda_w= \colnorm{\sg{\mW}}        \\
        1/4          & \text{if }   \vlambda_w= \colnorm{\sg{\mW}}^{-1}.
    \end{cases}$}
\label{tab:tied-valid-beta}
\end{table}
If the stop gradient operator is omitted from the reconstruction loss in order to include the encoder contribution, that is, when the loss is
\begin{align}
    \cL_{\text{RAE}}(\mW) = \frac{1}{2}\Exp{||\vx - \vx\mW\mW^T||^2_2} +  \Exp{  g(\vx\mW\mSigmay^{-1})}\vbeta^T\label{eq:rec-loss-with-prior-without-sg},
\end{align}
 then the upper bounds in Tab.~\ref{tab:tied-valid-beta} are simply multiplied by 2 (see  Appendix \ref{ap:rae-encoder-contrib}).

\subsection{Untied autoencoder}

In an untied autoencoder, the encoder and decoder matrices are decoupled, allowing them to represent non-orthogonal transformations. 
This decoupling introduces overparameterization, since the aim is to recover the identifiable PCA solution, which consists of orthogonal eigenvectors.  Therefore, to recover the identifiable solution additional regularization will be required.
At a minimum, in addition to the regularizer on the latent vector $\vy$, this will require placing an $\ell_2$ regularizer on the decoder weight matrix $\mW_d$. 

\subsubsection{Naive extension from the tied autoencoder}

Before treating the full model, let us first see what happens when we naively untie the autoencoder model of Eq. \ref{eq:reg-tied-ae-prob}:
\begin{equation}
    p(\mW_e,\mW_d|\vx,\vy,\vxr ) \propto p(\vxr |\vy,\vx,\mW_e,\mW_d)p(\vy|\vx,\mW_e)
\end{equation}
where
\begin{align}
    p(\vxr |\vy,\vx,\mW_e,\mW_d) & =\mathcal{N}(\vx\mW_e\mW_d^T|\vx,\mI)                      \\
    p(\vy|\mW_e,\vx)                 & \propto e^{- g(\vy\mSigmay^{-1})\vbeta^T }.
\end{align}
The corresponding loss becomes
\begin{equation}
    \frac{1}{2}\Exp{||\vx - \vx\mW_e\mW_d^T||^2_2} +\Exp{\beta g(\vx\mW_e\mSigmay^{-1})\mSigmay\mLambda_w}\mathbf{1}^T.
\end{equation}

If $\beta > 0$, the loss has no stable stationary point (see Appendix \ref{ap:untied-sparse-ae}), because it would result in the condition
\begin{align}
    \vzero & =\beta\Exp{\vx^Th(\vx\mW_e\mSigmay^{-1})\mLambda_w\big} ,
\end{align}
with the only valid solution being trivial, i.e. $\mW_e = \vzero$ and $\colnorm{\mW_d} \to \infty$.

\subsubsection{Full model}

To prevent the trivial solution above, the loss needs to include an additional term that serves as a counterbalance.
A natural choice is to add an $\ell_2$ regularizer on $\mW_d$, which is akin to placing an independent Gaussian prior on each element of $\mW_d$. Let us consider the following full model from which we can derive special cases:

\begin{center}
    \includegraphics[page=5]{autoencoder-summary.pdf}
\end{center}

\begin{align*}
    p(\vy|\mW_e,\vx)                 & \propto e^{-\beta g(\vy\mSigmay^{-1})\mSigmay\mLambda_w } \\
    p(\vxr |\vy,\vx,\mW_e,\mW_d) & =\mathcal{N}( \vxr |\vx,\mI)                          \\
    p(\mW_d)                         & =\prod \mathcal{N}(0,\alpha^{-2})                         \\
    p(\mW_e)                         & =\prod \mathcal{N}(0,\gamma^{-2})
\end{align*}
where  $\alpha^2$ and $\gamma^2$ are scalars denoting the strength of the $\ell_2$ regularizers on $\mW_d$ and $\mW_e$, respectively.
The corresponding loss takes the following form:
\begin{equation}
    \Exp{\ell(\mW_e, \mW_d)}          = \frac{1}{2}\Exp{||\vx - \vx\mW_e\mW_d^T||^2_2} +\beta\Exp{  g(\vx\mW_e \mSigmay^{-1}) \mSigmay\mLambda_w\mathbf{1}^T}  + \frac{\alpha^2}{2}||\mW_d||^2_F  + \frac{\gamma^2}{2}||\mW_e||^2_F \label{eq:untied-loss-function}
\end{equation}
and its gradient
\begin{align}
    \frac{\partial \mathcal{L}}{\partial  \mW_e} =  \Exp{\frac{\partial \ell}{\partial \mW_e}} & =  \mC\mW_e\mW_d^T\mW_d- \mC\mW_d + \beta \Exp{\vx^Th(\vx\mW_e\mSigmay^{-1})\mLambda_w }  + \gamma^2\mW_e \label{eq:untied-gradient-encoder} \\
    \frac{\partial \mathcal{L}}{\partial  \mW_d}=  \Exp{\frac{\partial \ell}{\partial \mW_d}}  & = \mW_d \mW_e^T\mC\mW_e - \mC\mW_e + \alpha^2\mW_d.
\end{align}

\subsubsection{Stationary point and the upper bound on \texorpdfstring{$\beta$}{beta}}
\label{sec:untied-stationary-point}
It can be shown (Appendix~\ref{ap:untied-sparse-ae}) that a stable stationary point is achieved with
\begin{align}
    \mW_e\opt & = \mE_*\mIpm\mP_s\mL_e  \\
    \mW_d\opt & = \mE_*\mIpm\mP_s\mL_d,
\end{align}
where both $\mL_e$ and $\mL_d$ satisfy the following equations:
\begin{align}
    \mL_d  & =  \mL_e(\mL_e^2 +\alpha^2\mSigmays^{-2})^{-1}                                                                       \\
    \vzero &=\mL_e^4 +2\alpha^2\mSigmays^{-2}\mL_e^2 -\alpha^2(\beta\mLambda_w\mLambda_h +  \gamma^2\mL_e)^{-1}\mL_e   + \alpha^4\mSigmays^{-4}.
\end{align}
We have a quartic equation in $\mL_e$ with a complicated discriminant. 
Nonetheless, if we choose ${\mLambda_w = \diag(\colnorm{\mW_e})}$, which at the stationary point is equal to $\mL_e$,  we obtain an easier biquadratic equation:
\begin{equation}
  \vzero  = (\mL_e^2)^2 + 2\mL_e^2 \alpha^2\mSigmays^{-2}-\alpha^2(\beta\mLambda_h+\gamma^2\mI)^{-1}+\alpha^4\mSigmays^{-4}.
\end{equation}

Solving for a positive discriminant results in
\begin{align}
    \vzero <\beta\mI<   (\alpha^{-2}\mSigmays^{4} -\gamma^2\mI)\mLambda_h^{-1}.
\end{align}
We can thus find $\beta$ by taking the minimum of the non-zero components:
\begin{equation}
\beta < \min_j (\frac{\Exp{y_{*,j}^2}^2/\alpha^2-\gamma^2}{\lambda_{h,j}} ).
\end{equation}

Table~\ref{tab:untied-valid-beta} lists the upper bounds on $\beta$ depending on the distribution function.
\begin{table}[H]
\centering
  \begin{tabular}{c|c|c}
  Distribution & $g(y)$ &  $\beta$ upper bound\\
  \hline
Super-Gaussian & $|y|$ & $\min_j\big(\frac{\bbE[y_{*,j}^2]^2/\alpha^2-\gamma^2}{\bbE[|y_{*,j}|]} \big) $ \\
Gaussian & $\frac12y^2$ & $\min_j\big(\frac{\bbE[y_{*,j}^2]^2/\alpha^2-\gamma^2}{\sqrt{\bbE[y_{*,j}^2]}} \big) $ \\
Sub-Gaussian & $\frac13|y|^3$ & $\min_j\big(\frac{\bbE[y_{*,j}^2]^3/\alpha^2-\gamma^2\bbE[y_{*,j}^2]}{\bbE[|y_{*,j}|^3]} \big) $ \\
\end{tabular}
\caption{Upper bounds on $\beta$ for an untied autoencoder for three different distribution functions.}
\label{tab:untied-valid-beta}
\end{table}

\subsubsection{Determining \texorpdfstring{$\alpha^2$}{alpha} and \texorpdfstring{$\gamma^2$}{gamma}} 
There are two cases to consider.

\paragraph{Case $\alpha^2> 0$ and $\gamma^2 = 0$.}  This corresponds to applying an $\ell_2$ regularizer on the decoder but no regularizer on the encoder.  
The condition becomes  $\beta\mI<   (\alpha^{-2}\mSigmays^{4})\mLambda_h^{-1}$.
A valid choice is 
\begin{equation}
\alpha^2 = \min_j(\sigma_{y_{*,j}}^2), 
\end{equation}
which scales with the variances and still satisfies the condition on $\beta$. In such a case, $\mW_d$ will converge to the identifiable PCA solution, whereas  $\mW_e$ will converge to an identifiable PCA solution plus an initialization-dependent residual component lying in the orthogonal complement of the PCA subspace. This is because the gradient update of the encoder (Eq.~\ref{eq:untied-gradient-encoder}), without the $\ell_2$ regularizer, is always contained in the column space of $\mC$. Gradient descent cannot modify the component of $\mW_e$ orthogonal to this space, causing such components of the initialization to persist  (see Appendix~\ref{ap:untied-sparse-ae}).

\paragraph{Case $\alpha^2> 0$ and $\gamma^2 > 0$.}
In order to satisfy $(\alpha^{-2}\mSigmays^{4} -\gamma^2\mI) > \vzero$, both $\alpha^2\gamma^2$ must be smaller than the smallest squared source variances. That is,
\begin{equation}
    \alpha^2\gamma^2 < \min_j(\sigma_{y_{*,j}}^4) .
\label{eq:untied-alpha-gamma}
\end{equation}
A straightforward choice is to pick $ \gamma^2 = \alpha^2 $ so that the condition becomes 
\begin{equation}
    \alpha^2 < \min_j(\sigma_{y_{*,j}}^2) .
\end{equation}
An intuitive interpretation of this is that, in order to recover all the eigenvectors, $ \alpha^2$ needs to be smaller than the smallest source variance (the smallest eigenvalue of $\mC$).

\subsection{Practical estimation of \texorpdfstring{$\beta$}{beta}}
\label{sec:practical-estimation}
The analysis above rests on bounds that depend on  $\vy_*$, but we do not have direct access to it. 
Nonetheless, we can use its value implied by the stationary point, assuming that it exists. At the stationary point, we have
\begin{equation*}
    \mLambda_h = \diag(\Exp{\vy_*\odot h(\vy_*\mSigmays^{-1})\big})  =   \diag(\Exp{(\vy\mL^{-1})\odot h(\vy\mL^{-1}\mSigmay^{-1})\big}),
\end{equation*}
with $\mL = \diag(\colnorm{\mW})$. This relationship does not necessarily hold away from the stationary point, but it provides a reasonable approximation, as confirmed empirically.
Therefore, we can use the current estimated sources as a proxy for it\footnote{Note the use of the stop gradient to avoid introducing additional gradient terms.}:
\begin{equation*}
    \tilde{y}_j = \big[\frac{\vx\mW[:,j]}{||\mW[:,j]||_2}\big]_{sg},
\end{equation*}
with $\mSigma_{\tilde{y}} = \diag(\sqrt{\Var(\sg{\tilde{\vy}}}))$, such that
\begin{equation}
   \mLambda_h =  \diag(\Exp{\tilde{\vy}\odot h(\tilde{\vy}\mSigma_{\tilde{y}}^{-1})\big}).
\end{equation}
Substituting these estimates into the bounds of Tab.~\ref{tab:tied-valid-beta} and Tab.~\ref{tab:untied-valid-beta} yields a practical upper bound on $\beta$, computed strictly from quantities observable during training, with the running source estimates $\tilde{\vy}$ replacing $\vy_*$, and the estimated variances $\vsigma_{\tilde{y}}^2$ replacing $\vsigma_{y_*}^2$. 

A practical choice for $\beta$ is obtained by setting it to a fixed fraction of this upper bound, such as one-half or three-quarters. Note that $\beta$ becomes a function of $\tilde{\vy}$, since it adapts during training.

\subsubsection{Overcomplete case}
\label{sec:overcomplete-case}
The above estimation approach holds when the autoencoder is complete ($\mW, \mE_* \in \mathbb{R}^{p\times k}$ with $E_*$ of rank $k$) or undercomplete ($\mW \in \mathbb{R}^{p\times m}$ with $m < k$). In the overcomplete case ($\mW \in \mathbb{R}^{p\times m}$ with $m > k$), however, estimating the upper bound on $\beta$ becomes a problem because it is proportional to the minimum estimated source variance (see Eq.~\ref{eq:beta-upperbound-tied}), which can vanish. Since in the overcomplete case the identifiable solution takes the form $[\mE_* \mid \vzero]\mP_s\mIpm \in \mathbb{R}^{p\times m}$, its last $m-k$ components have zero variance. So, as $\mW$ approaches the identifiable solution during training, $\min_j(\sigma_{\tilde{y},j}^2)$ approaches zero. This collapses the estimated upper bound and effectively removes the regularization, preventing convergence to the identifiable solution.
Equivalently, this failure can be viewed as the covariance matrix of the inputs being rank-deficient.

There are two remedies. The first is to replace the adaptive upper bound with a fixed value that corresponds to the relevant distribution with an expected minimum source variance that we wish to extract. For example, for a zero-mean super-Gaussian of desired minimum variance $s_\text{min}^2$, the upper bound in Eq.~\ref{eq:super-beta-bound} becomes $\frac{2}{3\sqrt{3}}\frac{s_\text{min}^2}{s_\text{min}/\sqrt{2}} = \frac{2\sqrt{2}}{3\sqrt{3}}s_\text{min}$. However, we found that this is more sensitive to initialization, requiring the fading in of the regularizer to make it work.

The second remedy is simply to make the rank-deficient covariance matrix full rank by slightly perturbing the inputs during training with small isotropic Gaussian noise. This introduces a scalar hyperparameter, the noise standard deviation $\sigma_\text{noise}$, for which a reasonable adaptive default is $ \sigma_\text{noise} = s*\frac1p\sum_1^p \sqrt{\Var(\vx)_j}$, the average per-component standard deviation of the inputs scaled by a small factor $s > 0$  (e.g. $0.1$).  In such a case, the data covariance matrix is now $\Exp{\vx^T\vx} + \sigma_\text{noise}^2\mI = \mE(\mSigma_*^2 + \sigma_\text{noise}^2\mI)\mE^T$. This has the effect of guaranteeing that the minimum estimated variance, and consequently the upper bound, will be strictly greater than zero.

\subsection{Adaptive choice of function}
\label{sec:adaptive-choice}
So far we have assumed that all the sources have the same distribution, but this does not necessarily have to be the case. It is possible instead to use a different function $g_j$ per component.

If we have no prior knowledge about whether the distribution is sub- or super-Gaussian, then we could attempt to determine the likely distribution with an online estimate.
One such estimate is the following non-polynomial moment \citep[p.208]{hyvarinen2000independent}:
\begin{equation}
    \vm = \Exp{d(\rvy)},
\end{equation}
where
\begin{equation}
  d(y) = -y\tanh(y)+\big(1-\tanh(y)\big)^2
\end{equation}

is applied component-wise. The $j$th component, $m_j$, is typically positive for super-Gaussian and negative for sub-Gaussian:
\begin{equation*}
    \text{distribution} = \begin{cases}
        \text{super-Gaussian,} & \text{if } m_j > 0  \\
    \text{Gaussian, }& \text{if } m_j = 0  \\
        \text{sub-Gaussian, }  & \text{if } m_j < 0.
    \end{cases}
\end{equation*}

Taking, for example, the non-smooth symmetrical functions around the Gaussian (Section~\ref{sec:choice-of-functions}), we can naturally derive the following adaptive function:
\begin{equation}
    g_j(y_j) =\frac12 y_j^2+ \sg{m_{s,j}} |y_j|,
\end{equation}
where 
\begin{equation}
  m_{s,j} =  \frac{\Exp{d(y_j)}}{\sqrt{\Var{\big(d(y_j)\big)}}}
\end{equation}
is a standardized version.

An exponential moving average of $\vm$ can be used to make it less sensitive to noise.

\end{document}

\documentclass[../../main.tex]{subfiles}
\ifSubfilesClassLoaded{%
\externaldocument{../../out/main}%
}{}
\begin{document}

\section{Experiments}

This section reports a few experiments; additional ones are in Appendix~\ref{sec:appendix-experiments}.

\subsection{Dataset}
We extracted overlapping $11\times11$ px patches with zero padding from a random subset of 500 images from CIFAR-10 \citep{krizhevsky2009learning}, resulting in a total of 512K patches, which were then standardized in the image space. Such image patches are typically sparse. We call this dataset $D_{\text{orig}, G^+}$.

\begin{figure}[H]
    \centering

    \begin{subfigure}[t]{0.48\textwidth}
        \includegraphics[width=\linewidth]{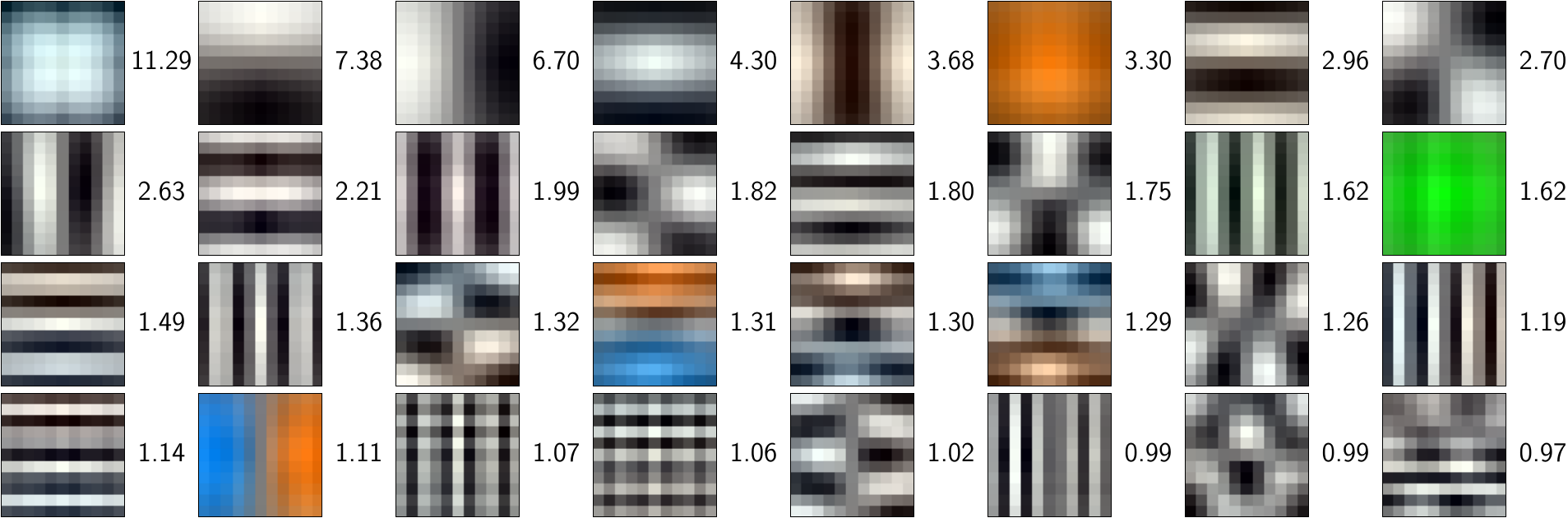}
        \caption{Linear PCA}
    \end{subfigure}
    \hfill
        \begin{subfigure}[t]{0.48\textwidth}
        \includegraphics[width=\linewidth]{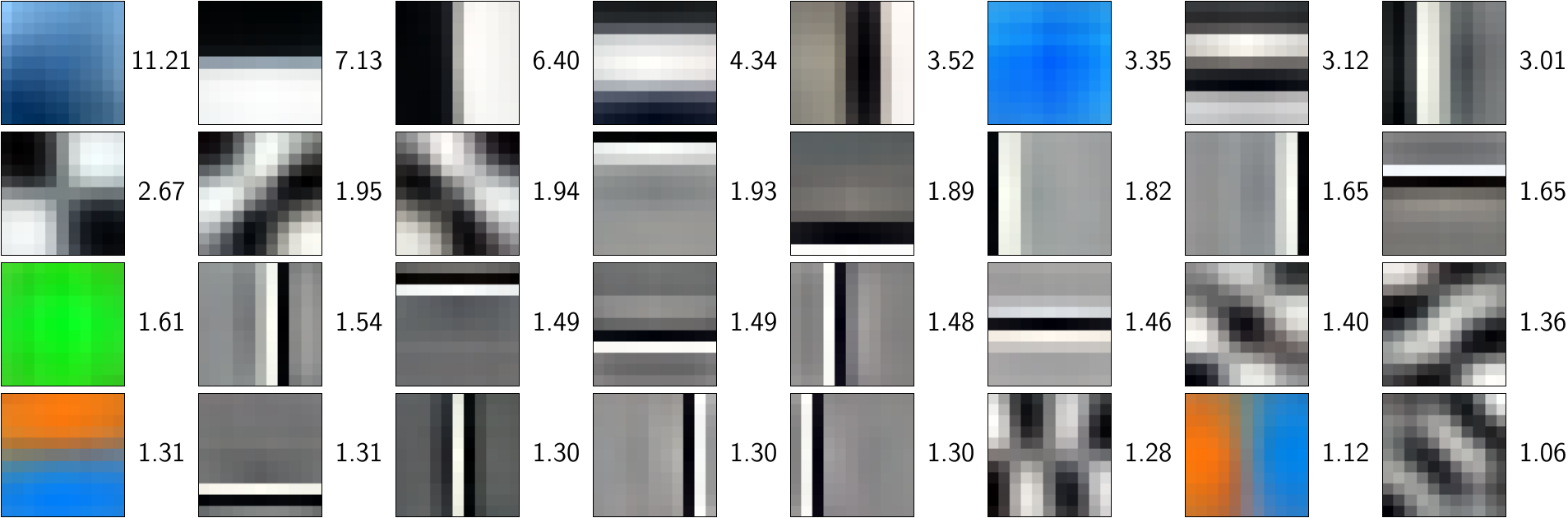}
                \caption{Independent PCA (using nonlinear $\sigma-$PCA)}
                    \label{fig:pca-base-filters-b}
    \end{subfigure}
    \caption{Filters obtained from  $D_{\text{orig}, G^+}$ using both linear PCA and independent PCA. The numbers next to a filter indicate its standard deviation.}

\end{figure}

We also constructed a synthetic version of the dataset to enable direct comparisons across super-Gaussian ($G^+$), Gaussian ($G$), and sub-Gaussian ($G^-$) source distributions to obtain $D_{\text{syn}, G^+}$,$D_{\text{syn}, G}$, and $D_{\text{syn}, G^-}$, respectively. This also allows us to obtain mixed datasets containing sources from different distributions, e.g. $D_{\text{syn}, (G^+,G^-)}$ denotes a dataset containing super-Gaussian and sub-Gaussian sources.
We first applied independent PCA, using nonlinear $\sigma$-PCA, with a super-Gaussian prior, to image patches to extract 32 orthogonal principal eigenvectors $\mE_0$ that maximize statistical independence (see Fig.~\ref{fig:pca-base-filters-b}).  These synthetic datasets are thus of rank 32.

 Using the extracted eigenvectors, we generated synthetic datasets according to
 \begin{equation*}
      \vx = \vz\mSigma_0\mE_0^T,
 \end{equation*}
where $\vz$ is a vector of independent unit-variance random variables drawn from a uniform (sub-Gaussian), Gaussian, or Laplace (super-Gaussian) distribution, and $\mSigma_0$ is a diagonal matrix of source standard deviations. We consider three settings for $\mSigma_0$: equal ($=$), partially distinct ($pd$), fully distinct ($fd$) variances.
Variance settings are encoded as superscripts. For example, $D_{\text{syn}, G^+}^=$ represents the synthetic super-Gaussian dataset with equal source variances. 

 Throughout the experiments, the goal is to see if we can recover the same filters as in Fig.~\ref{fig:pca-base-filters-b}.

 \subsection{Training}

 We used a batch size of 128, unless stated otherwise, and we used an exponential moving average for the variance estimation with a decay factor of $0.99$.
 
 \paragraph{Optimizer.}
 Although element-wise adaptive optimizers such as Adam \citep{kingma2014adam} or RMSprop work well here in general, they can have unintended side effects because they modify the gradient update element-wise. This problem can be seen for example with the regularizer function $g(y) = y^2$ (Gaussian prior) behaving like $g(y)=|y|$ (super-Gaussian prior) when the gradients have stabilized and are roughly constant (see Appendix~\ref{ap:adapative-optimizers}). To avoid such unintended side effects,  we use SGD with momentum where the gradient is normalized not element-wise but with an adaptive \emph{scalar}, such as the largest column or row norm (depending on the matrix shape), the Frobenius norm, or the largest singular value of the gradient. This is akin to an adaptive per-layer scalar learning rate  that removes the need to tune a global one. Here we use the largest column or row norm.
\subsection{Tied autoencoder}

\subsubsection{A solution that lies in the PCA subspace}

To verify that the solution does indeed lie in the PCA subspace, we decompose the weight into a product $\mW\mV \in \mathbb{R}^{p\times k}$, where $\mW \in \mathbb{R}^{p\times k}$, $\mV \in \mathbb{R}^{k\times k}$ and $\vy=\vx\mW\mV$, and optimize the split loss:
\begin{align}
    \cL_{\text{RAE}}(\mW,\mV) &= \cL(\mW) + \cL(\mV) \label{eq:tied-split-wv} \\
      \cL(\mW) & = \frac{1}{2}\Exp{||\vx - \vx\mW\mW^T||^2_2} \\
      \cL(\mV)&=   \frac{1}{2}\Exp{||\vx - \vx\sg{\mW}\mV\mV^T\sg{\mW}^T||^2_2} +\Exp{  g(\vx\sg{\mW}\mV\mSigmay^{-1})}\vbeta^T.
\end{align}

\begin{figure}[H]
    \centering
        \begin{subfigure}[t]{0.31\textwidth}
        \centering
        \includegraphics[width=\linewidth]{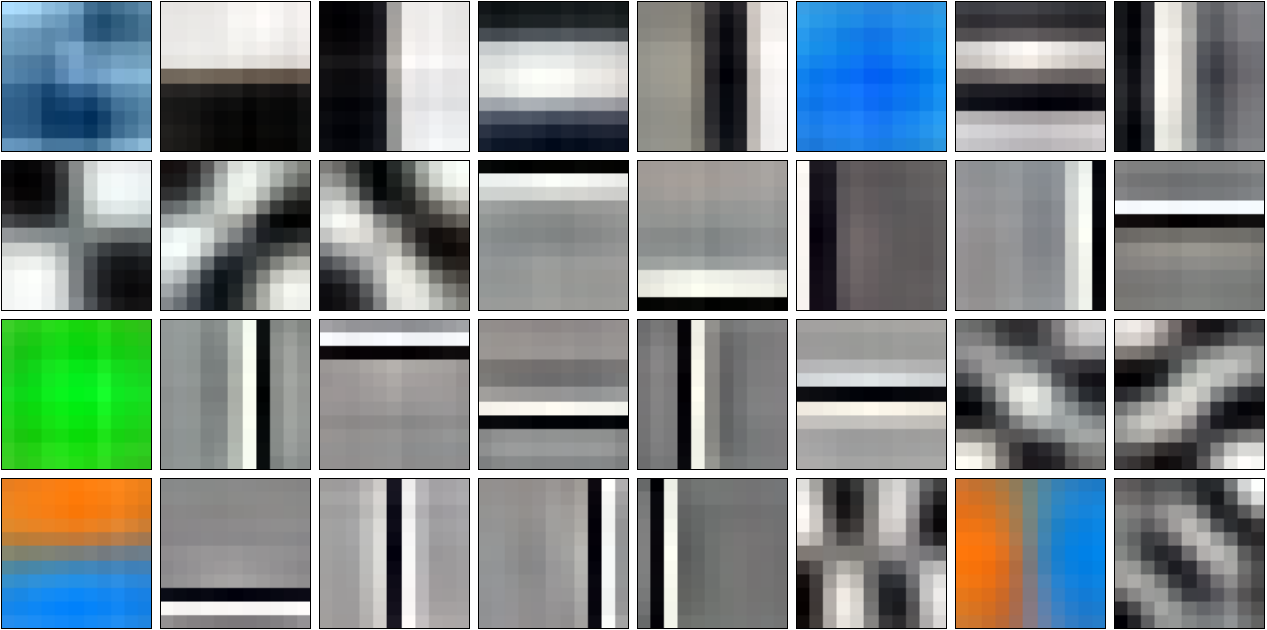}
        \caption{Filters obtained with Eq.~\ref{eq:rec-loss-with-prior-without-sg}.}
    \end{subfigure}
        \hfill
       \begin{subfigure}[t]{0.31\textwidth}
        \centering
        \includegraphics[width=\linewidth]{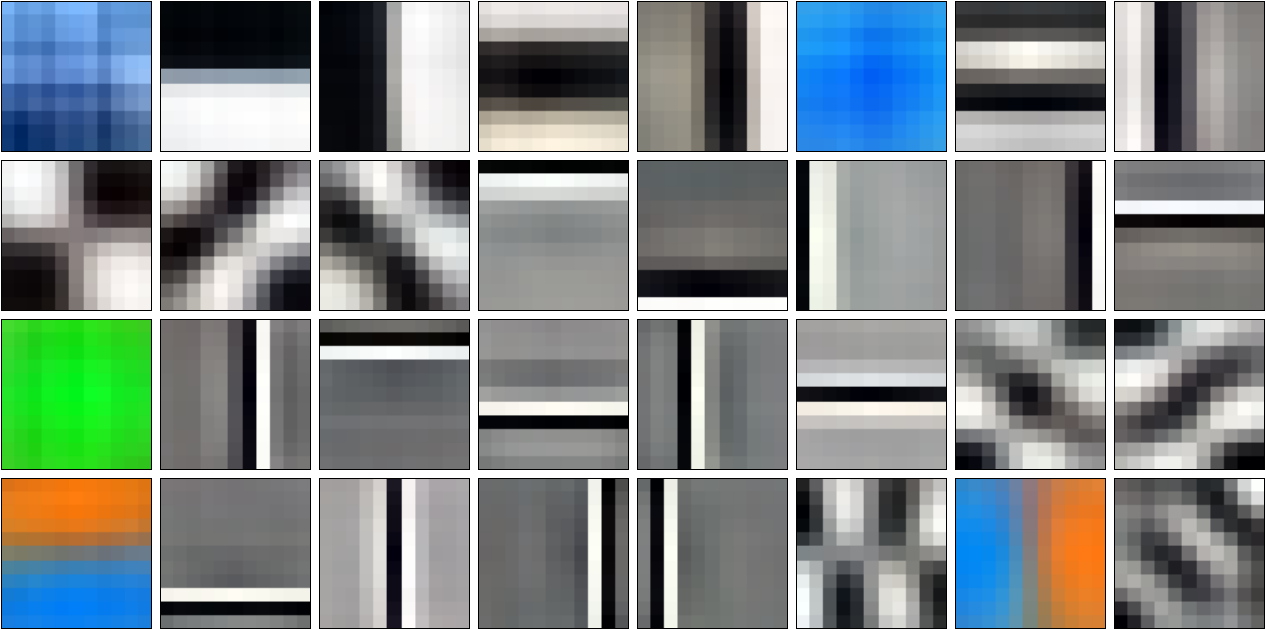}
        \caption{Filters obtained using the split model with Eq.~\ref{eq:tied-split-wv}.}
    \end{subfigure}
    \hfill
    \begin{subfigure}[t]{0.31\textwidth}
        \centering
        \includegraphics[width=\linewidth]{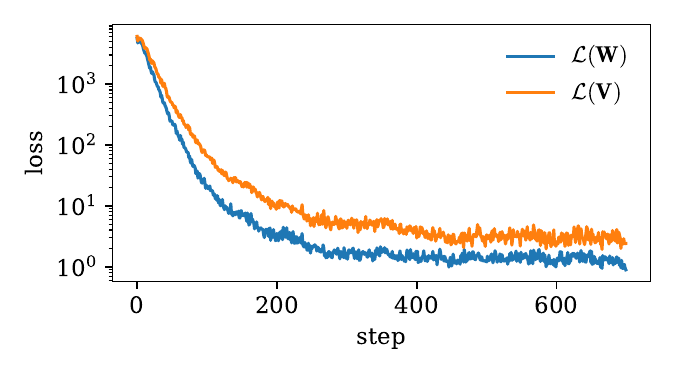}
        \caption{The losses of the split model.}
    \end{subfigure}
    \hfill
\caption{Two complete (model width equals rank)  models with super-Gaussian prior trained on $D_{\text{syn}, G^+}^{fd}$. The reconstruction loss $\cL(\mW)$ of the split model approaches zero since the model is complete. We see that we recover the same filters as in (a) with the split model (b) which searches for a rotation in the PCA subspace.}
\label{fig:split-model-compare}
\end{figure}

The stop gradient on $\mW$ in  $ \cL(\mV)$  allows us to prevent it from contributing any gradient terms to $\mW$, ensuring that $\mW$ will be in the PCA subspace, since its loss, $ \cL(\mW)$, corresponds to the traditional tied autoencoder, without any influence from the regularizer. On the other hand, $\mV$ will correspond to a rotation in the PCA subspace. Figure~\ref{fig:split-model-compare} shows that in both the regular tied sparse autoencoder (Eq.~\ref{eq:rec-loss-with-prior-without-sg} with sparse prior) and the split tied sparse autoencoder (Eq.~\ref{eq:tied-split-wv} with sparse prior), we obtain the same filters, which correspond to the true filters, confirming that they are eigenvectors that reside in the PCA subspace.

\subsubsection{Optimal value of \texorpdfstring{$\beta$}{beta}}
\begin{figure}[H]
    \centering
    \begin{subfigure}[t]{0.31\textwidth}
        \centering
        \includegraphics[width=\linewidth]{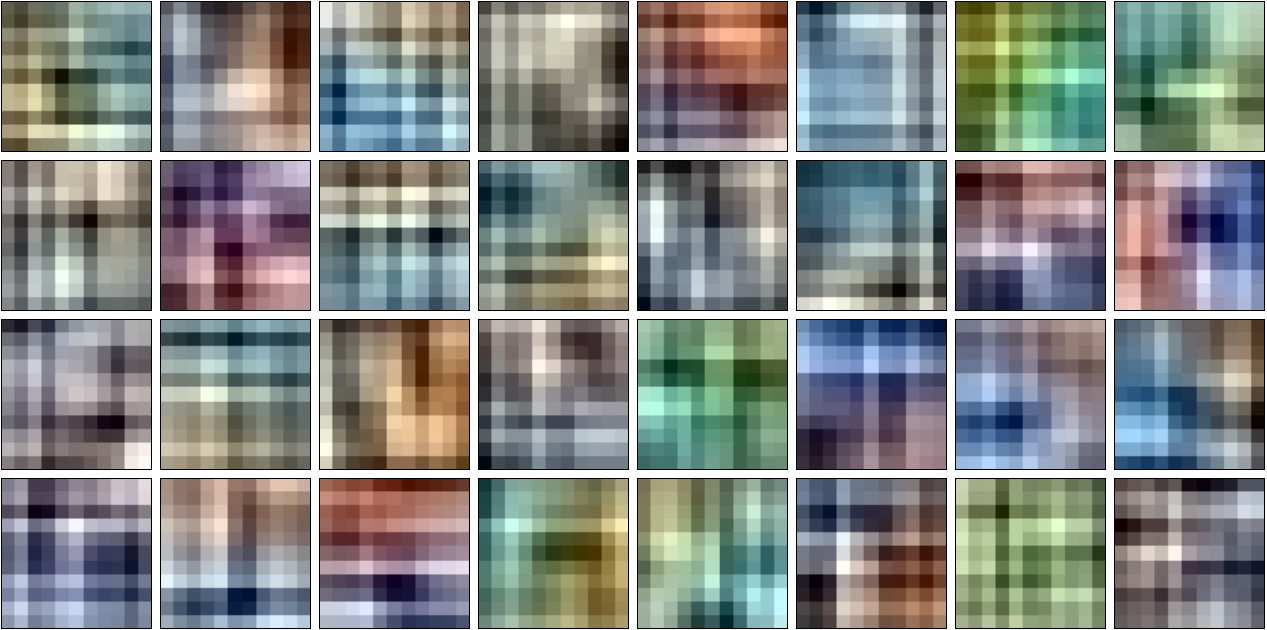}
        \caption{$\beta = 0$}
    \end{subfigure}
    \hfill
    \begin{subfigure}[t]{0.31\textwidth}
        \centering
        \includegraphics[width=\linewidth]{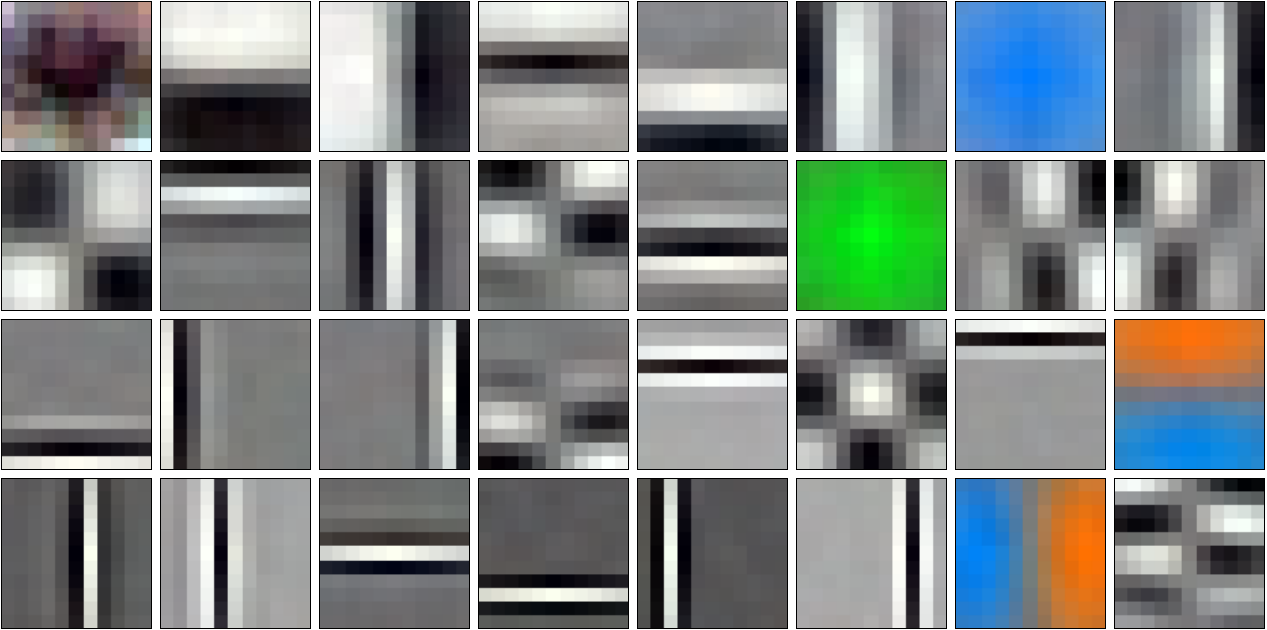}
        \caption{$\beta = \frac14 \min_j\frac{\Exp{\tilde{y}_{j}^2}}{\Exp{|\tilde{y}_{j}|}} < \beta_{\text{upper}}$}
    \end{subfigure}
    \hfill
    \begin{subfigure}[t]{0.31\textwidth}
        \centering
        \includegraphics[width=\linewidth]{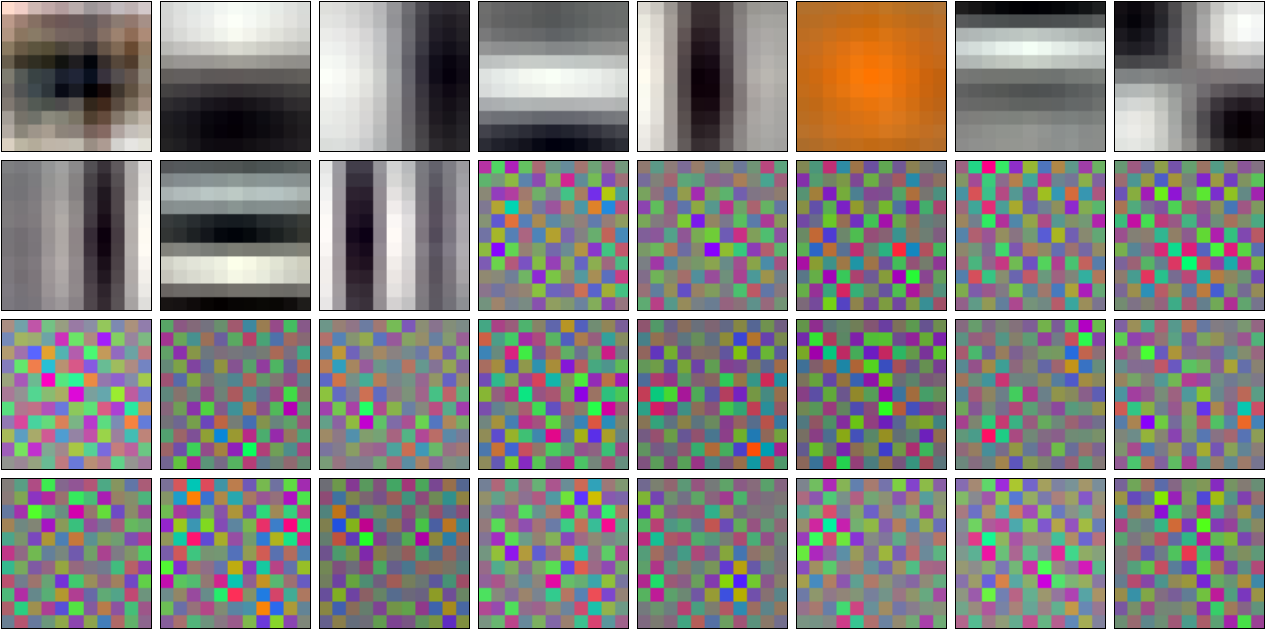}
        \caption{$\beta = 2 \min_j\frac{\Exp{\tilde{y}_{j}^2}}{\Exp{|\tilde{y}_{j}|}} > \beta_{\text{upper}}$}
    \end{subfigure}
    \caption{Here $g(y) = |y|$ with $\vbeta = \beta\vsigma_y$. When $\beta$ is above the upper bound (c),  we obtain "dead neurons". }
    \label{fig:tied-super-beta-range}
\end{figure}

To illustrate the effect of $\beta$, we applied the tied autoencoder where $\vbeta = \beta\vsigma$, with a super-Gaussian assumption on $D_{\text{orig},G^+}$. The upper bound for Eq.~\ref{eq:rec-loss-with-prior} is $\beta_{\text{upper}}  =\frac{2}{3\sqrt{3}}\min_j\frac{\Exp{\tilde{y}_{j}^2}}{\Exp{|\tilde{y}_{j}|}}$. Figure~\ref{fig:tied-super-beta-range} illustrates setting $\beta$ below and above the upper bound.

\subsubsection{Invariance to input scale}

\begin{figure}[H]
\centering
\begin{subfigure}[t]{0.31\textwidth}
\centering
\includegraphics[width=\linewidth]{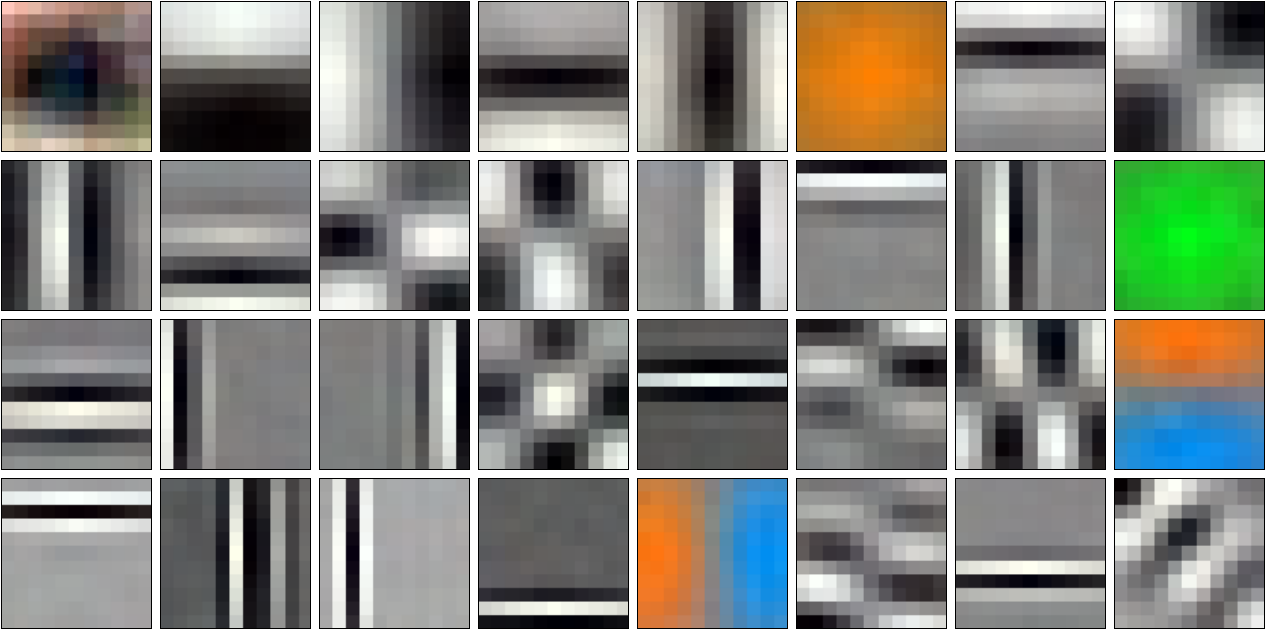}
\caption{input scale: $\times 1$}
\end{subfigure}
\hfill
\begin{subfigure}[t]{0.31\textwidth}
\centering
\includegraphics[width=\linewidth]{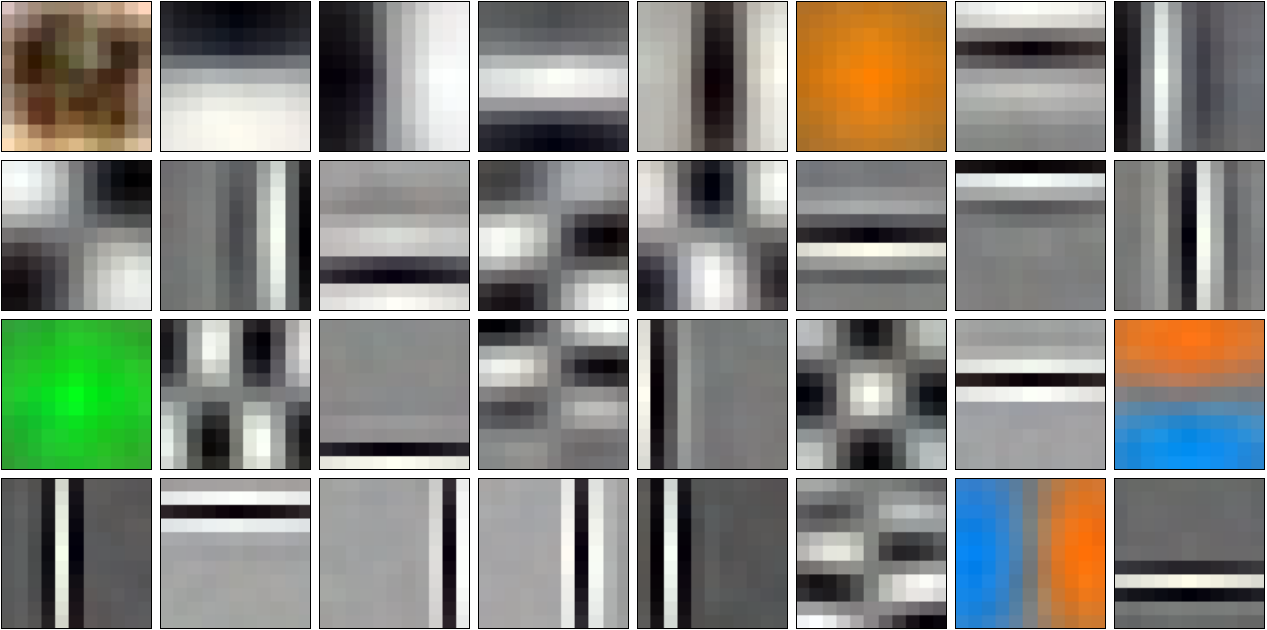}
\caption{input scale: $\times 100$}
\end{subfigure}
\hfill
\begin{subfigure}[t]{0.31\textwidth}
\centering
\includegraphics[width=\linewidth]{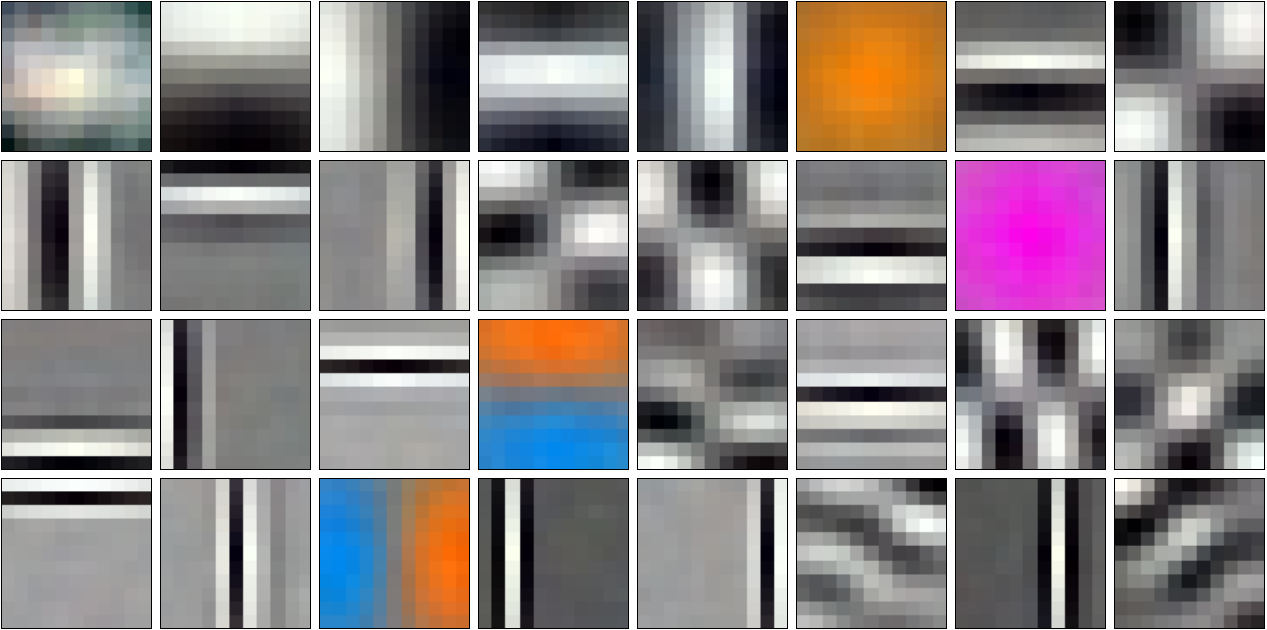}
\caption{input scale: $\times 1000$}
\end{subfigure}

\caption{Invariance of the tied model to input scale on $D_{\mathrm{orig},G^+}$. The input variables are multiplied by factors of $1$, $100$, and $1000$, while the underlying data-generating process is otherwise unchanged. The resulting estimates of $\beta$ remain stable across the three input scales.}
\label{fig:tied-super-input-scale}

\end{figure}

We examine the sensitivity of the tied models to the scale of the input variables. Starting from the same data-generating distribution, $D_{\mathrm{orig},G^+}$, we multiply the inputs by factors of $1$, $100$, and $1000$, without otherwise changing the data-generating process. Figure~\ref{fig:tied-super-input-scale} shows the resulting estimates of $\beta$ across the three input scales. The results indicate that the estimates remain stable as the input scale varies over several orders of magnitude, demonstrating the robustness of $\beta$ to the scale of the inputs.

\subsubsection{Distributional misspecification}
\begin{figure}[htbp]
\centering
\begin{subfigure}[t]{0.31\textwidth}
    \centering
    \includegraphics[width=\textwidth]{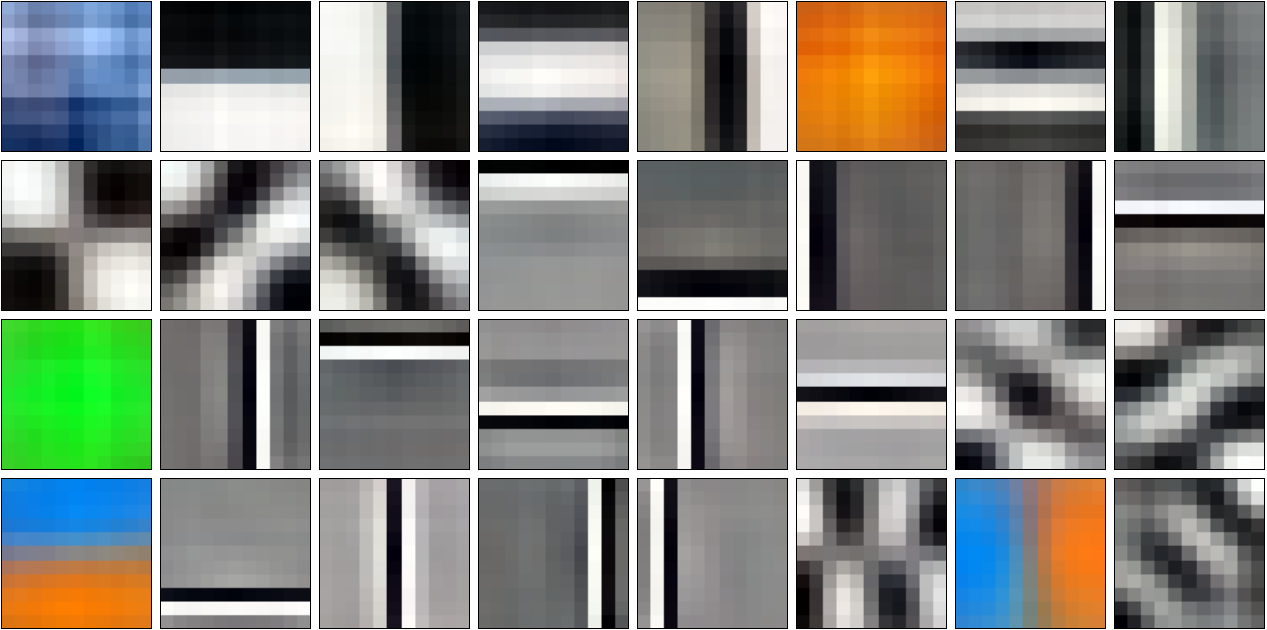}
    \caption{data: $G^-$, function: $G^-$}
\end{subfigure}
\hfill
\begin{subfigure}[t]{0.31\textwidth}
    \centering
    \includegraphics[width=\textwidth]{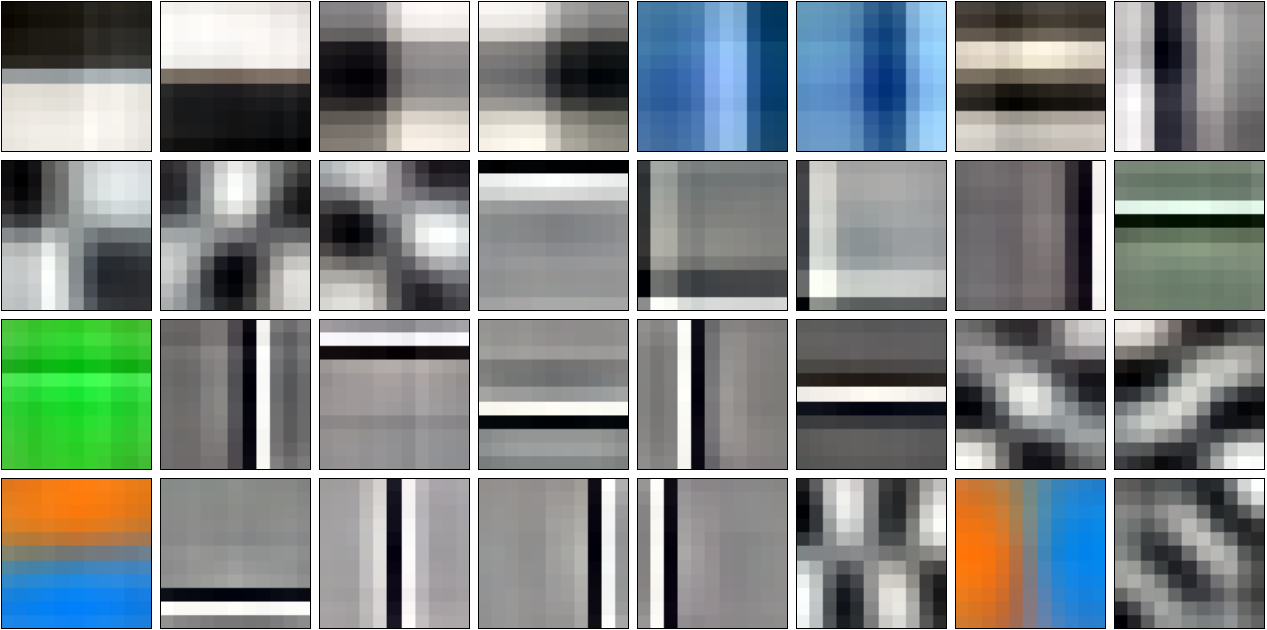}
    \caption{data: $G^-$, function: $G$}
\end{subfigure}
\hfill
\begin{subfigure}[t]{0.31\textwidth}
    \centering
    \includegraphics[width=\textwidth]{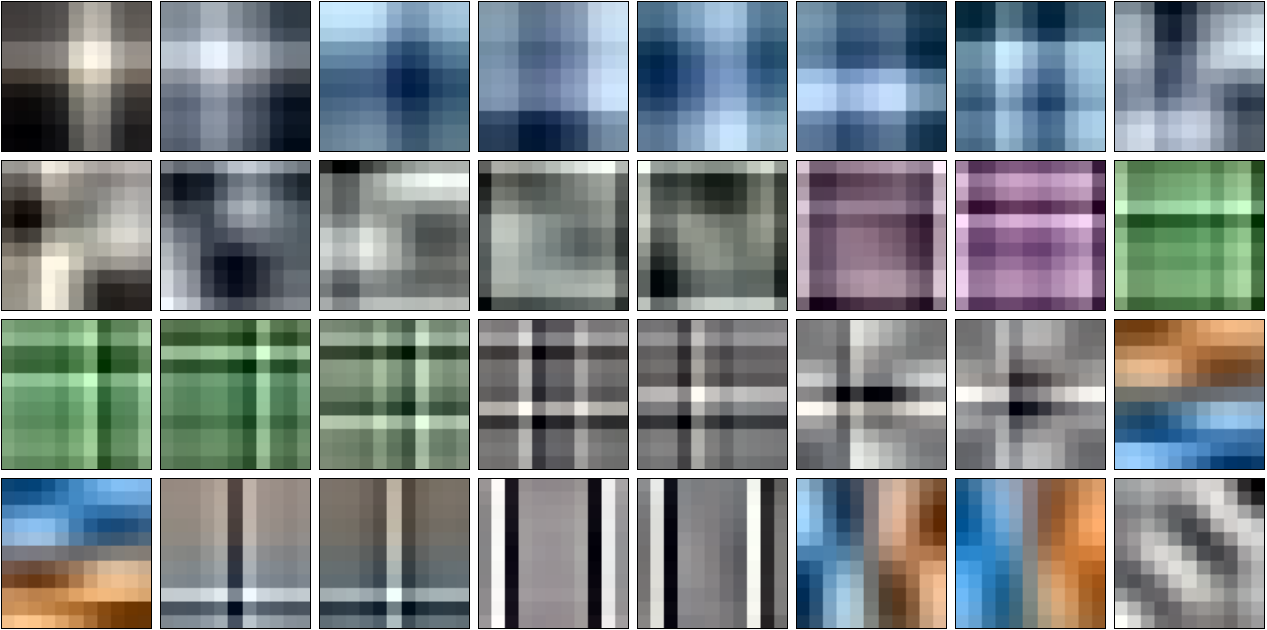}
    \caption{data: $G^-$, function: $G^+$}
\end{subfigure}

\vspace{0.75em}

\begin{subfigure}[t]{0.31\textwidth}
    \centering
    \includegraphics[width=\textwidth]{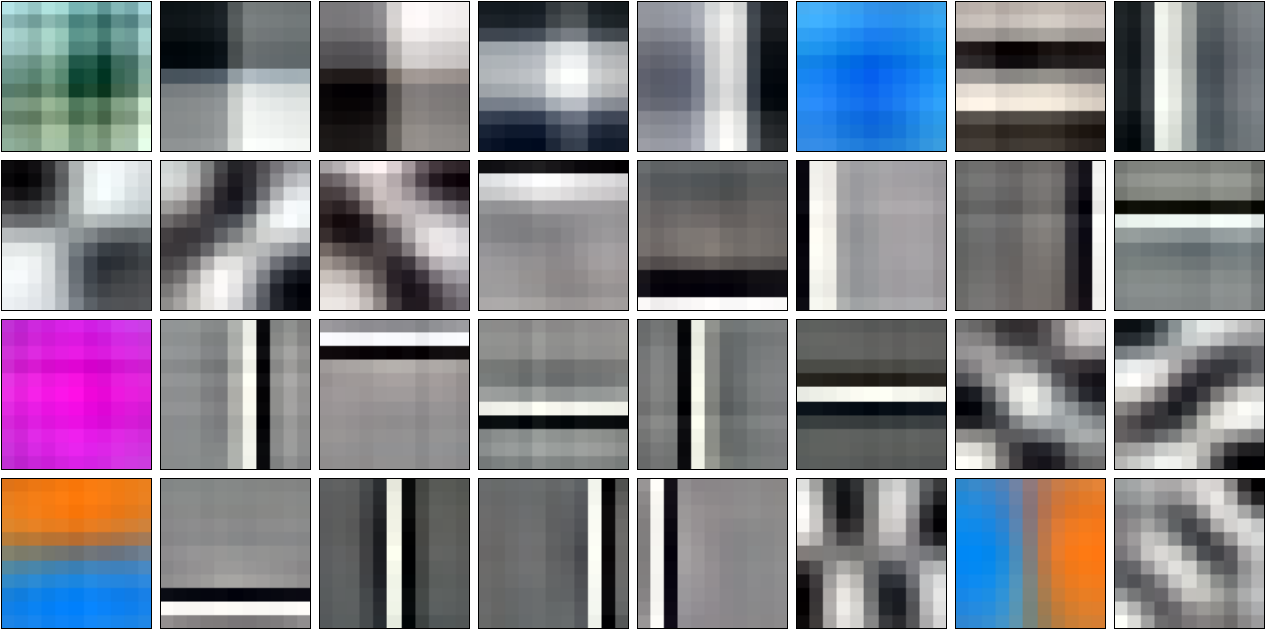}
    \caption{data: $G$, function: $G^-$}
\end{subfigure}
\hfill
\begin{subfigure}[t]{0.31\textwidth}
    \centering
    \includegraphics[width=\textwidth]{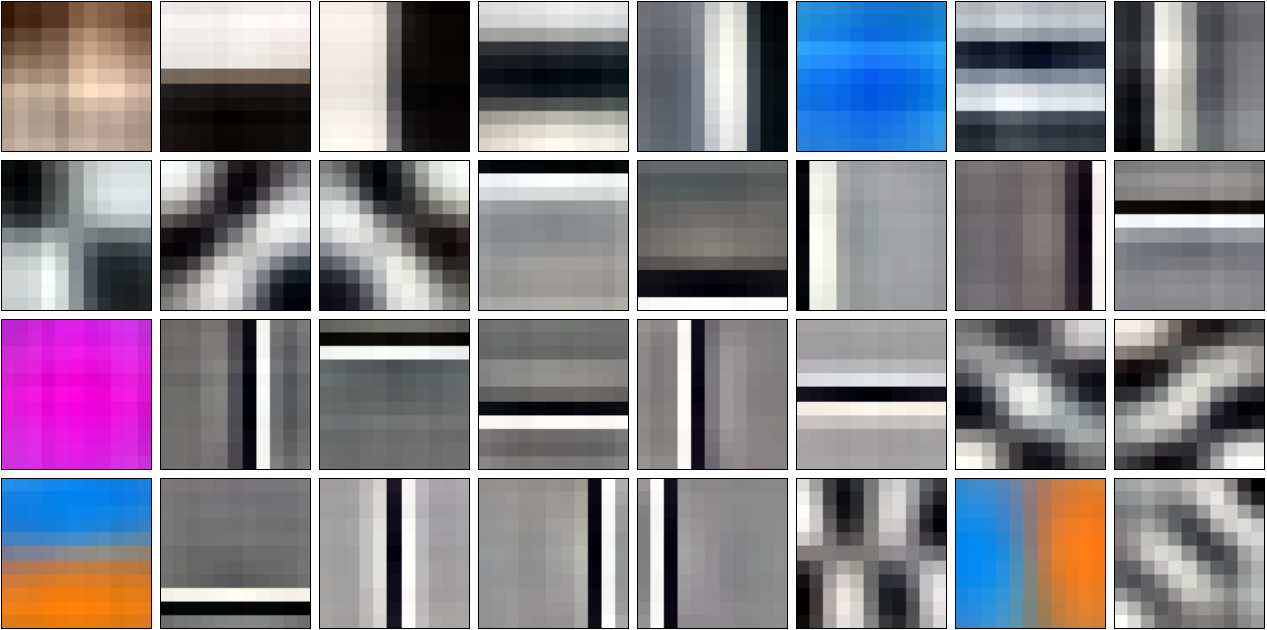}
    \caption{data: $G$, function: $G$}
\end{subfigure}
\hfill
\begin{subfigure}[t]{0.31\textwidth}
    \centering
    \includegraphics[width=\textwidth]{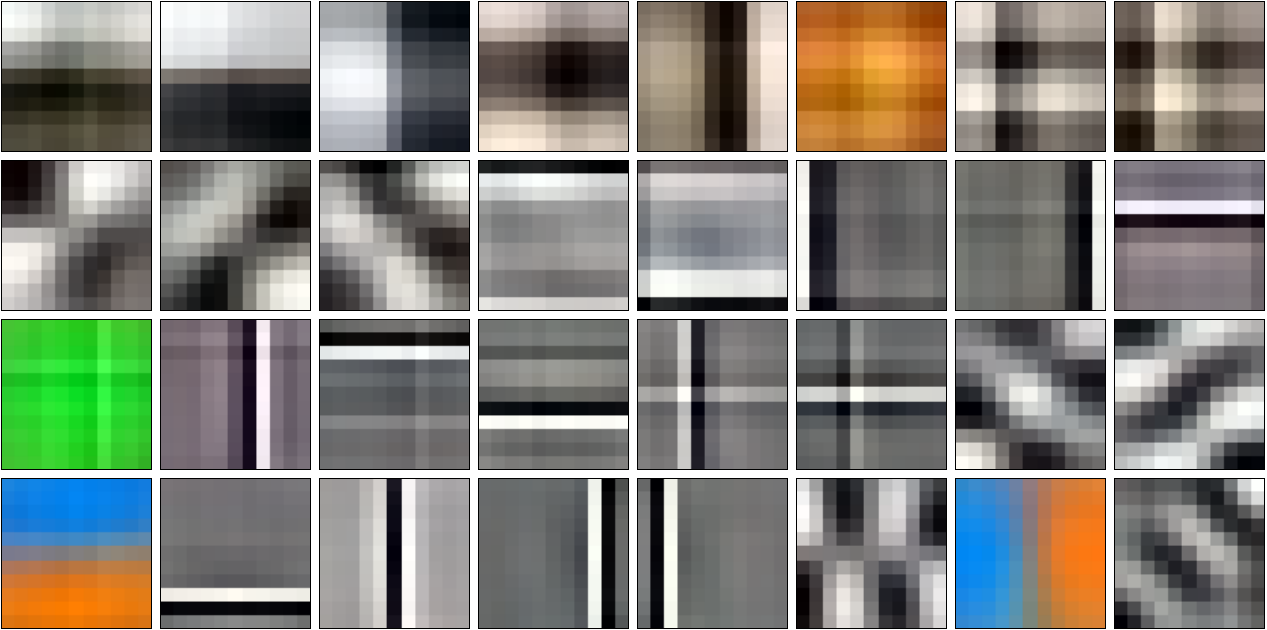}
    \caption{data: $G$, function: $G^+$}
\end{subfigure}

\vspace{0.75em}

\begin{subfigure}[t]{0.31\textwidth}
    \centering
    \includegraphics[width=\textwidth]{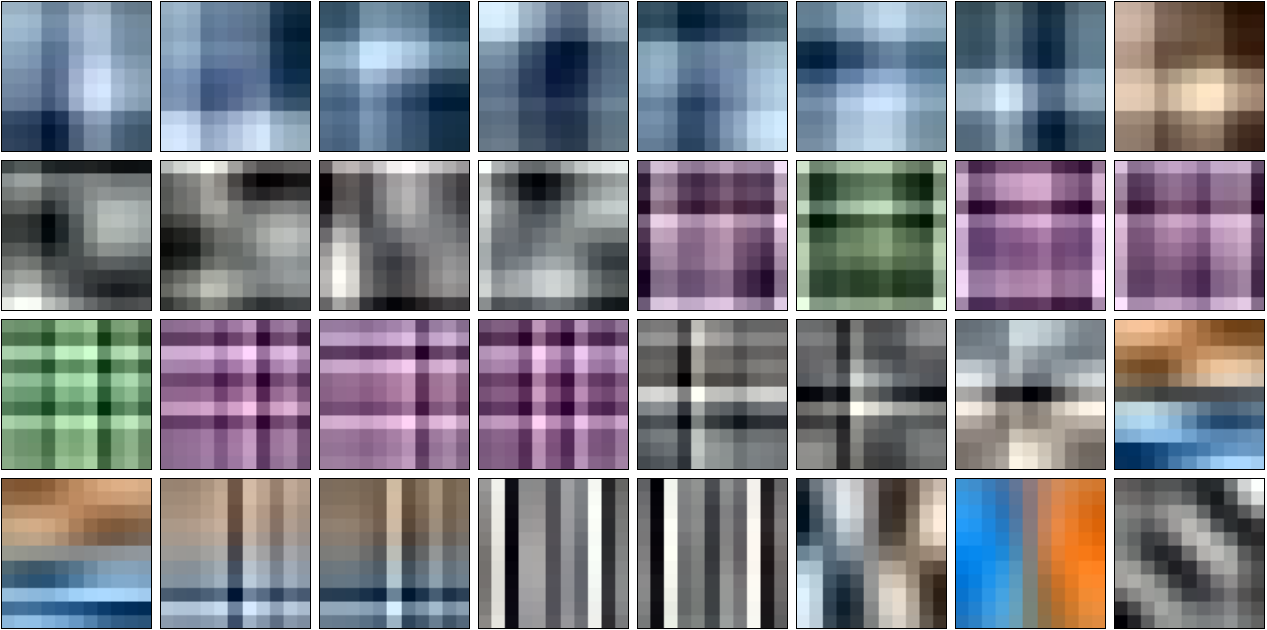}
    \caption{data: $G^+$, function: $G^-$}
\end{subfigure}
\hfill
\begin{subfigure}[t]{0.31\textwidth}
    \centering
    \includegraphics[width=\textwidth]{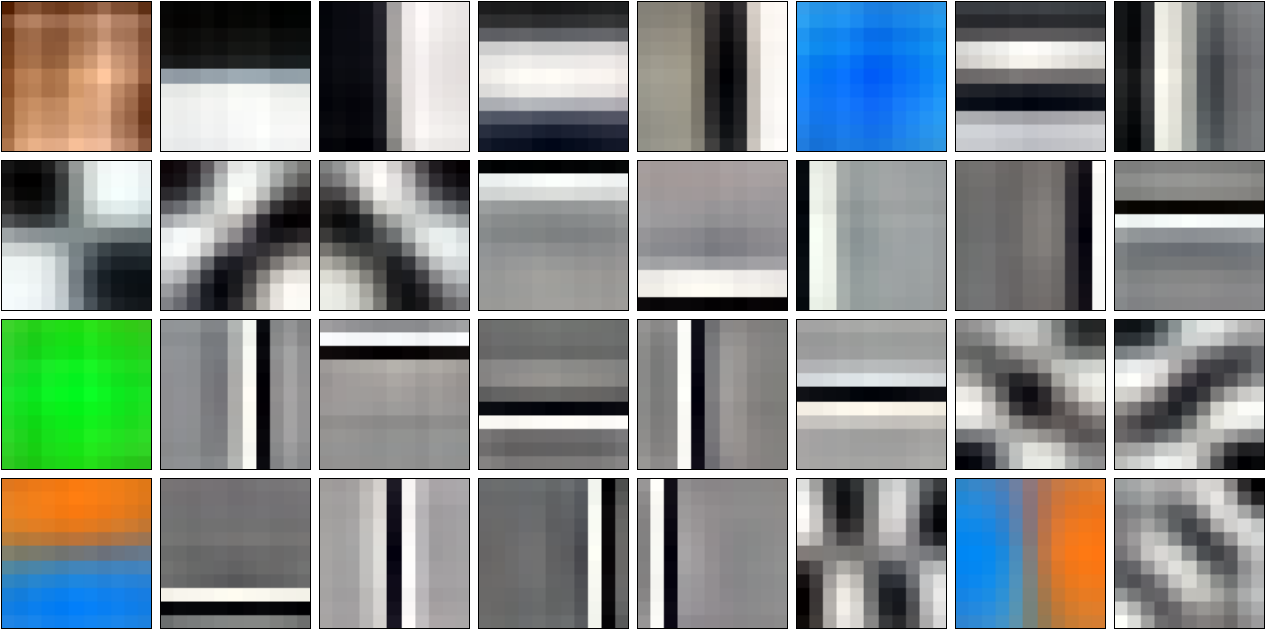}
    \caption{data: $G^+$, function: $G$}
\end{subfigure}
\hfill
\begin{subfigure}[t]{0.31\textwidth}
    \centering
    \includegraphics[width=\textwidth]{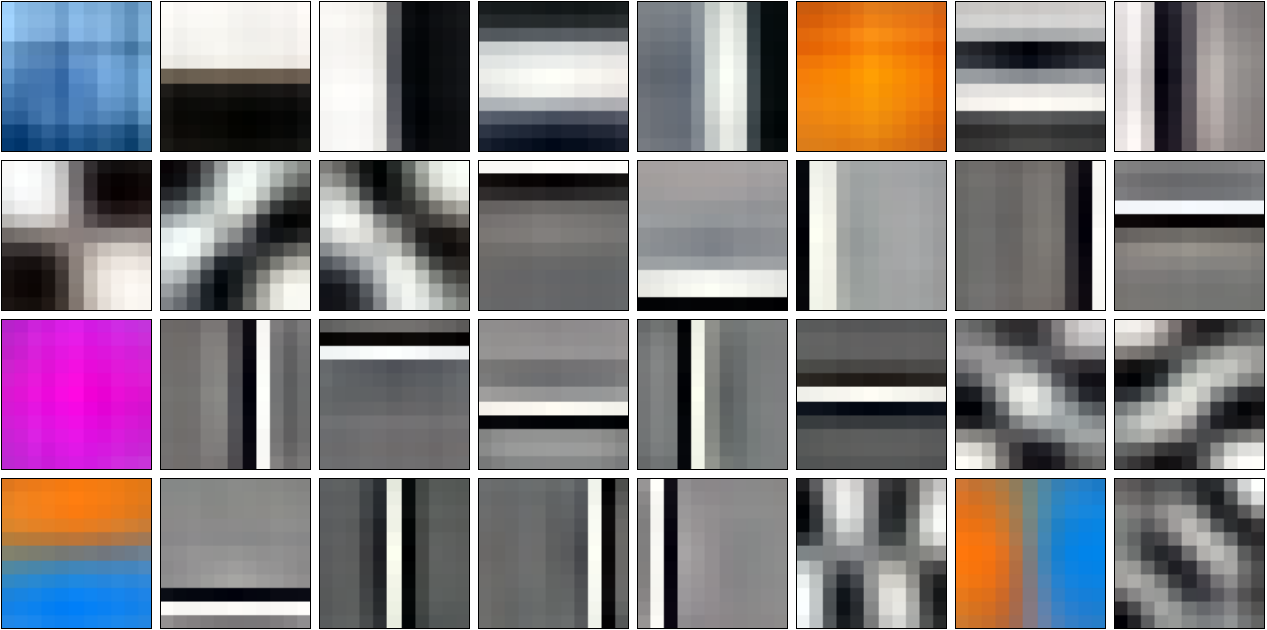}
    \caption{data: $G^+$, function: $G^+$}
\end{subfigure}

\caption{Performance of the tied models under distributional misspecification on $D_{\mathrm{syn}}^{fd}$. Rows correspond to the data-generating distribution and columns to the distribution assumed by the fitted function. The three distributions are sub-Gaussian ($G^-$), Gaussian ($G$), and super-Gaussian ($G^+$). Diagonal panels correspond to correctly specified distributions, while off-diagonal panels correspond to distributionally misspecified distributions.}
\label{fig:tied-dist-vs-func}

\end{figure}

\FloatBarrier
To assess the sensitivity of the tied models to distributional misspecification, we vary the distribution used to generate the data independently of the distribution assumed by the fitted function. Figure~\ref{fig:tied-dist-vs-func} shows the resulting performance across all nine combinations of sub-Gaussian ($G^-$), Gaussian ($G$), and super-Gaussian ($G^+$) distributions.

\FloatBarrier
\subsubsection{Overcomplete}

\begin{figure}[H]
    \centering

        \begin{subfigure}[t]{0.31\textwidth}
        \centering
        \includegraphics[width=\linewidth]{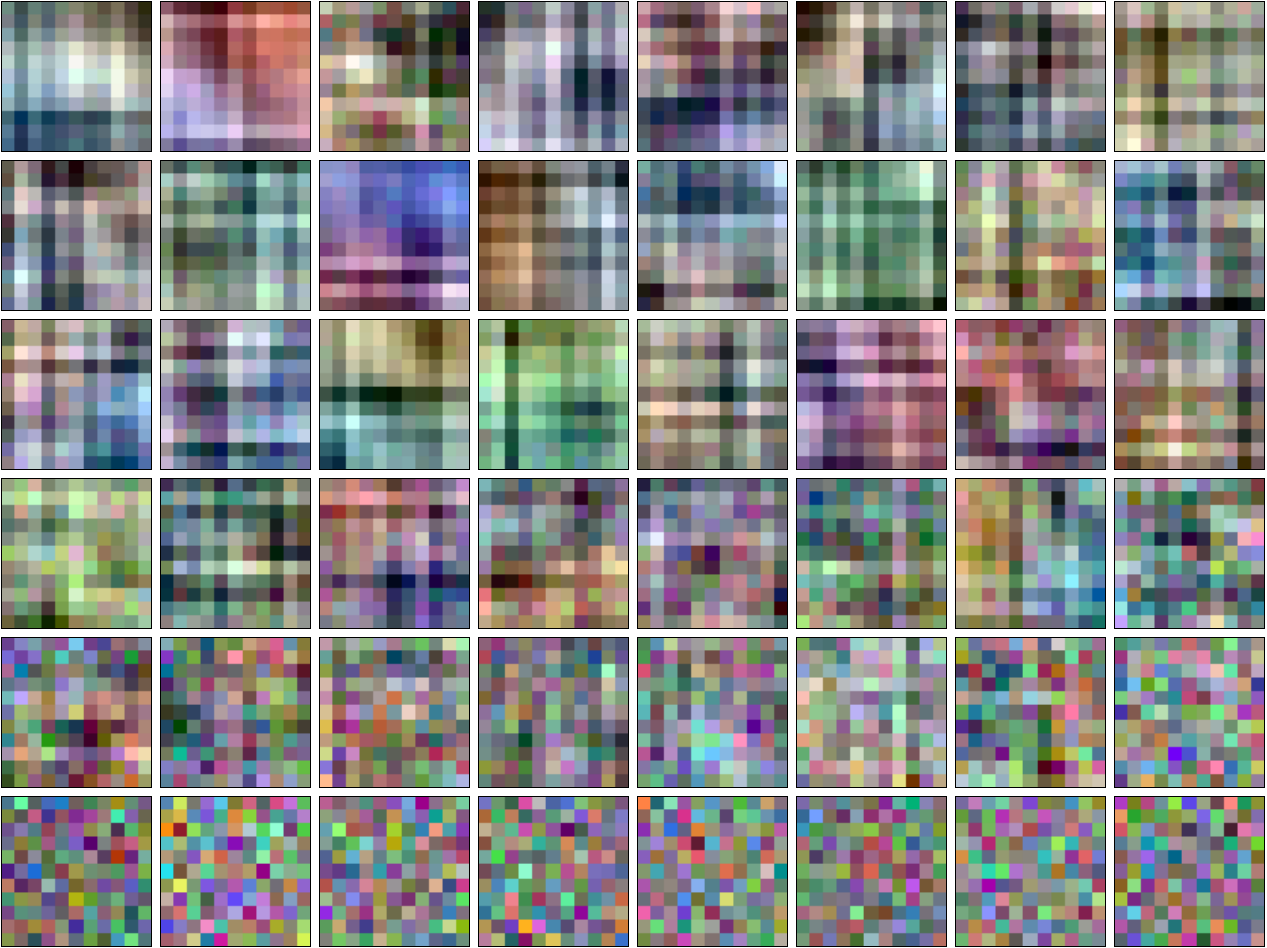}
        \caption{Filters learnt without noise injection}
    \end{subfigure}
        \begin{subfigure}[t]{0.31\textwidth}
        \centering
        \includegraphics[width=\linewidth]{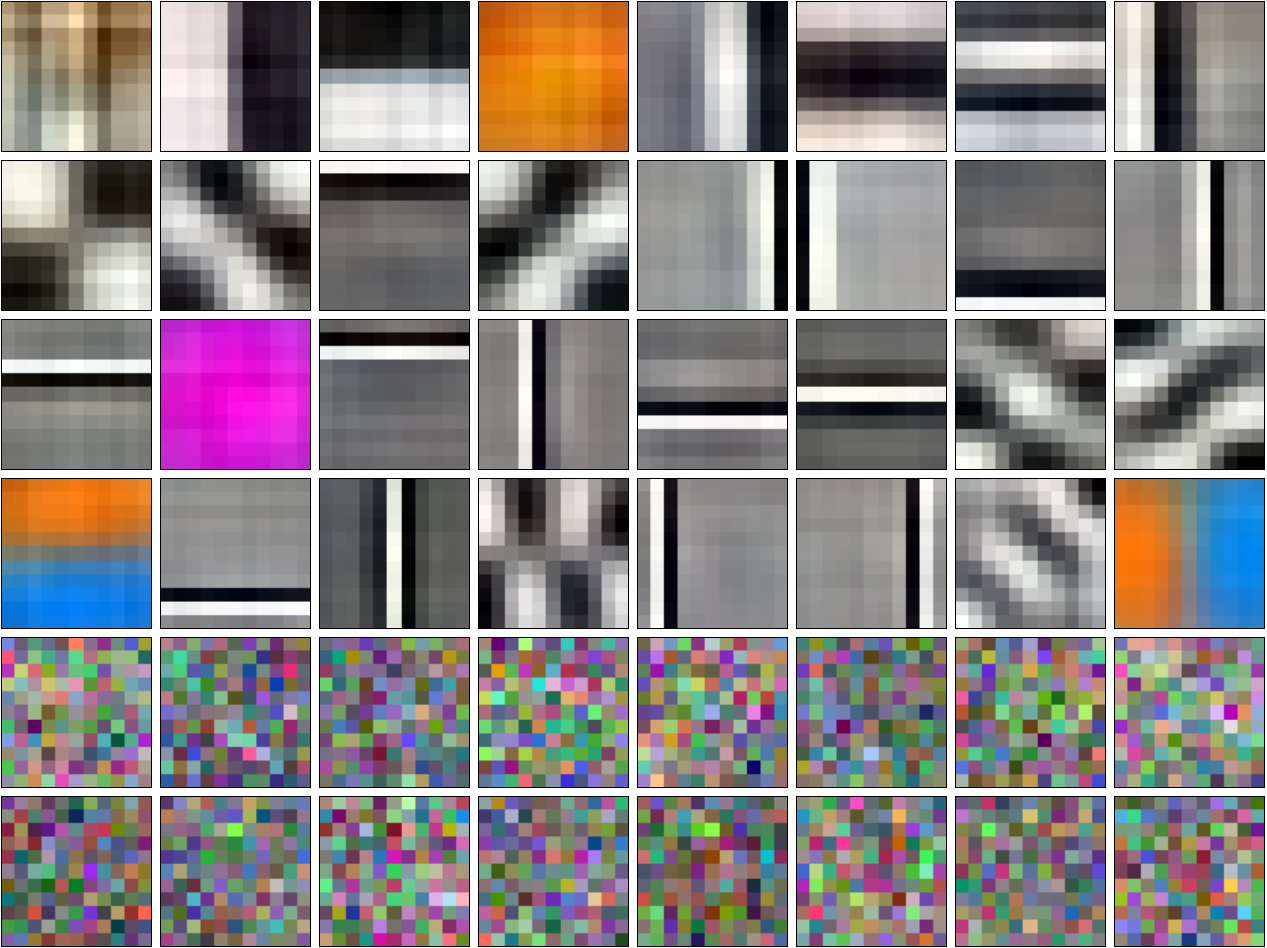}
        \caption{With input noise injection}
    \end{subfigure}
    \caption{In the overcomplete case, where the model has dimension 48 while the rank-deficient data have rank 32, injecting noise allows for the recovery of the filters. }
    \label{fig:tied-overcomplete}
\end{figure}

We apply an overcomplete model with latent dimension $48$ on  $D_{\text{syn},G^+}^{pd}$, which is of rank 32, so the data covariance is rank-deficient relative to the 48-dimensional model. To make it full rank, we inject input Gaussian noise as described in Section~\ref{sec:overcomplete-case}.
Figure~\ref{fig:tied-overcomplete} shows the result.

\FloatBarrier
\subsubsection{Adaptive}

To evaluate the adaptive model, we applied it on a mixed dataset $D_{\text{syn}, (G^+,G^-)}$, where half the sources are super-Gaussian and half are sub-Gaussian, for both fully distinct variances and equal variances, and we compare against a model with a super-Gaussian function, i.e. a sparse autoencoder. This shows that blindly applying a sparse autoencoder without ensuring that it is distributionally well-specified can result in entangled filters.

\begin{figure}[H]
    \centering
        \begin{subfigure}[t]{0.31\textwidth}
        \centering
        \includegraphics[width=\linewidth]{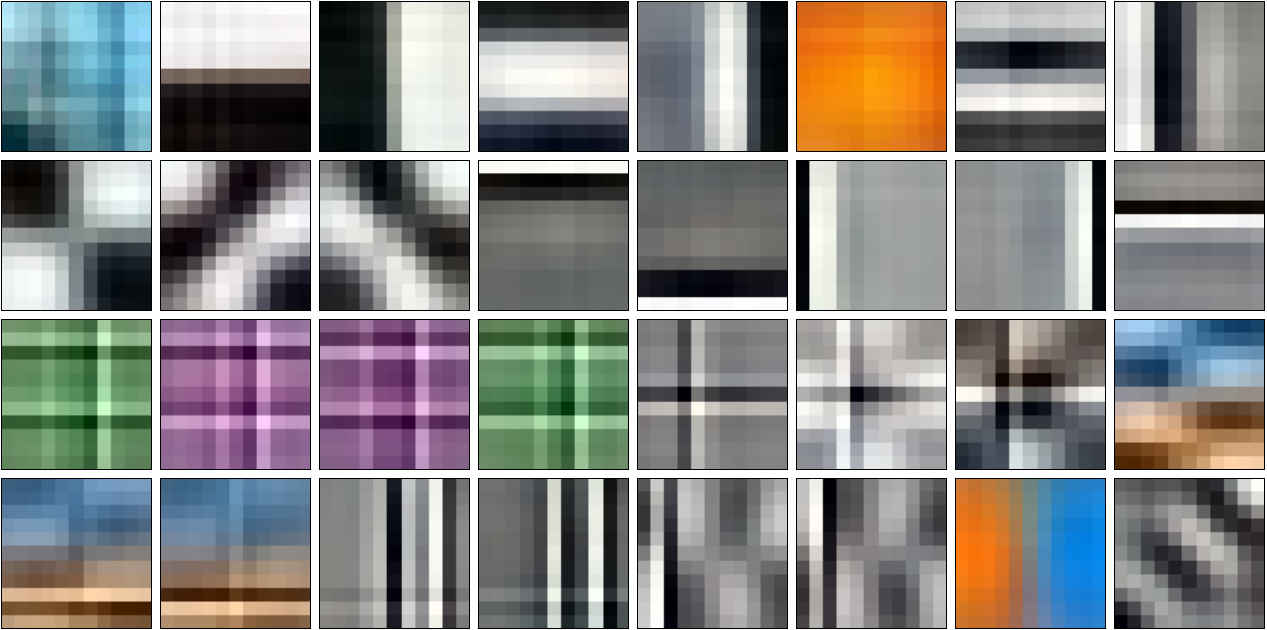}
        \captionsetup{format=hang}
        \caption{function: $G^+$\\ variances: fully distinct}
    \end{subfigure}
        \begin{subfigure}[t]{0.31\textwidth}
        \centering
        \includegraphics[width=\linewidth]{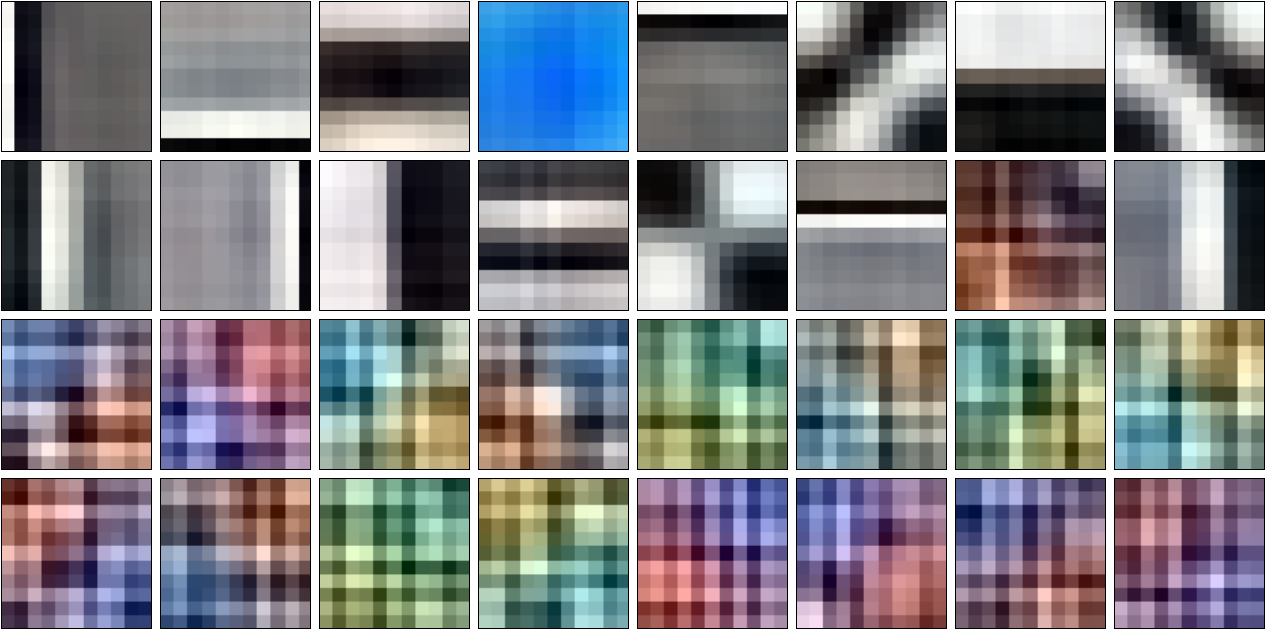}
          \captionsetup{format=hang}
        \caption{function: $G^+$\\ variances: equal}
    \end{subfigure}

    \begin{subfigure}[t]{0.31\textwidth}
        \centering
        \includegraphics[width=\linewidth]{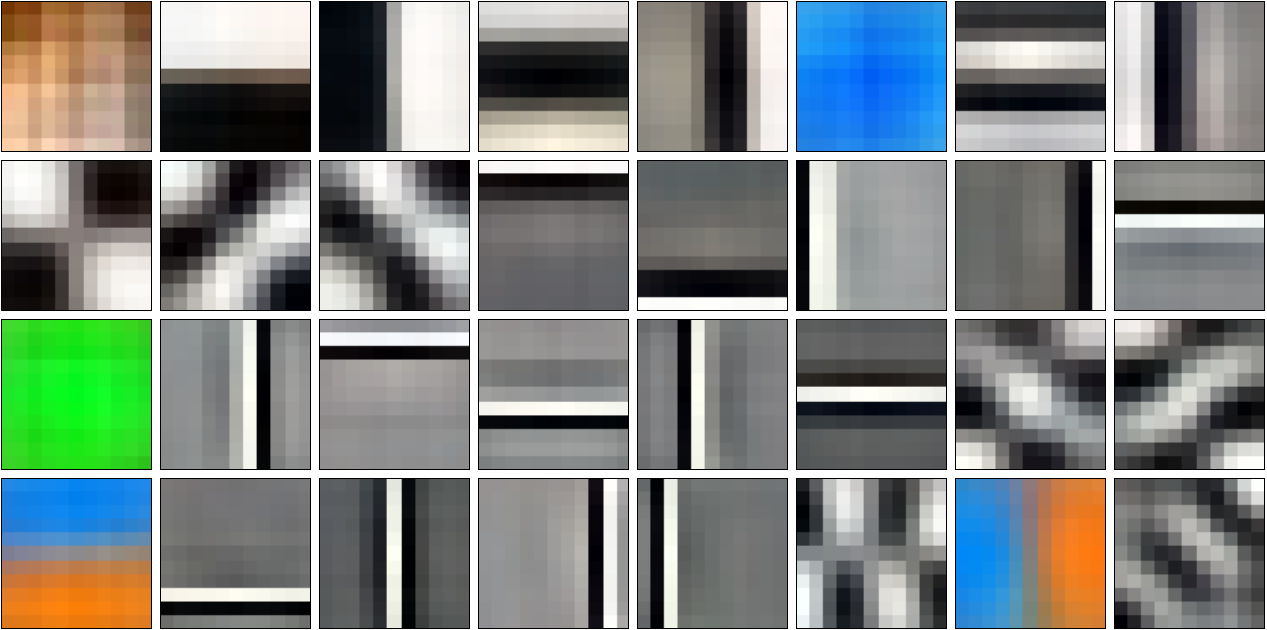}
          \captionsetup{format=hang}
        \caption{function: adaptive\\ variances: fully distinct }
    \end{subfigure}
        \begin{subfigure}[t]{0.31\textwidth}
        \centering
        \includegraphics[width=\linewidth]{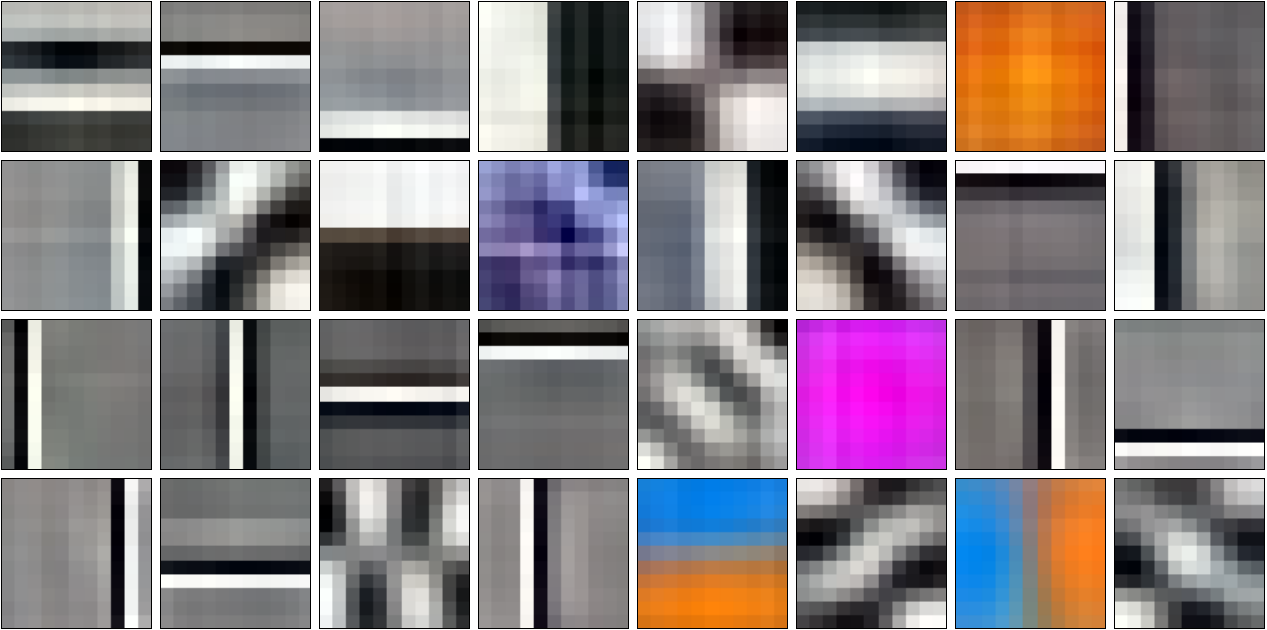}
          \captionsetup{format=hang}
        \caption{function: adaptive\\ variances: equal}
    \end{subfigure}
    \caption{Comparing an adaptive model vs sparse model on a dataset consisting of half super-Gaussian and half sub-Gaussian sources. The sparse autoencoder fails to recover the filters from the sub-Gaussian sources. }
    \label{fig:tied-adaptive}
\end{figure}

\subsection{Untied autoencoder}

\begin{figure}[H]
    \centering
    \begin{subfigure}[t]{0.31\textwidth}
        \centering
        \includegraphics[width=\linewidth]{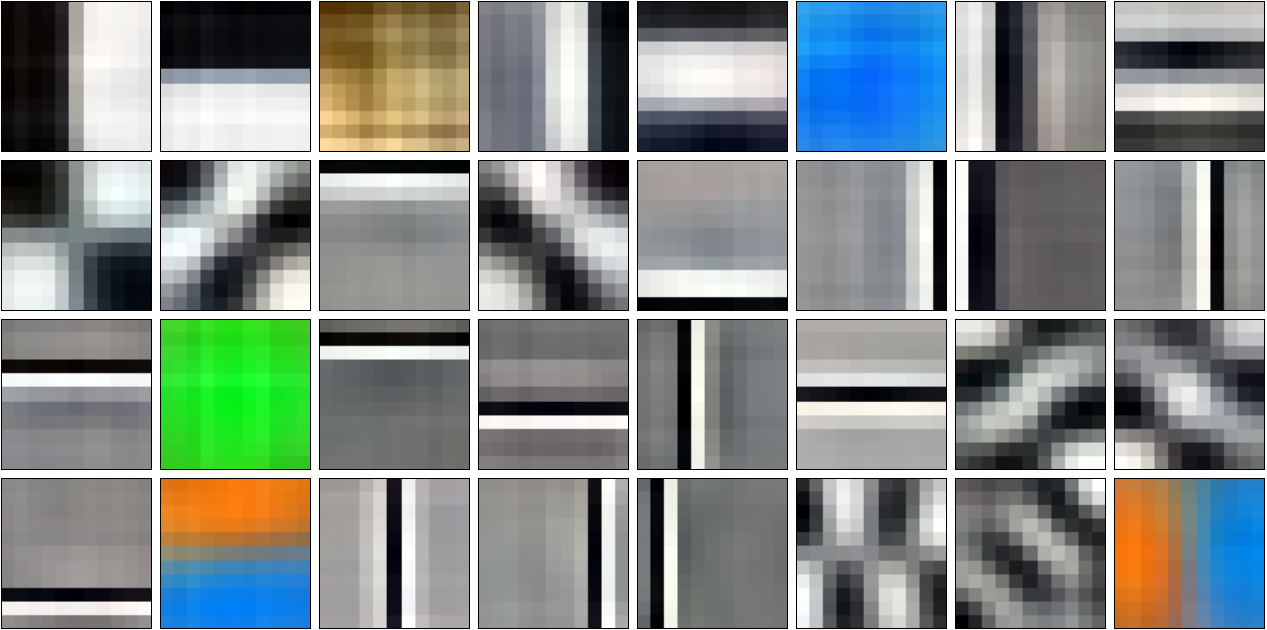}
        \caption{With encoder $\ell_2$ regularization: encoder filters }
    \end{subfigure}
        \begin{subfigure}[t]{0.31\textwidth}
        \centering
        \includegraphics[width=\linewidth]{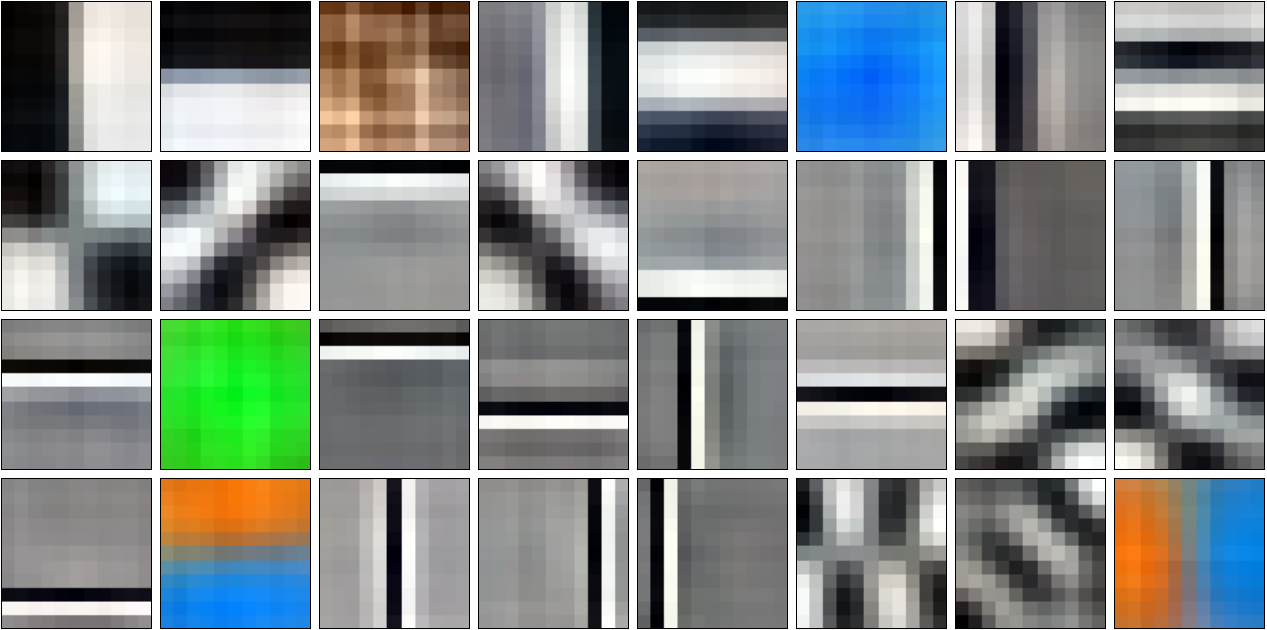}
        \caption{With encoder $\ell_2$ regularization: decoder filters}
    \end{subfigure}

               \begin{subfigure}[t]{0.31\textwidth}
        \centering
        \includegraphics[width=\linewidth]{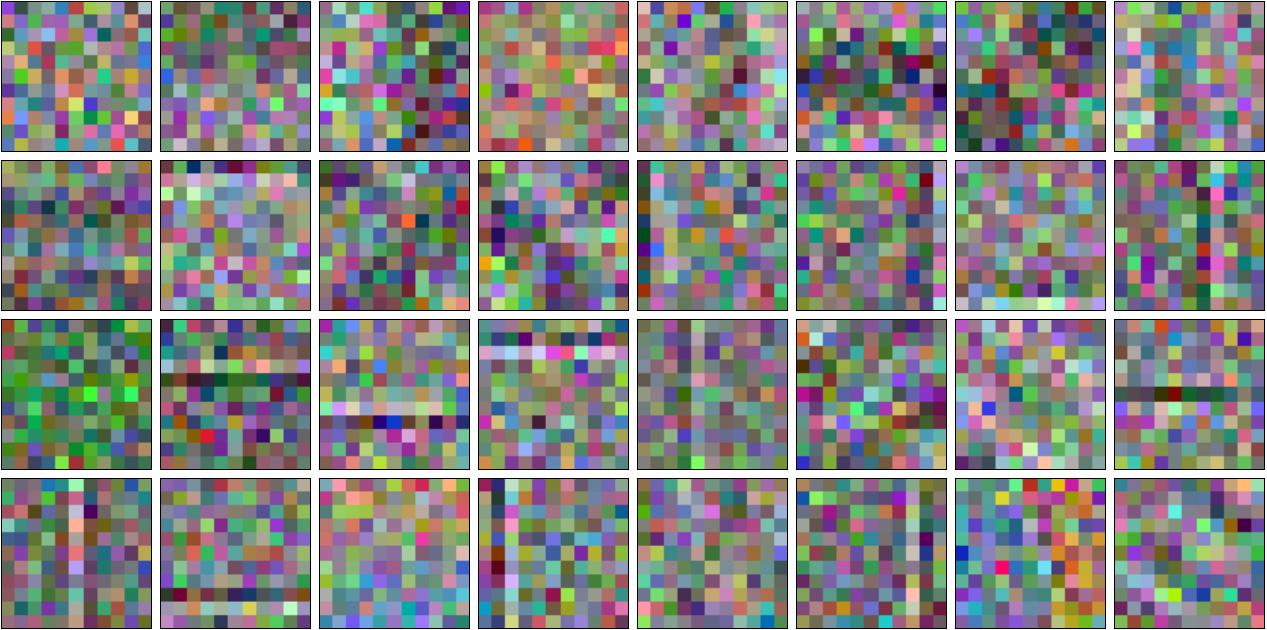}
        \caption{Without encoder $\ell_2$ regularization: encoder filters}
    \end{subfigure}
        \begin{subfigure}[t]{0.31\textwidth}
        \centering
        \includegraphics[width=\linewidth]{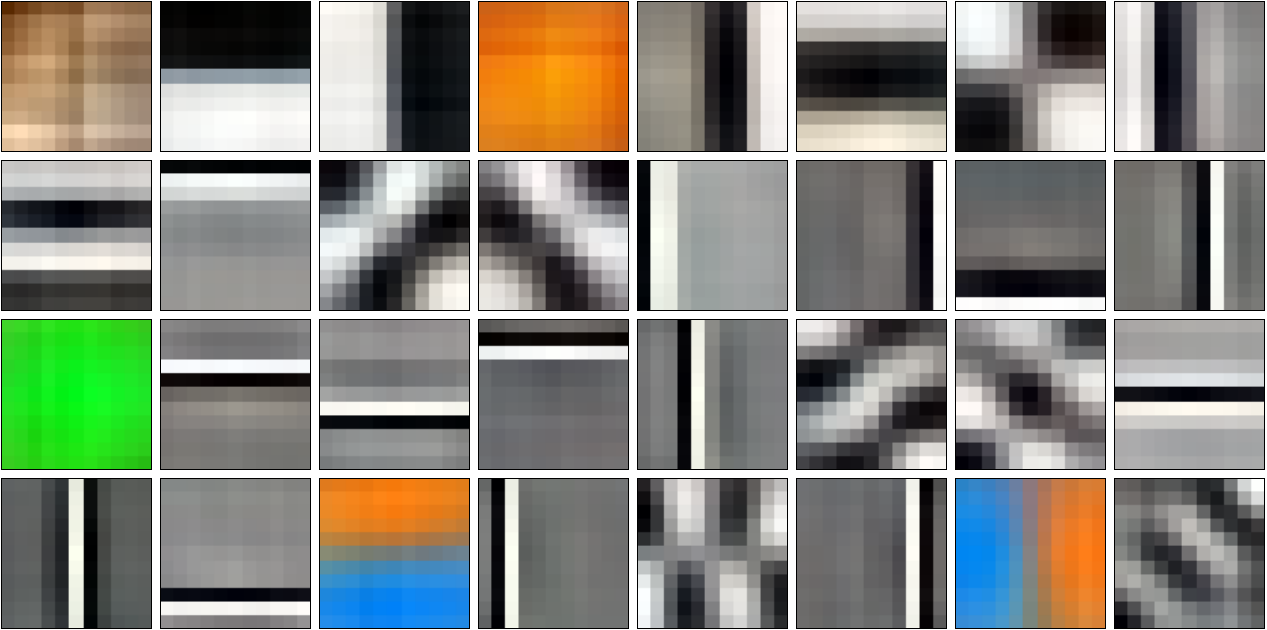}
        \caption{Without encoder $\ell_2$ regularization: decoder filters}
    \end{subfigure}
    \caption{An untied autoencoder applied to $D^{pd}_{\text{syn}, G^+}$. The first row shows the encoder and decoder filters learned with $\alpha$ and $\gamma$ set as in Eq.~\ref{eq:untied-alpha-gamma}. The second row shows the result of setting $\gamma = 0$: only the decoder filters are fully recovered, while the encoder weights contain an initialization-dependent residual additive component (see Sec.~\ref{sec:untied-stationary-point}).}
    \label{fig:untied-encoder-regularization}
\end{figure}

We now turn to the untied autoencoder with the loss function defined in Eq.~\ref{eq:untied-loss-function}. Figure~\ref{fig:untied-encoder-regularization} shows how additional encoder regularization is required in the case of the untied autoencoder in order that both the encoder and decoder weights converge to the identifiable PCA solution.

\end{document}

\documentclass[../../main.tex]{subfiles}
\ifSubfilesClassLoaded{%
\externaldocument{../../out/main}%
}{}
\begin{document}

\section{Related work}

This manuscript expands from the work in \citet{kanavati2023sigma}, which introduced a tied, unregularized autoencoder formulation of independent PCA, and which noted a connection in the super-Gaussian case with sparse autoencoders. 
More broadly, the present manuscript builds further connections between the literatures of PCA/ICA and regularized autoencoders, two lines of research that have each been studied extensively, but whose direct interconnections have, at times, remained implicit.

It has long been known that the following are closely related: PCA and single-level linear autoencoders \citep{oja1983subspace,oja1989neural, baldi1988linear,karhunen1998nonlinear}, sparse coding and linear ICA \citep{olshausen1996emergence, bell1997independent}.
The latter holds because maximizing sparsity is another method for maximizing non-Gaussianity \citep[p.~396]{hyvarinen2000independent}, and maximizing non-Gaussianity is itself one particular approach to performing linear ICA.

Some works have examined certain forms of regularized autoencoders for the recovery of the canonical linear PCA solution
\citep{kunin2019loss, bao2020regularized}. 
One of the earliest forms, which can be reexpressed as being equivalent to a regularized autoencoder (see Appendix~\ref{ap:weighted-subspace-learning-algorithm}), was proposed by  \citet{oja1992principal,oja1992principal3,xu1993least}, under the name of weighted subspace learning algorithm.

In manifold learning, the problem of the multiplicity of eigenvectors has been referred to as the Repeated Eigendirection Problem \citep{meilua2024manifold}.
The rotational indeterminacy caused by degenerate eigenspaces is described as "factor rotation indeterminacy'' \citep[p.~23]{harman1976modern}, discussed in the PCA literature \citep[p.~27]{jolliffe2002principal} \citep[p.~103]{hyvarinen2000independent}.
 In the context of autoencoders, this particular problem is rarely addressed but has been noted in the context of variational autoencoders \citep{rolinek2019variational}.

Recently, there has been strong interest in using single-layer sparse autoencoders to extract interpretable representations from large language models (LLMs) \citep{yun2021transformer,tamkin2023codebook,sharkey2023technical,cunningham2023sparse,bricken2023monosemanticity}, building on earlier machine learning lines of work that use sparsity to learn useful, interpretable representations \citep{elad2006image,lee2007sparse,ranzato2007sparse,elad2010sparse,coates2011analysis,le2011ica,elhage2022toy,whittington2023disentanglement}. Generally, most methods have focused almost exclusively on sparsity, with variations typically relying on $\ell_1$ penalties. Outside neural architectures, related non-neural formulations abound in the form of sparse SVD and sparse PCA \citep{jolliffe2003modified,zouSparsePrincipalComponent2006,shenSparsePrincipalComponent2008,wittenPenalizedMatrixDecomposition2009,benidisOrthogonalSparsePCA2016,zhang2019optimal,gataricSparsePrincipalComponent2020,bertsimas2022sparse}.

\end{document}

\documentclass[../../main.tex]{subfiles}
\ifSubfilesClassLoaded{%
\externaldocument{../../out/main}%
}{}
\begin{document}

\section{Discussion and conclusion}

In this manuscript we have shown how, and under what conditions, identifiable principal eigenvectors can be learnt with single-level regularized autoencoders, using, as a unifying concept, independent PCA. The idea of independent PCA arises naturally from both linear PCA and linear ICA. Whereas linear PCA is a method for the recovery of orthonormal principal eigenvectors that maximize statistical independence up to second order, independent PCA simply drops the second-order restriction. 

Independent PCA helps resolve the unidentifiability problem of linear PCA that arises when components share the same variances, that is, when the data covariance matrix has repeated eigenvalues. Linear PCA can identify up to eigenspaces, but cannot identify eigenvectors within multidimensional eigenspaces. Independent PCA resolves this unidentifiability problem within each multidimensional eigenspace by using non-Gaussianity, provided that at most one source in each eigenspace is Gaussian.
It is a special case of linear ICA that restricts the maximally independent components to be principal components, without requiring the components to have unit variance. Traditional linear ICA can be seen as two successive stages of independent PCA, which thus serves as a building block.

Independent PCA provides a bridge to a better understanding of the nature of the solutions obtained with regularized autoencoders, consisting of a reconstruction term and a regularization term: the linear reconstruction term restricts the solution space to the PCA subspace, the span of the principal eigenvectors, and the regularization term, within the PCA subspace, finds the solution that fits the prior. This allows us to understand when such a solution is identifiable, which depends on where the regularization is applied, the model prior, and the distribution of the (pseudo-)true sources.
When regularization is applied to the sources,
an anisotropic independent Gaussian prior recovers the canonical linear PCA solution, which is fully identifiable when the sources have distinct variances, whereas an independent non-Gaussian prior recovers the independent PCA solution, which is fully identifiable when at most one source in each eigenspace is Gaussian. 
If, however, the distribution of the sources is an isotropic Gaussian, then a super-Gaussian (sparse) prior on the weights can recover identifiable eigenvectors, provided that the weights are sparse (see Appendix~\ref{ap:sparse-weights}).
Understanding autoencoders in terms of how they relate to the eigenvectors and eigenvalues of the data covariance therefore offers a deeper account of what they are doing and why.

\subsection{Relevance for sparse autoencoders}

This is of particular relevance to sparse autoencoders, which have seen a resurgence of interest as a tool for interpreting large language models \citep{shu2025survey}.  Although the usual interpretation is that they maximize sparsity, an equally instructive interpretation is that they perform independent PCA with a super-Gaussian prior, that is, they look for orthonormal principal eigenvectors that maximize the statistical independence of the components under the assumption of super-Gaussianity. This also offers a better understanding of the conditions under which they fail.

One primary challenge with sparse autoencoders has been the ad hoc tuning of the strength of the sparsity regularizer. This has generally been observed in the form of $\ell_1$ activation shrinkage resulting in dead features/neurons \citep{cunningham2023sparse}. Various forms have been proposed in an attempt to mitigate this issue \citep{shu2025survey}.
Here we showed that there is only a bounded range of values that allow for the existence of a stationary point. The upper bound of this range is directly to the minimum eigenvalue of the data covariance matrix, as well as on a further factor determined by the super-Gaussian prior. Values of $\beta$ that exceed the upper bound empirically result in dead neurons.

Some forms of sparse autoencoders have ReLU activations or are untied (see Appendix~\ref{ap:alternative-forms-sparse}). When the goal is to learn a linear transformation, which happens in this case to correspond to principal eigenvectors, such activations serve only to partition the space into positive and negative independent principal components (see Appendix~\ref{sec:relu-activation}), adding no further representational benefit.
The same holds for an untied sparse autoencoder: it is overparameterized and requires additional regularization to be identifiable.

Sparse autoencoders are directly applied with the intention of disentangling the sources, but sources are not necessarily always sparse. For example, the distribution of certain sources could be uniform such as the position in a frame or the colour of an object. Applying a sparse prior, when data is uniform, would result in an identifiable but biased entangled output.

\subsection{Relevance for deep autoencoders}

Here we have considered only single-level autoencoders for the recovery of identifiable principal eigenvectors.
How does this extend to deep autoencoders? The key idea is that a deep autoencoder, with suitable regularization, performs piecewise PCA.

In the linear case, the manifold is flat, and so it can be represented with a linear transformation using PCA. In the nonlinear case, the manifold is curved, but such a nonlinear manifold   \citep{cayton2005algorithms, brahma2016} can still be flattened using piecewise linear approximations, that is, piecewise PCA.

\begin{figure}
        \centering
    \includegraphics[width=0.5\textwidth]{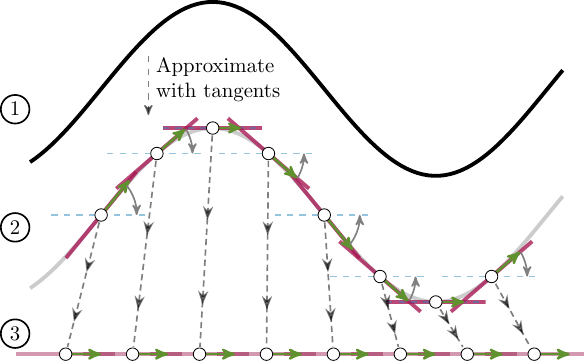}
    \caption{Flattening a 1D manifold in 2D space by approximating it with its tangents.  First, the manifold is approximated with its local tangents at various points; second, the local tangents are rotated and translated until the transformed local tangents align, and, third, the aligned tangents are projected  to 1D along a shared global axis. }
    \label{fig:flatten-1d-manifold}
\end{figure}

Piecewise linear approximations is the process of approximating the manifold with its tangent spaces. To perform this, the space needs to be partitioned and tangents computed for each partition. Flattening the manifold then consists of two steps: finding a local basis of each tangent space, and aligning these local bases with a single global basis. Since the local tangents are linear, identifiable local bases can be recovered by performing PCA locally. These local bases are subsequently rotated and translated (both affine transformations) to align with a global identifiable basis (see Fig.~\ref{fig:flatten-1d-manifold}). 

A non-parametric method implementing exactly this procedure, proposed by \citet{zhang2004principal}, is local tangent space alignment.
The key components involved are the Jacobian and PCA, the former serving to represent, at each point, the local tangent space within a partition, and the latter serving both to obtain a local basis of the tangent space and to align the local bases with a single global basis.
A deep autoencoder with the proper regularization is the parametric counterpart of this. A neural network with ReLU activations can serve both to partition the space and to apply affine transformations locally to each partition.

From this perspective we can gain a better understanding as to why a variational autoencoder with Gaussian priors, which is performing piecewise linear PCA, results in disentangled representations and fails when variances are equal \citep{rolinek2019variational}, and why the Jacobian, which serves to approximate the tangent space, plays an important role in learning the manifold.
Both VAE and the Jacobian have been dominant tools in the past few years for learning disentangled representations \citep{peebles2020hessian, gresele2021independent, rhodes2021local,wei2021orthogonal,zheng2022identifiability, reizinger2022jacobian, pan2023geometric}.

Independent PCA minimizes reconstruction error and is characterized by two assumptions:
\begin{enumerate}[topsep=1pt,noitemsep]
    \item the transformation is semi-orthogonal; and
    \item the sources are maximally statistically independent.
\end{enumerate}
The generalization of this to the nonlinear case, under a smoothness assumption, is straightforward:
\begin{enumerate}[topsep=1pt,noitemsep]
    \item the Jacobian is locally semi-orthogonal; and
    \item the sources are maximally statistically independent.
\end{enumerate}
In other words, in piecewise independent PCA the encoder Jacobian is locally semi-orthogonal around each point $\vx$; that is, there exists a neighbourhood $\mathcal{U}(\vx)$ such that
\begin{equation}
\mJ_e(\mW,\vx')^T \mJ_e(\mW,\vx') = \mI,
\quad \forall,\vx' \in \mathcal{U}(\vx).
\end{equation}
Similarly, for the decoder Jacobian,
\begin{equation}
\mJ_d(\mW,\vy') \mJ_d(\mW,\vy')^T = \mI,
\quad \forall \vy' \in \mathcal{U}(\vy).
\end{equation}
In the linear case, where $\vy = \vx\mW$, the Jacobian is $\mJ_e(\mW,\vx') = \mJ_d(\mW,\vy') ^T = \mW$.

\begin{figure}[t]
    \centering
    \begin{subfigure}[t]{0.32\textwidth}
        \centering
        \includegraphics[width=\linewidth]{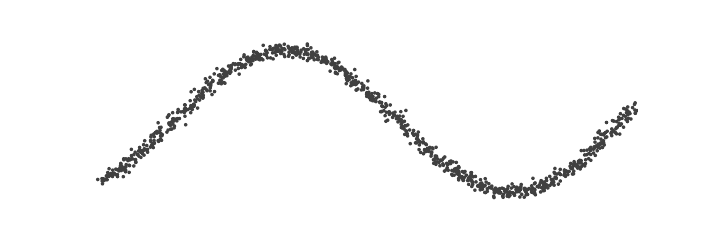}
        \caption{Points on a 1D manifold in 2D space.}
        \label{fig:pca-plain}
    \end{subfigure}\hfill
    \begin{subfigure}[t]{0.32\textwidth}
        \centering
        \includegraphics[width=\linewidth]{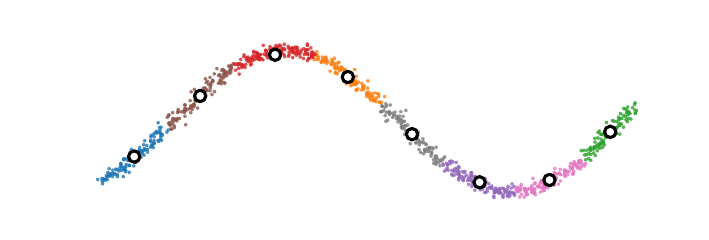}
        \caption{The manifold is split into partitions of local points.}
        \label{fig:pca-clusters}
    \end{subfigure}\hfill
    \begin{subfigure}[t]{0.32\textwidth}
        \centering
        \includegraphics[width=\linewidth]{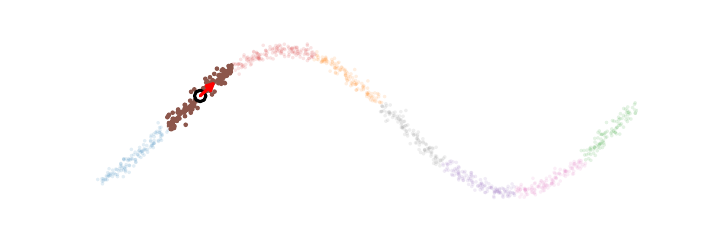}
        \caption{PCA is applied to one partition. The principal eigenvectors form an orthogonal basis of the tangent space.}
        \label{fig:pca-pca-highlight}
    \end{subfigure}
        \vspace{1em}

    \begin{subfigure}[t]{0.32\textwidth}
        \centering
        \includegraphics[width=\linewidth]{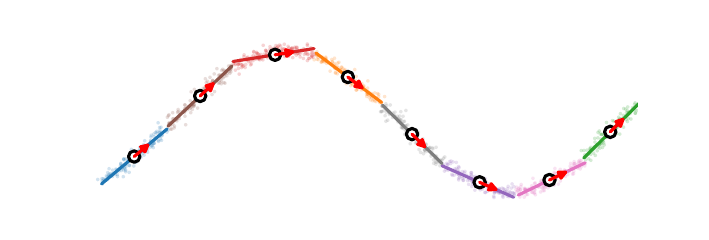}
        \caption{PCA applied locally on each partition, forming piecewise linear approximations.}
        \label{fig:pca-pca-clusters}
    \end{subfigure}\hspace{1em}
    \begin{subfigure}[t]{0.32\textwidth}
        \centering
        \includegraphics[width=\linewidth]{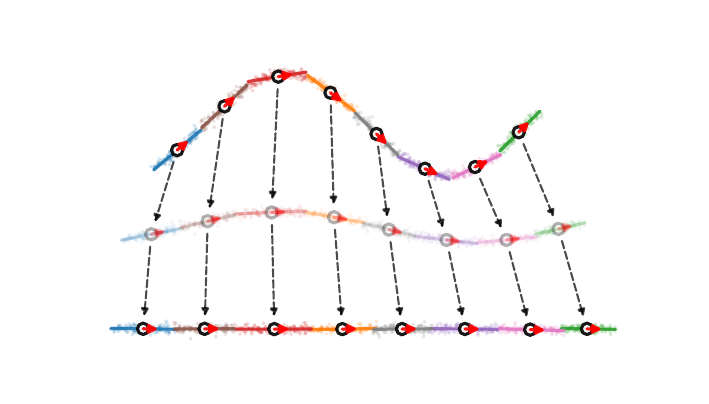}
        \caption{The final step is to rotate and translate all the local principal axes to align them to a single global axis. }
        \label{fig:pca-flatten}
    \end{subfigure}
    \caption{Piecewise PCA on a 1D manifold: the curve is partitioned (here with k-means), and the first principal direction of each partition is drawn at its centroid. The local principal directions approximate the local tangents. }
    \label{fig:manifold-1d-pca}
\end{figure}

Figure~\ref{fig:manifold-1d-pca} illustrates conceptually how to flatten a 1D manifold in a 2D space by applying piecewise PCA.

In the same way, single-level linear autoencoder applied on each partition would perform PCA. A deep autoencoder with proper regularization is simply one that allows for the sharing of parameters between the local linear autoencoders, assuming sufficient smoothness and boundary compatibility to link them.
We will elaborate all this in detail in a follow-up manuscript. 

\end{document}

\bibliography{references}

\appendix

\documentclass[../../main.tex]{subfiles}
\ifSubfilesClassLoaded{%
\externaldocument{../../out/main}%
}{}

\begin{document}

\section{Notation }

\begin{tabular}{ll}
\hline
\textbf{Symbol} & \textbf{Description}  \\
$\vx$ & $\vx \in \mathbb{R}^{1\times p}$  (row vector)  \\
$\rvx$ & $\rvx \in \mathbb{R}^{1\times p}$  (row random variable)  \\
$\vtheta\true$& True parameter \\
$\vtheta\opt$& Optimal parameter \\
$\vtheta_{*}$& Optimal parameter that maximizes statistical independence, subject to constraints \\
$\hat{\vtheta}$ or $\hat{\vtheta}_n$ &Empirical estimate \\ %
$\tilde{\vtheta}$ & Reconstructed variable \\ 
$\mSigmay^2$& $\mSigmay^2=\diag(\vsigma_y^2)$, where $\vsigma_y^2 = \Var(\rvy)$ \\
$\mSigma_*$ & Diagonal matrix whose entries are eigenvalues of the population covariance matrix \\
$\mC$ or $\mC_{\vx}$ & Population covariance matrix of $\rvx$, $\mC_{\vx} = \Exp{\rvx^T\rvx}$  \\ 
$\hat{\mC}$ or $\hat{\mC}_{\vx}$  &  Sample covariance matrix of $\rvx$, $\hat{\mC}_{\vx} = \frac{1}{n-1}\sum  \vx_i^T\vx_i$ 
\end{tabular}

\section{Maximum likelihood Example}

\subsection{Gaussian}

To illustrate how identifiability manifests in maximum likelihood estimation, consider the example of fitting a 2D Gaussian. For ease of illustration, let the variances be $\vsigma^2 = [s^2, 1]$. We reparameterize the covariance matrix as a function of the scale parameter $s$ and rotation angle $\theta$:
        \begin{align*}
\mC &= \mR(\theta)\mD( s)\mR(\theta)^T, \\
        \end{align*}
where 
\begin{align*}
  \mD( s) &= \begin{pmatrix}  s^2 & 0 \\ 0 & 1 \end{pmatrix}\ \ \text{and}\ \ \mR(\theta) = \begin{pmatrix} \cos\theta & -\sin\theta \\ \sin\theta & \cos\theta \end{pmatrix}.\\
\end{align*}
The resulting average log-likelihood takes the form:
\begin{align*}
  \frac1n\sum_{i=1}^n \ln p(\vx_i \mid \theta,  s)
&\propto -\frac1{2n} \sum_{i=1}^n \vx_i^\top C_{xx}^{-1} \vx_i - \ln s.
        \end{align*}
Figure \ref{fig:gaussian-maximum-likelihood} illustrates the likelihood surface for equal versus distinct variances, when fitting the Gaussian model to data from three different distributions (see Section \ref{sec:identifiability-and-optimization-landscape}).

\section{A note on the stationary-point analyses}
\label{ap:stationary-scope}
In the sections involving stationary point analyses, in particular as to the shape of the indeterminacies, we present \emph{heuristic derivations}, not formal proofs.
We assume that, at the stationary points, the solution is already of the form $\mW = \mE_*\mT$ with an indeterminacy $\mT = \mQ\mL\mR$, where $\mQ \in O(k)$, $\mL = \diag(l_1,\dots,l_k)$ with $l_1 \ge l_2 \ge \dots \ge l_k > 0$, and $\mR \in \mathrm{SO}(k)$.
We then use symmetry/consistency arguments, some of which are not fully rigorous, to identify plausible forms of $(\mQ,\mL,\mR)$.
We do not prove that all stationary points (or all global/local minima) lie in this parameterization or that they are reachable under gradient-based training.

In the case of linear PCA and the weighted subspace learning algorithm, rigorous proofs can be found in \citet{baldi1989neural} and \citet{oja1992principal}. In the case of independent PCA, a proof showing that independent components are stable stationary points can be found in \citet{hyvarinen1998independent}.

Under the assumption that a solution takes a given form, we derive analytically
for the regularized autoencoder the necessary first-order conditions for a
stationary point to exist.

We make use of the following result.

\begin{proposition}[Similarity between diagonal matrices]
\label{prop:diagonal-similarity}
Let $\mLambda_1,\mLambda_2 \in \mathbb{R}^{k\times k}$ be diagonal and let
$\mT \in GL(k)$. Assume without loss of generality that equal diagonal entries
of $\mLambda_1$ are adjacent, and let $\mathcal{I}_1,\ldots,\mathcal{I}_r$ be
the index sets of its distinct diagonal values. Then
\begin{equation} \label{eq:diagonal-similarity}
    \mLambda_1 = \mT \mLambda_2 \mT^{-1}
\end{equation}
if and only if there exist a permutation matrix $\mP$ and matrices
$\mT_\ell \in GL(|\mathcal{I}_\ell|)$ such that
\begin{equation}
    \mLambda_2 = \mP^T \mLambda_1 \mP
    \qquad \text{and} \qquad
    \mT = \mathrm{blockdiag}(\mT_1,\ldots,\mT_r)\,\mP.
\end{equation}
\end{proposition}

\begin{proof}
Suppose \eqref{eq:diagonal-similarity} holds. Similar matrices have the same
eigenvalues with the same algebraic multiplicities, so the diagonal entries of
$\mLambda_2$ are a permutation of those of $\mLambda_1$. Hence
$\mLambda_2 = \mP^T \mLambda_1 \mP$ for some permutation matrix $\mP$.
Substituting this into \eqref{eq:diagonal-similarity} gives
\begin{equation}
    \mLambda_1 = (\mT\mP^T)\, \mLambda_1\, (\mT\mP^T)^{-1},
\end{equation}
so $\mLambda_1 (\mT\mP^T) = (\mT\mP^T) \mLambda_1$. Writing
$\mLambda_1 = \mathrm{diag}(\lambda_1,\ldots,\lambda_k)$, the $(i,j)$-th entry
of this identity is
\begin{equation}
    (\lambda_i-\lambda_j)(\mT\mP^T)_{ij}=0.
\end{equation}
Thus $(\mT\mP^T)_{ij}=0$ whenever $\lambda_i\ne\lambda_j$, which means that
$\mT\mP^T = \mathrm{blockdiag}(\mT_1,\ldots,\mT_r)$. Since $\mT\mP^T$ is
invertible, so is each $\mT_\ell$. Right-multiplying by $\mP$ gives the stated
form of $\mT$.

Conversely, each block of $\mLambda_1$ is a multiple of the identity, so
$\mathrm{blockdiag}(\mT_1,\ldots,\mT_r)$ commutes with $\mLambda_1$. Since
$\mP\mLambda_2\mP^T = \mLambda_1$, the stated forms of $\mT$ and $\mLambda_2$
imply \eqref{eq:diagonal-similarity}.
\end{proof}

\paragraph{Special cases.}
If all diagonal entries are distinct, each block is $1\times 1$, so
$\mT=\mD\mP$ with $\mD$ an invertible diagonal matrix. Equivalently,
$\mT=\mP\mD'$, where $\mD'=\mP^T\mD\mP$ is also diagonal.

If the diagonal entries of $\mLambda_1$ and $\mLambda_2$ are ordered in the same
direction (both non-increasing or both non-decreasing), then
$\mLambda_1=\mLambda_2$ and we may take $\mP=\mI$, so
$\mT=\mathrm{blockdiag}(\mT_1,\ldots,\mT_r)$. If, in addition, the diagonal
entries are distinct, then $\mT$ is diagonal.

If $\mT=\mQ\in O(k)$, then $\mQ'=\mQ\mP^T$ is orthogonal, so each
$\mT_\ell \in O(|\mathcal{I}_\ell|)$. If, in addition,
$\mLambda_1=\mLambda_2$ has distinct entries, then $\mQ$ is a diagonal
matrix of sign flips, i.e. $\mQ=\mIpm$.

\begin{lemma}
\label{lem:spd-diagonal}
Let $\mM \in \mathbb{R}^{k\times k}$ be symmetric positive definite, let $\mL,\mD$
be invertible diagonal matrices, and let $\mU \in O(k)$ satisfy
$\mM\mL\mU = \mD$. Then $\mU = \mIpm$ and $\mM$ is diagonal.
\end{lemma}

\begin{proof}
Define $\mS = \mL\mM\mL$, which is symmetric positive definite. By assumption,
$\mS\mU = \mL\mD$, so $\mS = \mL\mD\mU^T$. Therefore
\begin{equation}
    \mS^2 = \mS\mS^T = (\mL\mD)^2.
\end{equation}
The unique positive definite square root of $(\mL\mD)^2$ is the diagonal matrix
$|\mL\mD|$, so $\mS = |\mL\mD|$. Hence $\mM = \mL^{-1}\mS\mL^{-1}$ is diagonal,
and $\mU = \mS^{-1}\mL\mD$ is diagonal. A diagonal orthogonal matrix has entries
$\pm 1$.
\end{proof}

\section{Subspace Learning Algorithm}
\label{ap:pca-ae-subspace}

The subspace learning algorithm \citetext{\citealp{oja1983subspace}; \citealp{williams1985feature} ; \citealp{oja1989neural}; \citealp[p.~134]{hyvarinen2000independent}}
was proposed as a generalization of Oja's single component neural learning algorithm \citep{oja1982simplified}.
The stochastic weight update has the following form:
\begin{align}
    \Delta\mW & = \vx^T\vx\mW-\mW(\mW^T\vx^T\vx\mW) \label{eq:subspace-update} \\
              & =\vx^T\vy-\mW\vy^T\vy. \label{eq:subspace-update-2}
\end{align}
It is derived by maximizing the variance (minimizing the negative of the variance) under an orthonormality constraint:
\begin{align}
    \mathcal{L}(\mW) =  \Exp{\ell(\mW)} & = -\frac{1}{2}\Exp{||\vx\mW||^2_2}            \\
                                        & \text{subject to } \mW^T\mW = \mI.  \nonumber
\end{align}
The variance maximizing term results in the gradient
\begin{equation}
    \frac{\partial \ell}{\partial  \mW} = - \vx^T\vy.
\end{equation}
Once combined with an orthonormalization update, this results in the following algorithm:
\begin{align}
    \mW_{(i+1)} & = \mW_{(i)} + \eta \vx^T\vx\mW_{(i)}                       \\
    \mW_{(i+1)} & \leftarrow \mW_{(i+1)}( \mW_{(i+1)}^T \mW_{(i+1)})^{-1/2},
\end{align}
where $\eta$ is the learning rate.
After expanding both equations as a power series of $\eta$ up to first order, and assuming $\mW_{(i)}^T\mW_{(i)} = \mI$, we obtain
\begin{align}
    \mW_{(i+1)}( \mW_{(i+1)}^T \mW_{(i+1)})^{-1/2} & \approx \mW_{(i+1)}(\mI -\frac{1}{2}(\mW_{(i+1)}^T \mW_{(i+1)} - \mI))                                                         \\
                                                   & = \big(\mW_{(i)} + \eta \vx^T\vx\mW_{(i)})(\mI - \eta \mW_{(i)}^T\vx^T\vx\mW_{(i)} + \mathcal{O}(\eta^2) \big)                 \\
                                                   & = \mW_{(i)} + \eta \vx^T\vx\mW_{(i)} - \eta \mW_{(i)}\mW_{(i)}^T\vx^T\vx\mW_{(i)} + \mathcal{O}(\eta^2).                       \\
                                                   & = \mW_{(i)} + \eta(\underbrace{ \vx^T\vx\mW_{(i)} - \mW_{(i)}\mW_{(i)}^T\vx^T\vx\mW_{(i)}}_{\Delta\mW}) + \mathcal{O}(\eta^2).
\end{align}
We have recovered Eq. \ref{eq:subspace-update}.
The additional term, $-  \mW\vy^T\vy$, is thus an orthonormalization term.

This exact same weight update can be obtained as the stochastic gradient of
\begin{align}
    \mathcal{L}(\mW) = \frac{1}{2}\Exp{||\vx[\mW]_{sg}\mW^T-\vx||^2_2}.
\end{align}

\paragraph*{Gradient}
\begin{equation}
    \frac{\partial \mathcal{L}}{\partial  \mW}= -\mC\mW + \mW\mW^T\mC\mW , 
\end{equation}
where $\mC = \Exp{\vx^T\vx}$.
\subsection{Stationary point}

(See note in Appendix~\ref{ap:stationary-scope}.)

Let $\mC = \Exp{\vx^T\vx} = \mE_*\mSigmays^2\mE_*^T$ and assume that $\mW = \mE_*\mQ\mL\mR$.
We have
\begin{align*}
    \vzero    & =\Exp{{\Delta\mW}}                                                                                                \\
              & = -\mC\mW + \mW\mW^T\mC\mW                                                                                        \\
              & =-\mE_*\mSigmays^2\mE_*^T\mE_*\mQ\mL\mR + \mE_*\mQ\mL\mR\mR^T\mL\mQ^T\mE_*^T\mE_*\mSigmays^2\mE_*^T\mE_*\mQ\mL\mR \\
              & =-\mE_*\mSigmays^2\mQ\mL\mR + \mE_*\mQ\mL^2\mQ^T\mSigmays^2\mQ\mL\mR                                              \\
              & = \mE_*(-\mI +\mQ\mL^2\mQ^T)\mSigmays^2\mQ\mL\mR                                                                 
\end{align*}
Excluding the trivial solution, we have
\begin{align*}
\vzero &= -\mI +\mQ\mL^2\mQ^T\\
  \iff\mL &=\mI, \quad\forall \mQ \in O(k), \forall \mR \in \mathrm{SO}(k)
\end{align*}
Since $\mQ\in O(k)$ and $\mR\in SO(k)$ are arbitrary, their product $\mQ\mR$ is simply another arbitrary orthogonal matrix. Relabelling $\mQ\mR$ as $\mQ$ , we obtain
\begin{equation*}
    \mW{\opt} =   \mE_*\mQ.
\end{equation*}
A rigorous proof can be found in \cite{baldi1989neural,oja1992principal}.

\section{Weighted subspace learning algorithm}
\label{ap:weighted-subspace-learning-algorithm}
As originally proposed  \citep{oja1992principal,oja1992principal3,xu1993least}, the weight update takes the form
\begin{align}
    \Delta\mW & =\vx^T\vy-\mW\vy^T\vy\mLambda
    \qquad\text{ or }\qquad  \Delta\mW  =\vx^T\vy\mLambda-\mW\vy^T\vy, \label{eq:weighted-subspace-algorithm-update}
\end{align}
where $\mLambda = \diag(\lambda_1, ..., \lambda_k)$ is a non-trainable diagonal matrix such that $1 \geq \lambda_1 > ... > \lambda_k > 0$.

To write the second form as a loss,  we redefine $\mLambda :=\mI-\mLambda$, such that $1 >\lambda_1 > ... > \lambda_k \geq 0$ resulting in an equivalent formulation
\begin{align}
    \Delta\mW & =\vx^T\vy(\mI-\mLambda)-\mW\vy^T\vy = (\vx^T\vy-\mW\vy^T\vy) - \vx^T\vy\mLambda.
\end{align}
This weight update can be obtained as the stochastic gradient of
\begin{align}
    \mathcal{L}(\mW) = \frac{1}{2}\Exp{||\vx[\mW]_{sg}\mW^T-\vx||^2_2 + ||\vx\mW\mLambda^{1/2}||^2_2}.
\end{align}

\paragraph*{Gradient}
\begin{equation}
    \frac{\partial \mathcal{L}}{\partial  \mW}= - \mC\mW +  \mW\mW^T\mC\mW + \mC\mW\mLambda
\end{equation}

\subsection{Stationary point}

(See note in Appendix~\ref{ap:stationary-scope}.)

At the stationary point, we have
\begin{align*}
    \vzero & = -\mC\mW + \mW\mW^T\mC\mW + \mC\mW\mLambda                                                                   \\
           & = \mE_*(\mQ\mL^2\mQ^T\mSigmays^2\mQ\mL- \mSigmays^2\mQ\mL)\mR  +\mE_*\mSigmays^2\mE_*^T\mE_*\mQ\mL\mR\mLambda \\
           & = \mE_*(\mQ\mL^2\mQ^T\mSigmays^2\mQ\mL- \mSigmays^2\mQ\mL)\mR  +\mE_*\mSigmays^2\mQ\mL\mR\mLambda             \\
           & = \mE_*\big(-\mSigmays^2\mQ\mL\mR(\mI-\mLambda) + \mQ\mL^2\mQ^T\mSigmays^2\mQ\mL\mR\big) \\
             & = \mE_*\mQ\big(-\mQ^T\mSigmays^2\mQ\mL\mR(\mI-\mLambda) + \mL^2\mQ^T\mSigmays^2\mQ\mL\mR\big)
\end{align*}
Let $\mA = \mQ^T\mSigmays^2\mQ\mL\mR$. Supposing $\mL$ has non-zero entries, it is invertible, and, after rearranging, we obtain
\begin{align*}
    (\mI-\mLambda) = \mA^{-1}\mL^2\mA.
\end{align*}
This means $(\mI-\mLambda)$ and $\mL^2$ are similar. Since both are ordered and $\mLambda$ distinct, then Proposition~\ref{prop:diagonal-similarity} implies that $\mA=\mD$ is an invertible diagonal matrix, and  $ \mL^2 = \mI-\mLambda$. 
Hence $\mM\mL\mR=\mD$, where $\mM=\mQ^T\mSigmays^2\mQ$, and Lemma~\ref{lem:spd-diagonal} shows that $\mM$ is diagonal and $\mR=\mIpm$. It follows that  $\mQ$ is block orthogonal, i.e. $\mQ = \mQ_s = \mIpm\mR_s$.
Thus, we obtain 
\begin{equation}
    \mW{\opt} = \mE_*\mIpm\mR_s( \mI-\mLambda)^{1/2}.
\end{equation}

A rigorous proof is provided in \citet{oja1992principal}.

\section{Nonlinear $\sigma$-PCA}
\label{ap:nonlinear-sigma-pca}

The stochastic gradient of the loss in Eq.~\ref{eq:npca-loss-main} is
\begin{align}
    \frac{\partial\ell_{\text{NLPCA}}}{\partial  \mW}
     & = \vx^T(h(\vy\mSigmay^{-1}) \mSigmay \mW^T\mW   -\vy) \odot h'(\vy\mSigmay^{-1}).  \label{eq:nlpca-main-loss-gradient-2}
\end{align}
By taking its negative, the corresponding stochastic weight update is
\begin{align}
     & \Delta\mW  \propto \Big(\underbrace{\vx^T\vy-\vx^T h(\vy\mSigmay^{-1}) \mSigmay \overbrace{\mW^T\mW}^{\text{orthogonality}}}_{\text{contrast residual}}\Big) \odot \underbrace{h'(\vy\mSigmay^{-1})}_{\text{scale}}.
\end{align}
We can recognize two main forces: a contrast residual term and an orthogonalization term. The latter does not enforce orthonormality, which is why a unit norm constraint is required after applying the update:\footnote{Differentiable weight normalization by substituting $\mW$ with $\mW/||\mW||_{2,\text{col}}$ can also be used.}
\begin{align}
    \mW      & \leftarrow \mW + \Delta\mW                                \\
    \mW[:,j] & \leftarrow \mW[:,j]/||\mW[:,j]||_2,  \forall j \nonumber.
\end{align}

This suggests we can devise an alternative formulation where the two are decoupled in the form of
\begin{equation}
    \cL_\text{NLPCA}(\mW) =  \cJb(\mW)+\mathcal{J}_\text{orth}(\mW).
\end{equation}
One set of choice that will allow us to relate it most to the regularized autoencoder is
\begin{align}
    \cJb(\mW)                    & = \Exp{\jayb(\mW)} =                     \frac{1}{2}\Exp{||h(\vy\mSigmay^{-1})\mSigmay -  [\vy]_{sg} ||^2_2}, \quad \\
    \mathcal{J}_\text{orth}(\mW) & =   \frac{1}{2}\Exp{||[\vx\mW]_{sg}-[\vx\mW\mW^T]_{sg}\mW||^2_2}.
\end{align}
The loss consists of two terms operating in the latent space: a nonlinear criterion, $\cJb(\mW)$, and an orthogonalization term, $\mathcal{J}_\text{orth}(\mW)$.
Those familiar with blind convolution \citep{lambert1996multichannel,haykin1996adaptive}, the ancestor of many ideas used in ICA \citep[p.~252, p.~357]{hyvarinen2000independent}, can note that the first term is merely a generalization of the Bussgang criterion, $\frac{1}{2}\Exp{||h(\vy) -  \vy ||^2_2}$.

The corresponding gradients are
\begin{align}
    \frac{\partial \jayb}{\partial \mW}            & =  \vx^T(h(\vy\mSigmay^{-1})\mSigmay -  \vy) \odot h'(\vy\mSigmay^{-1}) \\
    \frac{\partial \jay_\text{orth}}{\partial \mW} & =   \mW\vy^T\vy(\mW^T\mW-\mI).
\end{align}
If $h(y) = a\tanh(y/a)$, then
\begin{align*}
    (h(y) -  y) \odot h'(y) & =     (a\tanh(y/a)-y)(1 - \tanh^2(y/a)) \\ & = \big(- \tanh^3(y/a) + y\tanh^2(y/a)+ a\tanh(y/a)\big) - y \\
                            & = h_2(y) - y
\end{align*}
and we can express the loss in a form that allows direct comparison with the regularized autoencoder:
\begin{equation}
   \frac{\partial\ell}{\partial  \mW} = \vx^T(h_2(\vy\mSigmay^{-1})\mSigmay -  \vy)          +  \mW\vy^T\vy(\mW^T\mW-\mI).
\end{equation}

\section{Regularized tied autoencoder}
\label{ap:stationary-point}

The regularized autoencoder loss (Eq. \ref{eq:rec-loss-with-prior}), with the encoder contribution omitted, is
\begin{align}
    \cL_{\text{RAE}}(\mW) = \Exp{\ell(\mW)} = \frac{1}{2}\Exp{||\vx - \vx[\mW]_{sg}\mW^T||^2_2} + \beta\Exp{g(\vx\mW\mSigmay^{-1})\mSigmay\mLambda_w\mathbf{1}^T},
\end{align}
where $\mSigmay = \diag(\sqrt{\Var([\vx\mW]_{sg}}))$.
Its stochastic gradient is
\begin{align}
    \frac{\partial\ell}{\partial  \mW} & =   -\vx^T \vx\mW+\mW\mW^T\vx^T\vx\mW +\beta \vx^Th(\vy\mSigmay^{-1})\mLambda_w ,
\end{align}
and its corresponding gradient is
\begin{align}
    \pdrv{\cL_\text{RAE}}{\mW} & =   -\mC\mW+\mW\mW^T\mC\mW +\beta \Exp{\vx^Th(\vy\mSigmay^{-1})\mLambda_w\big}.
\end{align}

\subsection{Stationary point}
\label{ap:reg-stationary-point-nonlinear}

(See note in Appendix~\ref{ap:stationary-scope}.)

\subsubsection{Likely form of indeterminacy}
We assume that the solution at the stationary point is of the form $\mE_*\mT$, where $\mT = \mQ\mL\mR$, but we do not make any assumptions on the convergence to this solution.
Let $\vx = \vy_*\mE_*^T$, $\mC = \Exp{\vx^T\vx} = \mE_*\mSigmays^2\mE_*^T$ of rank $k$, $\mW = \mE_*\mQ\mL\mR$, and $\vy = \vx\mW =\vy_*\mQ\mL\mR $, where $\mQ \in O(k)$, $\mL = \diag(l_1,...,l_k)$ and $\mR \in \mathrm{SO}(k)$.
At the stationary point, we have
\begin{align*}
    \vzero & =\pdrv{\cL_\text{RAE}}{\mW}                                                                                                                                             \\
           & = -\mC\mW + \mW\mW^T\mC\mW + \beta \Exp{\vx^Th(\vx\mW\mSigmay^{-1})\mLambda_w\big}                                                                                      \\
           & =-\mE_*\mSigmays^2\mE_*^T\mE_*\mQ\mL\mR + \mE_*\mQ\mL\mR\mR^T\mL\mQ^T\mE_*^T\mE_*\mSigmays^2\mE_*^T\mE_*\mQ\mL\mR  + \beta \Exp{\vx^Th(\vy\mSigmay^{-1})\mLambda_w\big} \\
           & =-\mE_*\mSigmays^2\mQ\mL\mR + \mE_*\mQ\mL^2\mQ^T\mSigmays^2\mQ\mL\mR  + \beta \Exp{\vx^Th(\vy\mSigmay^{-1})\mLambda_w\big}                                              \\
           & = \mE_*\Big((-\mI +\mQ\mL^2\mQ^T)\mSigmays^2\mQ\mL\mR  + \beta\Exp{\vy_*^Th(\vy_*\mQ\mL\mR\mSigmay^{-1})\mLambda_w\big} \Big)
\end{align*}
Assuming $h$ is antisymmetric and component-wise, rearranging gives
\begin{align}
         & \vzero  = \mQ(-\mI +\mL^2)\mQ^T\mSigmays^2\mQ\mL\mR  + \beta\Exp{\vy_*^Th(\vy_*\mQ\mL\mR\mSigmay^{-1})\mLambda_w\big}  \\
    \iff & \mQ(\mI -\mL^2)\mQ^T  = \beta\Exp{\vy_*^Th(\vy_*\mQ\mL\mR\mSigmay^{-1})\mLambda_w\big}\mR^T\mL^{-1}\mQ^T\mSigmays^{-2}
\end{align}
As the left term is symmetric, so must be the right term.
Let ${\mA = \beta\Exp{\vy_*^Th(\vy_*\mQ\mL\mR\mSigmay^{-1})\mLambda_w\big}\mR^T\mL^{-1}\mQ^T}$. The symmetry condition for the right term results in
\begin{align*}
    &\mA\mSigmays^{-2} = \mSigmays^{-2}\mA^T\\
\iff& \mSigmays\mA\mSigmays^{-1} = \mSigmays^{-1}\mA^T\mSigmays
\end{align*}
The only form of $\mA$ that satisfies this is
\begin{equation*}
    \mA=  \mSigmays^{-1}\mM\mSigmays,
\end{equation*}
where $\mM = \mM^T$. 

Suppose that the function $h$ is such that $\mA_h = \Exp{\vy_*^Th(\vy_*\mQ\mL\mR\mSigmay^{-1})\mLambda_w\big}$ is non-symmetric in every off-diagonal entry, that is $\mA_h[i,j]\neq \mA_h[j,i], \forall i \neq j$, then the only form  $\mA$ can take is a diagonal with permutation.
In such a case we obtain $\mQ = \mP_s\mIpm$ and $\mR = \mI$, resulting in 
\begin{equation}
    \mW\opt = \mE_*\mP_s\mIpm\mL.
\end{equation}

\subsubsection{Condition for optimal solution}
Suppose $\mW\opt = \mE_*\mP_s\mIpm\mL$. Substituting into the stationary point, we obtain
\begin{align*}
    \vzero       & = \mE_*\Big(-\mSigmays^2\mL\mP_s\mIpm + \mSigmays^2\mL^3\mP_s\mIpm  + \beta\mLambda_w\Exp{\vy_*^Th(\vy_*\mP_s\mIpm\mL\mSigmay^{-1})} \Big) \\
                 & =\mE_*\mSigmays^2\Big( -\mL +\mL^3  + \beta\mLambda_w\mSigmays^{-2}\Exp{\vy_*^T h(\vy_*\mL\mSigmay^{-1})} \Big) \mP_s\mIpm                 \\
    \iff  \vzero & = \mL^3 -\mL  + \beta\mLambda_w\mSigmays^{-2}\Exp{\vy_*^T h(\vy_*\mL\mSigmay^{-1})}
\end{align*}
Noting that at the stationary point we have $\mSigma_y=\mSigmays\mL$.
 Let 
 \begin{equation}
 \mLambda_h = \Exp{\vy_*^T h(\vy_*\mL\mSigmay^{-1})}  = \Exp{\vy_*^T h(\vy_*\mSigmays^{-1})}.
 \end{equation}
  We obtain
\begin{equation}
  \boxed{\vzero  = \mL^3 -\mL  + \beta\mLambda_w\mSigmays^{-2}\mLambda_h}
\end{equation}
\subsubsection{The condition on $\beta$ based on different values of \texorpdfstring{$\mLambda_w$}{Lambda w}  }

\paragraph{Case 1: $\mLambda_w=\mI$}
Assuming $\mLambda_w=\mI$, we obtain the following cubic equation:
\begin{equation}
    \vzero = \mL^3 -\mL   + \beta \mSigmays^{-2}\mLambda_h. \label{ap:eq:cubic-subspace}
\end{equation}
Solving for a positive discriminant,  and given that $\beta > 0 $ and $\mLambda_h$ has positive entries, we obtain
\begin{align}
    \vzero               & < -(27 \beta^2\mSigmays^{-4}\mLambda_h^2 - 4)                                               \\
    \iff  \vzero & < \boxed{|\beta|\mI <  \frac{2}{3\sqrt{3}}\mSigmays^{2}\mLambda_h^{-1}.} \label{eq:rae-beta-case1}
\end{align}
Thus for a solution to exist, $\beta$ needs to satisfy the above inequality.

The value of $\mL$ can be obtained numerically by computing $\colnorm{\mW}$.
To solve analytically for $\mL$, we require the roots of the cubic equation\footnote{Based on Cardano's method, the discriminant of a depressed cubic $t^3+pt+q$ is $\Delta=-(4p^3+27q^2)$, with roots expressed as $  r^3 = -\frac{q}{2}\pm\sqrt{\frac{q^2}{4}+\frac{p^3}{27}}$.}; however, as the expressions for the roots are algebraically involved and not informative for our purposes, we omit their explicit derivation here -- leaving that pleasure to the motivated reader.

Nonetheless, simpler expressions for $\mL$ can be derived by setting either  $\mLambda_w = \mL$ or  $\mLambda_w = \mL^{-1}$, each of which reduces the cubic equation to a quadratic. These cases are more tractable, and we provide the corresponding derivations below.

\paragraph{Case 2: $\mLambda_w = \mL$}
In this case, the equation becomes
\begin{align}
    \vzero & =  \mL\big(-\mI +\mL^2  + \beta\mSigmays^{-2}\mLambda_h).
\end{align}
Excluding the trivial solution $\mL = \vzero$, this reduces to
\begin{equation}
    \mL^2  = \mI -  \beta \mSigmays^{-2}\mLambda_h,
\end{equation}
which is a much simpler quadratic equation.
This has a solution when
\begin{equation}
    \boxed{ \beta\mI < \mSigmays^{2}\mLambda_h^{-1},}
\end{equation}
with
\begin{equation}
    \mL  = (\mI -  \beta \mSigmays^{-2}\mLambda_h)^{1/2}.
\end{equation}

\paragraph{Case 3: $\mLambda_w = \mL^{-1}$}
In this case, we obtain
\begin{align}
    \vzero & =   \mL^3 -\mL  + \beta\mL^{-1}\mSigmays^{-2}\mLambda_h.
\end{align}
Assuming $\mL \neq \vzero$, this is equivalent to
\begin{equation}
    \vzero  =   \mL^4 -\mL^2  + \beta\mSigmays^{-2}\mLambda_h,
\end{equation}
a biquadratic equation, which has for a discriminant
\begin{equation}
    \Delta = \sqrt{\mI-4\beta\mSigmays^{-2}\mLambda_h}.
\end{equation}
Solving for a positive discriminant, we obtain
\begin{equation}
    \boxed{\vzero<\beta\mI<\frac{1}{4}\mSigmays^{2}\mLambda_h^{-1},}
\end{equation}
with
\begin{equation}
    \mL^2 =\frac{1}{2}(\mI\pm \sqrt{\mI-4\beta\mSigmays^{-2}\mLambda_h}).
\end{equation}

The scalar $\beta$ needs to satisfy the inequalities for all the components, meaning that it should be upper-bounded by the smallest non-zero component:
\begin{equation}
    0 <   \beta <  \frac{1}{4}\min_j\big((\vsigma_{y_*}^{2}\odot\vlambda_h^{-1})_j\big).
\end{equation}

\subsubsection{Examples with different distribution types}

Let us now see what we obtain when we substitute concrete choices of $g$ for the three distribution types.
For each case, we compute its derivative $h = g'$, evaluate $\mLambda_h  = \Exp{\vy_*^T h(\vy_*\mSigmays^{-1})}$, and substitute the result into the general inequality on $\beta$.
We carry out the computation in detail for a sub-Gaussian case; the remaining cases follow by the same steps, and all results are collected in Table~\ref{tab:beta-bounds}.

Let $g(y) = \frac13|y|^3$, then $h(y) = \sign(y)y^2$. We obtain

\begin{align}
\mLambda_h = \Exp{\vy_*\odot h(\vy_*\mSigmays^{-1})} = \Exp{\vy_*\odot \vy_*^2\odot\sign(\vy_*)\mSigmays^{-2}}= \Exp{|\vy_*|^3}\mSigmays^{-2}.
\end{align}
Substituting into the $\beta$ inequalities from the previous section yields
\begin{equation}
    \vzero  < \beta\mI  < c(\mLambda_w) \cdot\diag\big(\Exp{|\vy_*|^3}^{-1}\big)\mSigmays^{4}
, \quad \text{where} \quad
    c(\mLambda_w)  =  \begin{cases}
        \frac{2}{3\sqrt{3}} & \text{if }    \mLambda_w=\mI       \\
        1                     & \text{if }  \mLambda_w= \mL        \\
        \frac{1}{4}            & \text{if }   \mLambda_w= \mL^{-1}.
    \end{cases}
\end{equation}

The other choices of $g$ are handled analogously; the resulting
$\mLambda_h$ and the corresponding upper bounds on $\beta\mI$ are
summarized in Table~\ref{tab:beta-bounds}. In all cases the constant is
\begin{equation}
    c(\mLambda_w) =
        \begin{cases}
            \frac{2}{3\sqrt{3}} & \text{if } \mLambda_w = \mI \\
            1                   & \text{if } \mLambda_w = \mL \\
            \frac{1}{4}         & \text{if } \mLambda_w = \mL^{-1}.
        \end{cases}
\end{equation}

\begin{table}[htbp]
    \centering
    \begin{tabular}{llll}
        \toprule
        Distribution & $g(y)$ & $h(y)=g'(y)$ & Upper bound on $\beta\mI$ \\
        \midrule
        Gaussian           & $\tfrac12 y^2$           & $y$                     &
            $c(\mLambda_w)\,\mSigmays$ \\
                    \addlinespace
        Super-Gaussian (i) & $|y|$                    & $\sign(y)$              &
            $c(\mLambda_w)\diag\big(\Exp{|y_*|}^{-1}\big)\mSigmays^{2}$ \\
                    \addlinespace
        Sub-Gaussian (i) & $\tfrac13 |y|^3$          & $\sign(y)\,y^2$         &
            $c(\mLambda_w)\diag\big(\Exp{|y_*|^3}^{-1}\big)\mSigmays^{4}$ \\
                    \addlinespace
        Super-Gaussian (ii) & $\tfrac12 y^2 + |y|$    & $y + \sign(y)$          &
            $c(\mLambda_w)\big(\mSigmays + \diag(\Exp{|y_*|})\big)^{-1}\mSigmays^{2}$  \\
                  \addlinespace
        Sub-Gaussian (ii) & $\tfrac12 y^2 - |y|$      & $y - \sign(y)$          &
            $c(\mLambda_w)\big(\mSigmays - \diag(\Exp{|y_*|})\big)^{-1}\mSigmays^{2}$ \\
        \bottomrule
    \end{tabular}
        \caption{Admissible ranges of $\beta$ for different functions $g$ corresponding to different distribution types. In all cases we have
    $\vzero < \beta\mI <$ the upper bound.}
    \label{tab:beta-bounds}
\end{table}

\paragraph{Practical estimation of $\beta$}

We do not know what the true components of $\vy_*$ are, but we can, nonetheless, use their estimate. At the stationary point, we have
\begin{equation}
    \mLambda_h=\Exp{\vy_*\odot h(\vy_*\mSigmays^{-1})\big} =\Exp{\mIpm\mP_s \mL^{-1}\vy\odot h(\vy\mL^{-1}\mP_s\odot\mIpm\mSigmays^{-1})\big} =  \Exp{(\vy\mL^{-1})\odot h(\vy\mL^{-1}\mSigmay^{-1})\big}.
\end{equation}
This relationship does not necessarily hold outside the stationary point, but it provides a good estimate.
We also know that  $\mL = \colnorm{\mW}$. Therefore, we can use\footnote{Note the use of the stop gradient to avoid introducing additional gradient terms.}  
$$\tilde{y}_j = [\frac{\vx\mW[:,j]}{||\mW[:,j]||_2}]_{sg}.$$ Suppose $\mLambda_w = \mI$. The other cases can be easily derived. The estimate for the inequality on $\beta$ becomes
\begin{equation}
    0 <   \beta <  \underbrace{\frac{2}{3\sqrt{3}}}_{\approx0.38}\min_j\frac{\Exp{\tilde{y}_j^2}}{\Exp{\tilde{y}_jh(\tilde{y}_j/\sigma_{*j})\big}}.
\end{equation}

\section{Regularized tied autoencoder with encoder contribution}
\label{ap:rae-encoder-contrib}

Let us reconsider the loss with the encoder contribution:
\begin{align}
    \cL_{\text{RAE}}(\mW) = \Exp{\ell(\mW)} = \frac{1}{2}\Exp{||\vx - \vx\mW\mW^T||^2_2} +\beta\Exp{g(\vx\mW\mSigmay^{-1})\mLambda_w\mathbf{1}^T}.
\end{align}
Its stochastic gradient is
\begin{align}
    \frac{\partial \ell}{\partial \mW}   =     \underbrace{\vx^T\vy(\mW^T\mW-\mI)}_{\substack{\text{encoder} \\ \text{ contribution}}}  +  \underbrace{(\vx\mW\mW^T-\vx)^T \vy}_{\substack{\text{decoder} \\ \text{ contribution}}} +  \underbrace{\beta \vx^Th(\vy\mSigmay^{-1})\mLambda_w}_{\substack{\text{regularizer term} \\ \text{}}}.
\end{align}
At the stationary point, we have
\begin{align*}
    \vzero & = \Exp{  \frac{\partial \ell}{\partial \mW}}                                                                                                                             \\
            & = (\mC\mW\mW^T\mW - \mC\mW) + (\mW\mW^T\mC\mW -\mC\mW) + \beta \Exp{\vx^Th(\vx\mW\mSigmay^{-1})\mLambda_w\big}                                                           
\end{align*}
By substituting with the identifiable form, we obtain
\begin{align}
    \vzero & = \mE_*\Big(-2\mSigmays^2\mP_s\mIpm\mL + \mSigmays^2\mL^3\mP_s\mIpm +\mL^3\mSigmays^2\mP_s\mIpm  + \beta\Exp{\vy_*^Th(\vy_*\mP_s\mIpm\mL\mSigmay^{-1})\mLambda_w} \Big) \\
           & = \mE_*\mSigmays^2\Big(-2\mL + 2\mL^3  + \beta\mSigmays^{-2}\Exp{\vy_*^Th(\vy_*\mSigmays^{-1})} \Big)\mP_s\mIpm.
\end{align}
We arrive at the cubic equation
\begin{equation}
    \vzero =  -\mL +\mL^3  + \frac{\beta}{2}\mLambda_w\mSigmays^{-2}\mLambda_h.
\end{equation}
If we substitute $\beta'=\frac{\beta}{2}$, then we obtain the exact same equation as Eq. \ref{ap:eq:cubic-subspace}, where we omitted the encoder contribution.

\section{Untied autoencoder}
\label{ap:untied-sparse-ae}

Consider the following untied autoencoder with the following loss
\begin{align}
\cL(\mW_e, \mW_d)     = \frac{1}{2}\Exp{||\vx - \vx\mW_e\mW_d^T||^2_2} +\beta\Exp{  g(\vx\mW_e \mSigmay^{-1}) \mSigmay\mLambda_w\mathbf{1}^T}  + \frac{\alpha^2}{2}||\mW_d||^2_F  + \frac{\gamma^2}{2}||\mW_e||^2_F,
\end{align}
where $\alpha^2$ and $\gamma^2$ are both scalars.

This loss is derived from
\begin{equation}
    p(\mW_e,\mW_d|\vx,\vy,\vxr ) \propto p(\vxr |\vy,\vx,\mW_e,\mW_d)p(\vy|\vx,\mW_e)p(\mW_e)p(\mW_d),
\end{equation}
where
\begin{align*}
    p(\vy|\mW_e,\vx)                 & \propto e^{- g(\vy\mSigmay^{-1})\vbeta^T } \\
    p(\vxr |\vy,\vx,\mW_e,\mW_d) & =\mathcal{N}( \vxr |\vx,\mI)  \\
    p(\mW_d)                         & =\prod \mathcal{N}(0,\alpha^{-2}) \\
    p(\mW_e)                         & =\prod \mathcal{N}(0,\gamma^{-2})
\end{align*}
\subsubsection*{Stochastic gradients}
\begin{align}
    \frac{\partial \ell}{\partial \mW_e} & =    \vx^T\vx\mW_e\mW_d^T\mW_d-\vx^T\vx\mW_d  + \beta \vx^Th(\vx\mW_e\mSigmay^{-1})\mLambda_w + \gamma^2\mW_e \\
    \frac{\partial \ell}{\partial \mW_d} & =\mW_d \mW_e^T\vx^T\vx\mW_e - \vx^T\vx\mW_e + \alpha^2\mW_d
\end{align}

\subsubsection*{Gradients}
\begin{align}
    \frac{\partial \mathcal{L}}{\partial  \mW_e} =  \Exp{\frac{\partial \ell}{\partial \mW_e}} & =  \mC\mW_e\mW_d^T\mW_d- \mC\mW_d + \beta \Exp{\vx^Th(\vx\mW_e\mSigmay^{-1})\mLambda_w }  + \gamma^2\mW_e \\
    \frac{\partial \mathcal{L}}{\partial  \mW_d}=  \Exp{\frac{\partial \ell}{\partial \mW_d}}  & = \mW_d \mW_e^T\mC\mW_e - \mC\mW_e + \alpha^2\mW_d
\end{align}

\subsection{Stationary points}

(See note in Appendix~\ref{ap:stationary-scope}.)

At the stationary points, we have
\begin{align}
    \frac{\partial \mathcal{L}}{\partial  \mW_e}  = \vzero\qquad \text{and}\qquad \frac{\partial \mathcal{L}}{\partial  \mW_d}  =\vzero.
\end{align}
Let $\mW_e = \mE_*\mQ\mL_e\mR$ and $\mW_d = \mE_*\mQ\mL_d\mR$, then, solving for the encoder stationary point, we obtain

\begin{align}
    \vzero      & =\frac{\partial \mathcal{L}}{\partial  \mW_e}                                                                                                                   \\
                & = \mE_*\Big(\mSigmays^2\mQ\mL_e\mL_d^2\mR-\mSigmays^2\mQ\mL_d\mR + \beta \Exp{\vy_*^Th(\vx \mE_*\mQ\mL_e\mR\mSigmay^{-1})\mLambda_w + \gamma^2\mQ\mL_e\mR \Big} \\
                & = \mE_*\Big(\mSigmays^2\mQ\mL_d(\mL_e\mL_d-\mI) + \gamma^2\mQ\mL_e+ \beta \Exp{\vy_*^Th(\vx \mE_*\mQ\mL_e\mR\mSigmay^{-1})\mLambda_w\mR^T \Big}\mR              \\
    \iff \vzero & = \mSigmays^2\mQ\mL_d(\mL_e\mL_d-\mI) + \gamma^2\mQ\mL_e + \beta \Exp{\vy_*^Th(\vx \mE_*\mQ\mL_e\mR\mSigmay^{-1})\mLambda_w\mR^T\big}
\end{align}

For the decoder stationary point, we have
\begin{align}
    \vzero & =\frac{\partial \mathcal{L}}{\partial  \mW_d}                                            \\
           & = \mE_*\Big((\mQ\mL_d\mL_e\mQ^T - \mI)\mSigmays^2\mQ\mL_e + \alpha^2\mQ\mL_d  \Big) \mR.
\end{align}
Given that the indeterminacy $\mR$ easily factors out, the decoder is not able to eliminate it.

Suppose $\alpha = 0$ and $\gamma = 0$, then we can also factor out $\mQ$:
\begin{align}
    \vzero           & = \mE_*(\mQ\mL_d\mL_e\mQ^T - \mI) \mSigmays^2\mQ\mL_e\mR \\
    \iff  \vzero     & = \mQ\mL_d\mL_e\mQ^T - \mI                               \\
    \iff       \mL_e & = \mL_d^{-1}, \quad \forall \mQ, \forall\mR.
\end{align}
Substituting back into the encoder stationary point, we obtain
\begin{align}
    \vzero & =  \beta \Exp{\vy_*^Th(\vy_*\mQ\mL_e\mR\mSigmay^{-1})\mLambda_w\big} ,
\end{align}
which implies that
\begin{equation}
    \mL_e \to \vzero \qquad \text{and}\qquad \mL_d \to \infty.
\end{equation}

Without including the decoder regularizer, there is no valid solution.

Let $\alpha > 0$, then we have
\begin{align}
    \vzero & =\frac{\partial \mathcal{L}}{\partial  \mW_d}                                                                             \\
           & = \mE_*\mQ\mL_d\Big((\mL_e - \mL_d^{-1})\mQ^T\mSigmays^2\mQ\mL_e + \alpha^2\mI  \Big) \mR                                 \\
           & = \mE_*\mQ\mL_d(\mL_e - \mL_d^{-1})\Big(\mQ^T\mSigmays^2\mQ + \alpha^2(\mL_e - \mL_d^{-1})^{-1}\mL_e^{-1}  \Big)\mL_e \mR \\
    \iff   & \mQ^T\mSigmays^2\mQ = -\alpha^2(\mL_e - \mL_d^{-1})^{-1}\mL_e^{-1}
\end{align}

Similar to a diagonal matrix, so $\mQ = \mR_s\mIpm$.
\begin{align}
    \vzero                & =  \mSigmays^2 +\alpha^2(\mL_e - \mL_d^{-1})^{-1}\mL_e^{-1} \\
    \vzero                & =  \mL_e^2 - \mL_d^{-1}\mL_e +\alpha^2\mSigmays^{-2}        \\
    \iff    \mL_d & =  \mL_e(\mL_e^2 +\alpha^2\mSigmays^{-2})^{-1} \label{eq:untied-le-ld}
\end{align}
Substituting $\mQ = \mR_s\mIpm$ into the encoder stationary point, we obtain
\begin{align}
    \vzero & = \mSigmays^2 \mR_s\mIpm\mL_d(\mL_e\mL_d-\mI) + \gamma^2 \mR_s\mIpm\mL_e + \beta \Exp{\vy_*^Th(\vy_* \mR_s\mIpm\mL_e\mR\mSigmay^{-1})\mLambda_w\big}\mR^T              \\
           & = \Big(\mSigmays^2\mL_d(\mL_e\mL_d-\mI) + \gamma^2\mL_e + \beta \Exp{\vy_*^Th(\vy_* \mR_s\mIpm\mL_e\mR\mSigmay^{-1})\mLambda_w\big} \mR^T \mIpm\mR_s^T\Big) \mR_s\mIpm 
\end{align}

Since $\mR$ cannot factor out of the nonlinear function, and we have the left term equal to a diagonal in
\begin{equation}
    \beta \Exp{\vy_*^Th(\vy_* \mR_s\mIpm\mL_e\mR\mSigmay^{-1})\mLambda_w\big} \mR^T \mIpm\mR_s^T = -\mSigmays^2\mL_d(\mL_e\mL_d-\mI)  \gamma^2\mL_e,
\end{equation}
then the left term must be a diagonal, too.
The indeterminacies become $\mR_s\mIpm \rightarrow \mP_s\mIpm$ and $\mR \rightarrow \mI$. We thus arrive at
\begin{align}
    \mW_e\opt &= \mE_*\mIpm\mP_s\mL_e \\
      \mW_d\opt &= \mE_*\mIpm\mP_s\mL_d.
\end{align}
\subsubsection{Condition for optimal solutions}
Let $\mLambda_h = \Exp{\vy_*^Th(\vy_*\mSigmays^{-1})\big}$. Substituting with the optimal solutions and using Eq.~\ref{eq:untied-le-ld}, we have
\begin{align*}
    \vzero           & =\Big(\mSigmays^2 \mL_d(\mL_e\mL_d-\mI)+ \gamma^2\mL_e  + \beta\mLambda_w \mLambda_h \Big)\mIpm\mP_s                                                                              \\
    \iff  \vzero     & = \mSigmays^2 \mL_d(\mL_e\mL_d-\mI)+ \gamma^2\mL_e  + \beta\mLambda_w\mLambda_h                                                                                                   \\
                     & = \mSigmays^2 \mL_e\mL_d^2- \mSigmays^2 \mL_d + \gamma^2\mL_e + \beta\mLambda_w\mLambda_h                                                                                         \\
    \iff \vzero      & = \mSigmays^2\mL_e ^3- \mSigmays^2 \mL_e(\mL_e^2 +\alpha^2\mSigmays^{-2}) + (\beta\mLambda_w\mLambda_h+ \gamma^2\mL_e )(\mL_e^2 +\alpha^2\mSigmays^{-2})^2                        \\
\end{align*}

If we expand, we obtain a quintic equation with rather unwieldy roots.

\paragraph{Case $\mLambda_w = [\mL_e]_{sg}$} This can be greatly simplified by setting $\mLambda_w = [\mL_e]_{sg}$, resulting in a quadratic equation in $\mL_e^2$:
\begin{align}
    \vzero     & = \mL_e(\beta\mLambda_h+\gamma^2\mI)\big(\mL_e^4 +2\alpha^2\mSigmays^{-2}\mL_e^2 -\alpha^2(\beta\mLambda_h+\gamma^2\mI)^{-1}   + \alpha^4\mSigmays^{-4}\big) \\
    \iff\Aboxed{\vzero & = (\mL_e^2)^2 + 2\mL_e^2 \alpha^2\mSigmays^{-2}-\alpha^2(\beta\mLambda_h+\gamma^2\mI)^{-1}+\alpha^4\mSigmays^{-4}.}
\end{align}
The discriminant is
\begin{align*}
    \Delta & = 4 \alpha^4\mSigmays^{-4} -4(\alpha^4\mSigmays^{-4}-\alpha^2(\beta\mLambda_h+\gamma^2\mI)^{-1}) \\
           & = 4\alpha^2(\beta\mLambda_h+\gamma^2\mI)^{-1},
\end{align*}
and the roots are
\begin{align}
    \mL_e^2 = - \alpha^2\mSigmays^{-2} \pm \alpha(\beta\mLambda_h+\gamma^2\mI)^{-1/2}
\end{align}
As $\mL_e^2 > 0$, only the positive root is valid. We can now look for the value of $\beta$:
\begin{align*}
    &\mL_e^2=   - \alpha^2\mSigmays^{-2} + \alpha(\beta\mLambda_h+\gamma^2\mI)^{-1/2} > 0 \\
    \iff & (\beta\mLambda_h+\gamma^2\mI)^{-1/2} >   \alpha\mSigmays^{-2}                   \\
    \iff & \beta\mLambda_h+\gamma^2\mI <   \alpha^{-2}\mSigmays^{4}                        \\
    \iff & \beta\mLambda_h< \alpha^{-2}\mSigmays^{4} -\gamma^2\mI                          \\
    \iff & \boxed{\beta\mI<   (\alpha^{-2}\mSigmays^{4} -\gamma^2\mI)\mLambda_h^{-1}.}
\end{align*}
 
Taking the minimum, we obtain
\begin{equation}
  0 < \beta < \min_j\big((\alpha^{-2}\vsigma_{y_{*,j}}^4-\gamma^2)\odot\vlambda_{h,j}^{-1} \big).
 \end{equation}
In order to satisfy $(\alpha^{-2}\vsigma_{y_{*,j}}^4-\gamma^2) > \vzero, \ \forall j$, the product $\alpha^2\gamma^2$ must be smaller than the smallest source squared variances. That is,
\begin{equation}
    \alpha^2\gamma^2 < \min_j(\sigma_{y_{*,j}}^4) .
\end{equation}
A straightforward choice is to pick $ \gamma^2 = \alpha^2 $ so that the condition becomes 
\begin{equation}
    \alpha^2 < \min_j(\sigma_{y_{*,j}}^2) .
\end{equation}

If $\gamma = 0$ and $\alpha^2 > 0 $, such as  $\alpha^2 = \min_j(\sigma_{y_{*,j}}^2)$, then one thing to note is that the encoder gradient update will only consist of components that are projected in the PCA subspace and will not have terms that eliminate the part that is in the orthogonal complement of the PCA subspace. That is, if 
$$\mW_e^{0} = {\mW_e^{0}}_{||} + {\mW_e^{0}}_{\perp},$$then the term ${\mW_e^{0}}_{\perp}$ will not be eliminated via the gradient update, resulting in 
\begin{equation*}
  \mW_e\opt  = \mW_d\opt\mL + {\mW_e^{0}}_{\perp},
\end{equation*}
where $\mL$ is a diagonal matrix.

\section{Alternative forms of sparse autoencoders}
\label{ap:alternative-forms-sparse}

There are a few variations of the sparse autoencoder formulation \citep{shu2025survey}. Here we show how some relate to the general form discussed in this manuscript.

\subsection{What does adding a ReLU do?}
\label{sec:relu-activation}
Some recent variants of sparse autoencoders include a ReLU activation function \citep{cunningham2023sparse, shu2025survey}.
When learning a linear transformation, adding a ReLU simply serves to partition the space into its positive and negative parts, so its solution can just as well be recovered from an autoencoder without ReLU.

For an untied, unregularized autoencoder, the loss is 
$$
\mathcal{L}(\mW_e, \mW_d)
    = \frac{1}{2}\,\mathbb{E}\!\left[
        \left\|\vx - \max(\vx\mW_e, \mathbf{0})\mW_d^T\right\|_2^2
      \right],
$$
where $\max(\cdot, \mathbf{0})$ is applied elementwise. Its optimal solution is of the form
\begin{align*}
    \mW_e\opt &=   [\mE\mT,-\mE\mT] \in \mathbb{R}^{p\times 2k},\\
     \mW_d\opt &=  [\mE\mT^{-T},-\mE\mT^{-T}] .
\end{align*}
Here $\mE \in \mathbb{R}^{p\times k}$ is the usual matrix of the orthonormal eigenvectors of the covariance matrix  $\mC_x = \mathbb{E}[\vx^T\vx]$ of rank $k$ and $\mT\in \mathbb{R}^{k \times k}$ is an arbitrary invertible matrix. 

In a single-level autoencoder with a linear transformation, this adds no benefit; in follow-up work, however, we shall show that there is a benefit in deeper autoencoders.

To verify that $(\mW_e\opt, \mW_d\opt)$ achieves the global minimum of zero, we simply need to substitute them into the loss.
The hidden activation is
\begin{equation*}
\max(\vx\mW_e\opt, \mathbf{0})
  = \begin{bmatrix}
      \max(\vx\mE\mT, \mathbf{0}) & \max(-\vx\mE\mT, \mathbf{0})
    \end{bmatrix}.
\end{equation*}
Letting $\vy = \vx\mE\mT \in \mathbb{R}^{1 \times k}$, we have $\max(\vx\mW_e\opt, \mathbf{0}) = \big[\max(\vy, \mathbf{0}),\; \max(-\vy, \mathbf{0})\big] \in \mathbb{R}^{1 \times 2k}$ and $(\mW_d\opt)^T = \begin{bmatrix} \mT^{-1}\mE^T \\ -\mT^{-1}\mE^T \end{bmatrix}$. 
Multiplying these two block matrices out  gives:
\begin{align*}
\max(\vx\mW_e\opt, \mathbf{0})(\mW_d\opt)^T
  &= \begin{bmatrix} \max(\vy, \mathbf{0}) & \max(-\vy, \mathbf{0}) \end{bmatrix}
     \begin{bmatrix} \mT^{-1}\mE^T \\ -\mT^{-1}\mE^T \end{bmatrix} \\
  &= \max(\vy, \mathbf{0})\mT^{-1}\mE^T + \max(-\vy, \mathbf{0})\big(-\mT^{-1}\mE^T\big) \\
  &= \Big(\max(\vy, \mathbf{0}) - \max(-\vy, \mathbf{0})\Big)\mT^{-1}\mE^T \\
  &= \vy\mT^{-1}\mE^T \\
  &= (\vx\mE\mT)\mT^{-1}\mE^T \\
  &= \vx\mE(\mT\mT^{-1})\mE^T \\
  &= \vx\mE\mE^T \\
  &= \vx,
\end{align*}
where we have used the facts that  $\max(\vy, \mathbf{0}) - \max(-\vy, \mathbf{0}) = \vy$ and  $\vx\mE\mE^T = \vx$.
Substituting this back into the loss gives
\begin{equation*}
\mathcal{L}(\mW_e\opt, \mW_d\opt)
  = \frac{1}{2}\,\mathbb{E}\!\left[\left\|\vx - \vx\right\|_2^2\right] = 0,
\end{equation*}
which attains the global minimum of zero.

Thus, for a linear transformation, a ReLU activation offers no advantage over simply learning $\mE\mT$ directly in a linear autoencoder of width $k$ (with decoder $\mE\mT^{-T}$), which already attains zero loss on data with covariance of rank $k$. A single-level autoencoder with latent dimension $2k$ simply learns the additional negative of the solution of an autoencoder without ReLU. The real benefit of using ReLU comes from using it in deep autoencoders; we shall discuss this in follow-up work.

\subsection{What happens if \texorpdfstring{$\mLambda_w = \diag(\colnorm{\mW_d})$}{lambda} is differentiable with respect to \texorpdfstring{$\mW_d$}{Wd}?}

Another form, introduced by \citet{conerly2024update}, is where the sparsity term is scaled with the norm of the decoder. This term has an implicit side effect of introducing a form of $\ell_2$ regularization on $\mW_d$.

Suppose $\mLambda_w = \diag(\colnorm{\mW_d})$ is differentiable with respect to $\mW_d$, then the gradient of
\begin{equation}
    \frac{1}{2}\Exp{||\vx - \vx\mW_e\mW_d^T||^2_2} +\beta\Exp{ g(\vx\mW_e\mSigmay^{-1})\mSigmay\colnorm{\mW_d}^T}
\end{equation}
introduces a weighted $\ell_2$ regularizer on $\mW_d$:
\begin{align}
    \frac{\partial \ell}{\partial \mW_e} & =    \vx^T\vx\mW_e\mW_d^T\mW_d-\vx^T\vx\mW_d  + \beta \vx^Th(\vx\mW_e\mSigmay^{-1})\mLambda_w                                                                \\
    \frac{\partial \ell}{\partial \mW_d} & =\mW_d \mW_e^T\vx^T\vx\mW_e - \vx^T\vx\mW_e + \beta\mW_d \underbrace{\diag\big(\Exp{ g(\vx\mW_e\mSigmay^{-1})\mSigmay\big}\big)}_{\mLambda_g}\mLambda_w^{-1}
\end{align}
where $\mLambda_g$ is a diagonal matrix.
This is equivalent to the following:
\begin{equation}
    \frac{1}{2}\Exp{||\vx - \vx\mW_e\mW_d^T||^2_2} +\beta\Exp{ g(\vx\mW_e\mSigmay^{-1})\mSigmay}\sg{\mLambda_w} + \beta ||\mW_d\sg{\mLambda_g^{1/2}\mLambda_w^{-1/2}}||_F^2
\end{equation}
We do not work out the stationary point equation, but one can see why this help the model as it introduce the required regularization on $\mW_d$ for it to converge to the identifiable solution.
\subsection{Renormalization of decoder weights}

Another modification of the above is to simply renormalize the columns of $\mW_d$ to be unit-norm, as in \citet{gao2025scaling}. It is not hard to see that this is akin to a form of regularization on $\mW_d$ that enforces unit-norm, preventing the decoder weight norm from going to infinity, and acting similar to regularizer of the form
\begin{equation*}
    ||\colnorm{\mW_d} - \vone||^2_2.
\end{equation*}

\section{Experiments}
\label{sec:appendix-experiments}
\FloatBarrier
\subsection{Linear PCA}

\begin{figure*}[!h]
    \centering

    \begin{subfigure}[t]{0.31\textwidth}
        \centering
        \includegraphics[width=\linewidth]{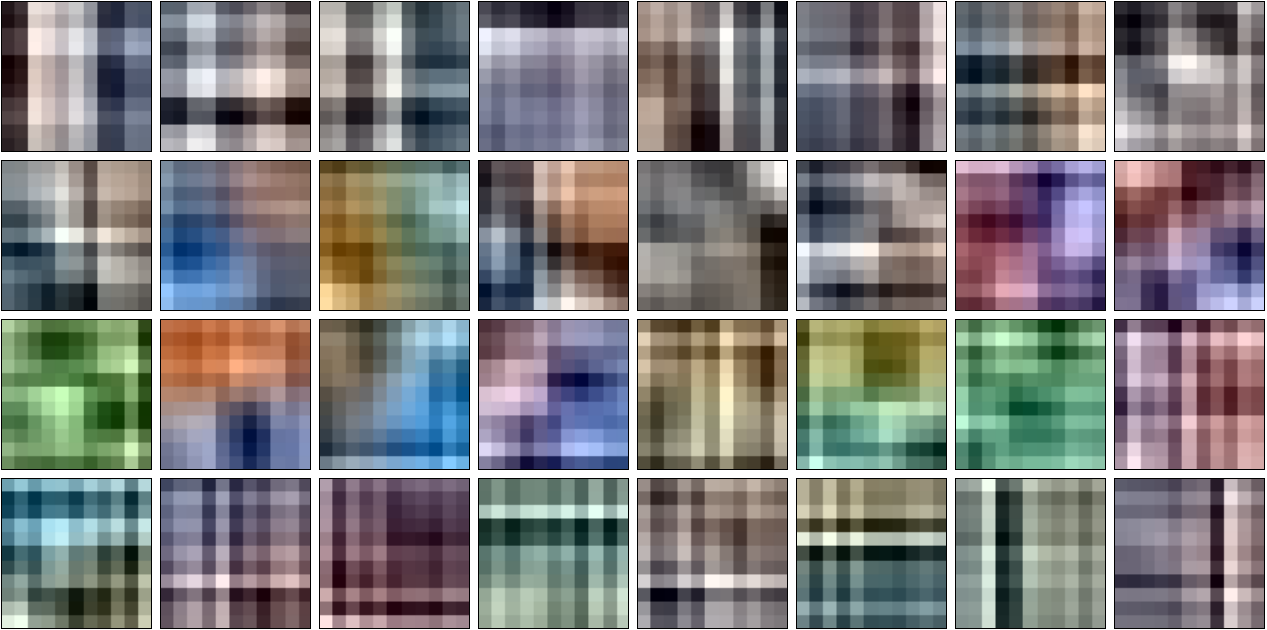}
        \caption{Super-Gaussian, unit variance}
    \end{subfigure}
    \hfill
    \begin{subfigure}[t]{0.31\textwidth}
        \centering
        \includegraphics[width=\linewidth]{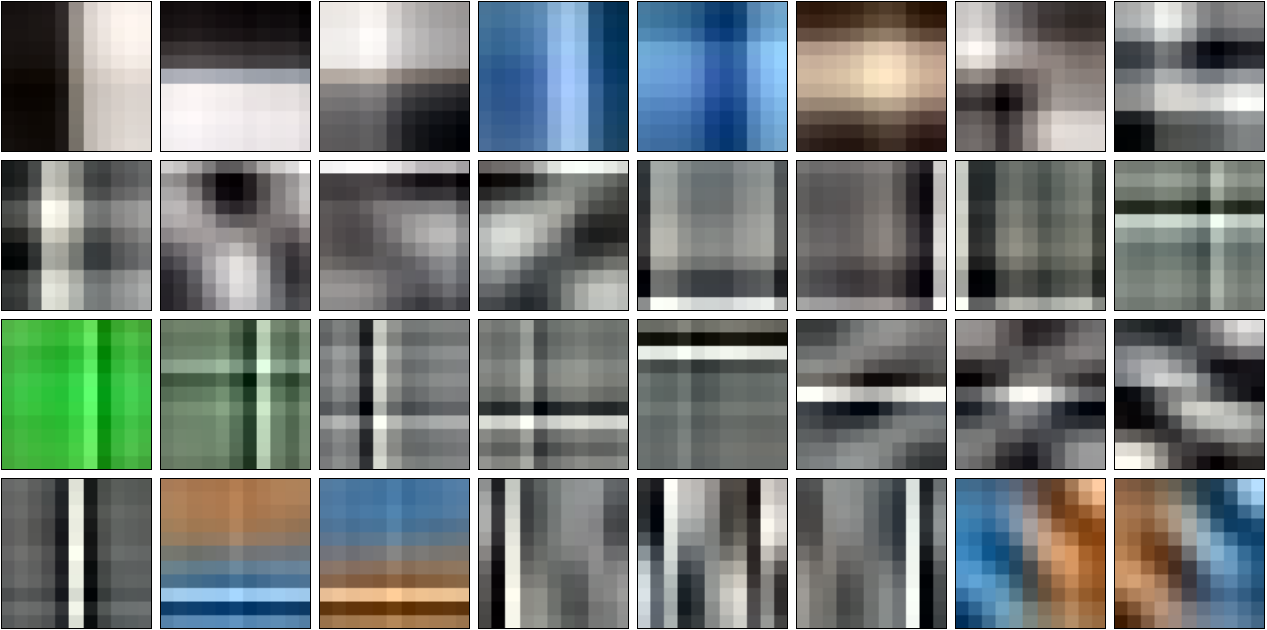}
        \caption{Super-Gaussian, block-repeated variances}
    \end{subfigure}
    \hfill
    \begin{subfigure}[t]{0.31\textwidth}
        \centering
        \includegraphics[width=\linewidth]{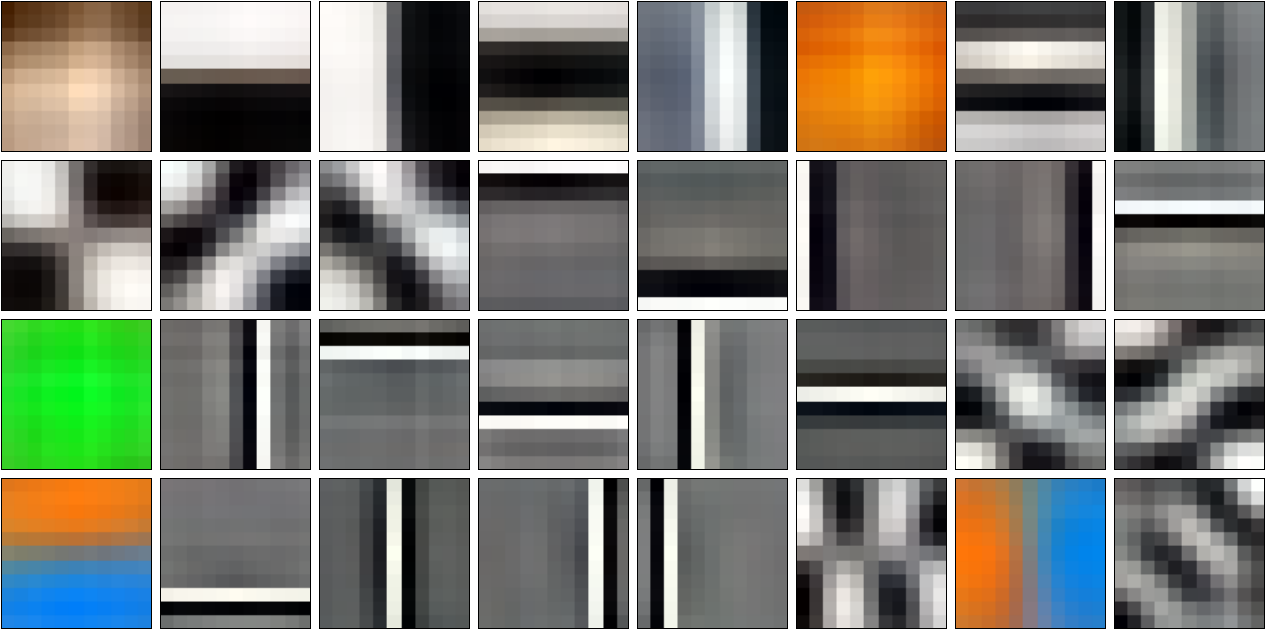}
        \caption{Super-Gaussian, linearly spaced variances}
    \end{subfigure}

    \vspace{0.5em}

    \begin{subfigure}[t]{0.31\textwidth}
        \centering
        \includegraphics[width=\linewidth]{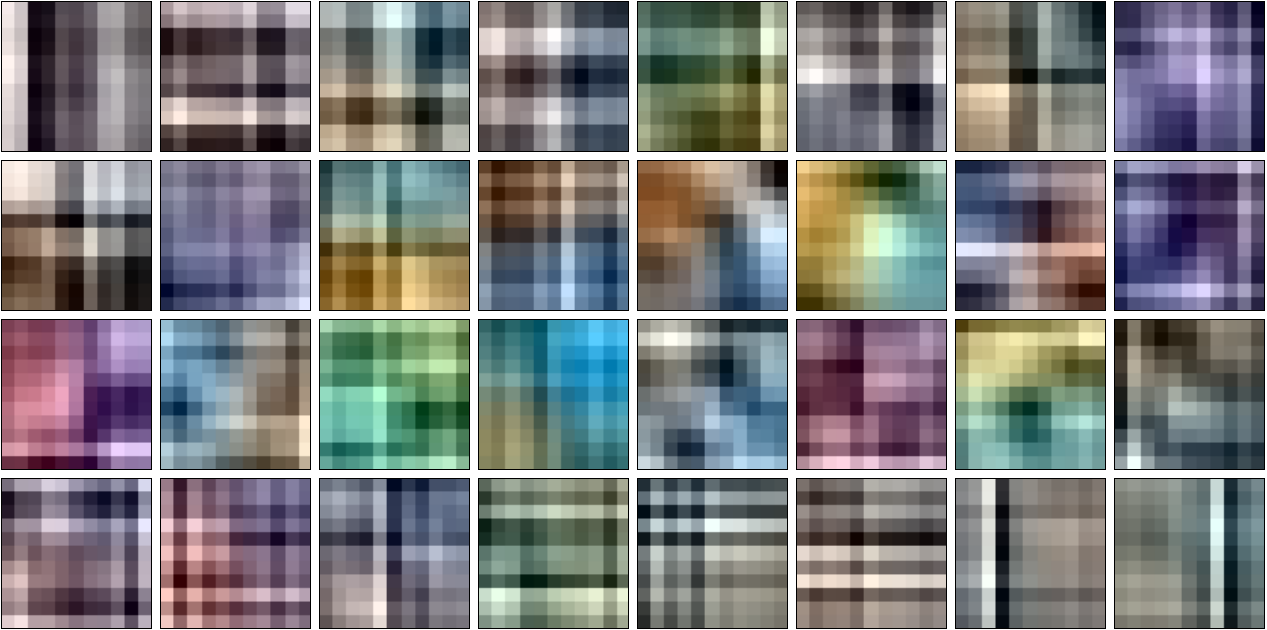}
        \caption{Gaussian, unit variance}
    \end{subfigure}
    \hfill
    \begin{subfigure}[t]{0.31\textwidth}
        \centering
        \includegraphics[width=\linewidth]{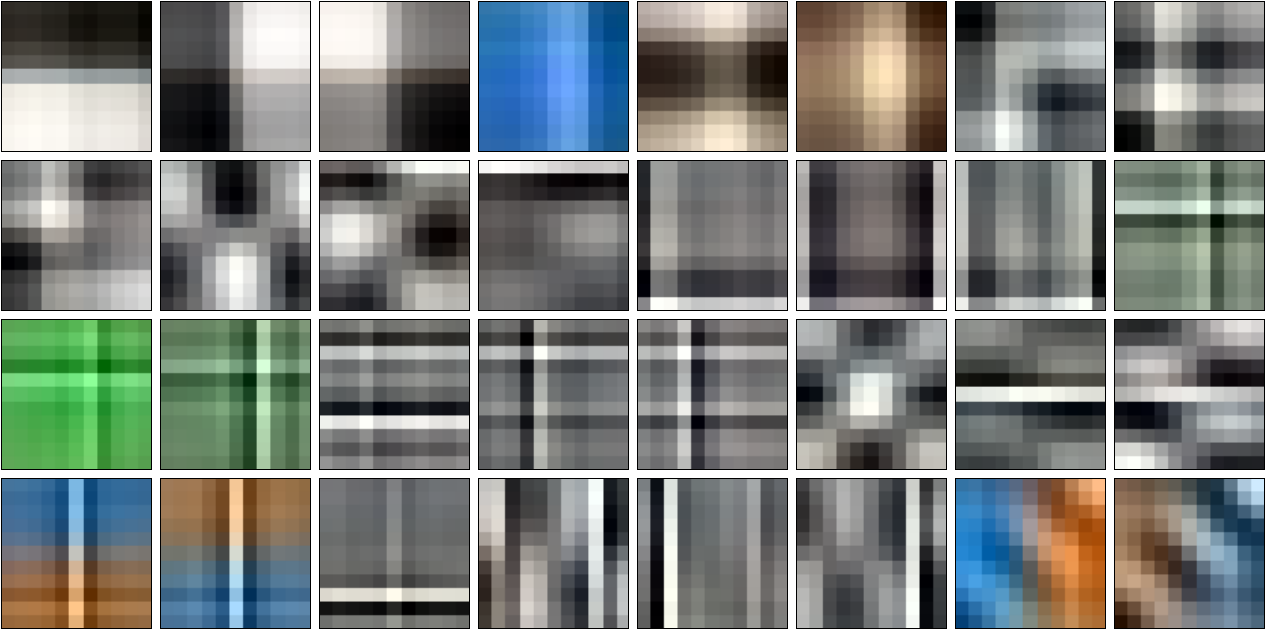}
        \caption{Gaussian, block-repeated variances}
    \end{subfigure}
    \hfill
    \begin{subfigure}[t]{0.31\textwidth}
        \centering
        \includegraphics[width=\linewidth]{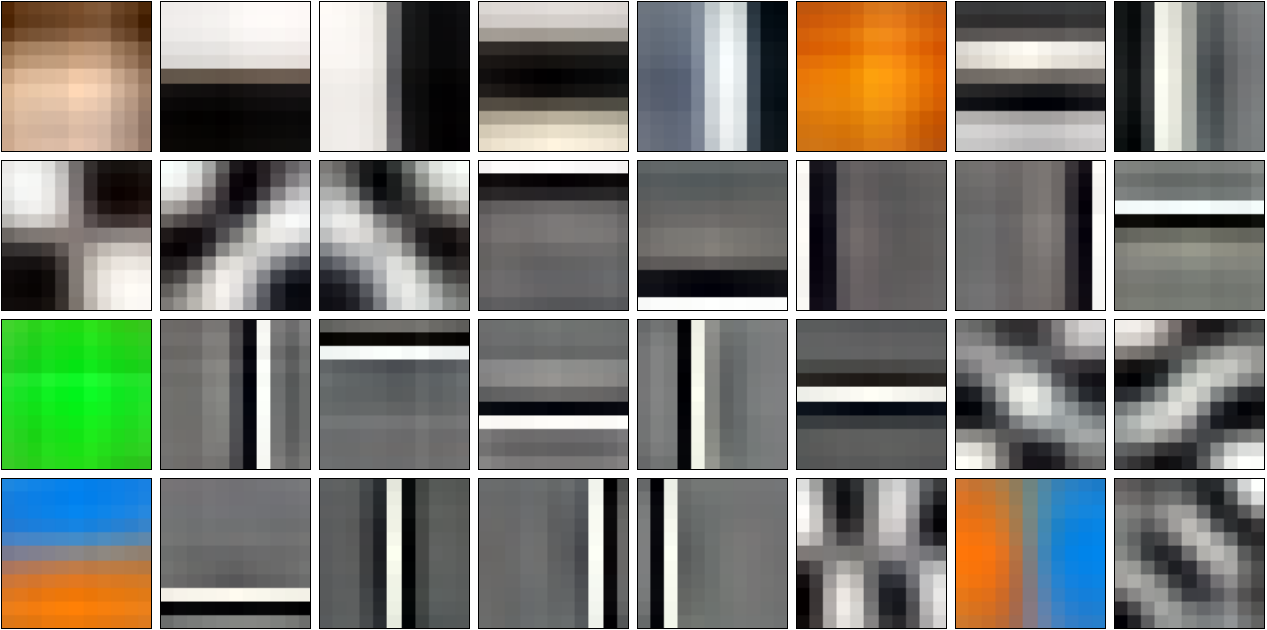}
        \caption{Gaussian, linearly spaced variances}
    \end{subfigure}

    \vspace{0.5em}

    \begin{subfigure}[t]{0.31\textwidth}
        \centering
        \includegraphics[width=\linewidth]{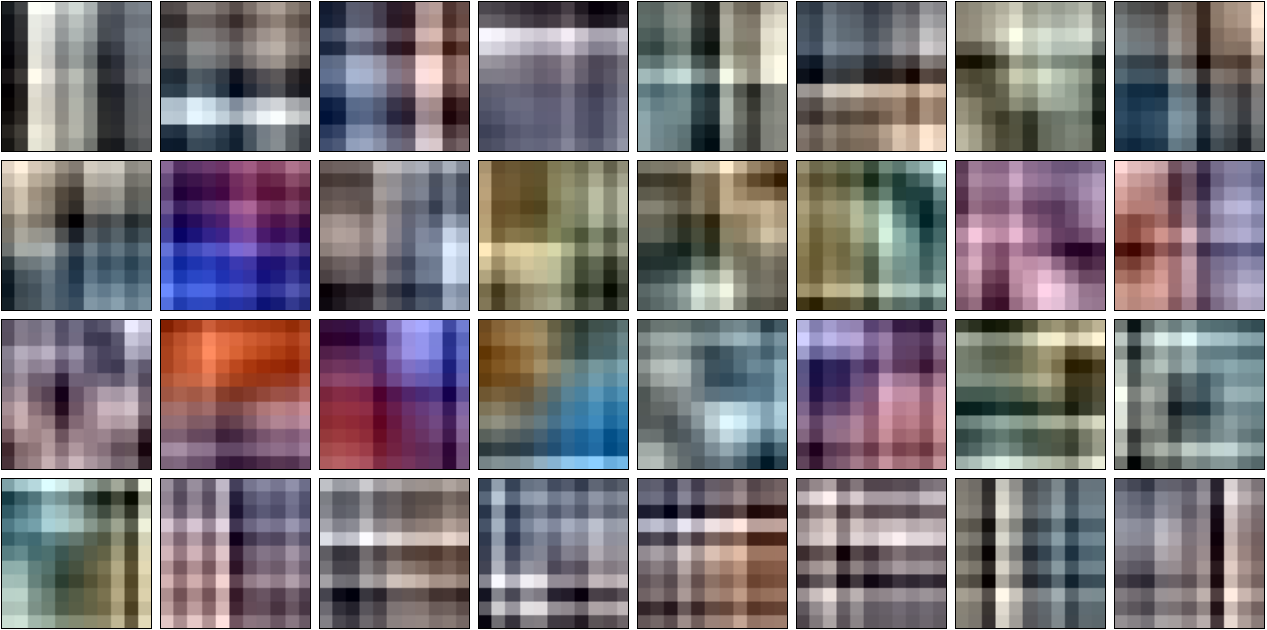}
        \caption{Sub-Gaussian, unit variance}
    \end{subfigure}
    \hfill
    \begin{subfigure}[t]{0.31\textwidth}
        \centering
        \includegraphics[width=\linewidth]{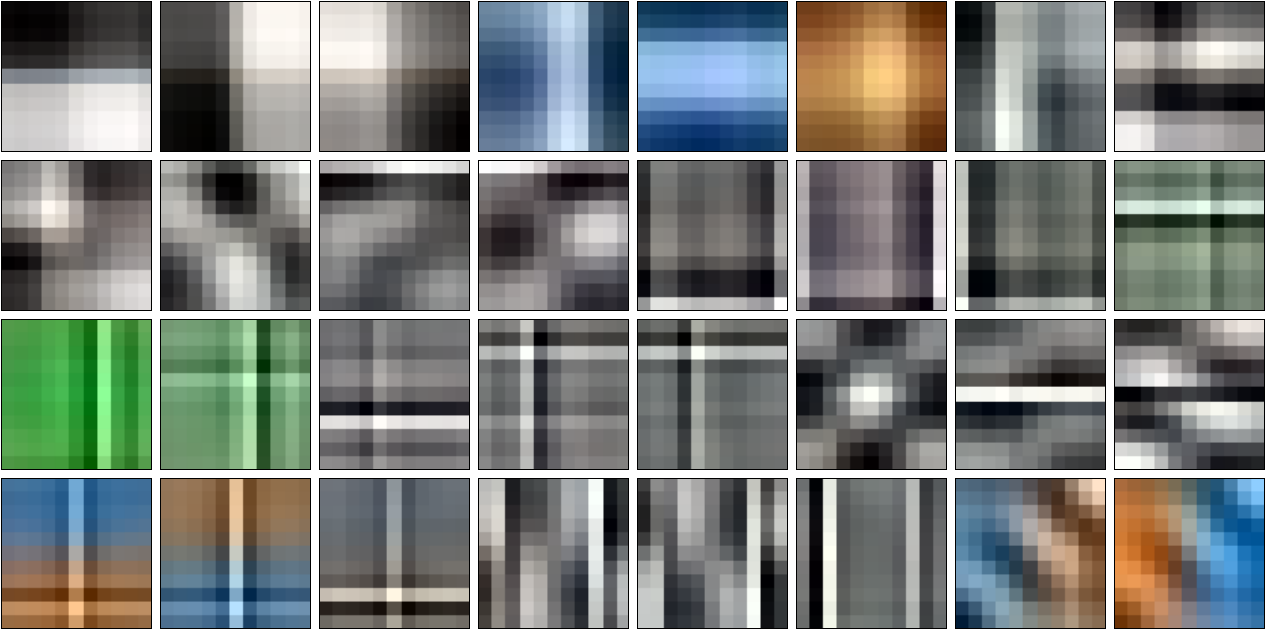}
        \caption{Sub-Gaussian, block-repeated variances}
    \end{subfigure}
    \hfill
    \begin{subfigure}[t]{0.31\textwidth}
        \centering
        \includegraphics[width=\linewidth]{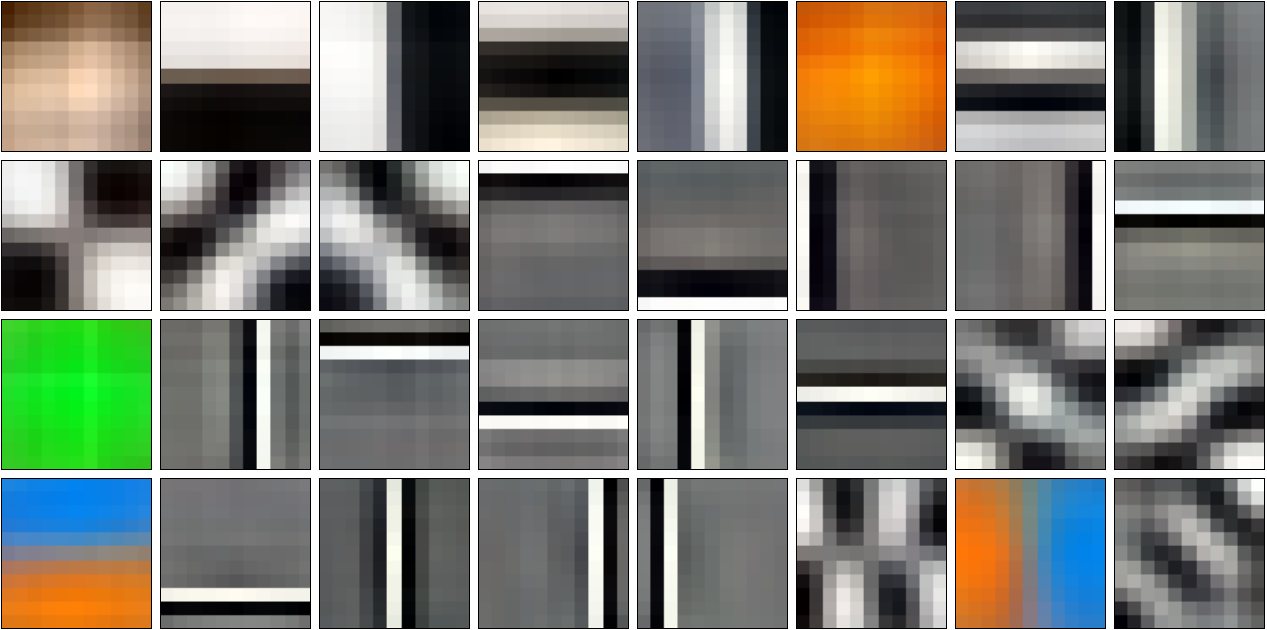}
        \caption{Sub-Gaussian, linearly spaced variances}
    \end{subfigure}

    \caption{Filters obtained using linear PCA via SVD from datasets under different source distributions and variance settings. Rows correspond to source distributions (super-Gaussian, Gaussian, and sub-Gaussian), while columns correspond to variance settings (unit, block repeated, and linearly spaced). Linear PCA fails for sources that have equal variances.}
    \label{fig:pca-filters-grid}
\end{figure*}

Here we can see the problem of linear PCA applied to data that have subsets of equal variances.  Linear PCA is not identifiable when variances are equal, resulting in unidentifiable filters. This is illustrated in Figure~\ref{fig:pca-filters-grid}.

\FloatBarrier
\subsection{Misspecification}

\begin{figure}[htbp]
\centering

\begin{subfigure}[t]{0.31\textwidth}
    \centering
    \includegraphics[width=\textwidth]{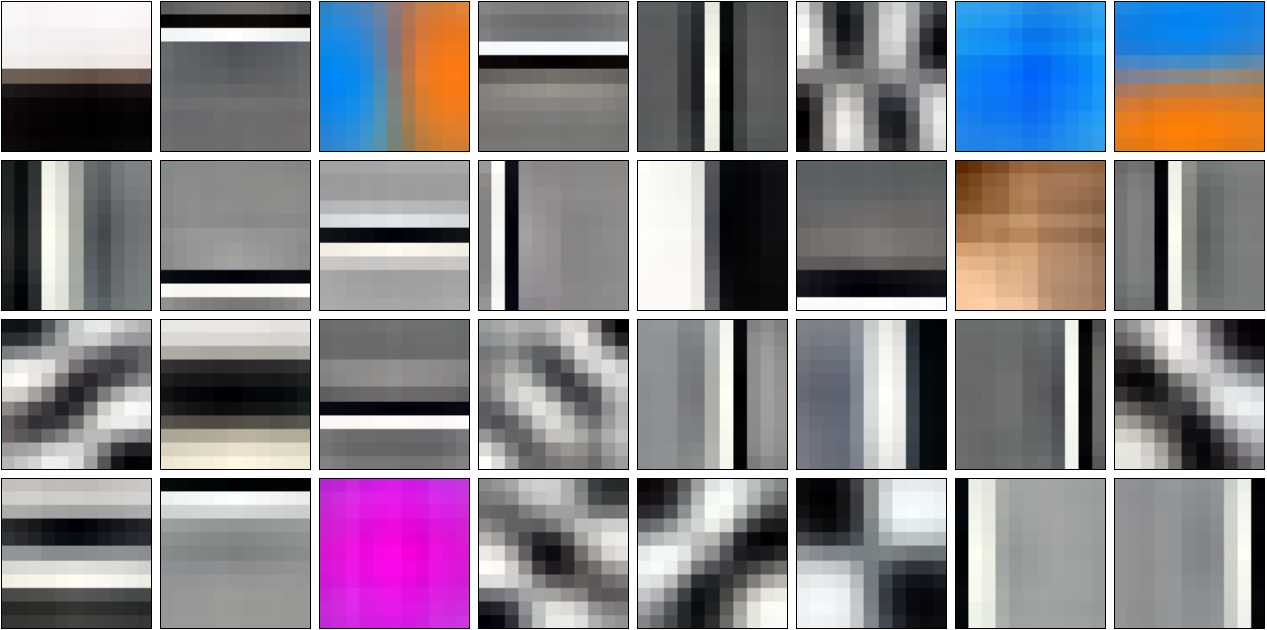}
    \caption{data: $G^-$, function: $G^-$}
\end{subfigure}
\hfill
\begin{subfigure}[t]{0.31\textwidth}
    \centering
    \includegraphics[width=\textwidth]{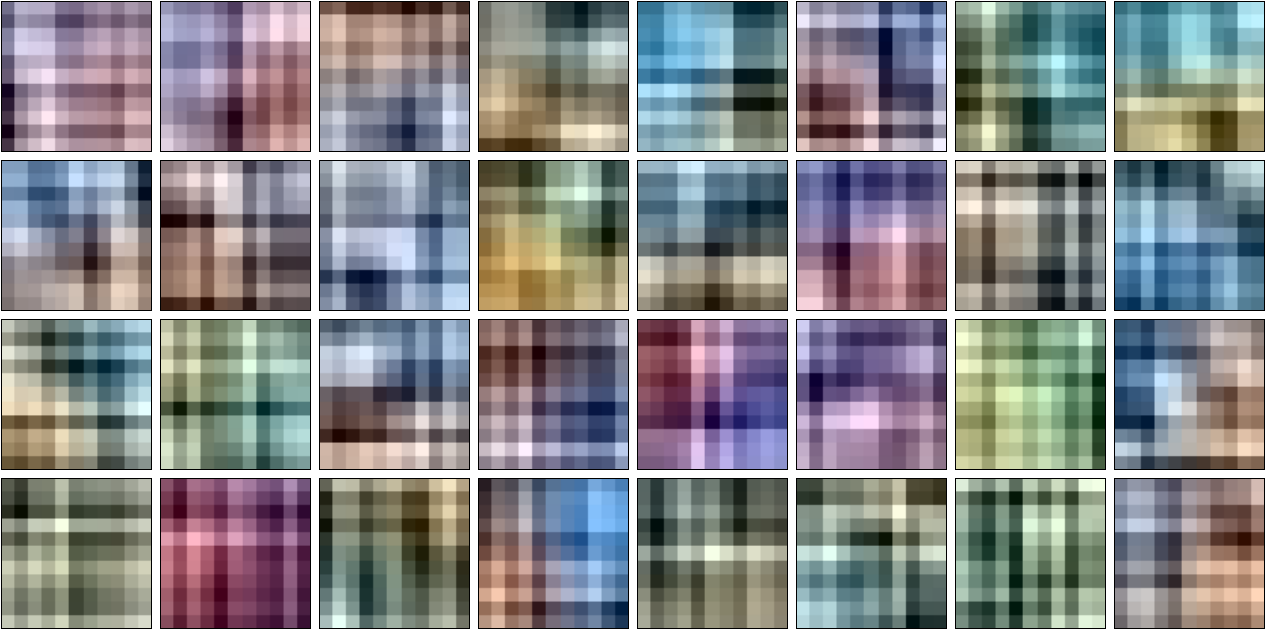}
    \caption{data: $G^-$, function: $G$}
\end{subfigure}
\hfill
\begin{subfigure}[t]{0.31\textwidth}
    \centering
    \includegraphics[width=\textwidth]{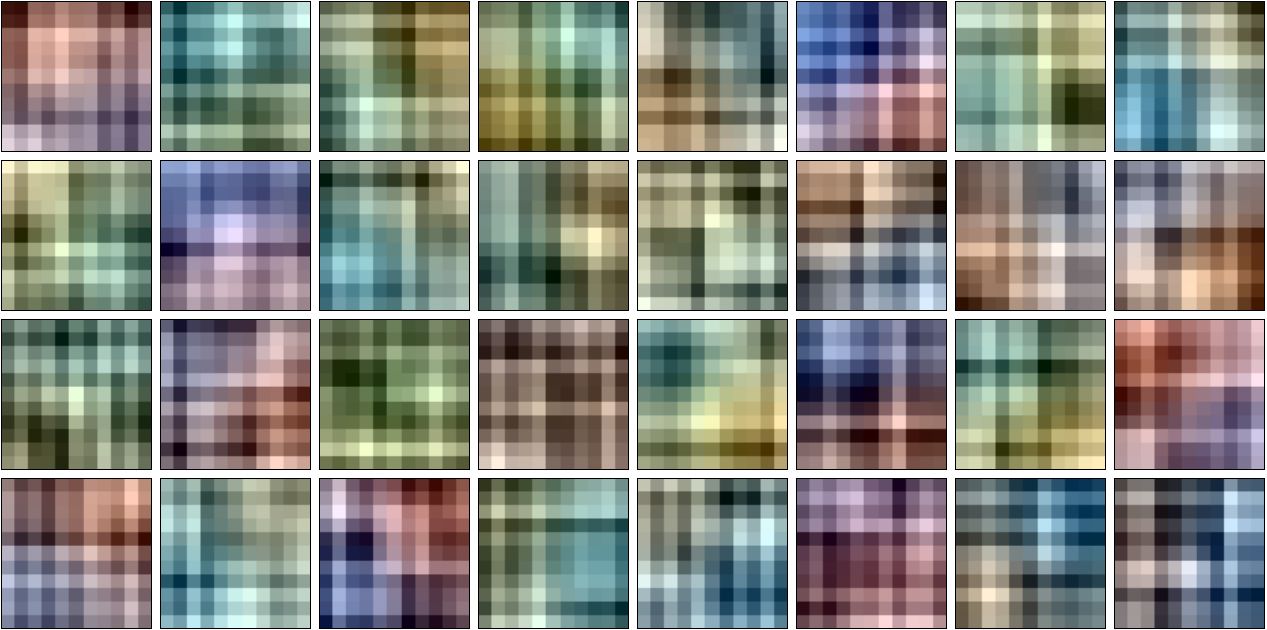}
    \caption{data: $G^-$, function: $G^+$}
\end{subfigure}

\vspace{0.75em}

\begin{subfigure}[t]{0.31\textwidth}
    \centering
    \includegraphics[width=\textwidth]{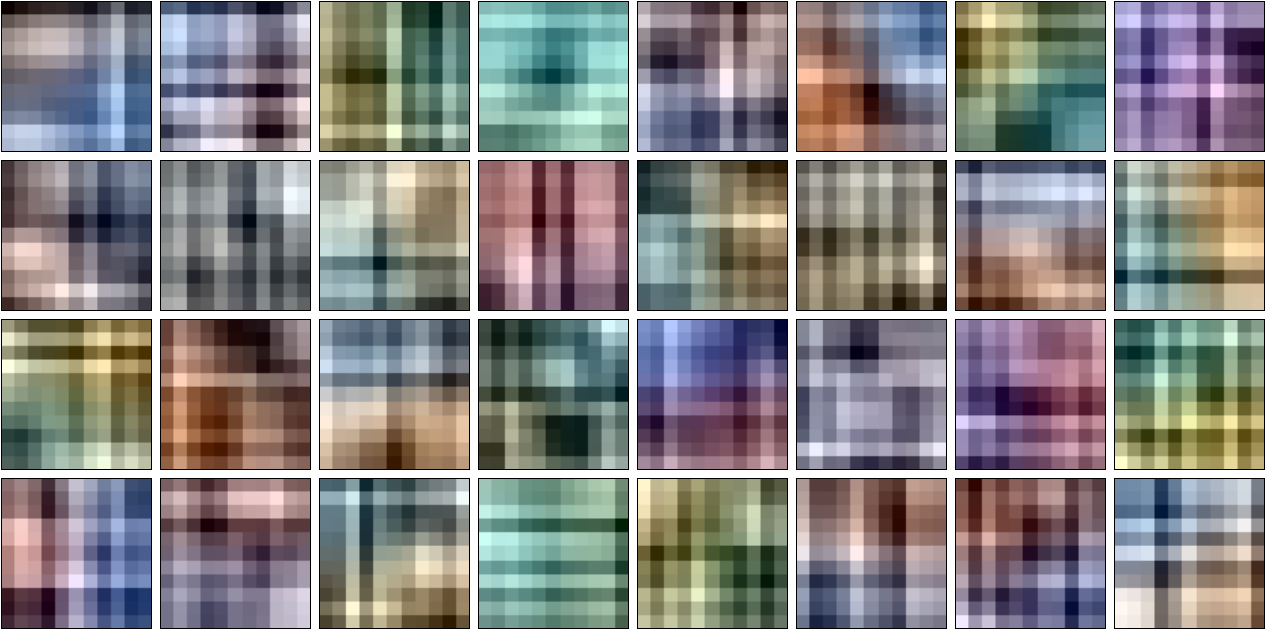}
    \caption{data: $G$, function: $G^-$}
\end{subfigure}
\hfill
\begin{subfigure}[t]{0.31\textwidth}
    \centering
    \includegraphics[width=\textwidth]{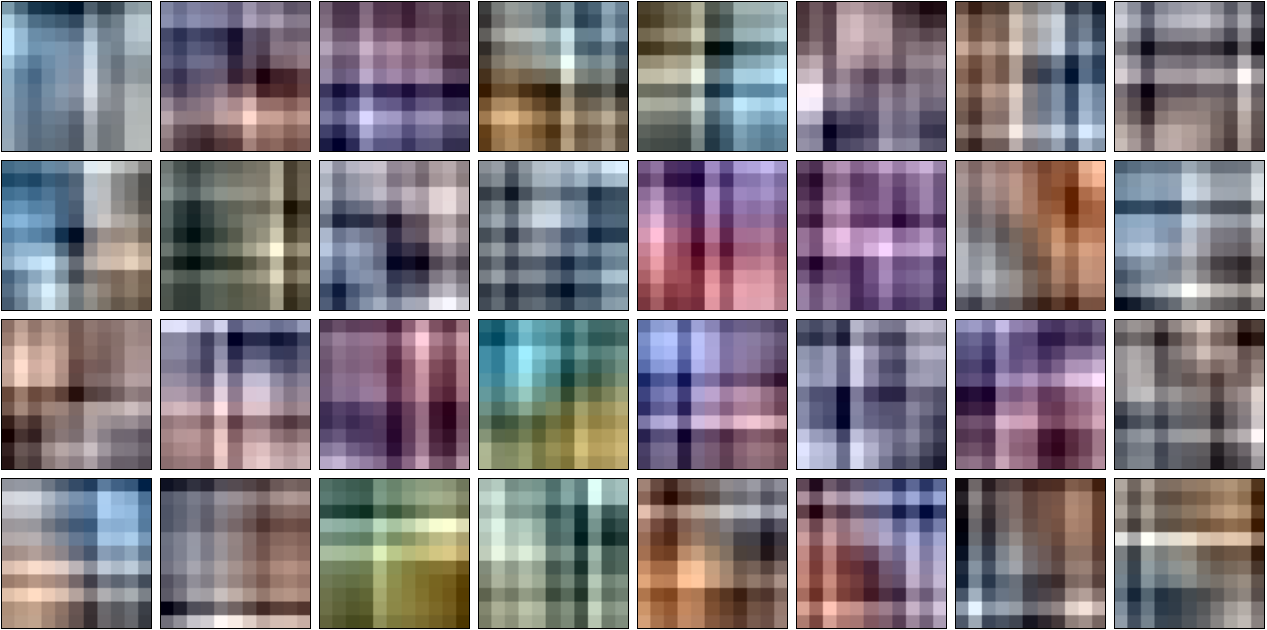}
    \caption{data: $G$, function: $G$}
\end{subfigure}
\hfill
\begin{subfigure}[t]{0.31\textwidth}
    \centering
    \includegraphics[width=\textwidth]{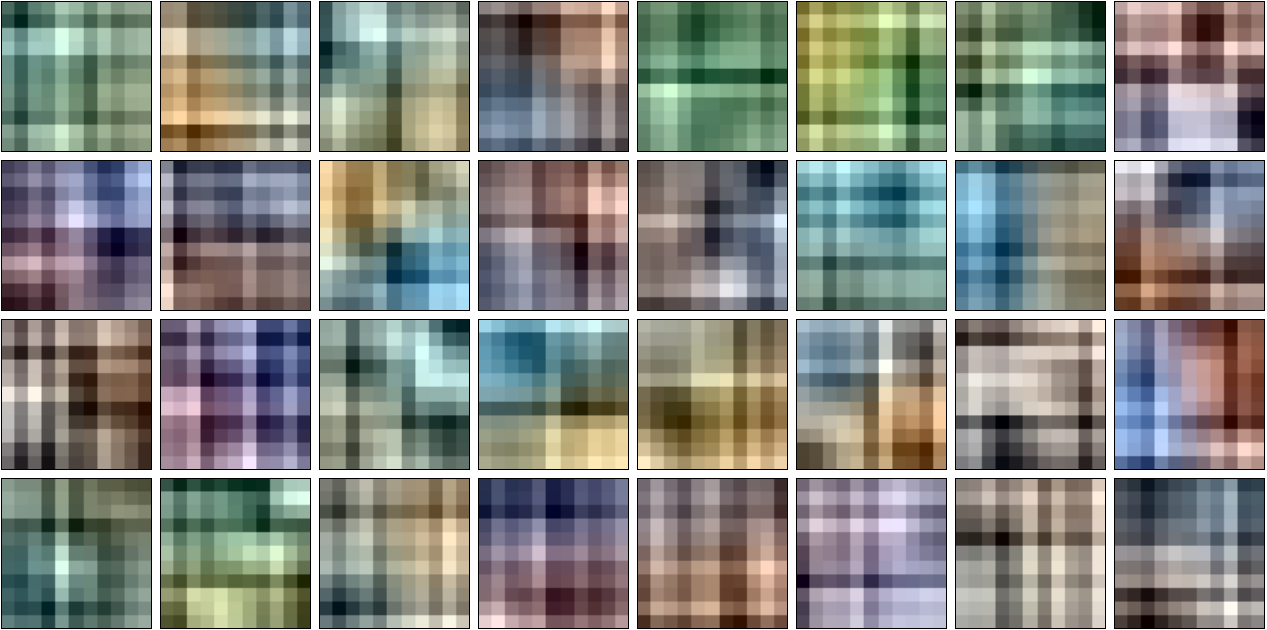}
    \caption{data: $G$, function: $G^+$}
\end{subfigure}

\vspace{0.75em}

\begin{subfigure}[t]{0.31\textwidth}
    \centering
    \includegraphics[width=\textwidth]{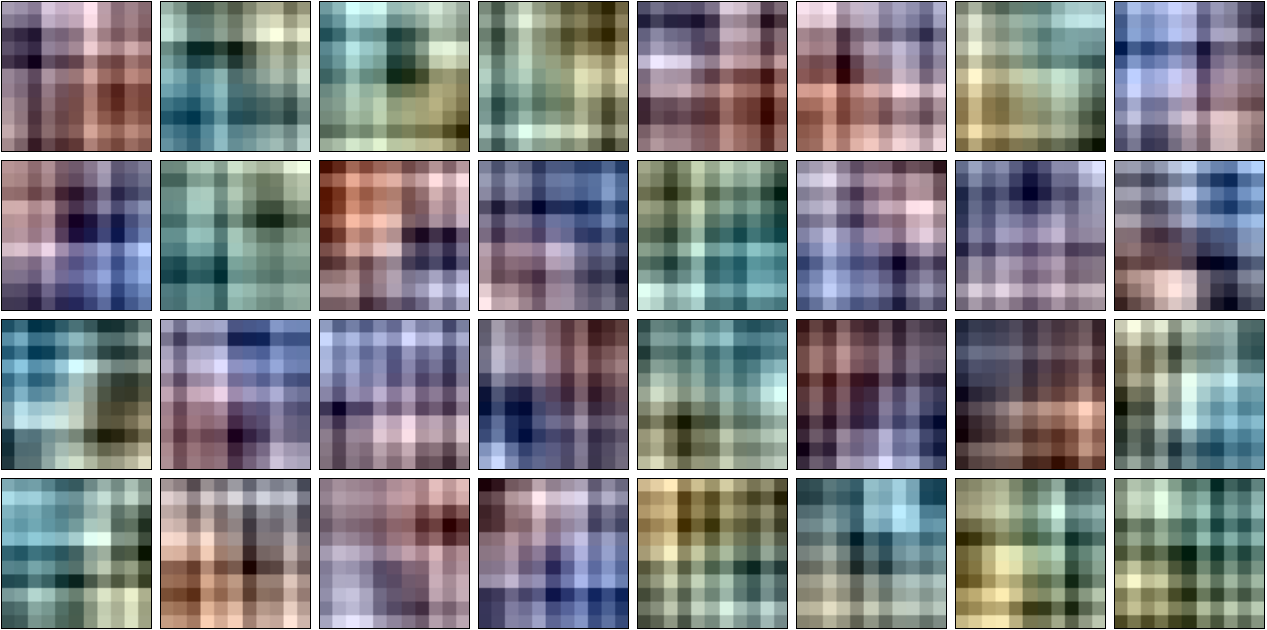}
    \caption{data: $G^+$, function: $G^-$}
\end{subfigure}
\hfill
\begin{subfigure}[t]{0.31\textwidth}
    \centering
    \includegraphics[width=\textwidth]{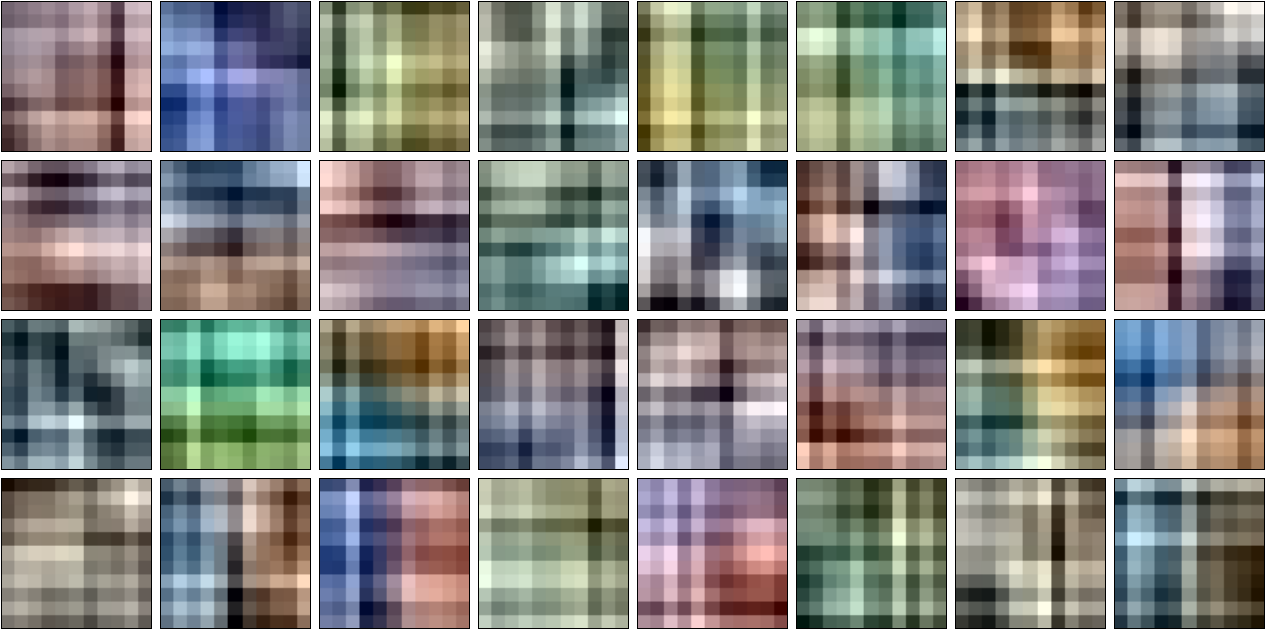}
    \caption{data: $G^+$, function: $G$}
\end{subfigure}
\hfill
\begin{subfigure}[t]{0.31\textwidth}
    \centering
    \includegraphics[width=\textwidth]{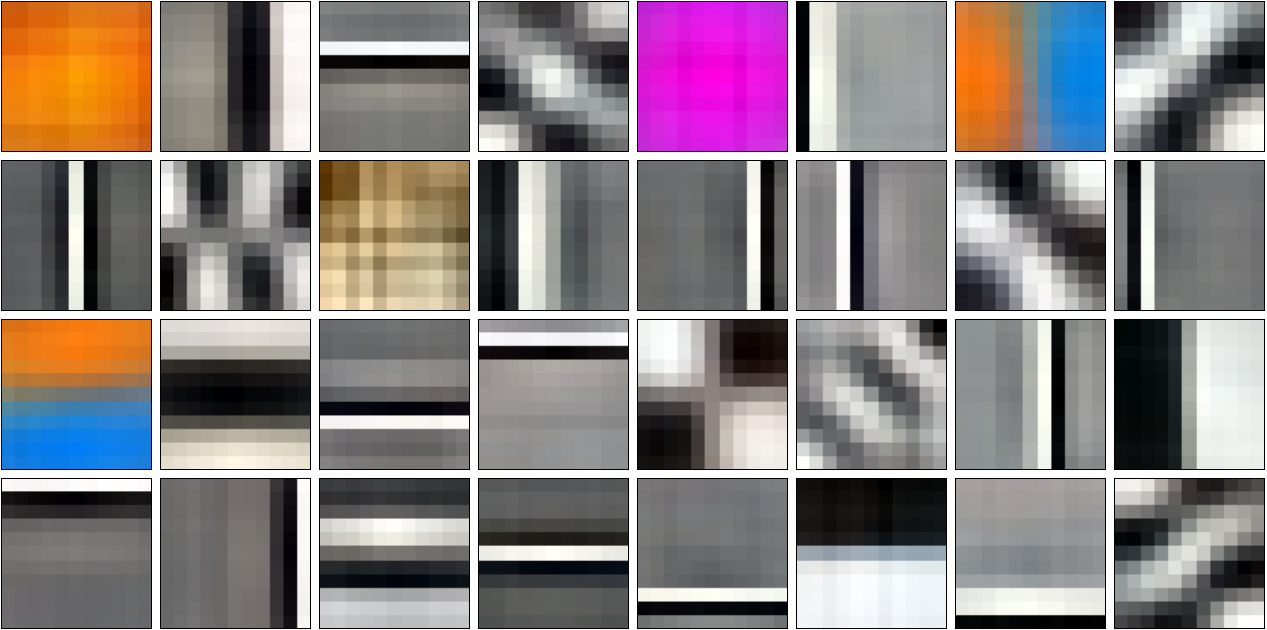}
    \caption{data: $G^+$, function: $G^+$}
\end{subfigure}

\caption{Performance of the tied models under distributional misspecification on $D_{\mathrm{syn}}$ with equal variances. Rows correspond to the data-generating distribution and columns to the distribution assumed by the fitted function. The three distributions are sub-Gaussian ($G^-$), Gaussian ($G$), and super-Gaussian ($G^+$). Diagonal panels correspond to correctly specified distributions, while off-diagonal panels correspond to distributionally misspecified distributions.}
\label{fig:tied-dist-vs-func-l1-equal}

\end{figure}

Figure~\ref{fig:tied-dist-vs-func-l1-equal} shows the filters learnt when variances are equal for various function and data distributions.

\FloatBarrier
\subsubsection{ReLU}
\label{sec:relu-activation-experiment}
Here we consider the untied autoencoder of Eq.~\ref{eq:untied-loss-function} except that we add a ReLU activation function:
\begin{align}
    \Exp{\ell(\mW_e, \mW_d)}          &= \frac{1}{2}\Exp{||\vx - \vy\mW_d^T||^2_2} +\beta\Exp{  g(\vy \mSigmay^{-1}) \mSigmay\mLambda_w\mathbf{1}^T}  + \frac{\alpha^2}{2}||\mW_d||^2_F  + \frac{\gamma^2}{2}||\mW_e||^2_F,\\ \nonumber
     \vy &= \mathrm{max}(\vx\mW_e,\vzero).
\end{align}

\begin{figure}[H]
    \centering
        \begin{subfigure}[t]{0.31\textwidth}
        \centering
        \includegraphics[width=\linewidth]{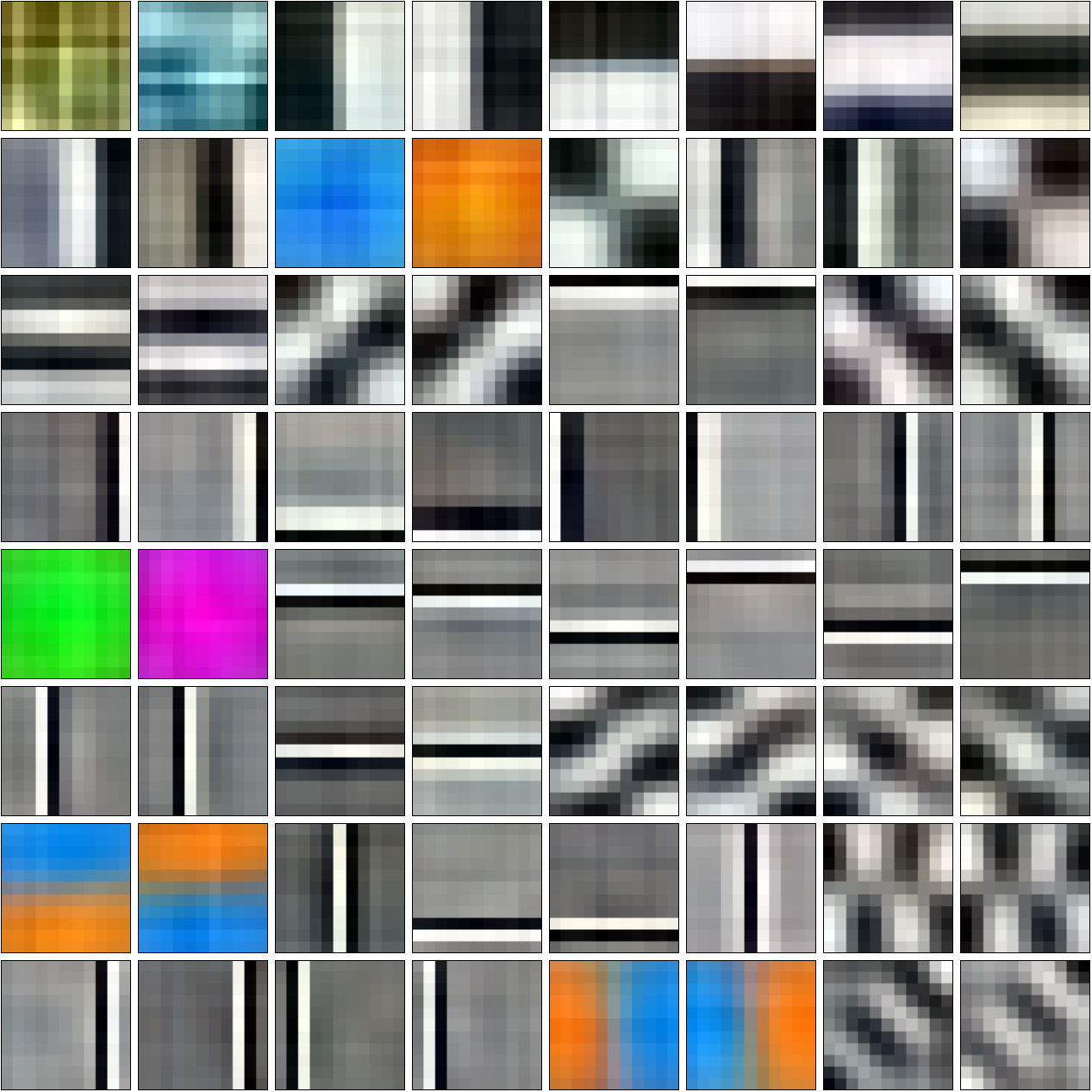}
        \caption{Encoder}
    \end{subfigure}
    \begin{subfigure}[t]{0.31\textwidth}
        \centering
        \includegraphics[width=\linewidth]{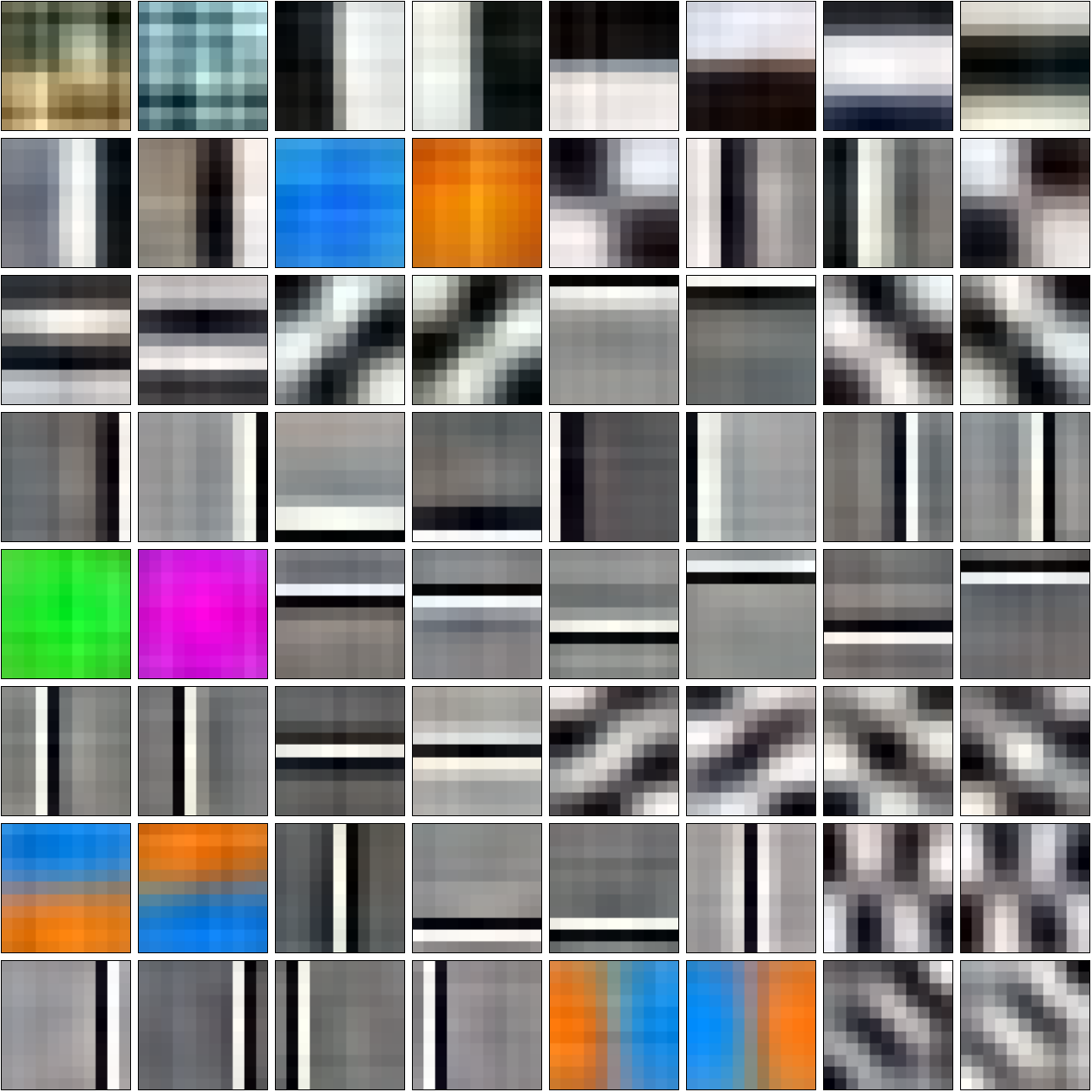}
        \caption{Decoder}
    \end{subfigure}
    \caption{Regularized untied autoencoder with ReLU activation on  $D^{pd}_{\text{syn}, G^+}$ applied using double the rank of the data. We see that adding ReLU learns the negative of the filters.}
    \label{fig:relu-untied}
\end{figure}

Figure~\ref{fig:relu-untied} shows how adding ReLU in the linear case simply split the latent space in half, learning the same filter as positive and negative.

\FloatBarrier
\subsection{Problem with adaptive optimizers}
\label{ap:adapative-optimizers}

\begin{figure}[htbp]
\centering
\begin{subfigure}[t]{0.31\textwidth}
    \centering
    \includegraphics[width=\textwidth]{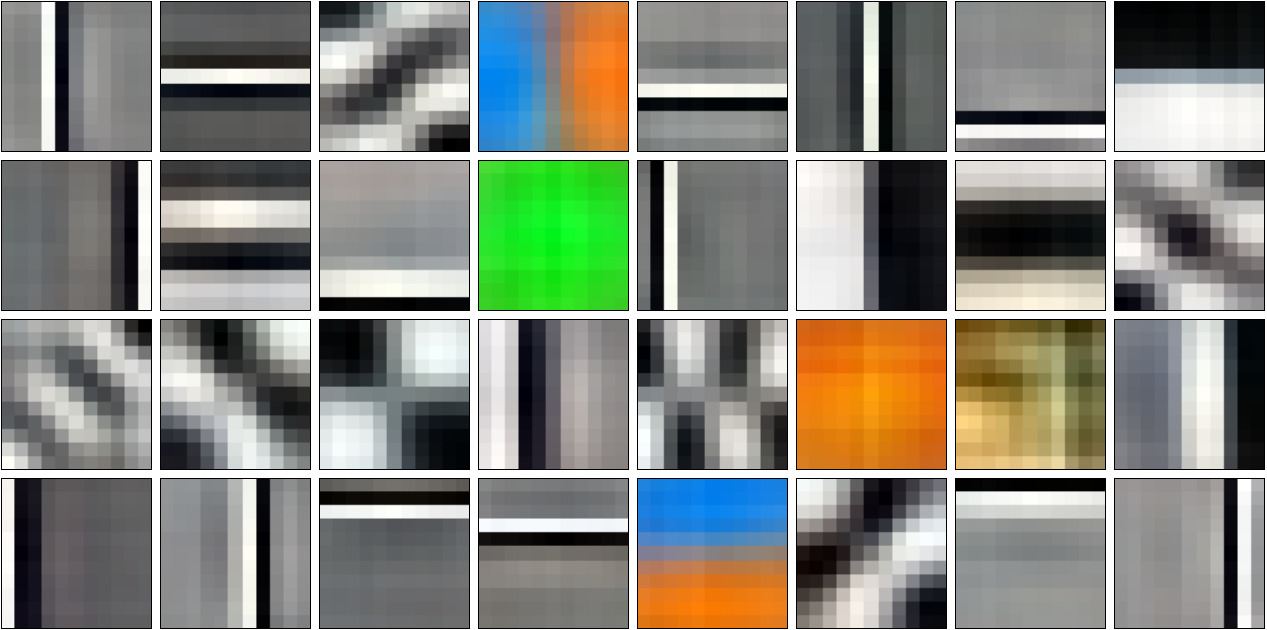}
    \caption{data: $G^-$, function: $G^-$}
\end{subfigure}
\hfill
\begin{subfigure}[t]{0.31\textwidth}
    \centering
    \includegraphics[width=\textwidth]{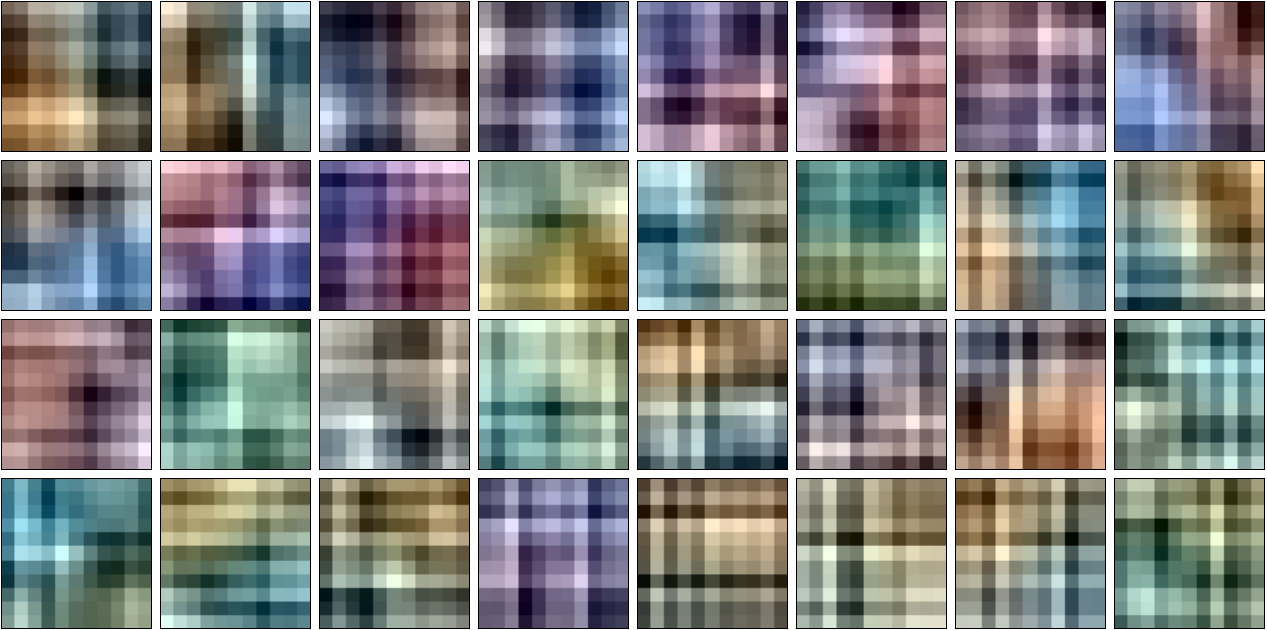}
    \caption{data: $G^-$, function: $G$}
\end{subfigure}
\hfill
\begin{subfigure}[t]{0.31\textwidth}
    \centering
    \includegraphics[width=\textwidth]{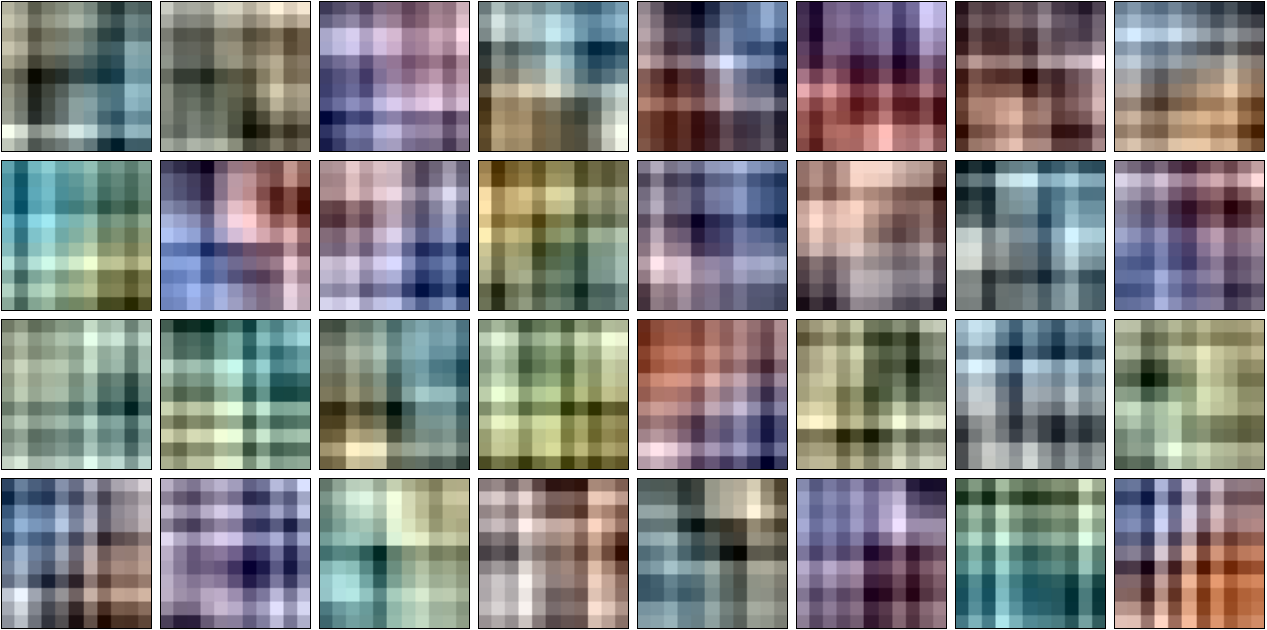}
    \caption{data: $G^-$, function: $G^+$}
\end{subfigure}
\vspace{0.75em}
\begin{subfigure}[t]{0.31\textwidth}
    \centering
    \includegraphics[width=\textwidth]{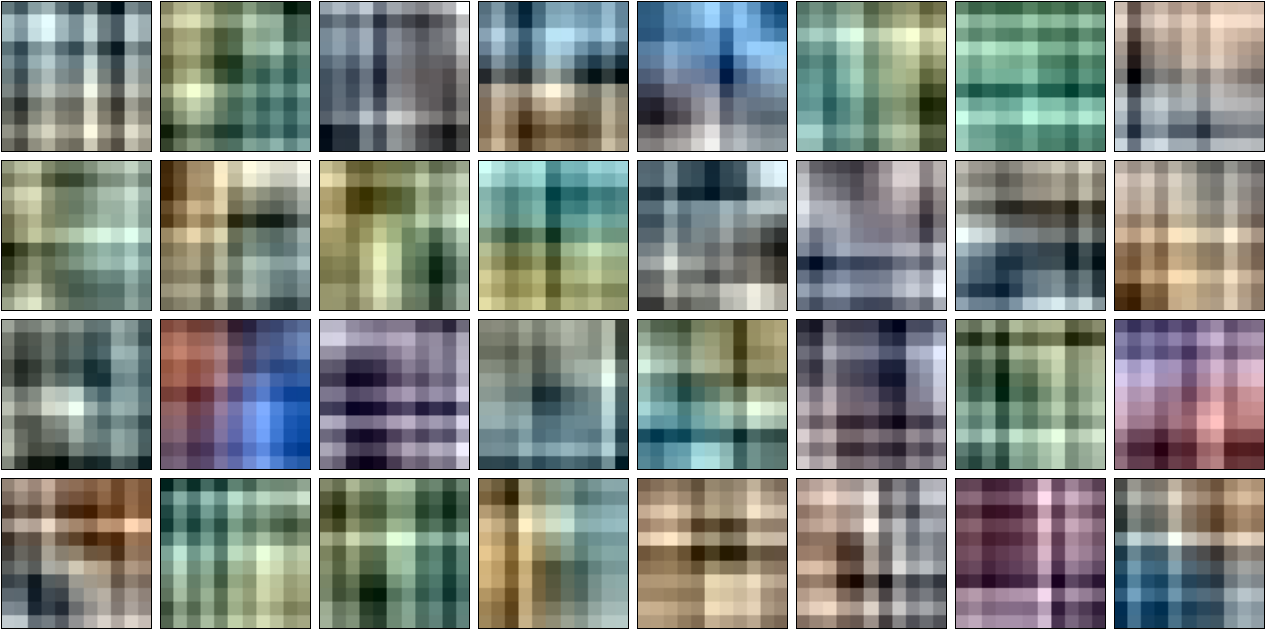}
    \caption{data: $G$, function: $G^-$}
\end{subfigure}
\hfill
\begin{subfigure}[t]{0.31\textwidth}
    \centering
    \includegraphics[width=\textwidth]{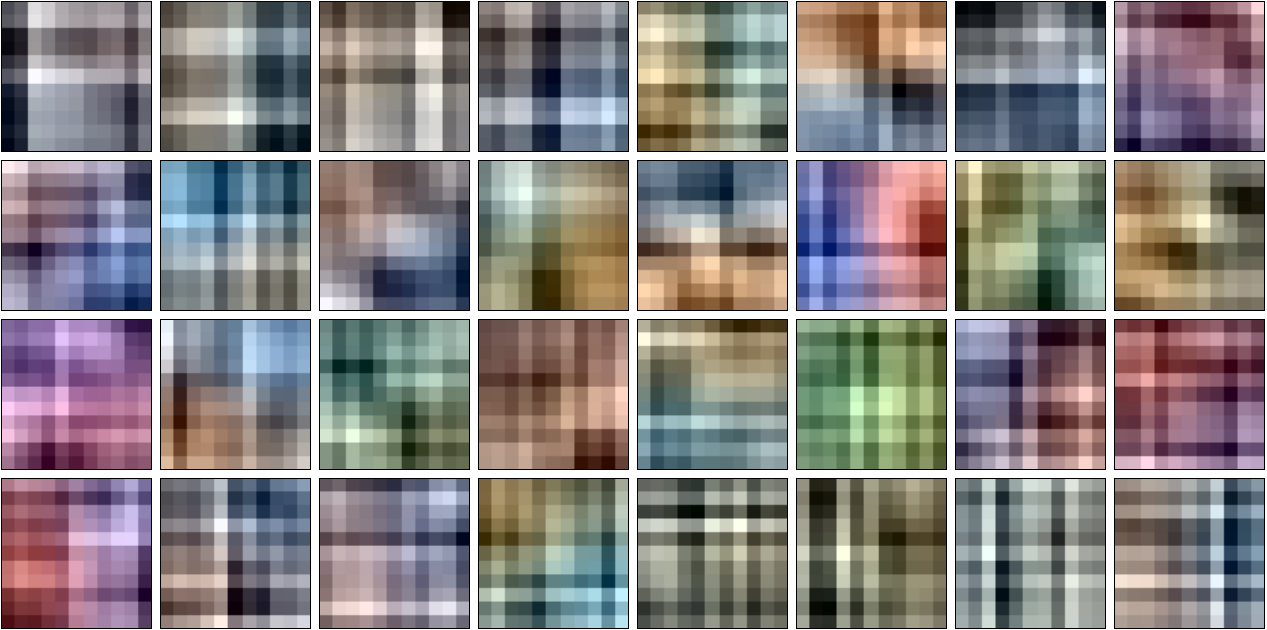}
    \caption{data: $G$, function: $G$}
\end{subfigure}
\hfill
\begin{subfigure}[t]{0.31\textwidth}
    \centering
    \includegraphics[width=\textwidth]{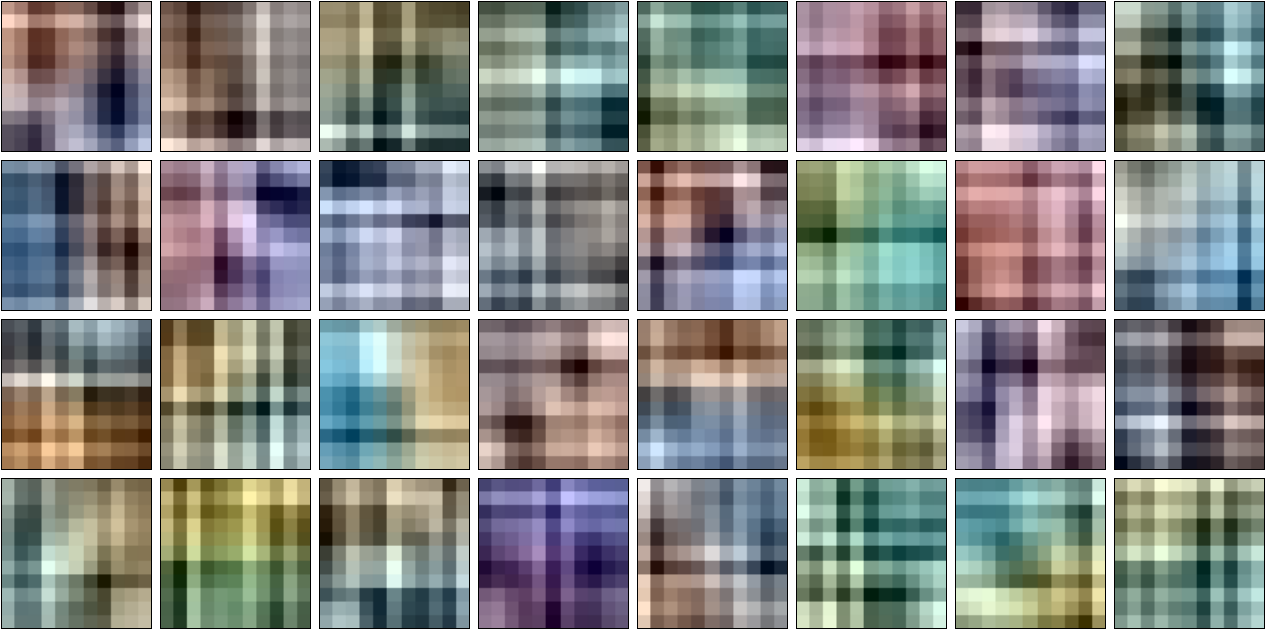}
    \caption{data: $G$, function: $G^+$}
\end{subfigure}

\vspace{0.75em}
\begin{subfigure}[t]{0.31\textwidth}
    \centering
    \includegraphics[width=\textwidth]{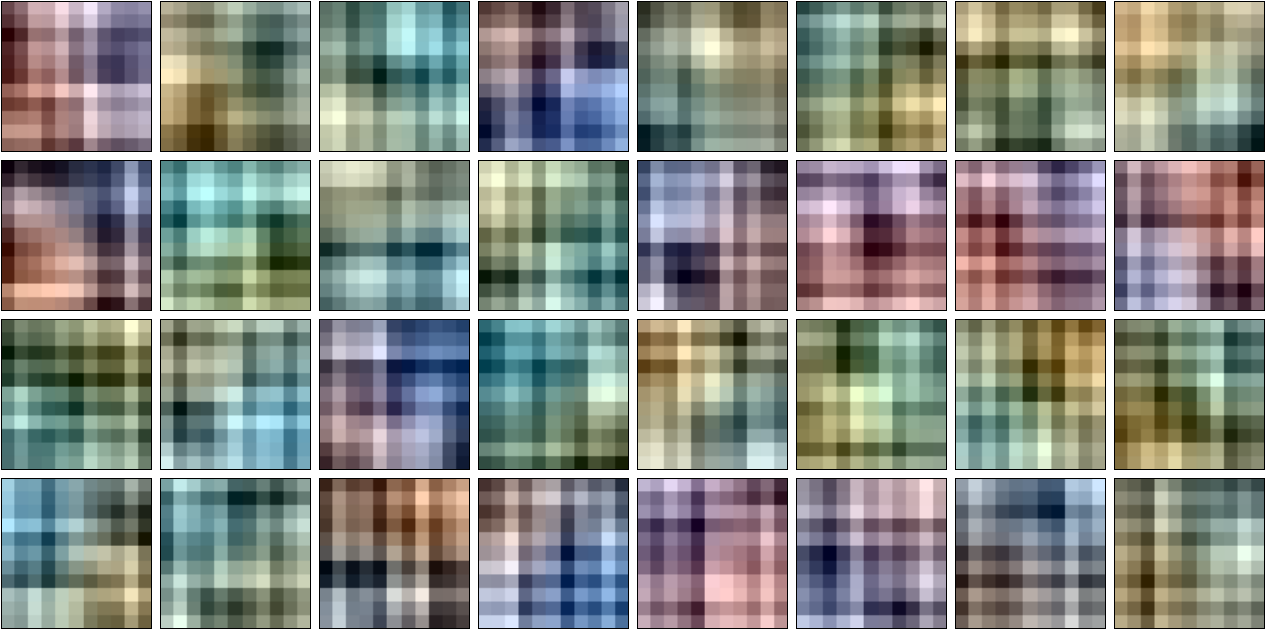}
    \caption{data: $G^+$, function: $G^-$}
\end{subfigure}
\hfill
\begin{subfigure}[t]{0.31\textwidth}
    \centering
    \includegraphics[width=\textwidth]{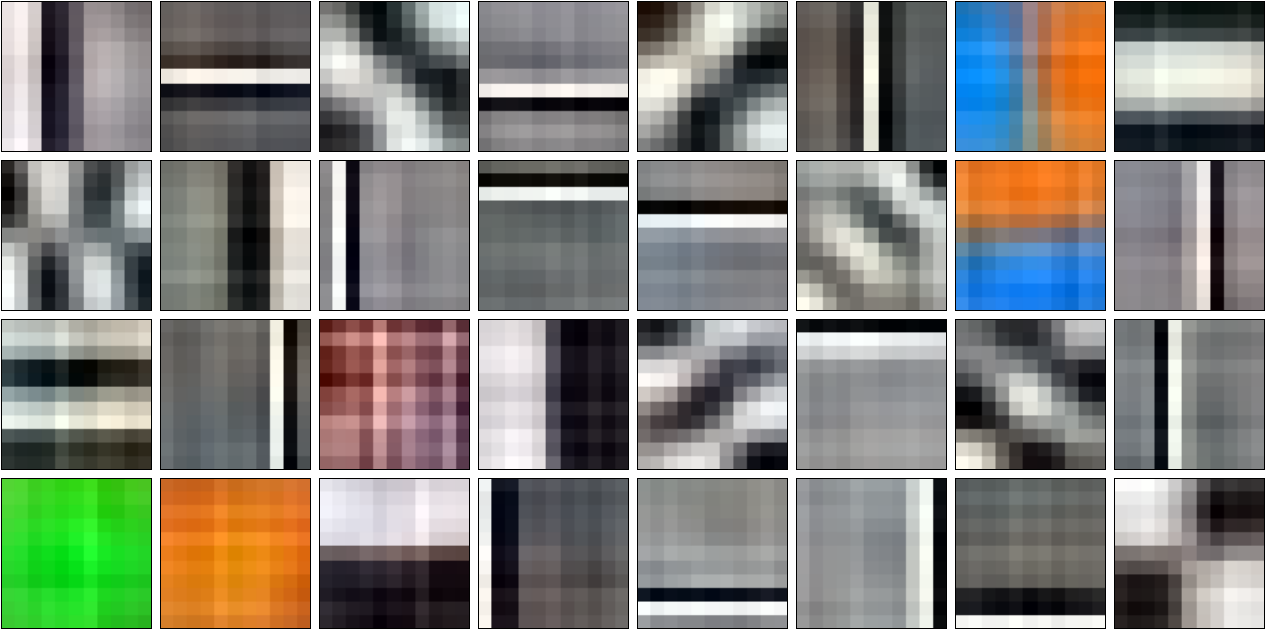}
    \caption{data: $G^+$, function: $G$}
    \label{fig:tied-dist-vs-func-optimizer-h}
\end{subfigure}
\hfill
\begin{subfigure}[t]{0.31\textwidth}
    \centering
    \includegraphics[width=\textwidth]{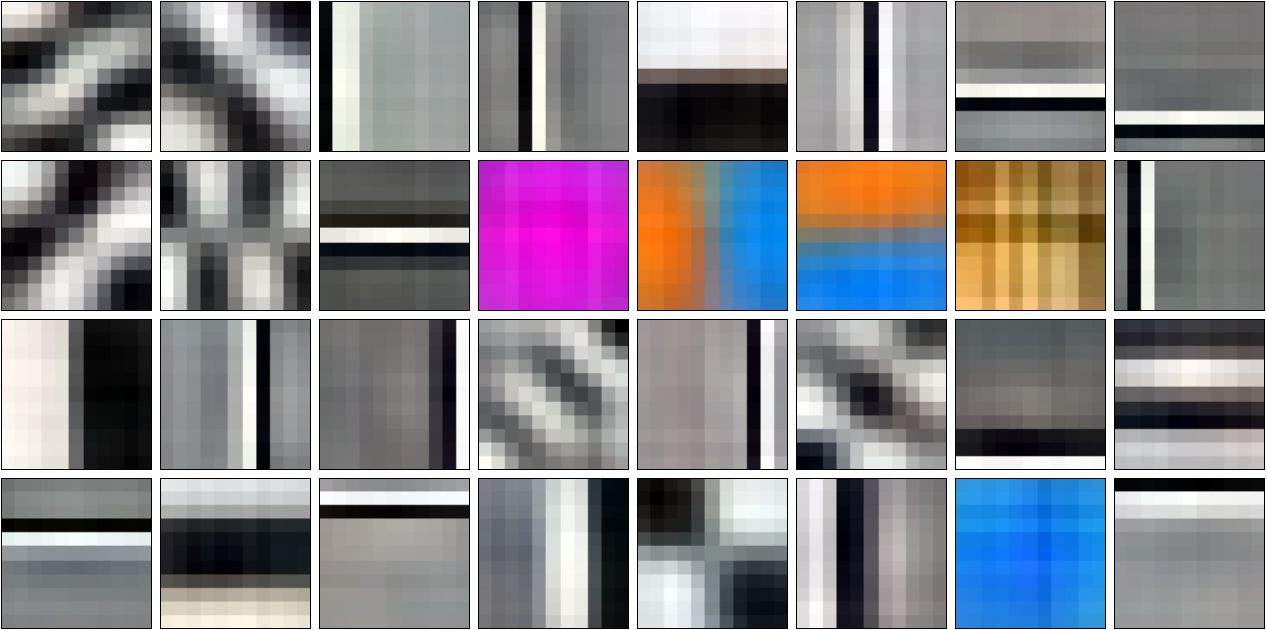}
    \caption{data: $G^+$, function: $G^+$}
\end{subfigure}

\caption{Performance of the tied models under distributional misspecification on $D_{\mathrm{syn}}^{=}$ using Adam optimizer. When variances are equal, the Gaussian model (function $G$) should not be able to recover the filters with super-Gaussian data (data $G^+$), yet when using adaptive optimizers such as Adam, the filters are recovered (\ref{fig:tied-dist-vs-func-optimizer-h}).}
\label{fig:tied-dist-vs-func-optimizer}

\end{figure}

Adaptive optimizers scale the gradient element-wise, which can have unintended side effects. One case where we observed this experimentally (see Fig.~\ref{fig:tied-dist-vs-func-optimizer-h}) is when the sources are super-Gaussian with unit variance, but the model assumes Gaussian sources, i.e.\ where $g(y) = \tfrac{1}{2} y^2$. In theory, the model should not be able to recover the filters, but the Adam optimizer nevertheless recovered them.

The likely explanation is that once the gradients stabilize and become roughly constant, the Adam update behaves like sign gradient descent, mirroring the behaviour expected under a super-Gaussian prior. To see why, recall that the Adam parameter update takes the form
\begin{equation}
  \Delta\theta_t = -\eta \frac{\hat{m}_t}{\sqrt{\hat{v}_t} + \epsilon},
\end{equation}
where $\hat{m}_t$ and $\hat{v}_t$ denote the bias-corrected first and second moment estimates (the exponentially decaying averages of past gradients and squared gradients, respectively). Assuming the gradients are approximately constant at $g_t \approx c$, these moment estimates converge to
\begin{equation}
  \hat{m}_t \approx c, \qquad \hat{v}_t \approx c^2.
\end{equation}
Substituting these approximations into the update rule yields
\begin{equation}
  \Delta\theta_t \approx -\eta \frac{c}{\sqrt{c^2} + \epsilon}
  = -\eta \frac{c}{|c| + \epsilon}
  \approx -\eta\,\mathrm{sign}(c),
\end{equation}
for $|c| \gg \epsilon$.

\FloatBarrier
\section{Sparse weights}
\label{ap:sparse-weights}
Methods that assume sparsity of the principal eigenvectors have generally been called sparse PCA \citep{zou2006sparse, shen2008sparse}. Their utility is that they can resolve the identifiability problem when the sources are isotropic Gaussian.

Consider now the case where the sources are isotropic Gaussian. Such a model is unidentifiable based on an assumption about the source; however, if the weights are sparse, then this model becomes identifiable. In other words, the sources cannot tell us anything about the semi-orthogonal transformation, but knowing something about the semi-orthogonal transformation, such as that it is sparse, allows us to recover it.

Consider the model
\begin{equation}
    p(\mW|\vx,\vy,\vxr )          \propto p(\vxr |\vy,\vx,\mW)p(\mW)           
\end{equation}
where
\begin{equation}
    p(\mW)            \propto \prod_i\prod_je^{-\beta |(\mW)_{ij}| }.
\end{equation}
The corresponding loss is
\begin{equation}
      \cL(\mW) = \Exp{\ell(\mW)} = \frac{1}{2}\Exp{||\vx - \vx\mW\mW^T||^2_2} +  \beta\sum_{i=1}^p\sum_{j=1}^k  |(\mW)_{ij}|.
      \label{eq:tied-sparse-w-prior}
\end{equation}

\begin{figure}[htbp]
\centering

\begin{subfigure}[t]{0.31\textwidth}
    \centering
    \includegraphics[width=\textwidth]{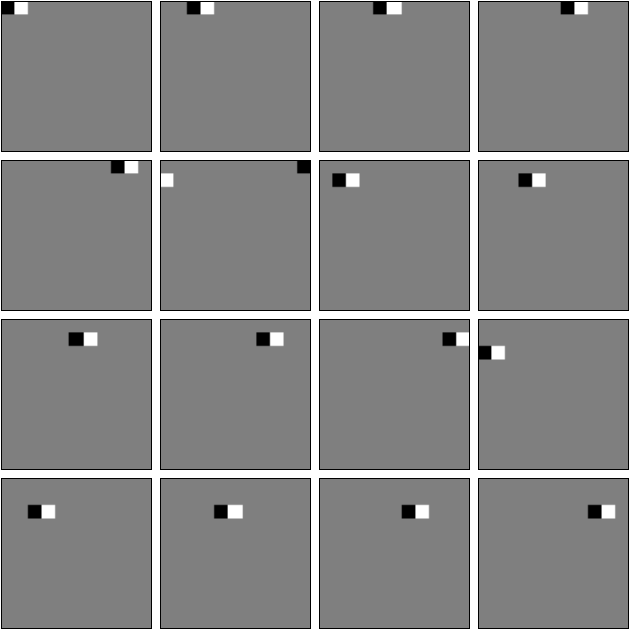}
    \caption{Original}
\end{subfigure}
\hfill
\begin{subfigure}[t]{0.31\textwidth}
    \centering
    \includegraphics[width=\textwidth]{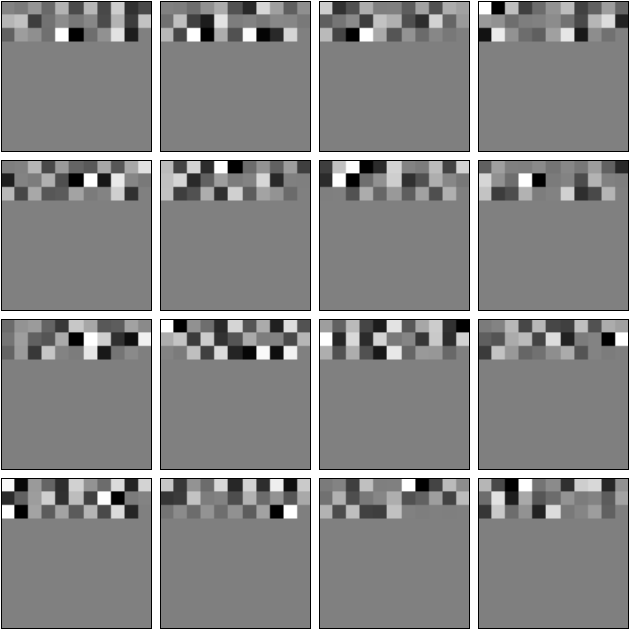}
    \caption{Recovery using linear PCA. Unidentifiable.}
\end{subfigure}
\hfill
\begin{subfigure}[t]{0.31\textwidth}
    \centering
    \includegraphics[width=\textwidth]{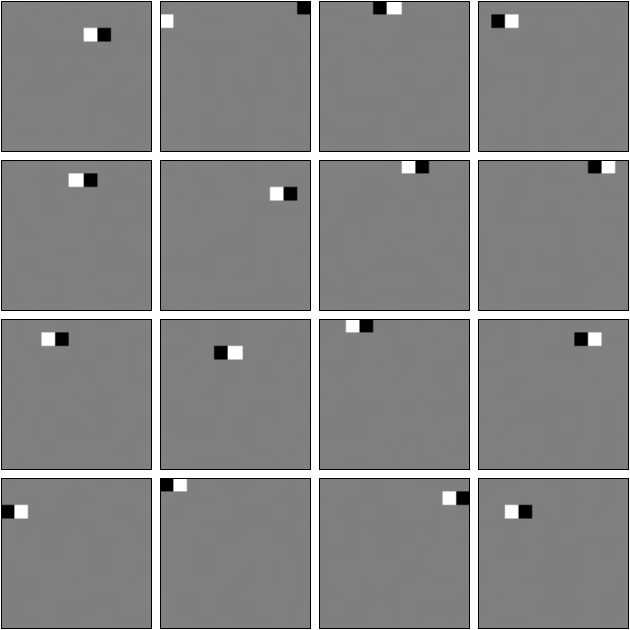}
    \caption{Recovered using sparse prior (Eq.~\ref{eq:tied-sparse-w-prior}). Identifiable.}
\end{subfigure}
\caption{Recovery of sparse filters using the tied autoencoder with a sparse prior on $\mW$.}
\label{fig:sparse-weights}
\end{figure}

Figure~\ref{fig:sparse-weights} shows an example of 16  sparse orthogonal 11x11 impulse filters and their recovery. The training data was generated by sampling $\mY \in \mathbb{R}^{n\times16}$ from an isotropic Gaussian and applying the filters in matrix form:
\begin{equation*}
    \mX = \mY_*\mE_*^T,
\end{equation*}
where $\mE_* \in \mathbb{R}^{121\times 16}$. These filters are eigenvectors of the covariance matrix, where we have 
\begin{equation*}
    \Exp{\vx^T\vx} = \mE_*\Exp{\vy_*^T \vy_*}\mE_*^T =  \mE_*\mI\mE_*^T = \mE_*\mE_*^T.
\end{equation*}

\end{document}

\end{document}